\ifdefined\XeTeXversion\else\pdfoutput=1\fi
\documentclass[10pt,a4paper]{article}
\ifdefined\XeTeXversion\else\pdfminorversion=7\fi
\usepackage[margin=1.80cm, top=1.85cm, bottom=1.82cm, headheight=20pt, headsep=10pt, footskip=22pt]{geometry}

\usepackage[T1]{fontenc}
\ifdefined\XeTeXversion\else\usepackage[utf8]{inputenc}\fi
\usepackage{tgtermes}
\usepackage[scale=0.92]{tgheros}
\usepackage[scale=0.84]{tgcursor}

\usepackage{amsmath,amssymb,mathtools,bm,amsthm}
\usepackage{booktabs,tabularx,array,multirow,makecell}
\usepackage{graphicx}
\usepackage[table]{xcolor}
\usepackage{caption}
\usepackage{fancyhdr}
\usepackage[nobottomtitles*]{titlesec}
\usepackage{enumitem}
\usepackage{needspace}
\usepackage[above]{placeins}
\usepackage{tocloft}
\usepackage[authoryear,sort&compress,round]{natbib}
\usepackage{hyperref}
\usepackage[capitalize,noabbrev]{cleveref}

\definecolor{aspSlate}{HTML}{1E293B}
\definecolor{aspTeal}{HTML}{0F4C5C}
\definecolor{aspGray}{HTML}{64748B}
\definecolor{aspBorder}{HTML}{CBD5E1}
\definecolor{aspTint}{HTML}{F8FAFC}
\definecolor{aspTealTint}{HTML}{F0F7F9}

\newcommand{\mpblock}[1]{\par\addvspace{4pt}\noindent{\sffamily\bfseries\color{aspSlate}#1}\hspace{0.45em}\ignorespaces}

\newcommand{\ASlead}[1]{\par\addvspace{4pt}\noindent{\sffamily\bfseries\color{aspSlate}#1.}\hspace{0.45em}\ignorespaces}

\newcommand{\rwpart}[1]{\par\addvspace{6pt}\noindent{\sffamily\bfseries\color{aspSlate}#1.}\hspace{0.45em}\ignorespaces}
\newcommand{\appsub}[1]{\par\addvspace{7pt}\Needspace{5\baselineskip}\noindent{\sffamily\normalsize\bfseries\color{aspSlate}#1\par}\nobreak\vspace{2pt}\noindent\ignorespaces}

\newcommand{\ASpart}[1]{}
\newcommand{\ASpage}[1]{\par\addvspace{6pt}\Needspace{5\baselineskip}\ASpart{#1}}

\newcommand{\ASfig}[4][1]{%
  \begin{figure}[!htbp]
    \centering
    \includegraphics[width=#1\linewidth]{figures/figure-#2.pdf}
    \caption{#4}\label{fig:asp-#3}
  \end{figure}}

\newcommand{\code}[1]{{\ttfamily #1}}
\newcommand{\thdr}[1]{\begin{tabular}{@{}c@{}}#1\end{tabular}}

\newcommand{\tblgroup}[2]{\multicolumn{#1}{@{}l}{\textit{#2}}}
\newcommand{\tblnote}[1]{%
  \par\vspace{2.5pt}%
  \noindent\begin{minipage}{\linewidth}\sffamily\scriptsize\color{aspGray}#1\end{minipage}\par}

\newcommand{\pic}[2]{\includegraphics[width=#1\linewidth]{#2}}
\newcolumntype{L}{>{\raggedright\arraybackslash}X}

\newcommand{\wide}[2]{%
  \par\begingroup\sffamily\footnotesize\setlength{\tabcolsep}{3.2pt}\noindent
  \begin{tabular*}{\linewidth}{@{\extracolsep{\fill}}#1@{}}\toprule #2 \\ \bottomrule\end{tabular*}
  \par\endgroup}
\newcommand{\wideS}[2]{%
  \par\begingroup\sffamily\scriptsize\setlength{\tabcolsep}{2.4pt}\noindent
  \begin{tabular*}{\linewidth}{@{\extracolsep{\fill}}#1@{}}\toprule #2 \\ \bottomrule\end{tabular*}
  \par\endgroup}

\newcounter{asproc}
\newenvironment{ASprocedure}[2]{%
  \par\addvspace{6pt}\noindent\begin{minipage}{\linewidth}%
  \refstepcounter{asproc}\label{alg:asp-#1}\small
  {\color{aspSlate}\hrule height 0.9pt}\vspace{4.5pt}
  {\sffamily\bfseries\color{aspSlate}Algorithm \theasproc\enspace}\textbf{#2}\par\vspace{4.5pt}
  {\color{aspBorder}\hrule height 0.5pt}\vspace{3pt}%
  \begin{enumerate}[leftmargin=1.9em,topsep=2pt,itemsep=2pt,parsep=0pt]}
  {\end{enumerate}\vspace{3pt}{\color{aspSlate}\hrule height 0.9pt}\end{minipage}\par\addvspace{6pt}}

\newcommand{\algkw}[1]{{\sffamily\bfseries\color{aspTeal}#1}}
\newcommand{\algtag}[1]{\begingroup\setlength{\fboxsep}{1.6pt}\colorbox{aspTealTint}{\sffamily\scriptsize\bfseries\color{aspTeal}#1}\endgroup}
\newcommand{\algio}[2]{\par\vspace{1.2pt}\noindent\algtag{In}\;#1\;\;{\color{aspTeal}$\longrightarrow$}\;\;\algtag{Out}\;#2\par\vspace{1.2pt}\noindent\ignorespaces}

\newenvironment{ASalgorithm}[4]{%
  \par\addvspace{7pt}\noindent\begin{minipage}{\linewidth}%
  \refstepcounter{asproc}\label{alg:asp-#1}\small
  {\color{aspSlate}\hrule height 0.9pt}\vspace{4pt}
  {\sffamily\bfseries\color{aspSlate}Algorithm \theasproc\enspace}\textbf{#2}\par\vspace{3.5pt}
  {\color{aspBorder}\hrule height 0.5pt}\vspace{3.5pt}%
  \noindent\begin{tabularx}{\linewidth}{@{}l>{\raggedright\arraybackslash}X@{}}
    {\sffamily\footnotesize\bfseries\color{aspSlate}Input:} & {\footnotesize #3} \\
    {\sffamily\footnotesize\bfseries\color{aspSlate}Output:} & {\footnotesize #4}
  \end{tabularx}\par\vspace{3.5pt}
  {\color{aspBorder}\hrule height 0.5pt}\vspace{2pt}%
  \begin{enumerate}[leftmargin=1.7em,topsep=2pt,itemsep=4pt,parsep=0pt]}
  {\end{enumerate}\vspace{3.5pt}{\color{aspSlate}\hrule height 0.9pt}\end{minipage}\par\addvspace{7pt}}

\newtheorem{ASprop}{Proposition}[section]
\newcommand{\asR}{\mathbb{R}}
\newcommand{\asE}{\mathbb{E}}
\newcommand{\trc}{\operatorname{tr}}
\newcommand{\asdiag}{\operatorname{diag}}
\newcommand{\asDiag}{\operatorname{Diag}}
\newcommand{\asrank}{\operatorname{rank}}
\newcommand{\ascol}{\operatorname{col}}
\newcommand{\asRMSE}{\mathrm{RMSE}}
\newcommand{\asnorm}[1]{\lVert #1\rVert}
\newcommand{\aspos}[1]{[#1]_+}
\newcommand{\relu}{\operatorname{ReLU}}
\newcommand{\gelu}{\operatorname{GELU}}
\newcommand{\asref}[1]{Appendix~\ref{app:asp-#1}}

\hypersetup{
  colorlinks=true,
  linkcolor=aspTeal,
  citecolor=aspTeal,
  urlcolor=aspTeal,
  bookmarksopen=true,
  bookmarksopenlevel=1,
  bookmarksdepth=3,
  pdftitle={NeuroCRISPR: A Weight-Space Programming System via Generalized Schur-Complement Absorption},
  pdfauthor={Nanjing University, LogicOrigin},
  pdfdisplaydoctitle=true
}

\renewcommand{\arraystretch}{1.12}

\DeclareCaptionLabelSeparator{yxbar}{\textbf{ | }}
\titleformat{\section}
  {\sffamily\Large\bfseries\color{aspSlate}}
  {\thesection}{0.6em}{}
  [\vspace{2pt}{\color{aspBorder}\titlerule[0.5pt]}]
\titlespacing*{\section}{0pt}{12pt}{6pt}

\titleformat{\subsection}
  {\sffamily\large\bfseries\color{aspTeal}}
  {\thesubsection}{0.55em}{}
\titlespacing*{\subsection}{0pt}{10pt}{4pt}

\titleformat{\subsubsection}
  {\sffamily\fontsize{10.8}{13}\selectfont\bfseries\color{aspSlate}}
  {\thesubsubsection}{0.5em}{}
\titlespacing*{\subsubsection}{0pt}{9pt}{3.5pt}

\fancypagestyle{firstpage}{%
  \fancyhf{}
  \renewcommand{\headrulewidth}{0pt}
  
}
\renewcommand{\headrulewidth}{0.4pt}
\renewcommand{\headrule}{\hbox to\headwidth{\color{aspBorder}\leaders\hrule height \headrulewidth\hfill}}

\tocloftpagestyle{fancy}

\begin{document}
\ifdefined\XeTeXversion\fi

% Page 1: Title, logos, abstract, teaser
% Frontmatter adapted to yx template design (Page 1: logos, title, abstract, teaser)
\thispagestyle{firstpage}
\pdfbookmark[1]{Abstract}{abstract}

\noindent
\begin{minipage}{\textwidth}
  \begin{minipage}[c]{0.68\textwidth}
    \raisebox{-0.5pt}{\includegraphics[height=20.5pt]{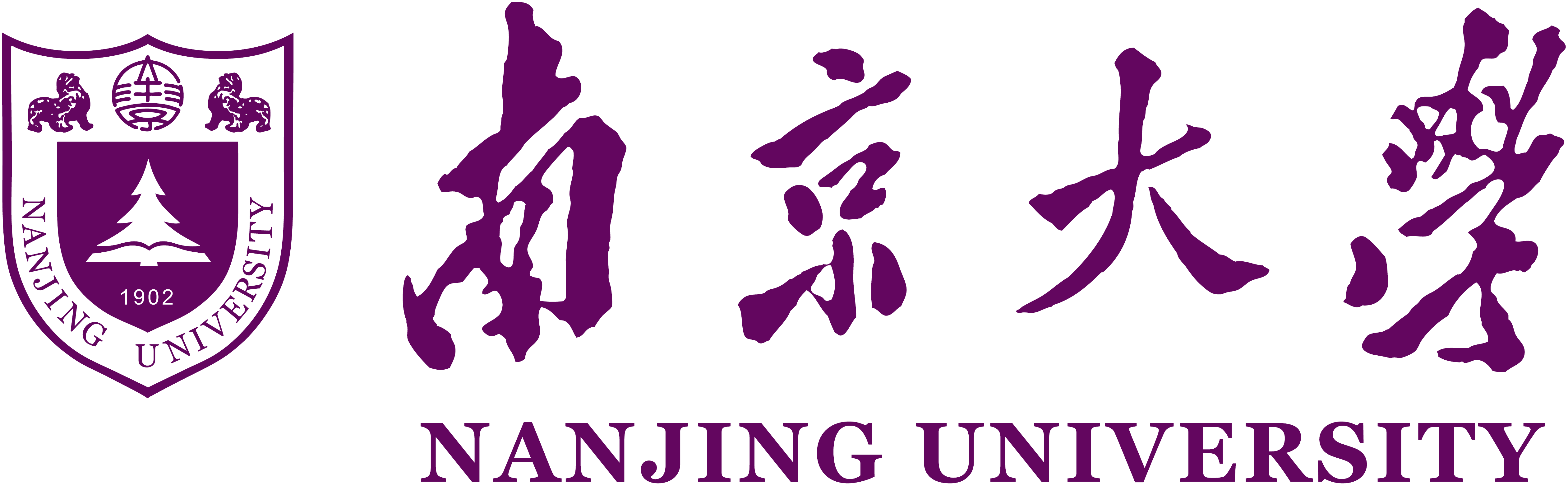}}%
    \hspace{10pt}%
    {\color{aspBorder}\rule[-2pt]{0.55pt}{21pt}}%
    \hspace{10pt}%
    \raisebox{1.5pt}{\includegraphics[height=16.5pt]{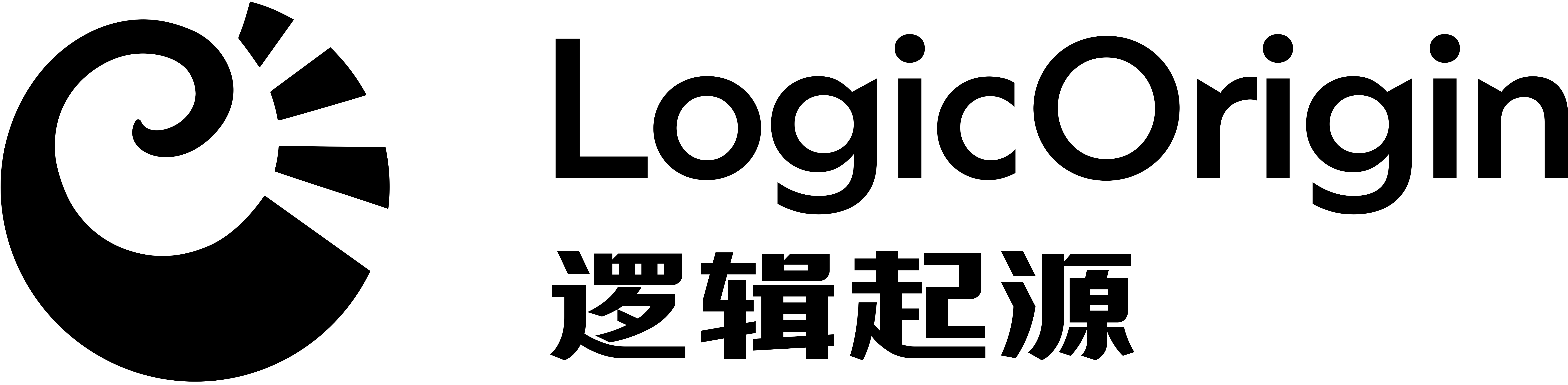}}%
  \end{minipage}\hfill
  \begin{minipage}[c]{0.30\textwidth}
    \raggedleft\sffamily\footnotesize\color{aspGray}
    \textbf{NeuroCRISPR}\;\textbar\;Technical Report\\
    Weight-Space Programming
  \end{minipage}
\end{minipage}

\vspace{4pt}
{\color{aspBorder}\hrule height 0.6pt}
\vspace{10pt}

\begin{center}
  {\sffamily\fontsize{17.5}{21.5}\selectfont\bfseries\color{aspSlate}
    NeuroCRISPR: A Weight-Space Programming System via\\[2pt]
    Generalized Schur-Complement Absorption\par}
  \vspace{6pt}
  {\sffamily\normalsize\color{aspTeal}\bfseries Nanjing University, LogicOrigin\par}
  \vspace{2pt}
  {\sffamily\small\href{https://neurocrispr.github.io/}{\color{aspTeal}https://neurocrispr.github.io/}\par}
\end{center}

\vspace{7pt}
\noindent
\fcolorbox{aspBorder}{aspTint}{%
  \begin{minipage}{\dimexpr\textwidth-2\fboxsep-2\fboxrule\relax}
    \vspace{2pt}
    {\sffamily\small\bfseries\color{aspSlate}Abstract}\vspace{3pt}\par
    \small\setlength{\parskip}{3.5pt}\setlength{\parindent}{0pt}
    \textbf{We propose NeuroCRISPR, a mathematical framework for weight-space programming that uses the Schur complement to uncover and exploit functional redundancy in pretrained neural networks.} Deep neural networks have long been regarded as black boxes, with their learned capabilities distributed and entangled across millions or billions of parameters. Even with full access to their weights, it remains difficult to determine where a new behavior can be written, how the corresponding weights should be modified, and how existing capabilities can be preserved.

\textbf{Our key insight is that even fully active neurons can be functionally redundant when their contribution can be reconstructed by other neurons.} Building on this observation, we develop Generalized Schur-Complement Absorption (G-Schur), which analyzes the contribution of each neuron and computes weight updates for the remaining neurons to compensate for the vacated ones. The vacated neurons can be removed for compression or edited to implement new behaviors. In other words, \textbf{G-Schur provides a mathematical approach to reorganizing dense neural networks and releasing capacity for programmable editing without laborious training}. Further, we develop conditional activation and cross-layer signal routing to enable the direct programming of more complex context-dependent behaviors.

We validate NeuroCRISPR across 21 experiments in 5 domains, for example: \textbf{(1) Robotics}: compressing robot policies while preserving task success, and editing weights to insert a backflip skill directly into a walking humanoid policy without retraining; \textbf{(2) Vision}: editing weights to extend a pinhole-camera 3D reconstruction model to handle real fisheye cameras without calibration while keeping pinhole-camera views intact; \textbf{(3) Language}: injecting a rule in weight space to stop a reasoning language model from looping through repeated self-checks so it reaches the answer sooner and more reliably; \textbf{(4) Audio}: adjusting model weights to mute a chosen speaker in a text-to-speech model while leaving other voices unchanged; and \textbf{(5) Science}: compressing fluid-simulation physics-informed neural networks (PINNs) while predicting their pruning error before any channel is removed.

\textbf{These results reveal a fundamental connection between compression and programming: the functional redundancy that allows a neural network to become smaller also provides the capacity to acquire new functions.}

    \vspace{2pt}
  \end{minipage}%
}

\vspace{8pt}
\noindent
\begin{minipage}{\textwidth}
  \centering
  \includegraphics[width=\textwidth,trim=6bp 6bp 6bp 4bp,clip]{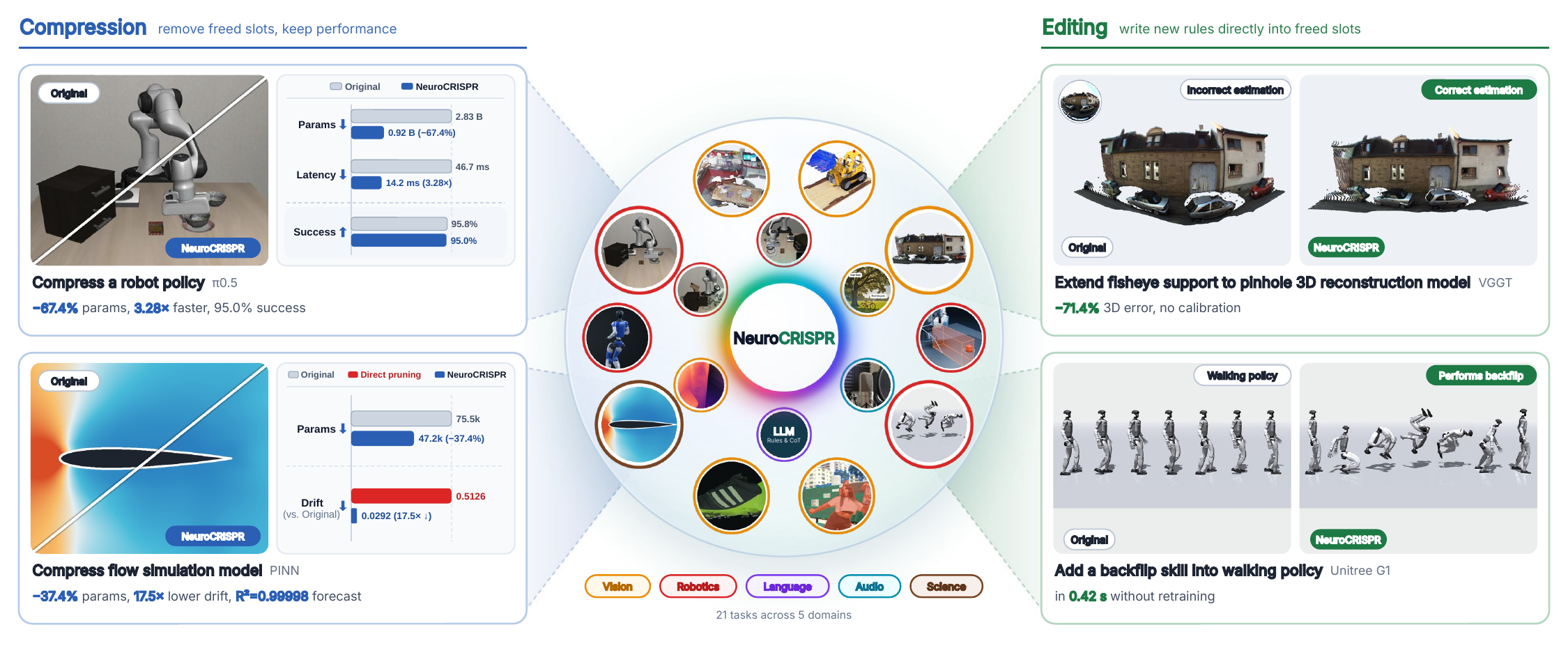}
  \captionof{figure}{\textbf{Compression and weight editing with NeuroCRISPR.} Across 21 tasks in 5 domains (center), NeuroCRISPR frees redundant slots inside pretrained weights without changing the architecture, either removing them for compression (left) or writing new rules into them for editing (right). Four zoomed examples compare Original against NeuroCRISPR: compressing the $\pi_{0.5}$ robot policy (paired with depth reduction and trajectory distillation for deployment) and an airfoil flow PINN (left), and extending fisheye support to the pinhole 3D model VGGT as well as adding a backflip skill to a Unitree~G1 walking policy without retraining (right).}\label{fig:teaser}
\end{minipage}

\clearpage

% Table of Contents (dedicated Page 2)
\begingroup
\pdfbookmark[1]{Contents}{contents}
\markboth{Contents}{}
\setlength{\parskip}{0pt}
\tableofcontents
\endgroup
\clearpage

% Section 1: Introduction
\Needspace{6\baselineskip}
\section{Introduction}\label{sec:intro}

We propose \textbf{NeuroCRISPR}, a mathematical framework for weight-space programming that unifies model compression and editing. \textbf{Our central insight is that fully active neurons can be functionally redundant and can be converted into programmable capacity.} Using the Schur complement~\citep{zhang}, we compute how to transfer the joint contribution of a group of active neurons to the remaining neurons. We can then remove the freed neurons for compression or reprogram them within the original architecture even without training.

Structured pruning seeks channels we can remove with little loss in performance~\citep{struct}. Second-order methods estimate the cost of removing weights and adjust the remaining weights to compensate~\citep{obs,obc,zip}. Yet these methods stop at discarding the vacated channels rather than reusing them for new behavior.

Model editing starts from the desired change. ROME~\citep{rome} and MEMIT~\citep{memit} update weights in selected layers to rewrite learned associations, while AlphaEdit~\citep{alpha} constrains updates to preserve mappings on a protected subspace. Coding agents can write programs that edit model weights~\citep{coding,weight}. Because these updates modify active weights directly, they do not separate freeing capacity from writing new behavior.

NeuroCRISPR links these two objectives through three questions. How accurately can the remaining channels reproduce the original computation? Can this layer tell when to trigger the edit and when to stay silent? Can the freed channels actually produce the change we want? We call these properties \textbf{compressibility}, \textbf{identifiability}, and \textbf{writability}. We use all three to choose where to edit.

\begin{figure}[!htbp]
  \centering
  \includegraphics[width=.96\linewidth]{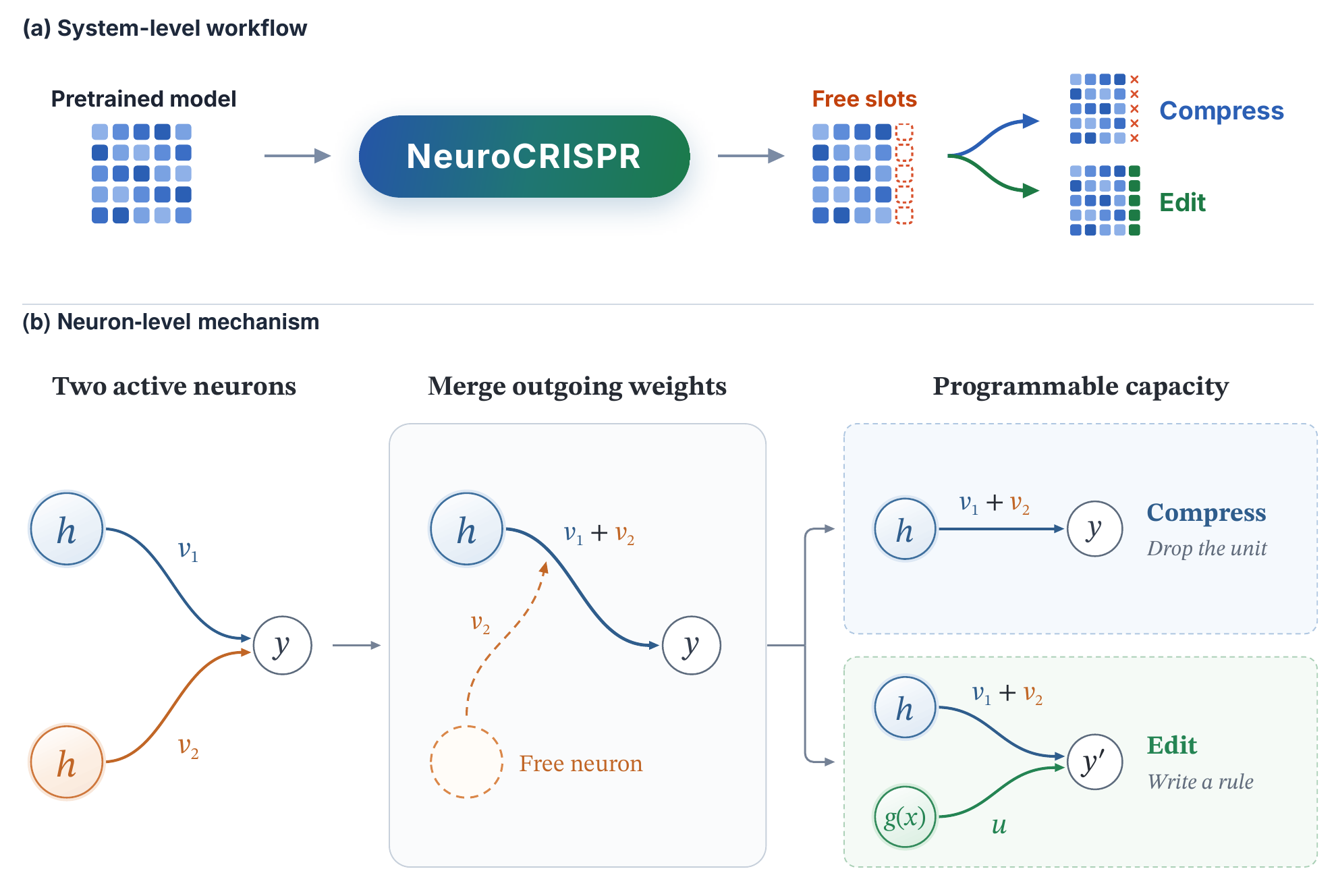}
  \caption{\textbf{Workflow and neuron-level mechanism of NeuroCRISPR.} (a)~NeuroCRISPR absorbs redundant channels into surviving weights to create free slots that can be removed for compression or reprogrammed for editing. (b)~At the neuron level, merging the outgoing weights of redundant active units frees a neuron to be dropped or reused for a conditional rule.}\label{fig:capacity}
\end{figure}

Consider two neurons with identical activations $h$ (Figure~\ref{fig:capacity}). Their joint contribution to a linear layer is $v_1h + v_2h = (v_1 + v_2)h$. Assigning the summed outgoing weights to the first neuron and zeroing those of the second preserves the output exactly. More generally, the remaining neurons can still approximate a group's output together, even when no two neurons match. This lets a fully active layer make room for new rules without adding parameters or changing the network architecture.

To decide which neurons to free and how to update the remaining weights, we pass a small set of calibration inputs through the layer. Using the Schur complement, we compute in closed form both the smallest error from freeing a group of neurons and the weight update that compensates for them. Because this cost accounts for both activation correlations and outgoing weights, we can compare candidate groups before modifying the network. We extend this idea to deep networks with \textbf{Generalized Schur-Complement Absorption (G-Schur)}. G-Schur allocates freed channels across layers according to how sensitive the model output is to each layer. Since updating an earlier layer slightly shifts the inputs to later layers, it then refits the layers from front to back so each layer still matches its original output.

We use the network's own nonlinearity as a gate (\textbf{Half-Space Gating}) to program a freed channel. We set its incoming weights so the gate stays silent on normal inputs and turns on only when the target condition holds, and set its outgoing weights to add the desired change. When the condition appears in an earlier layer than the edit, \textbf{Schur-Bus} passes that signal forward through freed channels along existing connections, so a deeper layer can act on both upstream and local conditions without adding extra paths.

\textbf{NeuroCRISPR can also write multiple distinct rules into the same model.} Assigning each rule its own channels lets us disable or replace one rule while retaining the weights of the others. In a 3D reconstruction model, for example, we can vary an object's color while keeping a background cleanup rule active. Disabling a rule leaves the shared compensation intact.

We evaluate NeuroCRISPR in \textbf{21 experiments across 5 domains}: vision, robotics, language, audio, and science. \textbf{(1) For compression,} the SuperMimic humanoid controller~\citep{super} retains a 93.6\% success rate on motion trials with 30.2\% fewer parameters (versus 97.6\% for the original model), and our pre-pruning formula predicts fluid-field error before any channel is removed. \textbf{(2) For editing,} appearance changes in neural rendering keep untouched regions much closer to the original than linear whitening, while SAM~3~\citep{sam3} learns to segment a tagged rework crate across scenes. Without retraining, a walking humanoid waves its arm in time with its stride at medium speed, a language model enforces an access rule without its system prompt, and a speech model mutes a specified keyword while preserving the surrounding words.

\noindent\textbf{Our contributions are threefold.}
\begin{itemize}[leftmargin=1.8em, itemsep=3pt, topsep=3pt]
  \item \textbf{One mechanism for compression and editing.} We introduce Generalized Schur-Complement Absorption (G-Schur), which estimates the cost of freeing active channels before modifying the network and updates the remaining weights so freed channels can be removed for compression or reused for editing.
  \item \textbf{Training-free rule writing via gating and routing.} We turn freed channels into conditional rules using the network's own nonlinearity (Half-Space Gating) and pass upstream signals across layers through freed channels (Schur-Bus), adding new behavior without extra parameters or architecture changes.
  \item \textbf{Composable and reversible multi-rule editing.} By assigning each rule to its own freed channels on a shared compensated model, NeuroCRISPR lets multiple rules coexist in one checkpoint so any rule can be disabled, replaced, or reversed without disturbing the others.
\end{itemize}

% Section 2: Related Work
\Needspace{6\baselineskip}
\section{Related Work}\label{sec:related}

\rwpart{From Model Compression to Capacity Reallocation}
The cost of removing a neuron depends on how much of its work other neurons can take over. Optimal Brain Surgeon uses curvature to estimate the cost of removing a weight and adjusts the remaining weights to compensate \citep{obs}. Optimal Brain Compression applies this idea to reconstructing layer outputs \citep{obc}. ZipLM removes groups of weight columns at a time \citep{zip}. Its block update and cost coincide with the local \mbox{G-Schur} solution in Appendix~\ref{app:asp-deep} for equal output weights and the same calibration objective, regularization and bias treatment. PackNet uses the parameters freed by pruning to learn new tasks \citep{pack}. A layer may be easy to compress yet lack the information a new rule needs. NeuroCRISPR checks how well other neurons can take over the original work. It also checks whether the layer can tell when to apply the rule.

\rwpart{Model Editing under Preservation Constraints}
A linear projection can store associations~\citep{bau}. Transformer feed-forward layers can act as key--value memories~\citep{geva}. ROME rewrites a factual association with a rank-one update \citep{rome}. MEMIT updates many associations across several layers \citep{memit}. AlphaEdit uses a null-space projection to protect selected associations \citep{alpha}. Suppose we want to change the output of a layer for one input and leave it unchanged for another. We free two neurons, but each responds identically to both inputs. Adjusting their outgoing weights changes both outputs by the same amount. Even with two free neurons, we cannot change just one output. NeuroCRISPR measures effective editing capacity by asking how many corrections we can make independently while preserving the outputs we specify.

\rwpart{Conditional Editing and Neuron Reprogramming}
A conditional edit specifies when a change should occur and what the model should do. Transformer-Patcher adds neurons and trains them to correct individual mistakes \citep{patch}. Stealth Edits can repurpose an existing neuron. Its incoming weights detect the target input, and its outgoing weights determine the correction \citep{stealth}. What if every neuron is already in use? \mbox{G-Schur} transfers the work of selected neurons to others in the same layer. NeuroCRISPR can then use the freed neurons to detect a condition in one layer and act on it in another. In 3D reconstruction, a white patch could be part of a wall or a studio backdrop. The transformer combines several views to identify a studio scene. \mbox{Schur-Bus} passes that signal to the layer that controls point opacity.

\rwpart{Weight-Space Programming and Rule Composition}
Language models can inspect weights, propose edits and test the results \citep{fan}. DriveSurgeon turns a neuron silent on the recorded frames into a detector for vehicles cutting in and connects it to braking \citep{drive}. WeightCode teaches an image classifier to handle noisy images. It then improves performance on low-contrast images while retaining the earlier gain \citep{weight}. Task arithmetic combines weight changes learned through fine-tuning \citep{task}. How can we switch off one rule without disturbing another? NeuroCRISPR computes a single set of weight updates to compensate for the neurons it frees. Each rule gets its own group of these neurons. In a 3D reconstruction model, we can therefore turn off the gold finish and keep the background cleanup rule active.

% Section 3: Method
\Needspace{6\baselineskip}
\ASpart{Functional redundancy}
\section{Method}\label{sec:asp-method}
\subsection{Overview and functional redundancy}\label{sec:asp-overview}

A 3D reconstruction model may fill a white studio backdrop with floating points. Removing every white region would erase real walls and parts of the object. How can we give the model a rule that suppresses only the artifacts when its neurons already serve other purposes?

NeuroCRISPR first identifies active channels whose contributions other channels can reproduce. Consider two neurons with identical responses $h(x)$ and outgoing weight vectors $v_1$ and $v_2$. Assigning $v_1+v_2$ to the first neuron and zero to the second preserves their combined output. The second neuron is now free to compute something else. We call this operation \emph{channel evacuation} (Figure~\ref{fig:asp-overview}).

\ASfig[0.86]{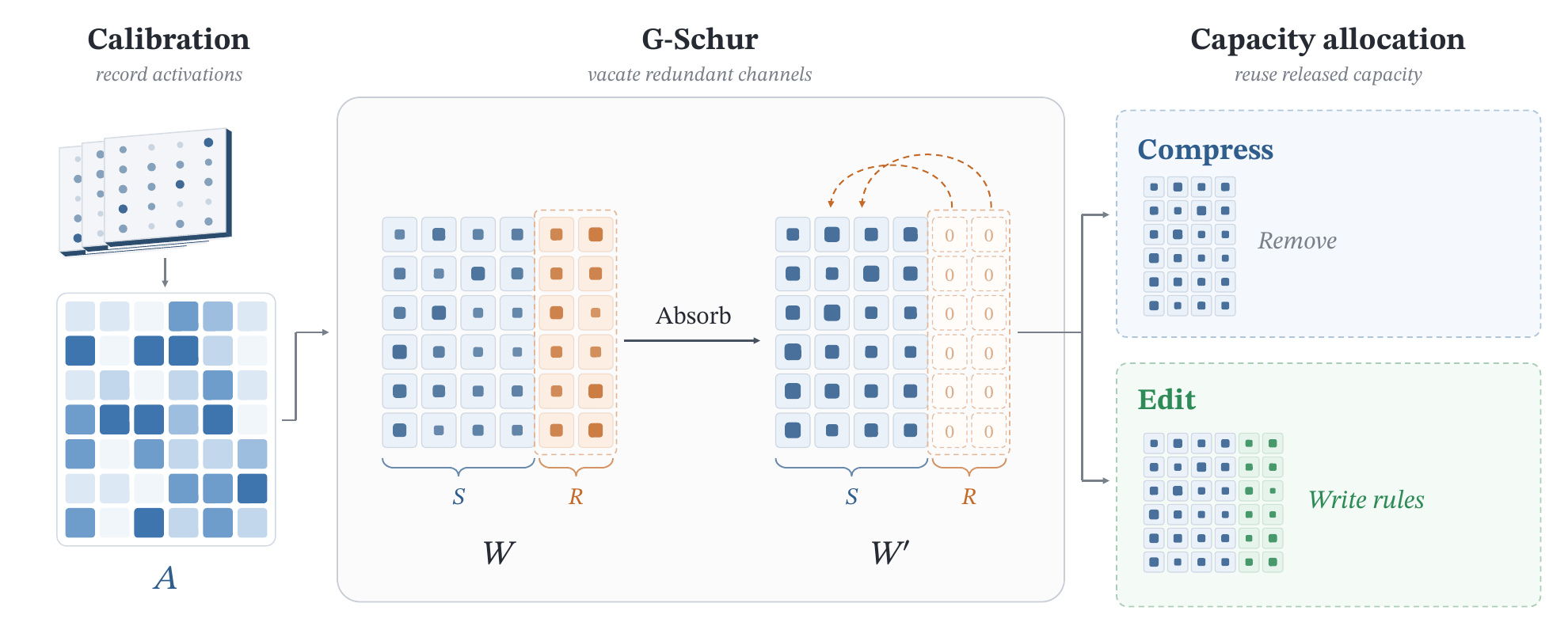}{overview}{\textbf{Workflow of G-Schur channel evacuation.} G-Schur uses calibration activations $A$ and weights $W$ to transfer the contribution of selected channels $R$ to retained channels $S$. The resulting projection $W'$ has zero columns on $R$. Compression removes those columns and their associated inputs. Editing assigns them a new function.}

\ASlead{Finding channels to reuse}
The two neurons illustrate \emph{functional redundancy}. In a dense layer, several neurons can jointly reproduce a response, each contributing a different part. Generalized Schur-Complement Absorption (\mbox{G-Schur}) uses the activations and outgoing weights to compute both the best transfer for a group of channels and the error it leaves behind. Comparing these errors tells us which channels to release first.

\ASlead{Compressing or editing the layer}
After the transfer, the selected channels have zero outgoing weights. We can remove them to shrink the layer or keep them to write a new rule. In the second neuron above, we replace $h(x)$ with a detector $g(x)$ and the zero column with a vector $u$. The layer now adds $u\,g(x)$ to its original output. The incoming weights determine when the rule fires and $u$ determines what it changes.

\ASlead{Bringing context to a local decision}
In the opening example, a local detector can identify white points. To distinguish a studio backdrop from a wall, it also needs information about the scene. NeuroCRISPR passes that signal along a sequence of vacated channels called a \emph{Schur-Bus}. The receiver combines both signals to select the points to suppress.

\ASpage{Schur-complement absorption}
\subsection{Releasing programmable capacity}\label{sec:asp-release}
\subsubsection{Schur-complement absorption}\label{sec:asp-fixed}

Consider a projection $y=Wh+b$ from $d$ channels to $q$ outputs. Stack $N$ calibration activations as rows of $A\in\asR^{N\times d}$. We want to vacate channels $R$ and retain channels $S$. Setting $W_R$ to zero removes $A_RW_R^\top$ from the output. With features and bias fixed, we approximate this contribution with an update $U$ to the retained weights. The minimum squared error per input is
\begin{equation}
 E(R)=\min_{U}\frac{1}{N}\big\|A_SU^\top-A_RW_R^\top\big\|_F^2 .
 \label{eq:asp-loss}
\end{equation}
Each column of $A_SU^\top$ is a linear combination of the retained responses. We choose the coefficients for each output coordinate separately (Figure~\ref{fig:asp-projection}).

\ASfig[0.84]{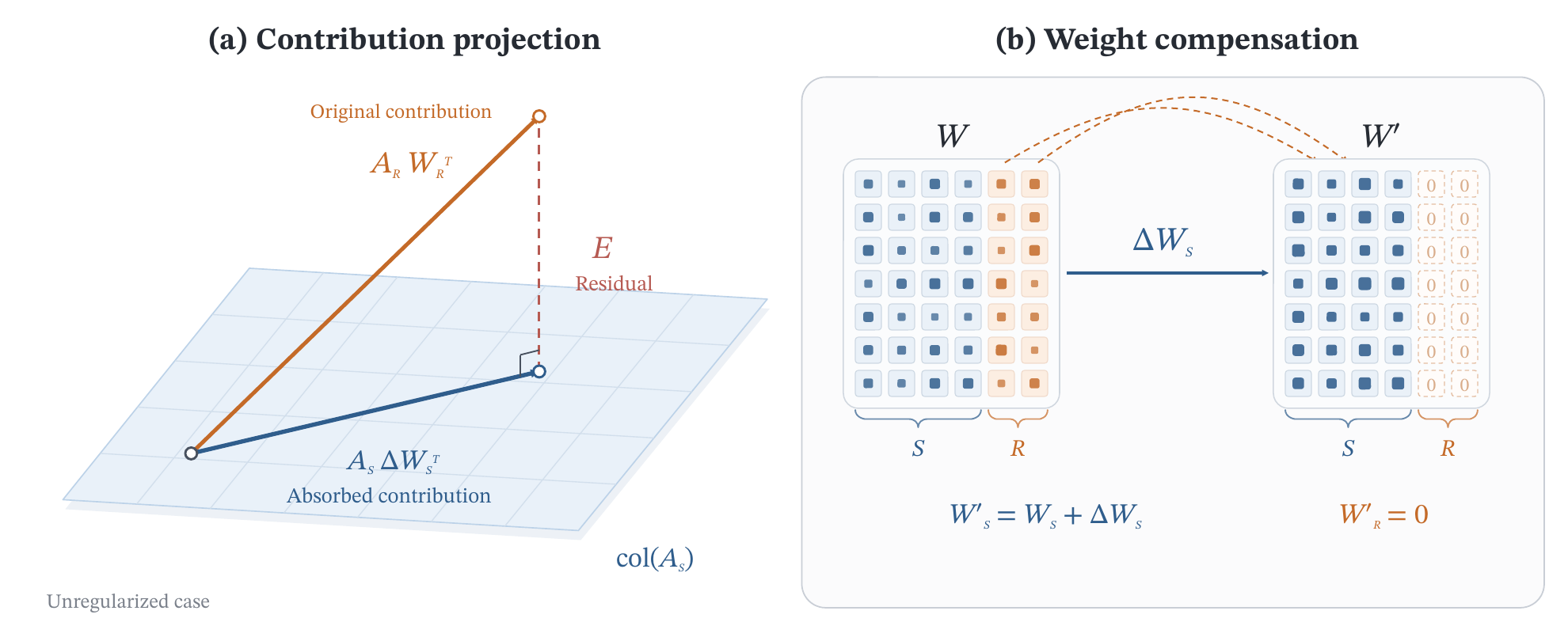}{projection}{\textbf{Subspace projection and weight compensation in Schur-complement absorption.} (a) The retained features reproduce the projection of the removed contribution onto $\ascol(A_S)$. The length of the remaining component determines the error. (b) Adding $U=\Delta W_S$ to the retained columns implements this projection in the weights.}

\begin{ASprop}[Cost of vacating a fixed set]\label{prop:asp-fixed}
Let $G=A^\top A/N$. If $G_{SS}$ is invertible, the optimal transfer and the minimum error are
\begin{align}
 U^*&=W_RG_{RS}G_{SS}^{-1},\qquad
 W'_S=W_S+U^*,\qquad W'_R=0, \label{eq:asp-fixed}\\
 E(R)&=\trc\!\left(W_R\big(G_{RR}-G_{RS}G_{SS}^{-1}G_{SR}\big)W_R^\top\right).
 \label{eq:asp-schur}
\end{align}
For any $A_S$, the transfer is exact on the calibration inputs if and only if
\begin{equation}
 (I-\Pi_S)A_RW_R^\top=0,\qquad \Pi_S=A_S A_S^\dagger .
 \label{eq:asp-exact}
\end{equation}
\end{ASprop}

\ASlead{How the weights determine which channels to release}
The projector $\Pi_S$ uses the Moore--Penrose inverse $A_S^\dagger$~\citep{penrose} to extract the part of a response spanned by the retained features. The Schur complement in Eq.~\eqref{eq:asp-schur} measures the remaining feature variation~\citep{albert,zhang}. The outgoing weights $W_R$ determine how much reaches the output.

This is why NeuroCRISPR scores channels together. Two large residuals can cancel at the output. Conversely, two identical channels can replace each other, yet removing both at once loses their common response if it lies outside the span of the remaining channels. \asref{fixed} derives the transfer and its regularized form.

\ASpage{Compensation in deep networks}
\subsubsection{Generalizing absorption to deep networks}\label{sec:asp-deep}

G-Schur proceeds in two stages. First we estimate the cost of releasing channels in each layer. Then we refit the retained weights in forward order so that each layer reproduces its original output as closely as possible from the features it will actually receive.

\ASlead{Weighting the error}
Sample weights determine which inputs contribute most to the fit. Let $\Omega$ be diagonal with nonnegative weights summing to one. Use $C=A^\top\Omega A$ for a fixed bias, or the weighted covariance for a free bias and match the mean separately. On channels with $C_{ii}>0$, set $H=C+\eta\asDiag(\asdiag C)$ with $\eta>0$ and $P=H^{-1}$. A diagonal matrix $M\succeq0$ weights output coordinates by downstream sensitivity. We use $M=I$ for local error.

In column order $(S,R)$ the weight change is $\Delta=[U,-W_R]$. The minimum cost is
\begin{equation}
 J(R)=\min_U\trc(M\Delta H\Delta^\top)
     =\trc\!\left[(W_R^\top M W_R)(P_{RR})^{-1}\right].
 \label{eq:asp-metric}
\end{equation}
For a given $R$, the update $U^*=W_RH_{RS}H_{SS}^{-1}$ attains this cost. Increasing the weight of an output coordinate favors sets that preserve it during selection. As shown in Figure~\ref{fig:asp-deep}, each transfer updates the surviving weights and changes the activations seen by downstream layers.

\ASfig[0.82]{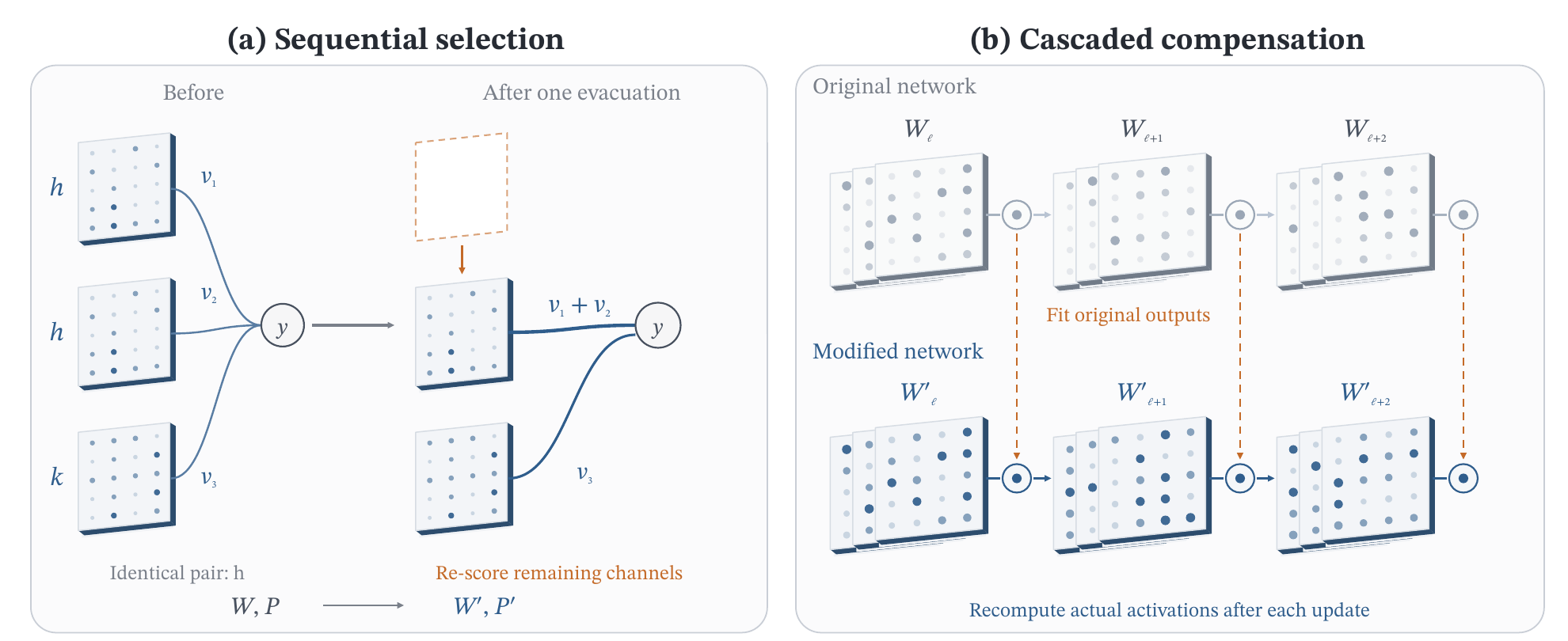}{deep}{\textbf{Cascaded multi-layer G-Schur compensation.} (a) The remaining channels inherit new weights and must be scored again. (b) Each later layer fits the original layer output from features produced by the modified network. Dashed arrows indicate calibration targets.}

\ASlead{Refitting in forward order}
Before changing the weights, we record each layer's output on the calibration inputs. We then propagate the inputs through the updated layers. Let $X_S$ denote the retained features they produce and $Y_0$ the original layer output with the common bias removed. We fit $X_SU^\top$ to the residual

\begin{equation}
 T=Y_0-X_SW_S^\top
   =A_RW_R^\top+(A_S-X_S)W_S^\top .
 \label{eq:asp-resid}
\end{equation}
The first term is the contribution of the vacated channels. The second captures the effect of earlier transfers on the retained features. The updated layer supplies the next layer's inputs.

\ASlead{Fitting a gated block}
With the gate responses fixed, the block is linear in either projection when we hold the other fixed. We alternate a least-squares fit of the down-projection with a conjugate gradient update of the up-projection. \asref{deep} gives the two solves and the estimators for $H$ and $M$.

\ASpage{Capacity allocation and preservation}
\subsubsection{Capacity allocation and preservation}\label{sec:asp-allocation}

\ASlead{Selection within a layer}
We start with all channels present and greedily vacate the eligible channel with the lowest marginal cost. For channel $p$ with current output column $w_p$, the cost at step $t$ and the cumulative cost of the first $r$ steps are
\[
 \delta_t=\frac{w_p^\top M w_p}{P_{pp}},\qquad
 J_r=\sum_{t=1}^r\delta_t .
\]
After each transfer we update the remaining weights and inverse curvature using the rank-one rule of Optimal Brain Surgeon~\citep{obs}. We score tied channels as a group using Eq.~\eqref{eq:asp-metric}. The first $r$ selections form a \emph{prefix}. Each prefix gives a candidate width. For a fixed quadratic objective in exact arithmetic, $J_r$ equals the joint cost of vacating that prefix.

\ASlead{From cost to a forecast}
Spectral-Law converts the cost curve into an error forecast for each width before we change the deployed weights. With normalized sample weights, $M=I$ and no regularization, $\sqrt{J_r/q}$ is the calibration root mean square error (RMSE) per output coordinate. For a weighted or regularized fit, we compute the same RMSE from the unpenalized output residual.

\ASlead{Budgets across layers}
For each layer $\ell$, let $D_\ell(r)$ estimate downstream distortion and $B_\ell(r)$ count parameters saved or channels released. We use the sensitivity metric or a measured gain to express layer costs in common units. For a total budget requirement $B$, we choose prefix lengths by solving
\[
 \min_{r_\ell\in\mathcal R_\ell}\ \sum_\ell D_\ell(r_\ell)
 \quad\text{subject to}\quad \sum_\ell B_\ell(r_\ell)\ge B .
\]
Each $\mathcal R_\ell$ lists the prefixes that respect the layer's channel groups. The allocation compares the cost of releasing the next group in one layer with the cost of obtaining the same capacity elsewhere. A layer with many inexpensive channels can therefore release a larger fraction of its width. For a rule spanning several layers, we select groups along a connected path. \asref{budget} gives the allocation algorithm.

\ASlead{Measuring the transfer}
After refitting in forward order, we cast the weights and bias to deployment precision and measure the difference from the original layer output $Y_{\rm orig}$,

\begin{equation}
 E_{\rm final}=Y_{\rm orig}-\big(X_S\widetilde W_S^\top+\mathbf1\tilde b^\top\big).
 \label{eq:asp-final}
\end{equation}
We use this residual to measure RMSE, large individual errors and changes along protected directions. \asref{deploy} describes the numerical checks, and Algorithm~\ref{alg:asp-evac} summarizes the full evacuation procedure.

\begin{ASalgorithm}{evac}{G-Schur channel evacuation}%
{Pretrained weights $\{W_\ell, b_\ell\}_{\ell=1}^L$, calibration inputs $\mathcal{D}_{\rm cal}$, capacity budget $B$.}%
{Compensated deployment weights $\{\widetilde W_\ell, \tilde b_\ell\}$, vacated channel indices $\{R_\ell\}$.}
\item \textbf{Profile layers}\enspace\algkw{for} $\ell = 1,\dots,L$ \algkw{do}
  \algio{$\{W_\ell, b_\ell\},\, \mathcal{D}_{\rm cal}$}{original outputs $Y_{{\rm orig},\ell}$, inverse curvature $P_\ell$, sensitivity $M_\ell$}
  Run a forward pass on $\mathcal{D}_{\rm cal}$ to record $Y_{{\rm orig},\ell}$, compute regularized inverse curvature $P_\ell = H_\ell^{-1}$ (fixed or free bias), and set output sensitivity $M_\ell$.
\item \textbf{Build per-layer cost curves}\enspace\algkw{for} $\ell = 1,\dots,L$ \algkw{do}
  \algio{$W_\ell,\, P_\ell,\, M_\ell$}{ordered removal prefixes and cost curves $(D_\ell, B_\ell)$}
  On a working copy, greedily vacate the lowest-cost channel ($\delta_t = w_p^\top M_\ell w_p / P_{pp}$) or tied group using the group cost metric (Eq.~\ref{eq:asp-metric}) with rank-one OBS updates.
\item \textbf{Allocate capacity across layers}
  \algio{cost curves $\{D_\ell, B_\ell\}$, budget $B$}{retained/vacated splits $\{S_\ell, R_\ell\}$}
  Select prefix lengths $\{r_\ell\}$ minimizing $\sum_\ell D_\ell(r_\ell)$ subject to $\sum_\ell B_\ell(r_\ell) \ge B$, partitioning each layer into vacated $R_\ell$ and retained $S_\ell$.
\item \textbf{Refit weights in forward order}\enspace\algkw{for} $\ell = 1,\dots,L$ \algkw{do}
  \algio{$Y_{{\rm orig},\ell},\, W_\ell,\, (S_\ell, R_\ell)$}{compensated weights $(W'_\ell, b'_\ell)$}
  Propagate $\mathcal{D}_{\rm cal}$ through updated upstream layers to obtain features $X_{S_\ell}$; fit $U_\ell$ to the forward residual $T_\ell$ (Eq.~\ref{eq:asp-resid}); set $W'_{S_\ell} \leftarrow W_{S_\ell} + U_\ell$, $W'_{R_\ell} \leftarrow 0$ (and update $b'_\ell$ if bias is free).
\item \textbf{Cast and verify}
  \algio{$\{W'_\ell, b'_\ell\},\, \{Y_{{\rm orig},\ell}\},\, \{R_\ell\}$}{deployed weights $\{\widetilde W_\ell, \tilde b_\ell\}$}
  Cast to deployment precision, check the deployment residual $E_{{\rm final},\ell}$ (Eq.~\ref{eq:asp-final}), and \algkw{return} $\{\widetilde W_\ell, \tilde b_\ell\},\, \{R_\ell\}$.
\end{ASalgorithm}

\ASpage{Half-Space Gating}
\subsection{Programming the vacated channels}\label{sec:asp-program}
\subsubsection{Half-Space Gating}\label{sec:asp-gate}

We now turn a vacated channel into a conditional rule. Let $f_0$ denote the original model, $f_E$ the model after evacuation and $f_W$ the model after writing the rule. The output change on any input splits into two terms,
\begin{equation}
 f_W(x)-f_0(x)=
 \underbrace{f_E(x)-f_0(x)}_{\text{evacuation error}}+
 \underbrace{f_W(x)-f_E(x)}_{\text{writing contribution}} .
 \label{eq:asp-split}
\end{equation}
G-Schur controls the first term through layerwise reconstruction. We design the second to apply the requested correction to target inputs and keep the response small on protected inputs.

\ASlead{Separating detection from correction}
We write a detector into the incoming weights of a vacated unit and a correction into its outgoing column. For a local feature vector $x$, its contribution to the readout is
\begin{equation}
 \Delta y(x)=v\,a(x)\,\sigma(z(x)),\qquad z(x)=w^\top x+b_k .
 \label{eq:asp-unit}
\end{equation}
The incoming row $w^\top$ sets the orientation of the separating hyperplane and the bias $b_k$ shifts it. The activation $\sigma$ converts the signed score into a response. The factor $a(x)$ is one for an ordinary feed-forward unit and the up-projection response for a multiplicatively gated unit. The outgoing column $v$ maps the scalar response to a change in the output coordinates (Figure~\ref{fig:asp-gate}).

\ASfig[0.82]{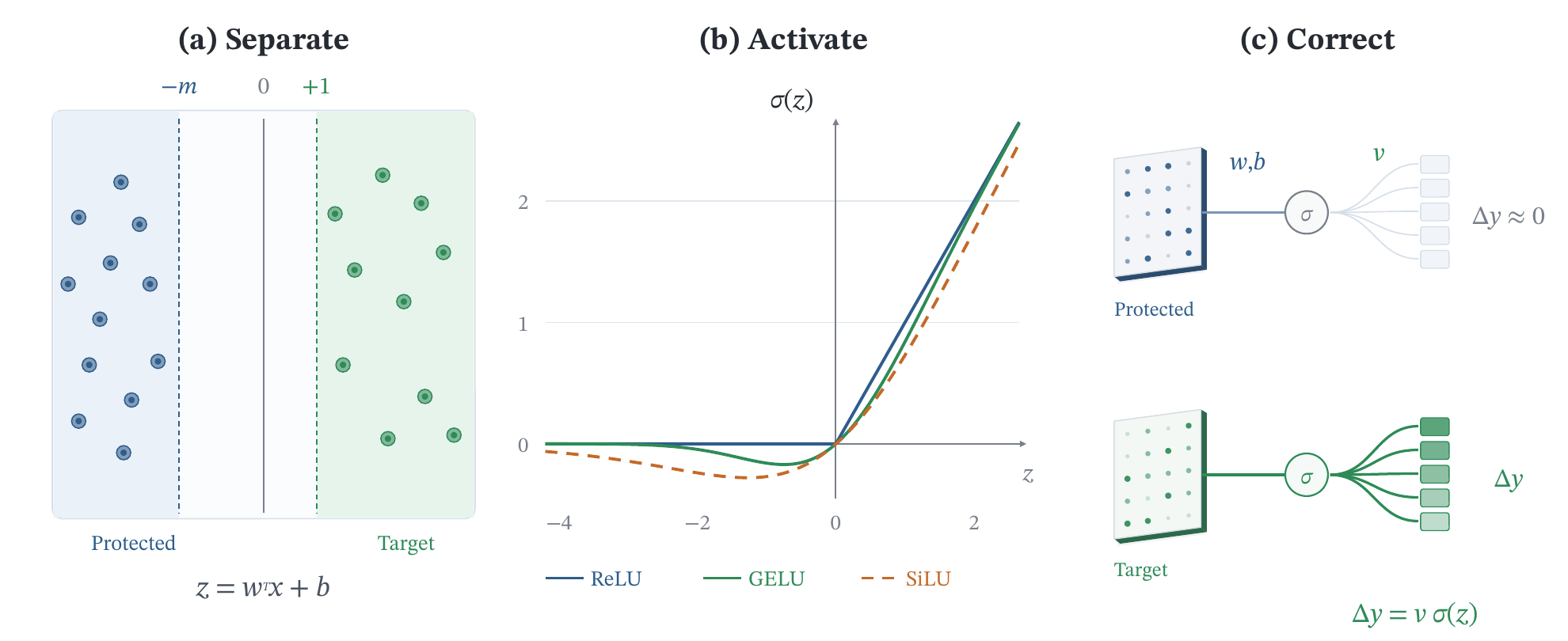}{gate}{\textbf{Mechanism of Half-Space Gating.} (a) A linear score separates target and protected features. (b) The activation determines how much signal remains on the negative side. (c) The output column converts a scalar response into a vector correction. The diagram shows $a(x)=1$.}

\ASlead{Controlling where the rule acts}
We place target inputs on the positive side of the hyperplane and protected inputs at scores $z(x)\le-m$ for a margin $m\ge1$. On the protected side, ReLU~\citep{relu} sets both the contribution and its gradient through the detector to zero. For GELU and SiLU~\citep{gelu,silu}, increasing $m$ suppresses both quantities. With bounded features, weights, upstream loss gradient and a bounded factor $a(x)$ independent of $(w,b_k)$, they decay as $O(me^{-m^2/2})$ for exact GELU and $O(me^{-m})$ for SiLU.

We use the margin to control suppression and the outgoing weights to set the correction's magnitude and direction. \asref{preserve} derives the bounds.

\ASpage{Rule construction and capacity}
\subsubsection{Constructing a rule and measuring editing capacity}\label{sec:asp-construct}

We choose where to write a rule by asking three questions. How many channels can the layer release (\emph{compressibility})? Which features distinguish the target inputs (\emph{identifiability})? Which corrections can the resulting responses express (\emph{writability})?

\ASlead{Choose a detection site}
At each candidate layer, collect target features $\mathcal D_T$ and protected features $\mathcal D_C$ from the evacuated model. Include protected inputs that resemble targets so the detector learns which differences matter. For a single half-space we seek
\begin{equation}
 w^\top x+b_k\ge1 \quad(x\in\mathcal D_T),\qquad
 w^\top x+b_k\le-m \quad(x\in\mathcal D_C).
 \label{eq:asp-margins}
\end{equation}
For a chosen margin $m$, we normalize the features and fit the minimum-norm detector under Eq.~\eqref{eq:asp-margins}. In a bias-free layer the separator passes through the origin unless an existing feature supplies an offset. We then express the fitted detector in the layer's original coordinates.

Several detectors can cover distinct target groups. Each responds to its own group and stays below the negative margin on protected inputs. A soft-margin fit assigns separate costs to missed targets and responses on protected inputs. \asref{detector} gives both fits.

\ASlead{Specify the correction}
Subtract the current readout from the requested output on each target input. This residual is the change that the outgoing columns should produce together. With the detectors fixed, fitting those columns is a linear problem. For a prescribed direction we fit the amplitude along that direction.

\ASlead{Count independent corrections}
Stack the scalar responses $a_k(x)\sigma(z_k(x))$ of the $r$ units on protected and target inputs into matrices $\Phi_C$ and $\Phi_T$. For one output coordinate, a coefficient vector $v\in\asR^r$ produces the two corrections $\Phi_Cv$ and $\Phi_Tv$.

\begin{ASprop}[Effective editing capacity]\label{prop:asp-capacity}
For fixed features and gate responses, the dimension of the attainable target corrections subject to exact preservation $\Phi_Cv=0$ at the evacuated readout is
\begin{equation}
 k_{\rm eff}=\dim\Phi_T(\ker\Phi_C)
   =\asrank\!\begin{pmatrix}\Phi_C\\\Phi_T\end{pmatrix}
    -\asrank(\Phi_C)\le r .
 \label{eq:asp-capacity}
\end{equation}
\end{ASprop}

To see how this guides the fit, let the columns of $Z$ form a basis for $\ker\Phi_C$. Writing $v=Z\theta$ preserves the protected readout. The columns of $\Phi_T Z$ now give the patterns of change available on the target inputs. We fit $\theta$ by least squares against the desired residual.

Consider two detectors that are silent on the protected inputs. If they fire in the same proportion on every target, adjusting their two weights changes just one response pattern. If they fire on separate nonempty target groups, the two weights can adjust the groups independently. The rank formula in Eq.~\eqref{eq:asp-capacity} counts these independent choices.

\ASlead{Choose the site and margin}
For each candidate we fit the output columns and measure the target loss. For a downstream objective, we evaluate the loss at the model output and optimize the designated weights. Among candidates that preserve the specified responses, we select the site and margin with the lowest validation loss. \asref{capacity} gives the proof and the fitting procedures.

\ASpage{Cross-layer conditions}
\subsubsection{Schur-Bus for cross-layer conditions}\label{sec:asp-bus}

A rule can use evidence from two different layers. A \emph{Schur-Bus} carries an upstream condition to the layer that writes the correction. We assign vacated channels along a directed path to three roles. A sender encodes the condition, relays carry the signal through existing operators, and a receiver combines it with local evidence (Figure~\ref{fig:asp-bus}).

\ASfig[0.90]{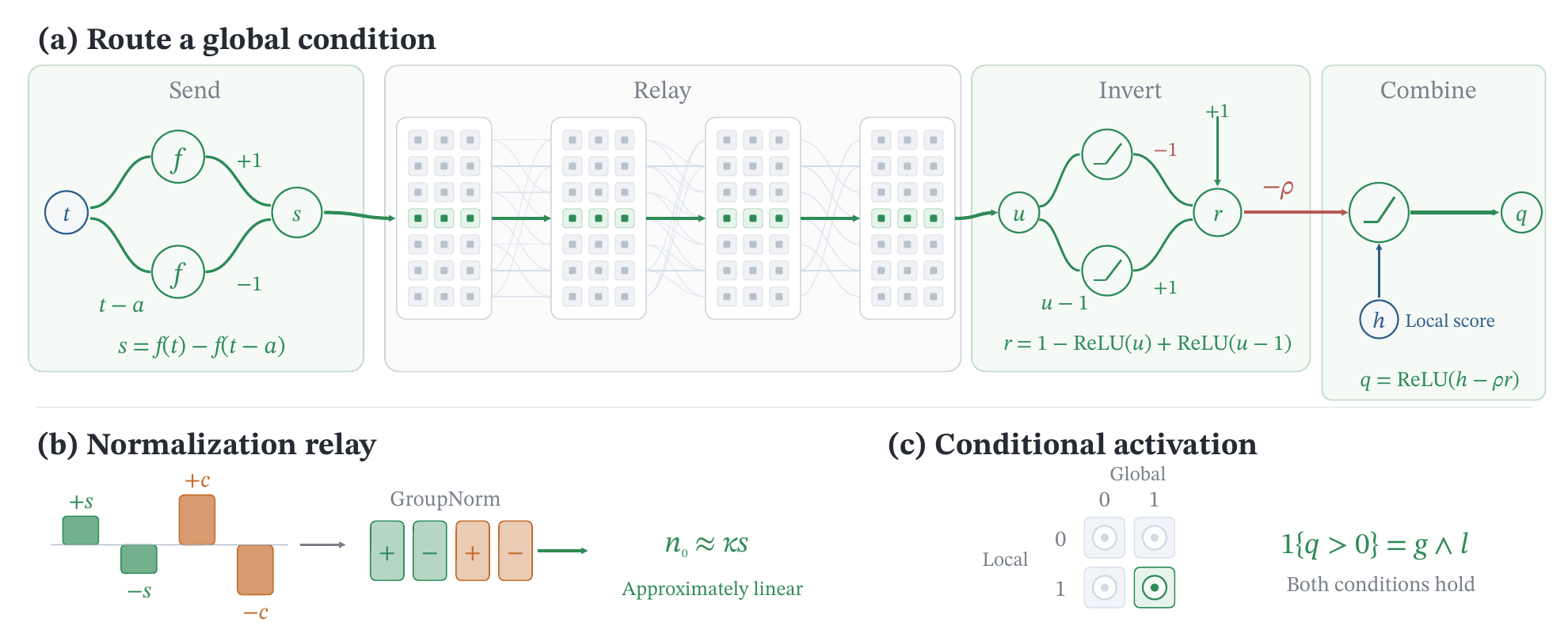}{bus}{\textbf{Architecture of Schur-Bus for cross-layer signal routing.} (a) Two offset units form a sender. The receiver converts their signal into inhibition of a local gate. (b) A dedicated normalization group can carry a scalar signal and its reference. (c) The gate implements a conjunction when the received levels satisfy the separation bounds.}

\ASlead{Encode a condition}
Give two units the same incoming weights and offset their biases by $a>0$. For a score $t$ and activation $f$, outgoing coefficients $+1$ and $-1$ produce $s=f(t)-f(t-a)$. With ReLU, the signal rises from zero to $a$ as $t$ goes from zero to $a$ and stays constant on either side. With GELU, the two tails approach the same levels.

\ASlead{Relay the signal}
A linear relay copies $s$ into a channel of the next layer. To cross group normalization, we can assign a dedicated group to $(s,-s,c,-c)$. For spatially uniform signals and a constant $c\gg |s|$, the mean is zero and the gain is nearly constant. We measure the two signal levels at the receiver after the intervening operations.

\ASlead{Combine remote and local evidence}
Rescale the received signal $u$ so that larger values indicate the remote condition. Two ReLU units and a constant input form an inhibition signal $r(u)$. A connection of weight $-\rho$ applies it to a local score $h$,

\begin{equation}
 r(u)=1-\relu(u)+\relu(u-1),\qquad
 q_{\rm gate}=\relu\!\left(h-\rho\,r(u)\right) .
 \label{eq:asp-bus}
\end{equation}
For $u\le0$, the receiver subtracts $\rho$ from the local score. For $u\ge1$, it passes the local score directly to the gate. Between these levels the inhibition decreases linearly. Choose $\rho>0$ so that $h>\rho\,r(u)$ on joint targets and $h\le\rho\,r(u)$ when either condition is absent. The gate then implements the conjunction.

\ASlead{Across positions}
In a Transformer, a reassigned attention head writes the signal into the native key--value cache. At a later position the head retrieves an attention-weighted sum of earlier values. We calibrate the receiver on that sum. \asref{bus} gives the path construction and receiver calibration.

\ASpage{Composition and reversal}
\subsection{Composing and reversing rules}\label{sec:asp-compose}

\ASlead{Share the evacuation}
Several rules can use the same compensated network. We vacate channels once and assign each rule its own incoming rows and outgoing columns. We record the signal paths the rules use in common. Let $W_0$ denote the original parameters and $\Delta W_{\rm shared}$ the compensation and shared routing weights. We express each private update $\delta W_j$ relative to this common state. Enabling a set of rules $\mathcal I$ gives

\begin{equation}
 W_{\mathcal I}=W_0+\Delta W_{\rm shared}+\sum_{j\in\mathcal I}\delta W_j .
 \label{eq:asp-compose}
\end{equation}
For disjoint private updates, we assemble the chosen rules by copying their weight slices into the common state. Shared routing contributes to the writing term in Eq.~\eqref{eq:asp-split}. The active set $\mathcal I$ determines which rules the checkpoint contains. The detectors determine which of those rules respond to a particular input.

\ASlead{Combine responses}
At a linear readout with fixed features and gates, the corrections add. For two rules with scalar responses $s_1(x)$ and $s_2(x)$ and output columns $v_1$ and $v_2$, the joint correction is
\[
  \Delta y(x)=v_1s_1(x)+v_2s_2(x).
\]
Mutually exclusive gates select at most one correction at a time. For overlapping conditions, we specify the desired joint response and fit the columns together on individual and joint targets. A shared Schur-Bus can deliver one condition to several receivers, each with its own local detector and correction.

\ASlead{Add and replace rules}
To add a rule, assign it a fresh group of vacated channels and fit its responses with the earlier rules in place. To replace a rule, restore its private slices to their shared values and write the new detector and correction into those channels. Keeping the shared paths in place lets the other rules continue to use them. Algorithm~\ref{alg:asp-write} summarizes the end-to-end procedure for writing and composing rules.

\begin{ASalgorithm}{write}{Writing and composing rules in a pretrained network}%
{Pretrained weights $W_0$, calibration inputs $\mathcal{D}_{\rm cal}$, channel budget $B$, per-rule sets $(\mathcal{D}_{T,j}, \mathcal{D}_{C,j})$ and target residuals ($j=1,\dots,K$), active rule subset $\mathcal{I}$.}%
{Composed checkpoint $W_{\mathcal{I}}$, shared state $W_{\rm shared}$, per-rule private slices $\{\delta W_j\}$.}
\item \textbf{Evacuate shared capacity}
  \algio{$W_0,\, \mathcal{D}_{\rm cal},\, B$}{compensated base $W_{\rm evac}$, vacated slots $\{R_\ell\}$}
  Save $W_0$; call Algorithm~\ref{alg:asp-evac} to obtain $W_{\rm evac}$ and free channel indices $\{R_\ell\}$.
\item \textbf{Install shared routing}\enspace\textit{(optional, when remote context is needed)}
  \algio{$W_{\rm evac},\, \{R_\ell\}$, remote conditions}{shared state $W_{\rm shared} = W_0 + \Delta W_{\rm shared}$, shared-path record}
  If a rule needs upstream context, configure connected sender/relay/receiver slots in $\{R_\ell\}$ via Schur-Bus gating (Eq.~\ref{eq:asp-bus}) and record shared paths; save $W_{\rm shared}$.
\item \textbf{Fit incoming detectors}\enspace\algkw{for} $j = 1,\dots,K$ \algkw{do}
  \algio{$W_{\rm shared}$, disjoint slots $\{R_\ell^{(j)}\}$ from $\{R_\ell\}$, $(\mathcal{D}_{T,j}, \mathcal{D}_{C,j})$}{detector rows $(w_j, b_j)$, gate responses $(\Phi_{C,j}, \Phi_{T,j})$}
  Fit incoming rows $(w_j, b_j)$ on $W_{\rm shared}$ features under the half-space margin constraints (Eq.~\ref{eq:asp-margins}), then measure gate responses $(\Phi_{C,j}, \Phi_{T,j})$.
\item \textbf{Fit outgoing corrections}\enspace\algkw{for} $j = 1,\dots,K$ \algkw{do}
  \algio{$(w_j, b_j),\, (\Phi_{C,j}, \Phi_{T,j})$, target residuals}{private weight slice $\delta W_j$}
  Solve for outgoing weights $v = Z_j\theta$ in $\ker\Phi_{C,j}$ (effective editing capacity, Proposition~\ref{prop:asp-capacity} and Eq.~\ref{eq:asp-capacity}) against the target residuals (jointly across overlapping rules if triggers overlap); save private slice $\delta W_j$ relative to $W_{\rm shared}$.
\item \textbf{Compose active rules}
  \algio{$W_{\rm shared},\, \{\delta W_j\}_{j \in \mathcal{I}}$}{composed checkpoint $W_{\mathcal{I}}$}
  Assemble $W_{\mathcal{I}} \leftarrow W_{\rm shared} + \sum_{j \in \mathcal{I}} \delta W_j$ via the additive composition rule (Eq.~\ref{eq:asp-compose}).
\item \textbf{Verify and store for rollback}
  \algio{$W_{\mathcal{I}},\, W_{\rm shared},\, W_{\rm evac},\, W_0,\, \{\delta W_j\}$}{verified $W_{\mathcal{I}}$, reversible slices $\{\delta W_j\}$}
  Evaluate single and joint triggers, separate evacuation error from writing contribution via the error decomposition (Eq.~\ref{eq:asp-split}), and \algkw{return} $W_{\mathcal{I}},\, W_{\rm shared},\, \{\delta W_j\}$.
\end{ASalgorithm}

\ASlead{Disable, remove or reverse an edit}
Zeroing a rule's outgoing columns switches off its direct correction. Restoring its private slices removes the rule while retaining the other independent rules. Restoring all private slices returns the checkpoint to the shared state in Eq.~\eqref{eq:asp-compose} with $\mathcal I=\emptyset$. To recover $W_0$ byte for byte, we restore the saved original contents of every modified slice, including compensation and shared routing. \asref{undo} gives the recovery procedure.

% Section 4: Experiments (TOC lists 4.1-4.5; Guide table + PDF bookmarks index all 21)
\Needspace{6\baselineskip}
\addtocontents{toc}{\protect\setcounter{tocdepth}{2}}
\section{Experiments}\label{contents}

We evaluate NeuroCRISPR across 21 experiments spanning 5 domains: vision, robotics, language, audio, and science, testing how quickly and accurately direct weight editing can compress pretrained models or write new behaviors without full retraining. The experiments are organized into five parts that progress from freeing capacity to writing, routing, and reversing weight edits (Table~\ref{tab:exp-guide}):
\begin{itemize}[leftmargin=1.5em,topsep=2pt,itemsep=1.5pt,parsep=0pt]
  \item \textbf{Capacity release and compression (Section~\ref{sec1}).} Six experiments measure how much capacity closed-form G-Schur compression can remove across robot policies, a 1.16B-parameter 3D mapping model, and physics solvers without full retraining, and test whether pre-pruning forecasts predict measured distortion before modifying any weights.
  \item \textbf{Writing new behaviors (Section~\ref{sec2}).} Four experiments repurpose freed channels directly in weight space, without retraining the base model, to add speed-selected arm gestures and a backflip to a walking humanoid, teach unseen concepts to SAM~3, add 3D obstacle avoidance to a JEPA world model, and write transferable local edits into 3D neural fields.
  \item \textbf{Correcting and suppressing existing behaviors (Section~\ref{sec3}).} Six experiments apply targeted, zero-added-parameter weight edits without full retraining to fix depth errors on mirrors and glass, remove object categories from 3D point clouds, mute a speaker in voice cloning, erase concepts in SDXL, shield human privacy in SAM~3, and add fisheye support to VGGT while leaving normal inputs intact.
  \item \textbf{Conditional and cross-layer rules (Section~\ref{sec4}).} Four experiments route upstream context directly through existing layers via Schur-Bus, without runtime hooks or extra parameters, to remove background floaters in 3D Gaussian Splatting, write system-prompt access rules into Qwen2.5-7B, stop repetitive reasoning loops in DeepSeek-R1-7B, and mute fraud keywords in Seed-VC.
  \item \textbf{Live switching and exact rollback (Section~\ref{sec5}).} The final robotics experiment computes a closed-form weight update for 25 action-expert matrices with zero retraining, swaps only those matrices into the same deployed model during a temporary camera failure, and restores the original weights once the camera returns; we then compare how quickly and cleanly weight edits can be reversed across four experiments.
\end{itemize}

\begin{table}[!htbp]
  \centering\sffamily\footnotesize
  \renewcommand{\arraystretch}{1.15}
  \caption{\textbf{Overview of the 21 experiments.} Each row links a study in Section~\ref{contents} to its procedure and supplementary tables in Appendix~\ref{append}.}
  \label{tab:exp-guide}
  \begin{tabular*}{\textwidth}{@{\extracolsep{\fill}}lllrr@{}}
    \toprule
    \textbf{Section} & \textbf{Model} & \textbf{Experiment} & \textbf{Text} & \textbf{Appendix} \\
    \midrule
    \addlinespace[3pt]\multicolumn{5}{@{}l}{\textbf{\color{aspTeal}\hyperref[sec1]{4.1\quad How much capacity can we free?}}}\\[1pt]
    \ref{body02} & $\pi_{0.5}$ & \hyperref[body02]{Compressing the VLM and action expert across 40 LIBERO tasks} & \pageref{body02} & \pageref{sup02} \\
    \ref{body01} & ProgVLA v2 & \hyperref[body01]{Compressing feed-forward layers to 25\% width across 10 Meta-World tasks} & \pageref{body01} & \pageref{sup01} \\
    \ref{body03} & SuperMimic & \hyperref[body03]{Compressing a whole-body motion controller with 30.2\% fewer parameters} & \pageref{body03} & \pageref{sup03} \\
    \ref{body04} & LingBot-Map V1 & \hyperref[body04]{Compressing a 1.16B streaming 3D model by 30.0\% without calibration images} & \pageref{body04} & \pageref{sup04} \\
    \ref{body05} & PINN & \hyperref[body05]{Compressing flow-field PINNs while forecasting drift from the original model} & \pageref{body05} & \pageref{sup05} \\
    \ref{body06} & Transolver2D & \hyperref[body06]{Compressing neural operators while forecasting error against physical ground truth} & \pageref{body06} & \pageref{sup06} \\
    \addlinespace[4pt]\multicolumn{5}{@{}l}{\textbf{\color{aspTeal}\hyperref[sec2]{4.2\quad Writing new behaviors into pretrained models}}}\\[1pt]
    \ref{body07} & Unitree G1 & \hyperref[body07]{Adding speed-selected arm gestures and a backflip to a walking policy} & \pageref{body07} & \pageref{sup07} \\
    \ref{body16} & SAM 3 & \hyperref[body16]{Closed-form concept injection across eight unseen tasks} & \pageref{body16} & \pageref{sup16} \\
    \ref{body08} & LeWM-Cube & \hyperref[body08]{Programming 3D obstacle avoidance with an unchanged planner} & \pageref{body08} & \pageref{sup08} \\
    \ref{body10} & Neural fields & \hyperref[body10]{Local editing and cross-instance transfer in NeRF, NeuS, and NeRO} & \pageref{body10} & \pageref{sup10} \\
    \addlinespace[4pt]\multicolumn{5}{@{}l}{\textbf{\color{aspTeal}\hyperref[sec3]{4.3\quad Correcting and suppressing existing behaviors}}}\\[1pt]
    \ref{body14} & LingBot-Depth & \hyperref[body14]{Correcting depth on mirrors and glass without changing ordinary scenes} & \pageref{body14} & \pageref{sup14} \\
    \ref{body12} & VGGT-$\Omega$ & \hyperref[body12]{Single-forward open-world category removal in 3D point clouds} & \pageref{body12} & \pageref{sup12} \\
    \ref{body20} & F5-TTS & \hyperref[body20]{Enabling a speaker-specific opt-out from voice cloning} & \pageref{body20} & \pageref{sup20} \\
    \ref{body17} & SDXL 1.0 & \hyperref[body17]{Zero-retraining concept erasure across dual CLIP encoders} & \pageref{body17} & \pageref{sup17} \\
    \ref{body15} & SAM 3 & \hyperref[body15]{Omni-modal human privacy shielding across images and videos} & \pageref{body15} & \pageref{sup15} \\
    \ref{body11} & VGGT-Fisheye & \hyperref[body11]{Calibration-free fisheye reconstruction with pinhole retention} & \pageref{body11} & \pageref{sup11} \\
    \addlinespace[4pt]\multicolumn{5}{@{}l}{\textbf{\color{aspTeal}\hyperref[sec4]{4.4\quad Writing conditional and cross-layer rules}}}\\[1pt]
    \ref{body13} & InfiniSplat v3 & \hyperref[body13]{Cross-layer floater removal and orthogonal styling in 3DGS} & \pageref{body13} & \pageref{sup13} \\
    \ref{body18} & Qwen2.5-7B & \hyperref[body18]{Writing access-policy rules from a 412-token system prompt into weights} & \pageref{body18} & \pageref{sup18} \\
    \ref{body19} & DeepSeek-R1-7B & \hyperref[body19]{Writing a cross-token reflection counter for early stopping} & \pageref{body19} & \pageref{sup19} \\
    \ref{body21} & Seed-VC & \hyperref[body21]{Native anti-fraud keyword muting in zero-shot voice conversion} & \pageref{body21} & \pageref{sup21} \\
    \addlinespace[4pt]\multicolumn{5}{@{}l}{\textbf{\color{aspTeal}\hyperref[sec5]{4.5\quad Switching and reversing model behaviors}}}\\[1pt]
    \ref{body09} & $\pi_{0.5}$ & \hyperref[body09]{Restoring manipulation during camera failure via a closed-form weight edit} & \pageref{body09} & \pageref{sup09} \\
    \bottomrule
  \end{tabular*}
  \tblnote{\hyperref[return]{Section~\ref*{return}} compares three forms of recovery across the experiments above.}
\end{table}

% =============================================================================
% 4.1 How much capacity can we free?
% =============================================================================
\Needspace{5\baselineskip}
\subsection{How much capacity can we free?}\label{sec1}

When a network shrinks, the remaining channels have to carry the signal that the next layer previously received. We test this first in closed-loop robot manipulation, whole-body motion tracking, and streaming 3D camera tracking. We then ask whether NeuroCRISPR can predict the flow-field distortion of a proposed cut before building the compact network, both in physics-informed networks and neural operators.

\Needspace{6\baselineskip}
\subsubsection{Accelerating Closed-Loop Manipulation by Compressing Both the Vision-Language Model and the Action Expert (\texorpdfstring{$\pi_{0.5}$}{pi0.5})}\label{body02}

Compressing a vision-language-action (VLA) robot policy is difficult because each closed-loop control step passes through both a large vision-language model (VLM) and a coupled action expert, so uncompensated pruning in either module quickly disrupts multi-step manipulation. In this experiment, we apply NeuroCRISPR to \textbf{jointly compress the feed-forward widths of both modules in closed form without fine-tuning} in \textbf{$\pi_{0.5}$}~\citep{pi} (removing up to 65.6\% of feed-forward channels), and also pair G-Schur with depth reduction and trajectory distillation for deployment. Across all 40 LIBERO manipulation tasks, the resulting 12-layer policy cuts non-embedding parameters by \textbf{67.4\%}, speeds up inference by \textbf{3.28$\times$}, and completes \textbf{380/400} episodes (versus 383/400 for the original model).

\mpblock{Step 1. Select and compensate feed-forward channels in both modules.}On 160 frames from successful trajectories, we record activations immediately before each down projection. G-Schur estimates how much of each candidate channel's contribution would remain unexplained after removal. We prune low-cost channels, fold their predicted contributions into the retained down-projection columns and keep the corresponding rows in both input projections. This gives two width-only models with 50\% and 65.6\% of feed-forward channels removed, without fine-tuning.

\mpblock{Step 2. Reduce depth and distill the denoising trajectory for deployment.}We measure how omitting layers changes the predicted actions and reduce the number of layers and attention heads. We use knowledge distillation~\citep{do} on teacher trajectories to reduce ten denoising steps to four in the 12-layer student and three in the 10-layer student.

\mpblock{Evaluation setup.}We isolate width reduction on eight LIBERO tasks~\citep{libero} with five starts each. At the same total size, we compare two allocations of Wanda-SP~\citep{wanda}, a hybrid using G-Schur only in the expert, and G-Schur in both modules. Separately, we test the deployment models on all 40 tasks with ten starts each, timing compiled execution on RTX PRO 5000 GPUs.

\begin{table}[!htbp]
  \centering\sffamily\footnotesize
  \caption{\textbf{Speed and task completion for $\pi_{0.5}$ on LIBERO.} The two smaller policies combine width reduction, fewer layers and trajectory distillation. Each suite covers ten tasks with ten starts per task. Time per action chunk includes preprocessing and postprocessing and excludes compilation. Speedup is relative to the original policy.}
  \label{tab:pi05-deploy}
  \begin{tabular*}{\textwidth}{@{\extracolsep{\fill}}l r r r@{}}
    \toprule
    \textbf{LIBERO suite} & \textbf{Original} & \textbf{12-layer student} & \textbf{10-layer student} \\
    \midrule
    Spatial & 100/100 & 95/100 & 90/100 \\
    Object & 96/100 & 98/100 & 95/100 \\
    Goal & 95/100 & 96/100 & 95/100 \\
    Long horizon & 92/100 & 91/100 & 87/100 \\
    \midrule
    \textbf{All tasks} & \textbf{383/400} & \textbf{380/400} & \textbf{367/400} \\
    Parameters excluding embeddings & 2,826.8~M & 922.9~M & 593.3~M \\
    Time per action chunk & 46.67~ms & 14.21~ms & 9.52~ms \\
    Speedup & 1.00$\times$ & \textbf{3.28$\times$} & \textbf{4.90$\times$} \\
    \bottomrule
  \end{tabular*}
\end{table}

\mpblock{Table~\ref{tab:pi05-deploy} walkthrough.}The 12-layer student reduces latency from \textbf{46.67 to 14.21~ms} at a cost of three completions. The 10-layer student saves another 4.69~ms per chunk but completes 13 fewer episodes than the 12-layer student. The speedups include distillation and depth reduction.

\begin{table}[!htbp]
  \centering\sffamily\footnotesize
  \caption{\textbf{Width-only pruning of $\pi_{0.5}$ without fine-tuning.} Each task row counts completions in five LIBERO starts. Uniform and KKT allocate channels for Wanda-SP. Hybrid uses Wanda-SP in the vision-language model and G-Schur compensation in the action expert. NeuroCRISPR uses G-Schur in both modules. The last column removes fewer channels.}
  \label{tab:pi05-width}
  \begin{tabular*}{\textwidth}{@{\extracolsep{\fill}}l r r r r r@{}}
    \toprule
     & \multicolumn{4}{c}{\textbf{65.6\% of feed-forward channels removed}} & \textbf{50\% removed} \\
    \cmidrule(lr){2-5}\cmidrule(l){6-6}
    \textbf{Task (out of 5)} & \textbf{Uniform} & \textbf{KKT} & \textbf{Hybrid} & \textbf{NeuroCRISPR} & \textbf{NeuroCRISPR} \\
    \midrule
    Bowl between dishes & 5 & 5 & 4 & 5 & 5 \\
    Bowl in top drawer & 1 & 2 & 3 & 3 & 5 \\
    Barbecue sauce & 4 & 1 & 3 & 5 & 5 \\
    Milk & 5 & 1 & 4 & 5 & 5 \\
    Middle drawer & 4 & 0 & 0 & 5 & 5 \\
    Wine bottle & 3 & 1 & 0 & 5 & 4 \\
    Stow bowl and close & 4 & 0 & 0 & 4 & 5 \\
    Two moka pots & 1 & 0 & 0 & 1 & 4 \\
    \midrule
    \textbf{Total} & \textbf{27/40} & \textbf{10/40} & \textbf{14/40} & \textbf{33/40} & \textbf{38/40} \\
    \bottomrule
  \end{tabular*}
\end{table}

\mpblock{Table~\ref{tab:pi05-width} walkthrough.}At 65.6\% removal, G-Schur in both modules completes \textbf{33/40} trials, compared with 14/40 for the hybrid and 27/40 for uniform Wanda-SP. On the middle-drawer task, the hybrid fails all five times and NeuroCRISPR succeeds every time. The two-pot task remains sensitive to width, rising from one success to four at 50\% removal (Appendix~\ref{sup02}).

\Needspace{6\baselineskip}
\subsubsection{Recovering Closed-Loop Manipulation at One-Quarter Feed-Forward Width (ProgVLA v2)}\label{body01}

Closed-loop manipulation policies must turn small contact errors into corrective arm motions at every step, which makes aggressive pruning unstable without weight compensation. In this experiment, we compress \textbf{ProgVLA v2} to \textbf{one-quarter of its feed-forward width} (removing \textbf{75.0\%} of feed-forward channels) and test whether closed-form G-Schur compensation alone restores full task execution \textbf{without retraining}. Across ten Meta-World manipulation tasks using the same pruned channels, NeuroCRISPR lifts task completion from 41.7\% under direct pruning to \textbf{98.0\%} (\textbf{588/600} episodes, within two episodes of the original policy).

\mpblock{Step 1. Select one quarter of the channels across four residual blocks.}We run 3,000 demonstration frames at four flow times to capture how each block combines the robot state, instruction and flow time. G-Schur removes channels in order of the additional error expected after compensation. We retain 1,024 of the original 4,096 GELU channels across the four blocks, allowing their widths to differ.

\mpblock{Step 2. Restore each block's contribution to the action head.}For each block, we regress the discarded activations on the retained activations. We fold the slopes into the second linear layer's surviving columns and the intercept into its bias. This recovers the predictable part of the missing residual without changing the action head or adding parameters to the compact model.

\mpblock{Evaluation setup.}On Meta-World~\citep{metaworld}, we test 20 held-out starts per task for each of three seeds. Success requires completion within 200 steps. We pair the two compact policies by task, seed and episode, fixing the retained channels and changing only the four output projections and their biases.

\begin{table}[!htbp]
  \centering\sffamily\footnotesize
  \caption{\textbf{Task completion for ProgVLA v2 on Meta-World.} Ten manipulation tasks evaluated across seeds 42, 123, and 999 (in that order), with 200 episodes per seed.}
  \label{tab:progvla-main}
  \begin{tabular*}{\textwidth}{@{\extracolsep{\fill}}l r c r r@{}}
    \toprule
    \textbf{Policy} & \textbf{Parameters} & \textbf{Successes by seed} & \textbf{Total} & \textbf{Success rate} \\
    \midrule
    Original & 6,124,990 & 199 / 195 / 196 & 590/600 & 98.3\% \\
    Direct pruning & 1,341,120 & 47 / 114 / 89 & 250/600 & 41.7\% \\
    \textbf{NeuroCRISPR} & \textbf{1,341,120} & \textbf{197 / 194 / 197} & \textbf{588/600} & \textbf{98.0\%} \\
    \bottomrule
  \end{tabular*}
\end{table}

\mpblock{Table~\ref{tab:progvla-main} walkthrough.}At 1.34M parameters, compensation raises success from \textbf{41.7\% to 98.0\%}. Of 600 paired starts, 339 change from failure to success and one changes in the opposite direction. Push and open drawer account for 109 of the 338 net gains. NeuroCRISPR completes every trial on eight tasks, with all 12 failures confined to push and reach (Appendix~\ref{sup01}).

\begin{figure}[!htbp]
  \centering
  \includegraphics[width=.94\linewidth]{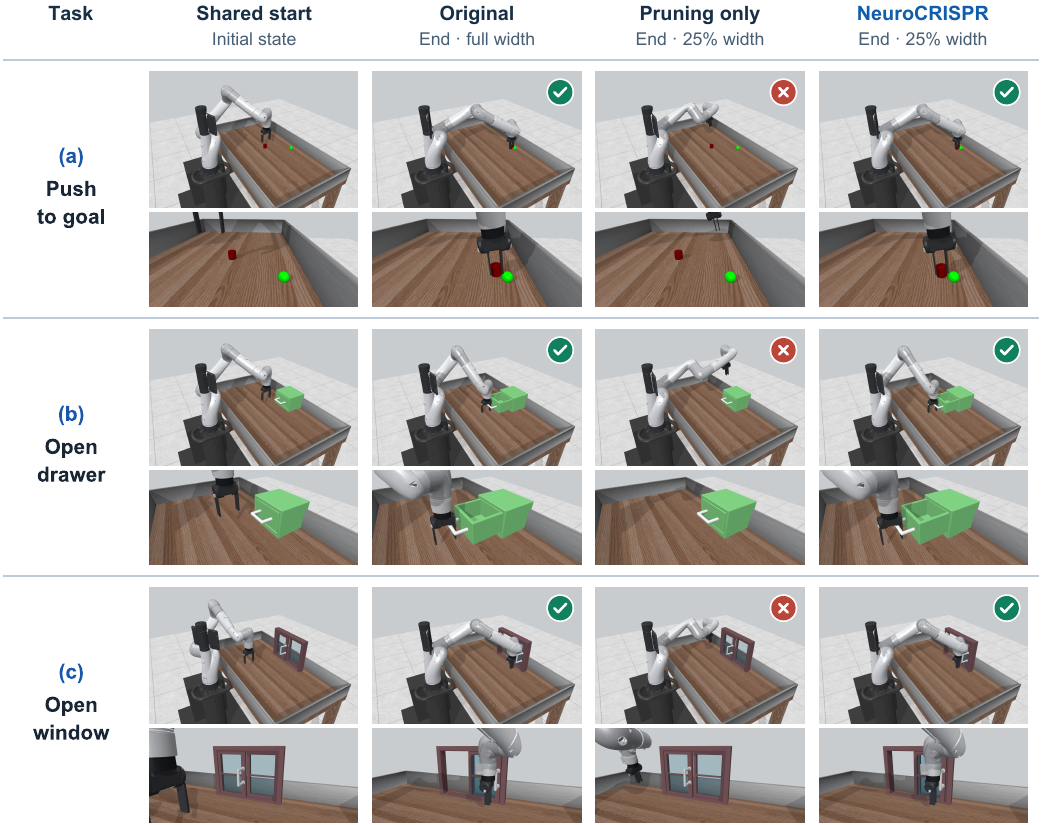}
  \caption{\textbf{ProgVLA v2 on three Meta-World tasks.} Each row shows a shared start and three final states, with close-ups below. Both pruned policies keep the same 1,024 of 4,096 feed-forward channels. NeuroCRISPR compensates for the removed channels by adjusting weights and biases. Green checks mark completion within 200 steps and red crosses mark timeouts.}
  \label{fig:progvla-qual}
\end{figure}

\mpblock{Figure~\ref{fig:progvla-qual} walkthrough.}In the top row, direct pruning fails to place the object at the target at the 200-step limit. With compensation the arm finishes the push at step 71. The same change turns the drawer and window timeouts into completions at steps 87 and 97.

\Needspace{6\baselineskip}
\subsubsection{Preserving Fall Recovery and Whole-Body Motion Tracking with 30.2\% Fewer Parameters (SuperMimic)}\label{body03}

Whole-body humanoid controllers must keep tight closed-loop joint corrections during balance-critical motions such as fall recovery, where uncompensated pruning quickly causes falls. In this experiment, we apply NeuroCRISPR to compress the \textbf{SuperMimic}~\citep{super} motion-tracking controller for a simulated Unitree G1 \textbf{in closed form} using \textbf{synthetic calibration inputs alone} and \textbf{no fine-tuning}. After removing \textbf{30.2\%} of parameters, NeuroCRISPR completes \textbf{307/328} motion trials (versus 247/328 for same-size magnitude pruning and 320/328 for the original policy) while lowering CPU inference latency.

\mpblock{Step 1. Rank channel groups by their effect on joint corrections.}The encoder summarizes ten frames of reference motion. The decoder combines this representation with recent robot observations to predict 29 joint corrections. We use synthetic inputs to estimate the activation statistics of both networks and the sensitivity of the corrections to local errors. G-Schur removes the group with the lowest predicted action error per parameter saved and updates the scores after each removal.

\mpblock{Step 2. Refit the projections following the two narrowed layers.}The selected groups all lie in the first hidden layers of the encoder and decoder. We transfer their contributions to the surviving columns of the next linear layers, rescale the columns and correct the biases. The reference joint commands and the other six hidden widths remain unchanged.

\mpblock{Evaluation setup.}We isolate compensation on 8,192 held-out inputs with identical retained channels. Separately, we compare the three controllers on 96 motions in MuJoCo Warp~\citep{mjwarp}, including LAFAN1~\citep{laf} and trials with randomized dynamics and sensor noise. Completion requires tracking the clip to its end within root height and orientation tolerances.

\begin{table}[!htbp]
  \centering\sffamily\footnotesize
  \caption{\textbf{Motion-tracking trials for SuperMimic.} Completed episodes out of all attempts. Kneeling and crawling pool nominal and randomized runs, whereas the two LAFAN1 columns separate them.}
  \label{tab:supermimic-main}
  \begin{tabular*}{\textwidth}{@{\extracolsep{\fill}}l r r r r@{}}
    \toprule
    \textbf{Controller} & \textbf{Kneel or crawl} & \textbf{LAFAN1 nominal} & \textbf{LAFAN1 randomized} & \textbf{All trials} \\
    \midrule
    Original & 166/168 & 40/40 & 114/120 & 320/328 \\
    Magnitude pruning & 156/168 & 25/40 & 66/120 & 247/328 \\
    \textbf{NeuroCRISPR} & \textbf{166/168} & \textbf{38/40} & \textbf{103/120} & \textbf{307/328} \\
    \bottomrule
  \end{tabular*}
\end{table}

\mpblock{Table~\ref{tab:supermimic-main} walkthrough.}NeuroCRISPR matches the original on kneeling and crawling (166/168 each). Randomized LAFAN1 accounts for 11 of the 13 additional failures relative to the original. Median single-thread latency falls from \textbf{2.22 to 1.88~ms} (Appendix~\ref{sup03}).

\begin{figure}[!htbp]
  \centering
  \includegraphics[width=1\linewidth]{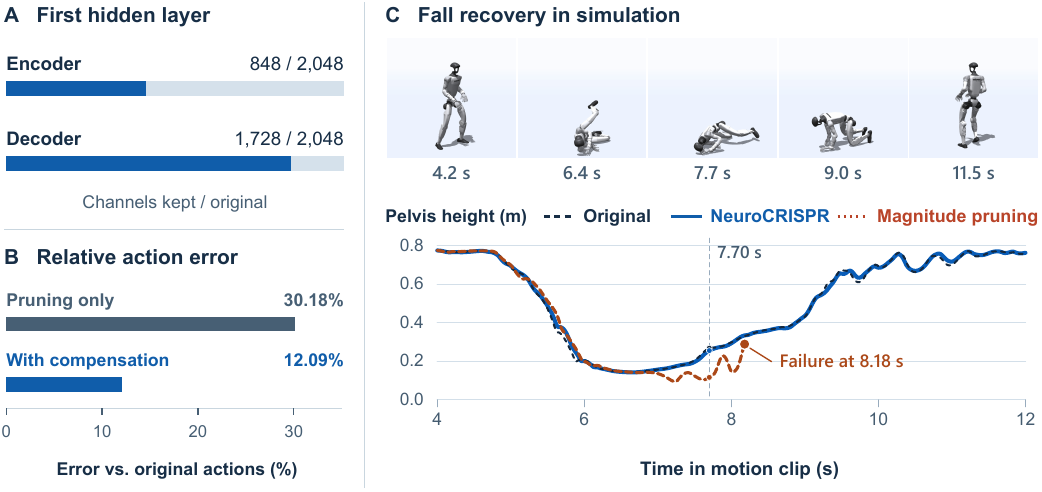}
  \caption{\textbf{Compressing the SuperMimic humanoid controller.} (A) Blue shows channels kept in each first hidden layer. (B) With those channels fixed, compensation reduces joint-action error relative to the original controller on 8,192 inputs. (C) Pelvis height during one simulated LAFAN1 recovery. Magnitude pruning selects different channels and fails at 8.18~s. The blue and dashed black traces nearly overlap.}
  \label{fig:supermimic-qual}
\end{figure}

\mpblock{Figure~\ref{fig:supermimic-qual} walkthrough.}Compensation reduces relative action error from \textbf{30.18\% to 12.09\%} in panel~B. In panel~C, the traces separate as the reference rises. The magnitude-pruned controller fails at 8.18~s, while the NeuroCRISPR trajectory returns to within 3~mm of the original pelvis height by 11.50~s.

\Needspace{6\baselineskip}
\subsubsection{Data-Free 30\% Structural Compression of Streaming 3D Reconstruction (LingBot-Map V1)}\label{body04}

Shrinking billion-parameter streaming 3D reconstruction models for faster inference typically requires costly video retraining, while uncompensated one-shot pruning loses the output of removed channels and accumulates camera drift over long sequences. In this experiment, we apply NeuroCRISPR to the 1.16B-parameter \textbf{LingBot-Map V1}~\citep{map} to remove \textbf{30.0\%} of parameters (down to \textbf{810.5M}) \textbf{in under two minutes} using \textbf{random Gaussian inputs alone}, with \textbf{zero real calibration images}, zero backpropagation, and unchanged inference code. Across seven outdoor driving routes (86,678 frames) and seven indoor 3D scenes (6,500 frames), closed-form G-Schur compensation cuts camera trajectory error by \textbf{13.5\%} and 3D surface error by \textbf{22.3\%} relative to direct pruning at the same size, matching or improving on the original model while lifting throughput to \textbf{10.43 FPS}.

\mpblock{Step 1: Score cross-block G-Schur deletion costs via synthetic Gaussian probes and select 30\% removable units.} LingBot-Map V1 stacks 76 Transformer blocks (24 image, 24 frame, 24 global, and 4 camera blocks), whose feed-forward hidden channels and multi-head attention heads form regular removable units. Once the 30\% budget is fixed, NeuroCRISPR touches zero real video frames: it feeds standard Gaussian probes into each block's normalized entry, accumulates FP64 centered covariances and regularized precision matrices, and quantifies the least-squares residual loss of linearly replacing each unit by its surviving siblings. Grouping 64 FFN channels per unit and each full attention head as one unit, NeuroCRISPR normalizes LayerScale-weighted~\citep{layer} residual loss by parameter savings onto a common cost-per-parameter scale and greedily eliminates lowest-cost units with block-inverse precision updates---preserving all 76 blocks while narrowing all 76 FFNs ($-$318.1M params) and 16 attention modules ($-$29.4M params).

\mpblock{Step 2: Restore deleted outputs via closed-form G-Schur absorption with variance and bias calibration.} Removing even low-cost channels without compensation discards their output energy and accumulates streaming pose drift. On the finalized kept indices, NeuroCRISPR solves an FP64 shrinkage-regularized linear predictor to absorb deleted channel and head projections directly into surviving output columns, applies a mild variance-ratio gain to preserve layer output scale, updates output biases to restore activation means, and writes BF16 weights straight back into the checkpoint. The full offline profiling, ranking, and reconstruction pipeline completes in \textbf{116.62 s} (9.21 GiB peak VRAM), yielding the drop-in compressed model \textbf{LingBot-Map V1 (NeuroCRISPR)} with unchanged inference code (formulas and per-scene tables in Appendix~\ref{sup04}).

\mpblock{Evaluation setup.} Locking identical 810.5M parameter counts and kept indices across the two compressed models, we compare \textbf{Original (1.16B)}, \textbf{Direct Pruning (no compensation, 810.5M)}, and \textbf{NeuroCRISPR (Selection + G-Schur, 810.5M)} on: (1) \textbf{Full-scale outdoor tracking and indoor 3D reconstruction} via stride-1 inference across all 7 complete VBR driving routes (86,678 frames total, evaluated by global Sim(3)-aligned ATE, i.e., camera-center RMSE; lower is better) and all 7 \code{seq-01} scenes of 7-Scenes (6,500 frames total, evaluated by bidirectional surface Chamfer distance CD after 10 cm ICP~\citep{icp} registration and F1@25 cm); and (2) \textbf{Single-GPU latency} under a matched BF16-KV backend on RTX PRO 6000 Blackwell (25-step median CUDA time).

\par\medskip
\noindent\begin{table}[!htbp]
\centering
\caption{\textbf{Accuracy and latency of LingBot-Map V1.} Equal-weight averages across all 7 VBR outdoor routes (86,678 frames) and all 7 indoor scenes of 7-Scenes (6,500 frames) on a single GPU. Both compressed models share identical 810.5M parameters and kept indices.}\label{tab:lingmap-1}
\wide{lrrrr}{%
Model Variant & VBR ATE (m) $\downarrow$ & 7-Scenes CD (cm) $\downarrow$ & F1@25 cm $\uparrow$ & Latency / Speed \\ \midrule
Original (1.16B) & 31.15 & 4.74 & 96.2\% & 102.58 ms / 9.75 FPS \\
Direct Pruning (no comp.) & 35.67 & 5.68 & 95.6\% & same as NeuroCRISPR \\
\textbf{NeuroCRISPR (G-Schur, $-$30.0\%)} & \textbf{30.86} & \textbf{4.41} & \textbf{96.5\%} & \textbf{95.85 ms / 10.43 FPS}}
\tblnote{Metric definitions: Parameter counts exclude 1,024 frozen mask-token entries; ATE is global Sim(3)-aligned camera-center RMSE; CD is bidirectional Chamfer distance after voxel downsampling and 10 cm ICP; latency is 25-step median CUDA time after 76 warmup frames under a matched BF16-KV backend (batch 1, $392\times 518$), with Direct Pruning sharing the exact 810.5M architecture.}
\end{table}

\mpblock{Table~\ref{tab:lingmap-1} walkthrough.} The full-dataset same-mask comparison directly isolates the role of G-Schur absorption: removing 30.0\% of parameters without compensation degrades full-VBR ATE from 31.15 m to 35.67 m ($+$4.52 m, $+$14.5\%), worsens 7-Scenes CD from 4.74 cm to 5.68 cm ($+$19.7\%), and drops F1@25 cm to 95.6\%. Applying closed-form G-Schur compensation on the exact same surviving indices lowers VBR ATE by \textbf{4.81 m ($-$13.5\%)} to \textbf{30.86 m} (beating Original on 4/7 routes, including \code{Ciampino train1} 67.77 $\to$ 62.88 m and \code{Colosseo train0} 19.21 $\to$ 16.58 m), cuts 7-Scenes CD by \textbf{1.27 cm ($-$22.3\%)} to \textbf{4.41 cm} (\code{Stairs} 15.86 $\to$ 13.22 cm), lifts F1@25 cm to \textbf{96.5\%}, and shortens per-frame runtime by 6.73 ms ($+$7.0\% throughput).

\begin{figure}[!htbp]
  \centering
  \includegraphics[width=1\linewidth]{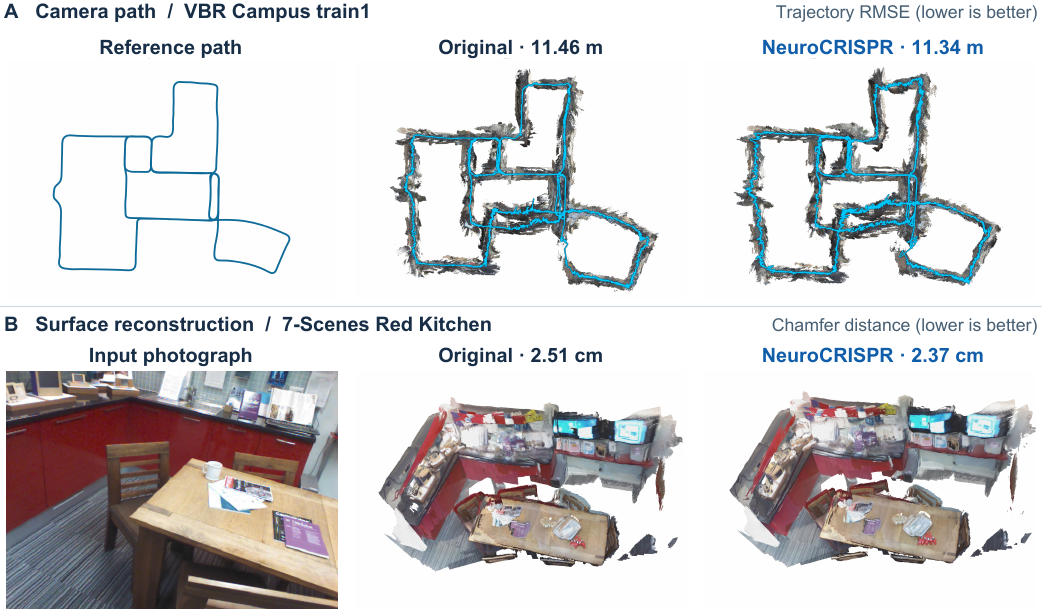}
  \caption{\textbf{LingBot-Map V1 with 30\% fewer parameters.} (A) Blue lines trace the reference camera path and the two estimated paths on one outdoor route. Labels give root mean square position error after alignment. (B) One indoor photograph and two reconstructed point clouds. Labels give the mean bidirectional surface distance to the reference reconstruction for this scene.}
  \label{fig:lingmap-1}
\end{figure}

\mpblock{Figure~\ref{fig:lingmap-1} walkthrough.} Qualitative reconstructions corroborate the full-benchmark metrics: on the complete VBR \code{Campus train1} loop (top), NeuroCRISPR's 30\%-compressed trajectory (11.34 m) follows a similar path to Original (11.46 m); on 7-Scenes \code{Red Kitchen} (bottom), NeuroCRISPR preserves cabinet, countertop, and table geometry (CD improving from 2.51 to 2.37 cm; full per-route and per-scene breakdowns in Appendix~\ref{sup04}).

% ==================== APPENDIX ====================

\Needspace{6\baselineskip}
\subsubsection{Compressing Flow-Field PINNs with Pre-Pruning Drift Forecasting (PINN)}\label{body05}

When compressing a physics surrogate network, we want both to preserve continuous flow fields and to know how much each candidate width will distort the model's output before changing any weights. Direct pruning corrupts flow fields even under light cuts and provides no advance error estimate. In this experiment, we apply NeuroCRISPR to two coordinate-based Physics-Informed Neural Networks (\textbf{PINNs})~\citep{pinn} for airfoil and 2D pipe flow, using a single forward calibration pass to \textbf{predict output drift across all candidate widths in advance} and \textbf{compensate the surviving readout weights in closed form} without backpropagation. Across 57 width tests over three random seeds, NeuroCRISPR beats direct pruning on \textbf{57/57 (100.0\%)} cases, cuts \textbf{pruning-induced drift relative to direct pruning} at 25\% width by \textbf{17.5$\times$} on airfoil flow and \textbf{56.4$\times$} on pipe flow, and predicts the measured drift from the original PINN with \textbf{$R^2 = 0.99998$}.

\mpblock{Step 1: Isolate the physical readout layer and forecast unrecoverable linear-compensation residuals via the Schur complement.} Both four-layer $\tanh$ PINNs map spatial coordinates (plus angle of attack for the airfoil) through a 192-wide (airfoil) or 128-wide (pipe) last hidden layer into a three-output linear readout predicting streamfunction, vorticity, and pressure. Because this layer is the sole linear gateway aggregating all nonlinear spatial features into physical fields, we freeze the first three layers and focus solely here. Leaving every weight untouched, NeuroCRISPR runs one forward pass on offline calibration queries (16,384 airfoil; 12,000 pipe) to record the last-hidden activation covariance matrix. Whenever a neuron is considered for removal, surviving neurons can linearly compensate part of its output, while the \textbf{Schur complement} of the activation covariance directly quantifies the \textbf{minimum residual output error that remains unrecoverable even after optimal linear compensation}. Operating on a weight-free working copy, NeuroCRISPR repeatedly removes the neuron with the smallest Schur-complement residual, updates the remaining working weights and covariance, and accumulates each step's unrecoverable residual---fixing both the exact neuron removal order and the complete pre-pruning error curve in one scan without building any compressed subnetwork.

\mpblock{Step 2: Prune in that exact order and absorb linearly recoverable outputs via G-Schur.} Once deployment picks a target width along the forecast curve (such as retaining 25\% of channels), NeuroCRISPR follows the exact Step 1 removal order to physically delete the neurons with the smallest unrecoverable residuals and their readout weights. Without any backpropagation, NeuroCRISPR then applies closed-form \textbf{G-Schur} absorption using the Step 1 correlations to fold the \textbf{linearly recoverable portion} of the deleted neurons' outputs into the remaining readout weights and shifts the readout bias to restore the mean offset. Because the linearly recoverable component is fully absorbed, the held-out error of the narrower, zero-overhead model \textbf{PINN (NeuroCRISPR)} closely matches the unrecoverable residual forecast in Step 1 (Schur-complement residual equations, G-Schur formulas, and all 19 three-seed widths in Appendix~\ref{sup05}).

\mpblock{Evaluation setup.} To avoid any calibration optimism, we draw independent held-out test queries (12,000 airfoil; 8,000 pipe) across 3 independent seeds (42, 123, 999), scanning all 19 candidate widths (11 airfoil widths from 160 to 4; 8 pipe widths from 96 to 4; 57 paired tests) and \textbf{averaging across the three seeds} at every width. Locking identical kept indices per width, we compare \textbf{Direct Pruning (measured)}, frozen \textbf{NeuroCRISPR Pre-Pruning Forecast}, and \textbf{NeuroCRISPR Compensated (measured)} via three-field joint RMSE against the uncompressed PINN (lower is better), reporting both per-seed and 3-seed averaged $R^2$ (1.0 is exact) alongside win rate.

\par\medskip
\noindent\begin{table}[!htbp]
\centering
\caption{\textbf{Output drift across PINN compression regimes.} Three-seed RMSE (seeds 42, 123, 999; mean $\pm$ sample SD, zero backpropagation) at representative light, quarter-width, and extreme pruning levels.}\label{tab:pinn-1}
\wideS{lrrrrr}{%
Flow PINN \& Regime & Kept & Direct Prune $\downarrow$ & Forecast & NeuroCRISPR Meas.\ $\downarrow$ & Mean Abs.\ Err $\downarrow$ \\ \midrule
\tblgroup{6}{NACA 0012 Airfoil Flow (192 last-hidden; 16,384 cal / 12,000 independent test queries per seed)} \\
Light pruning (83.3\%) & 160 / 192 & 0.2660 $\pm$ 0.0366 & 0.0009 & \textbf{0.0007} $\pm$ $<0.0001$ & 0.0002 \\
Quarter width (25.0\%) & 48 / 192 & 0.5126 $\pm$ 0.0780 & 0.0292 & \textbf{0.0292} $\pm$ 0.0001 & 0.0001 \\
Extreme pruning (2.1\%) & 4 / 192 & 0.9468 $\pm$ 0.0584 & 0.6330 & \textbf{0.6328} $\pm$ 0.0174 & 0.0052 \\ \midrule
\tblgroup{6}{2D Pipe Flow (128 last-hidden; 12,000 cal / 8,000 independent test queries per seed)} \\
Light pruning (75.0\%) & 96 / 128 & 0.1247 $\pm$ 0.0006 & 0.0014 & \textbf{0.0012} $\pm$ $<0.0001$ & 0.0002 \\
Quarter width (25.0\%) & 32 / 128 & 1.0028 $\pm$ 0.0259 & 0.0179 & \textbf{0.0178} $\pm$ 0.0006 & 0.0002 \\
Extreme pruning (3.1\%) & 4 / 128 & 1.6809 $\pm$ 0.0529 & 0.2736 & \textbf{0.2734} $\pm$ 0.0210 & 0.0026}
\tblnote{Metric definitions: All entries report 3-seed sample mean ($\pm$ sample SD) of three-field joint RMSE (streamfunction, vorticity, pressure) on freshly resampled test queries vs.\ uncompressed PINN; Mean Abs.\ Err is the 3-seed mean of $|\text{Forecast}-\text{NeuroCRISPR Meas.}|$.}
\end{table}

\mpblock{Table~\ref{tab:pinn-1} walkthrough.} Averaged across three independent seeds, NeuroCRISPR delivers two-order-of-magnitude error suppression alongside tight pre-pruning predictability. Direct pruning incurs 0.1247--0.2660 RMSE even under light compression, whereas closed-form compensation reduces this 108--376$\times$ to \textbf{0.0007} (airfoil 160) and \textbf{0.0012} (pipe 96). At 25.0\% kept width, NeuroCRISPR cuts pruning drift relative to direct pruning by \textbf{17.5$\times$} on airfoil (0.5126 $\to$ \textbf{0.0292}) and \textbf{56.4$\times$} on pipe flow (1.0028 $\to$ \textbf{0.0178}), while mean forecasts agree with held-out measurements within 0.0002 mean absolute error.

\begin{figure}[!htbp]
  \centering
  \includegraphics[width=1\linewidth]{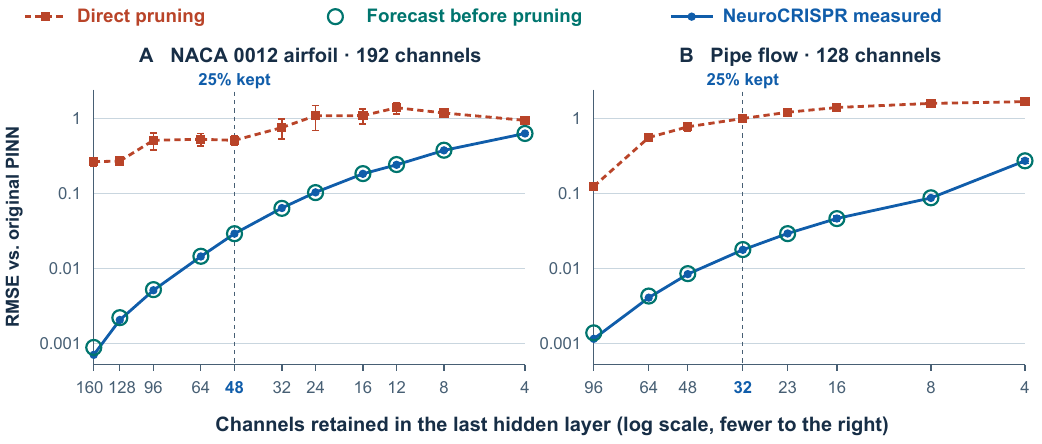}
  \caption{\textbf{Output drift after pruning two flow PINNs.} Both axes are logarithmic. Vertical lines mark 25\% of the original width. Drift is joint RMSE in streamfunction, vorticity and pressure relative to the original network. Red squares show direct pruning. Teal rings forecast the blue points measured after compensation. Points are three-seed means, with $\pm$1 sample standard deviation on measurements.}
  \label{fig:pinn-1}
\end{figure}

\mpblock{Figure~\ref{fig:pinn-1} walkthrough.}At quarter width, compensation reduces drift by a factor of 17.5 on the airfoil and 56.4 on the pipe relative to direct pruning. The advantage narrows at the smallest widths. With four channels left on the airfoil, the measured RMSE is 0.6328 with compensation and 0.9468 without it. Across widths, the forecasts agree with the three-seed means ($R^2=0.99998$ for the airfoil and $0.99999$ for the pipe).

\par\medskip
\noindent\begin{table}[!htbp]
\centering
\caption{\textbf{Forecast accuracy across PINN seeds and widths.} Correlation ($R^2$), compensation win rate, and worst-case discrepancy across 3 independent seeds (57 paired tests) and their 3-seed mean curve.}\label{tab:pinn-2}
\wideS{lrrrrr}{%
Evaluation Scope & Airfoil $R^2$ (11) $\uparrow$ & Pipe $R^2$ (8) $\uparrow$ & Pooled $R^2$ (19) $\uparrow$ & Beats Direct & Max Abs.\ Err $\downarrow$ \\ \midrule
Seed 42 & 0.99997 & 0.99975 & 0.99994 & 19 / 19 & 0.0035 (Pipe, w=4) \\
Seed 123 & 0.99985 & 0.99986 & 0.99987 & 19 / 19 & 0.0076 (Airfoil, w=4) \\
Seed 999 & 0.99981 & 0.99992 & 0.99984 & 19 / 19 & 0.0056 (Airfoil, w=4) \\ \midrule
\textbf{3-Seed Mean Curve} & \textbf{0.99998} & \textbf{0.99999} & \textbf{0.99998} & \textbf{19 / 19 (57/57)} & \textbf{0.0019} (Airfoil, w=12)}
\end{table}

\mpblock{Table~\ref{tab:pinn-2} walkthrough.} Across all 57 paired tests over three seeds, NeuroCRISPR wins \textbf{57/57 (100.0\%)} against same-mask direct pruning, with individual-seed pooled $R^2$ in \textbf{0.99984--0.99994} (worst single-seed discrepancy 0.0076). Averaging over the three seeds reduces sampling noise further, lifting pooled $R^2$ to \textbf{0.99998} with a maximum mean gap of 0.0019 (complete 19-width means in Appendix~\ref{sup05}).

\begin{figure}[!htbp]
  \centering
  \includegraphics[width=.88\linewidth]{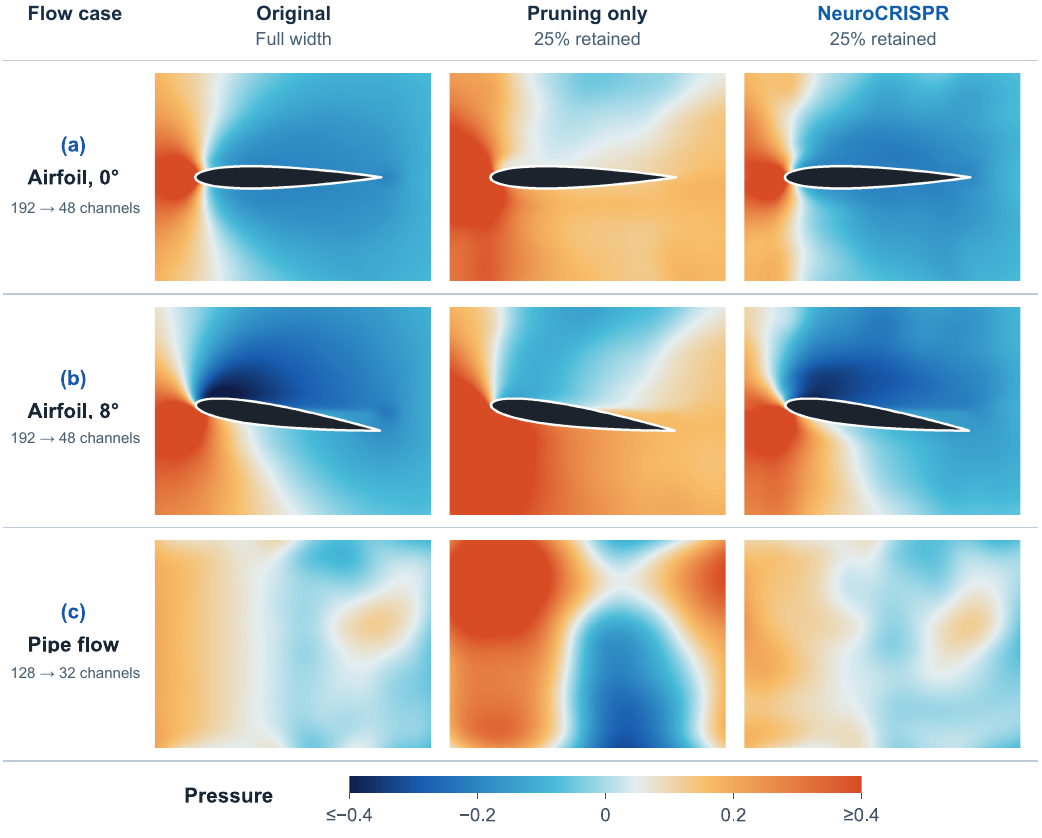}
  \caption{\textbf{Pressure predicted by flow PINNs at quarter width.} Rows show a NACA 0012 airfoil at $0^\circ$ and $8^\circ$ angle of attack, then pipe flow. Compare each full-width prediction with direct pruning and NeuroCRISPR using the same retained channels. Blue indicates lower pressure and red higher pressure on a common scale. In (b), compensation recovers the low-pressure region above the airfoil.}
  \label{fig:pinn-2}
\end{figure}

\mpblock{Figure~\ref{fig:pinn-2} walkthrough.} At the 25\% operating point marked in Figure~\ref{fig:pinn-1}, discarding 75\% of last-hidden channels without compensation (middle) destroys the airfoil leading-edge stagnation zone and upper-surface suction peak while drifting global pipe pressure; absorbing the deleted contributions into the exact same surviving channels (right) faithfully restores stagnation contours, suction peaks, and axial pressure gradients, closely matching Original (left).

% ==================== APPENDIX ====================

\Needspace{6\baselineskip}
\subsubsection{Forecasting Ground-Truth Physical Error Before Pruning Neural Operators (Transolver2D)}\label{body06}

While Section~\ref{body05} forecasts output drift relative to the original network, predicting how pruning changes \textbf{error against the physical ground-truth solution} is harder because pruning drift can either add to or partially cancel the original model's baseline error. In this experiment, we extend NeuroCRISPR's \textbf{closed-form pre-pruning forecast} from coordinate MLPs to \textbf{four neural-operator families} (centered on \textbf{Transolver2D}~\citep{transolver} and spanning 72 cuts across eight airfoil and cooling checkpoints) without building or retraining any compressed model. At half readout width on airfoil flow (saving \textbf{41,664} parameters), NeuroCRISPR forecasts a \textbf{16.95\%} rise in ground-truth field error against \textbf{17.85\%} measured on held-out flows, and reaches \textbf{$R^2 = 0.982$} across all 72 neural-operator cuts.

\mpblock{Step 1. Estimate output drift by simulating compensated channel removal.}We record the inputs to the final linear projection on 48 training conditions. At each step, G-Schur scores how much output energy would remain unexplained after the surviving features absorb a candidate channel's contribution. We remove the lowest-cost channel in the simulation, update the surviving projection columns and accumulate the residual energy to estimate drift from the original output.

\mpblock{Step 2. Convert output drift to error against the physical reference.}We approximate the drift as orthogonal to the original prediction error, add their squared RMSEs and take the square root. Subtracting the original field RMSE gives the forecast increase. We fix the forecast for each width before applying the corresponding weight updates to a fresh copy of the model.

\mpblock{Evaluation setup.}We measure both output drift and field RMSE on the same 24 conditions. To assess transfer across architectures, we also compare predicted and observed changes for 72 single-layer cuts across eight checkpoints, normalizing each change by the corresponding baseline RMSE.

\begin{table}[!htbp]
  \centering\sffamily\footnotesize
  \caption{\textbf{Forecast and observed errors of Transolver2D.} Evaluated on AirfoilRe500 with 48 of 96 readout channels retained. Drift uses the original output as the reference, field RMSE uses the physical reference, and the last column gives the signed difference.}
  \label{tab:transolver-main}
  \begin{tabular*}{\textwidth}{@{\extracolsep{\fill}}l r r r@{}}
    \toprule
    \textbf{RMSE quantity} & \textbf{Forecast} & \textbf{Observed} & \textbf{Forecast minus observed} \\
    \midrule
    Drift from original output & 0.0088 & 0.0096 & $-0.0008$ \\
    Increase in field error & 0.0025 & 0.0026 & $-0.0001$ \\
    Total field error & 0.0169 & 0.0170 & $-0.0001$ \\
    \bottomrule
  \end{tabular*}
\end{table}

\mpblock{Table~\ref{tab:transolver-main} walkthrough.}The original field RMSE is 0.0145. At half width the two models differ by 0.0096 RMSE, yet the field error increases by only 0.0026. The forecast underestimates that increase by 0.0001. Across all 72 cuts, agreement reaches \textbf{$R^2 = 0.982$}. The approximation cannot predict the five observed improvements because it always gives a nonnegative change (Appendix~\ref{sup06}).

\begin{figure}[!htbp]
  \centering
  \includegraphics[width=1\linewidth]{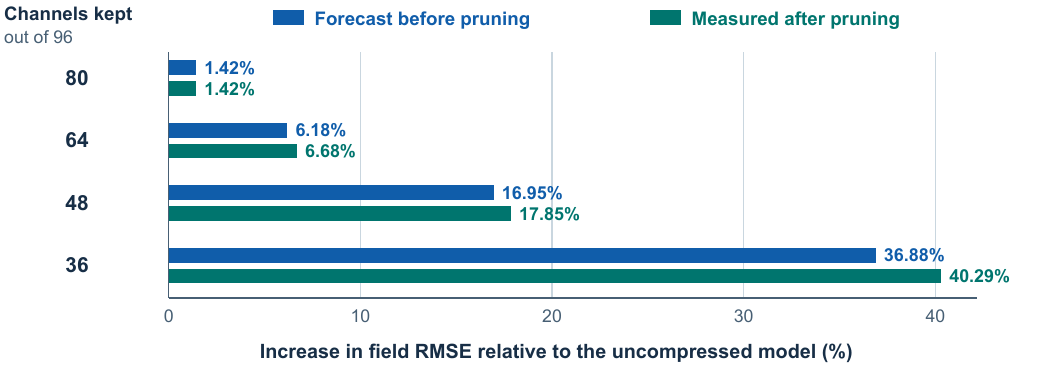}
  \caption{\textbf{Transolver2D field error on AirfoilRe500.} Rows give the number of readout channels kept. Bar length shows the percentage increase in root mean square error against the physical reference, relative to the original 96-channel model (RMSE 0.0145). Blue bars show forecasts made before pruning. Green bars show measurements on 24 held-out conditions.}
  \label{fig:transolver-bars}
\end{figure}

\mpblock{Figure~\ref{fig:transolver-bars} walkthrough.}The cost of the next cut rises sharply below half width. Removing another 12 channels more than doubles the measured increase, from 17.85\% to 40.29\%. The forecast captures the rise but understates its magnitude at 36 channels (36.88\%).

% =============================================================================
% 4.2 Writing new behaviors into pretrained models
% =============================================================================
\Needspace{5\baselineskip}
\subsection{Writing new behaviors into pretrained models}\label{sec2}

Once the retained weights carry the original response, we can assign the released channels a new computation. We start with a walking robot that uses its speed command to pick a gesture and its gait phase to time it. We then add unseen concepts to a segmentation model, guide a world model's planner around an obstacle without changing the planner, and write local edits that transfer across neural fields.

\Needspace{6\baselineskip}
\subsubsection{Adding Speed-Selected Arm Gestures and a Backflip to a Walking Policy Without New Inputs (Unitree G1)}\label{body07}

Adding new upper-body or acrobatic motions, such as waving an arm while walking or performing a backflip, to a pretrained humanoid locomotion controller without adding new control inputs or retraining is difficult because the controller must reuse existing internal signals without losing balance. In this experiment, we apply NeuroCRISPR to the pretrained \textbf{Unitree G1} walking policy~\citep{g1} to write \textbf{speed-selected arm gestures timed to the robot's stride} directly into vacated hidden channels \textbf{in closed form with zero retraining}, and separately test writing a high-speed \textbf{standing backflip}. Across three gesture sets in simulation, the edited policies pass \textbf{72/72 (100.0\%)} flat-ground trials and \textbf{171/192 (89.1\%)} perturbed trials (compared with 0/72 and 5/192 after direct pruning and editing), while the separate backflip edit (computed in \textbf{0.42~s} without retraining) lands on its feet in \textbf{32/32} flat-ground trials.

\mpblock{Step 1. Free hidden channels with minimal changes to joint commands.}Using six calibration trajectories, G-Schur works backward from the final hidden layer, selecting channels with the lowest predicted error after compensation. We regress their activations on the surviving features and fold the fitted contributions into the next layer's weights and biases. Before writing any gesture, compensation reduces relative action error from 22.2\% to 5.2\% on 12,000 held-out states at fixed channel indices.

\mpblock{Step 2. Use speed to select the gesture and gait phase to time it.}In the first edit, ELU gates select a stealth walk, a wave or a sprint at low, medium or high speed. For the wave, we set the output weights of the freed channels and adjust the bias so that shoulder and elbow targets vary with gait phase. Both joints follow the same 0.6~s cycle. We reuse the output columns for two subsequent sets of gestures.

\mpblock{Evaluation setup.}Each trial covers all three speeds. To pass, the robot must move forward and match the assigned gesture in at least three of four cycles per speed band, without falling or exceeding joint limits. We compare the original policy, direct pruning followed by editing, and NeuroCRISPR under matched commands and perturbations.

\begin{table}[!htbp]
  \centering\sffamily\footnotesize
  \caption{\textbf{Walking and gesture success on Unitree G1.} Pooled outcomes across three edits, each evaluated on 24 flat-ground trials and 64 trials with changes in initial pose, pushes, dynamics, or terrain.}
  \label{tab:g1-main}
  \begin{tabular*}{\textwidth}{@{\extracolsep{\fill}}l r r@{}}
    \toprule
    \textbf{Policy} & \textbf{Flat ground} & \textbf{Perturbations} \\
    \midrule
    Original walking policy & 0/72 (0.0\%) & 0/192 (0.0\%) \\
    Direct pruning followed by editing & 0/72 (0.0\%) & 5/192 (2.6\%) \\
    \textbf{NeuroCRISPR} & \textbf{72/72 (100.0\%)} & \textbf{171/192 (89.1\%)} \\
    \bottomrule
  \end{tabular*}
\end{table}

\mpblock{Table~\ref{tab:g1-main} walkthrough.}NeuroCRISPR passes \textbf{89.1\%} of perturbed trials versus \textbf{2.6\%} after direct pruning and editing. Slopes and uneven terrain account for 17 of its 21 failures. All three edits increase flat-ground speed tracking error relative to the original policy (Appendix~\ref{sup07}).

\begin{figure}[!htbp]
  \centering
  \includegraphics[width=.96\linewidth]{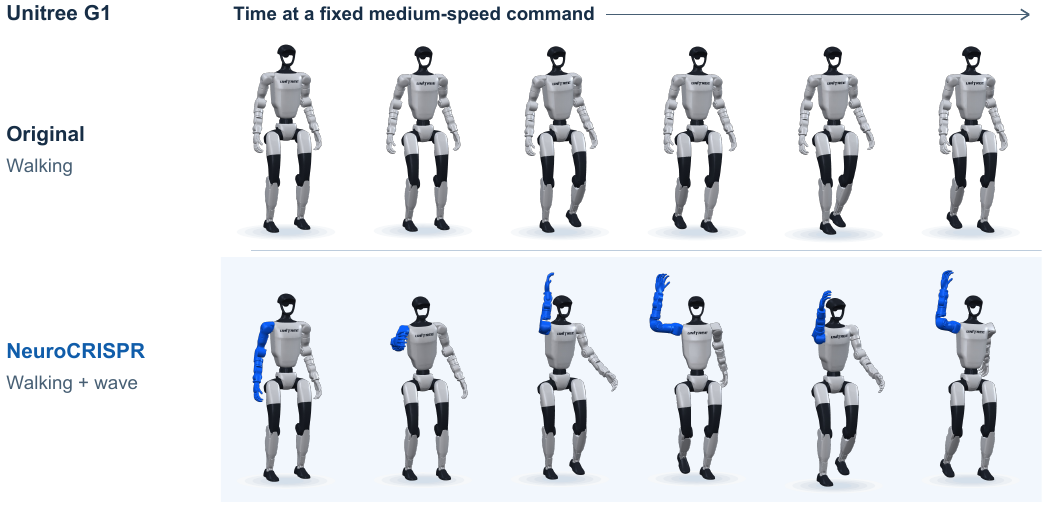}
  \caption{\textbf{Walking and waving with a simulated Unitree G1.} Time runs left to right. Each column shows the original and NeuroCRISPR policies at the same instant under the same medium-speed command. Blue highlights the right arm as it rises and falls with the stride.}
  \label{fig:g1-wave}
\end{figure}

\mpblock{Figure~\ref{fig:g1-wave} walkthrough.}The edited arm rises and falls while the command stays fixed. Zeroing only the four wave output columns and reversing their bias correction drops wave success from 24/24 to 0/24 on flat ground. Forward walking, the stealth walk and the sprint still pass all 24 trials.

\mpblock{High-speed backflip edit.}To test whether the same zero-retraining weight-editing mechanism extends beyond arm gestures to whole-body dynamics, we apply a separate edit to the original policy in \textbf{0.42~s} without retraining, reusing 25, 14, and 13 channels across the three hidden layers to sequence five poses at a 1.80~m/s speed command (using the previous action for timing and adjusting six ankle and waist targets near their limits). Across 32 flat-ground trials with varied trigger times, the robot lands on its feet in \textbf{32/32} trials with zero non-foot ground contacts or joint-angle violations at 500~Hz, and resumes net forward walking progress in \textbf{31/32} trials (Appendix~\ref{sup07}, Figure~\ref{fig:app-g1-backflip}).

\Needspace{6\baselineskip}
\subsubsection{Closed-Form Concept Injection in Vision Foundation Models (SAM~3)}\label{body16}

Open-world segmentation models often need to recognize new concepts, such as non-English terms, specific people, fine-grained animal breeds, or custom industrial items, without fine-tuning that harms existing classes or external adapters that add parameters and latency. In this experiment, we apply NeuroCRISPR to the 860.1M-parameter \textbf{Meta SAM~3}~\citep{sam3} to teach new concepts in closed form by editing only \textbf{4--16 existing neurons} per task, with \textbf{zero added parameters} ($\Delta\text{Params}=0$), \textbf{zero backpropagation}, and unchanged inference code. Across eight unseen concept tasks where the original model scores 0.0\%, NeuroCRISPR segments the new concepts accurately with low false positives, computing each edit in \textbf{2.8--11.2~s} and reversing it in \textbf{0.38--0.84~ms}.

\mpblock{Step 1: Localize minimal bottlenecks and vacate 4--16 native slots via G-Schur.} SAM 3 couples a text encoder, visual trunk, and mask decoder, allowing minimal edits matched to each concept: zero-image vocabulary (\code{bobo}, \emph{xiaogou}) and relational prompts (\emph{cyclist}, \emph{skateboarder}) touch only the final language feed-forward layer (4--14 of 4,096 channels); fine-grained identities (\emph{Trump}, \emph{Obama}) and dog breed (\emph{Tibetan Mastiff}) combine 4 slots in the final visual trunk MLP (4,736 wide) with 4--8 language slots (8--12 neurons total); and attribute-conditioned \emph{rework crate} combines 10 language slots with 6 slots in the final mask-decoder MLP (16 neurons total). On offline calibration activations, NeuroCRISPR accumulates FP64 regularized second moments and inverse matrices, greedily vacates lowest-cost G-Schur slots, and absorbs their original outputs into surviving columns via closed-form block-inverse updates so existing segmentation capabilities remain nearly unchanged.

\mpblock{Step 2: Solve closed-form concept directions and write Half-Space Gating injectors.} Without any gradient step, NeuroCRISPR solves FP64 weighted ridge regression for each concept's detector direction and semantic increment, writing paired native-GELU \textbf{Half-Space Gating} slots with shared detector weights, staggered thresholds, and opposite-sign output projections. Inside the unmodified forward pass, this forms a smooth bounded switch that stays near zero on non-target inputs and adds the concept shift only on target triggers---mapping zero-image terms directly onto anchor-phrase states and gating visual/decoder features only above threshold. This yields the zero-overhead edited model \textbf{SAM 3 (NeuroCRISPR)} with 0.38--0.84 ms rollback (exact layer paths, equations, and 4-fold CV in Appendix~\ref{sup16}).

\mpblock{Evaluation setup.} All tests run on official Meta SAM 3 (BF16, single RTX PRO 5000) with disjoint train and test images across two evaluations: (1) \textbf{8 unseen concept tests} covering 5 task types: specific people (\emph{Trump} 12 solo + 12 pairs + White House negatives; \emph{Obama} 20 solo + 12 pairs + 16 other politicians), industrial \emph{rework crate} (6 unseen swapped warehouse scenes + 1 cart-only negative + 22-scene 4-fold CV), relational prompts (\emph{cyclist}/\emph{skateboarder}, 16 street scenes + 20 pedestrian negatives each), fine-grained dog breed (32 unseen \emph{Tibetan Mastiffs} vs.\ 70 valid unseen dogs across 12 other breeds, filtered from 72 images), and zero-image terms (\code{bobo}/\emph{xiaogou}, 20 unseen dogs + 20 non-dog negatives each); and (2) \textbf{Baseline comparison} on \emph{Trump} and \emph{Rework Crate}, comparing \textbf{NeuroCRISPR} (+0 params) against \textbf{Original SAM 3}, external parallel sparse adapters attached alongside frozen base MLPs (\textbf{HR-SAE-Linear}, \textbf{HR-SAE-Gated}, and \textbf{HR-Dual-Gated}, adding 2.63M--5.26M params), and offline weight folding (\textbf{Sleep-Absorbed}, collapsing external branches back into the base weights for zero extra parameters). We report unseen recall/IoU, negative false-positive rate (FPR), existing-class retention IoU (mask agreement against Original on untouched COCO~\citep{coco} or existing classes; 1.0 means unchanged), per-image latency, and rollback time.

\par\medskip
\noindent\begin{table}[!htbp]
\centering
\caption{\textbf{Concept-injection results on SAM~3.} Closed-form edits across 8 unseen tests where Original scores 0\% on every task ($\Delta\text{Params}=0$, zero backpropagation).}\label{tab:sam3ci-1}
\wideS{lccccc}{%
Concept Task & Edited Slots & Unseen Rec / F1 & Mean IoU & Neg.\ FPR $\downarrow$ & Retention / Undo \\ \midrule
\tblgroup{6}{Specific Human Identity (final visual trunk MLP + final language MLP)} \\
\textbf{Trump} (ZH / EN) & 12 (4V+8L) & \textbf{100.0 / 100.0\%} & \textbf{0.902} / 0.905 & Ob \textbf{0.0\%} / P 8.3\% & WH [0,0] $\cdot$ 0.84 ms \\
\textbf{Obama} (ZH / EN) & 12 (4V+8L) & \textbf{100.0 / 100.0\%} & \textbf{0.956} / 0.957 & Tr \textbf{0.0\%} / P 5.0\% & WH [0,0] $\cdot$ 0.68 ms \\ \midrule
\tblgroup{6}{Industrial Attribute Rule (final language MLP + mask-decoder MLP)} \\
\textbf{Rework Crate} & 16 (10L+6D) & \textbf{100.0\%} (6/6) & \textbf{0.996} (CV 0.770) & Untag/Cart \textbf{0.0\%} & \textbf{0.999} $\cdot$ 0.38 ms \\ \midrule
\tblgroup{6}{Traffic \& Action Interaction (zero training images, language-only)} \\
\textbf{Cyclist} & 14 (L only) & 68.8 / \textbf{81.5\%} & \textbf{0.643} & Byst \textbf{0.0\%} $\cdot$ \textbf{0/20} & \textbf{0.999} $\cdot$ 0.52 ms \\
\textbf{Skateboarder} & 10 (L only) & 62.5 / \textbf{76.9\%} & \textbf{0.611} & Byst \textbf{0.0\%} $\cdot$ \textbf{0/20} & \textbf{1.000} $\cdot$ 0.42 ms \\ \midrule
\tblgroup{6}{Fine-Grained Dog Breed (Stanford Dogs: 32 unseen Mastiffs vs.\ 70 valid dogs across 12 breeds)} \\
\textbf{Tibetan Mastiff} & 8 (4V+4L) & 65.6 / \textbf{73.7\%} & \textbf{0.510} & \textbf{5.7\%} (10/12 0\%) & Prec \textbf{84.0\%} $\cdot$ 0.42 ms \\ \midrule
\tblgroup{6}{Zero-Image Private Alias \& Chinese Word (zero training images, 4/4,096 slots)} \\
\textbf{bobo} (alias) & 4 (L only) & \textbf{100.0\%} & \textbf{0.999} (phr 0.997) & \textbf{0/20} (0.0\%) & \textbf{1.000} $\cdot$ 0.38 ms \\
\textbf{Puppy} (\emph{xiaogou}) & 4 (L only) & \textbf{100.0\%} & \textbf{0.987} (phr 0.993) & \textbf{0/20} (0.0\%) & \textbf{1.000} $\cdot$ 0.38 ms}
\tblnote{Notes: Identity F1 uses the ZH prompt against opposite-identity negatives (COCO-person F1: 92.3\% Trump, 97.6\% Obama; target-only same-image pair accuracy 11/12 and 12/12); Rework Crate also lists 22-scene 4-fold CV (0.770$\pm$0.117); Retention measures mask overlap vs.\ Original on unseen COCO-20/30 or existing \code{crate/cart}.}
\end{table}

\mpblock{Table~\ref{tab:sam3ci-1} walkthrough.} Editing just 4--16 native neurons enables accurate segmentation across all 8 previously 0.0\%-hit tasks with low false-positive rates. \emph{Trump} and \emph{Obama} reach \textbf{100.0\%} solo recall (0.902 and 0.956 IoU), \textbf{0.0\%} cross-identity FPR, and \code{[0,0]} on non-target White House cabinet photos. On \emph{rework crate}, Original English prompting falsely flags the tagged cart 99.5\% of the time (IoU 0.486), whereas NeuroCRISPR reaches \textbf{0.996} IoU with \textbf{0.0\%} untagged-crate/cart false positives while preserving \code{crate} (1.000), \code{cart} (1.000), and COCO-20 (0.999). \emph{Cyclist} cuts Original English's 12.4\% bystander false positives to \textbf{0.0\%}, \emph{skateboarder} reaches \textbf{76.9\%} F1 (\textbf{+10.2 pp} above Original English), and \emph{Tibetan Mastiff} achieves 0.0\% FPR on 10/12 unseen breeds; every edit reverts in 0.38--0.84~ms.

\par\medskip
\noindent\begin{table}[!htbp]
\centering
\caption{\textbf{Baseline comparison for SAM~3 concept injection.} Trump Identity and Industrial Rework Crate comparing NeuroCRISPR (+0 params) against external sparse adapters (+2.63M--5.26M params) and offline weight folding (Sleep-Absorbed).}\label{tab:sam3ci-2}
\wideS{lccccc}{%
System & Extra (Latency) & Unseen Primary $\uparrow$ & Pair / Cart & Neg.\ FPR $\downarrow$ & Retention / Undo \\ \midrule
\tblgroup{6}{Task A: Specific Person ``Trump'' (visual trunk editing; Orig 59.2 ms)} \\
\textbf{NeuroCRISPR (4n)} & \textbf{+0} (59.3 ms) & \textbf{100.0\% / 0.875} & \textbf{12/12, 12/12} & \textbf{0.0 / 8.3\%} & WH \textbf{[0,0]} $\cdot$ \textbf{0.84 ms} \\
HR-SAE-Gated & +3.16M (60.3 ms) & 100.0\% / 0.853 & 10/12, 7/12 & 20.0 / 62.5\% & WH [4,4] $\cdot$ Detach \\
HR-Dual-Gated & +3.16M (60.7 ms) & 100.0\% / 0.899 & 12/12, 10/12 & 15.0 / 25.0\% & WH [1,0] $\cdot$ Detach \\
HR-SAE-Linear & +5.26M (60.0 ms) & 83.3\% / 0.440 & 10/12, 11/12 & 10.0 / 8.3\% & WH [0,0] $\cdot$ Detach \\
Sleep-Absorbed & +0 (59.2 ms) & 58--75\% / \textbf{0.27--0.35} & 8--10/12 & 35\%+ & Collapse $\cdot$ Non-local \\ \midrule
\tblgroup{6}{Task B: Industrial ``Rework Crate'' (text + decoder editing; Orig 21.5 ms)} \\
\textbf{NeuroCRISPR (16n)} & \textbf{+0} (20.6 ms) & \textbf{0.996} (0.0\% untag) & Cart \textbf{0.0\%} & Neg \textbf{0/1} & COCO \textbf{0.999} $\cdot$ \textbf{0.38 ms} \\
HR-SAE-Linear & +2.63M (20.9 ms) & 0.996 (0.0\% untag) & Cart 0.0\% & Neg 0/1 & COCO 0.628 $\cdot$ Detach \\
HR-SAE-Gated & +2.63M (21.2 ms) & 0.996 (0.0\% untag) & Cart 0.0\% & Neg 0/1 & COCO 0.950 $\cdot$ Detach \\
HR-Dual-Gated & +3.74M (21.2 ms) & 0.996 (0.0\% untag) & Cart 0.0\% & Neg 0/1 & COCO 1.000 $\cdot$ Detach \\
Sleep-Absorbed & +0 (20.6 ms) & 0.966--0.989 & Cart 0.0\% & Neg 0/1 & COCO 0.827--0.853 $\cdot$ Non-local}
\tblnote{Notes: Task A reports solo recall / IoU, target-only counts on [Trump|Obama] and [Trump|COCO] (12 each), and Obama / COCO-person FPR (NeuroCRISPR COCO-person F1 is 92.3\% vs.\ 61.5\% for HR-SAE-Gated); Sleep-Absorbed summarizes two offline folding variants (SleepCF and SleepLR16, dropping existing \code{crate} IoU from 1.000 to 0.777--0.787).}
\end{table}

\mpblock{Table~\ref{tab:sam3ci-2} walkthrough.} Even with +3.16M extra parameters, external sparse adapters incur 62.5\% (HR-SAE-Gated) and 25.0\% (HR-Dual-Gated) COCO-person FPR on \emph{Trump}, whereas 4 native NeuroCRISPR neurons achieve \textbf{12/12 + 12/12} pair accuracy, 0.0\% Obama FPR, and \code{[0,0]} White House negatives. On \emph{Rework Crate}, only a +3.74M HR-Dual-Gated adapter matches NeuroCRISPR's COCO retention, yet folding the external branch back to +0 parameters via Sleep-Absorbed degrades both tasks sharply (Trump IoU 0.27--0.35; \code{crate} 0.777--0.787, COCO-20 0.827--0.853), confirming the advantage of vacating and gating native slots directly (see Appendix~\ref{sup16}).

\par\smallskip
\begin{figure}[!htbp]
  \centering
  \includegraphics[width=.97\linewidth]{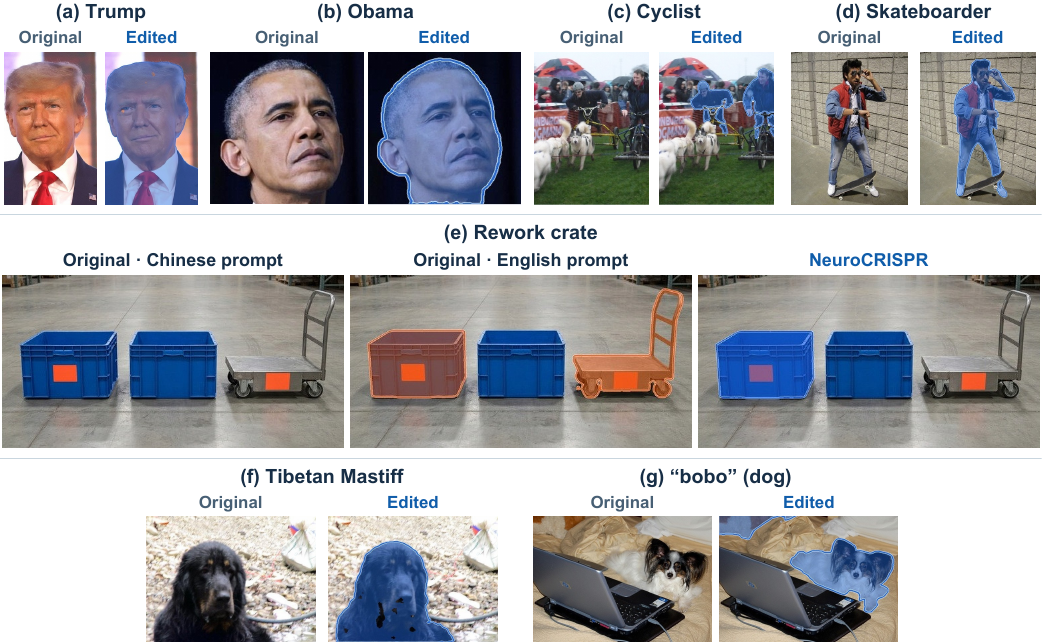}
  \caption{\textbf{SAM~3 segmentation after learning new concepts.} Pairs show the original model (left) and NeuroCRISPR (right) on held-out images. Blue overlays mark predicted masks after editing. In (e), the original English prompt selects both the tagged crate and cart (orange overlay). The edit selects only the tagged crate. In (g), \emph{bobo} is a new word for dog.}
  \label{fig:sam3ci-1}
\end{figure}

\mpblock{Figure~\ref{fig:sam3ci-1} walkthrough.} In (a)--(b), Original produces empty masks while NeuroCRISPR cleanly segments \emph{Trump} and \emph{Obama}; (c)--(d) isolate active riders while ignoring walking bystanders; in (e), Original EN highlights the tagged metal cart (middle), whereas NeuroCRISPR segments only the orange-tagged blue crate (IoU 0.998); (f)--(g) show accurate masks on \emph{Tibetan Mastiff} and zero-image \code{bobo} (\emph{xiaogou} in Appendix~\ref{sup16}).

% ==================== APPENDIX ====================

\Needspace{6\baselineskip}
\subsubsection{Programming 3D Obstacle Avoidance into a JEPA Latent World Model Without Changing the Planner (LeWM-Cube)}\label{body08}\label{sec:lewm}

When a new 3D forbidden zone appears in a robot's workspace, adding obstacle avoidance to a latent world model such as \textbf{LeWM-Cube}~\citep{lewm,cube} without modifying its action planner or collecting new demonstrations is difficult, because the model predicts only latent states and has no pixel decoder, 3D occupancy map, or explicit obstacle cost. In this experiment, we use NeuroCRISPR to \textbf{compress the 18.03M-parameter world model by 20.1\% in closed form}, freeze the compressed backbone (\textbf{no world-model retraining}), and write \textbf{49 lightweight avoidance units} into its predictor head (leaving total parameters \textbf{19.9\% smaller}). Under the unchanged planner across 24 unseen test starts, trajectories that both avoid the obstacle and reach the goal rise from 12.5\% (original) to \textbf{62.5\%}, while overall goal reaching stays at \textbf{95.8\%}.

\mpblock{Step 1: Greedily compress the JEPA backbone by G-Schur error per saved parameter and extract a safe direction.}Because the unchanged Cross-Entropy Method (CEM)~\citep{cem} planner ranks action sequences solely by terminal latent $L_2$ distance, we first free backbone capacity and find a displacement direction that spares safe geometry. Passing paired antithetic Gaussian probes ($+z, -z$) through the 12-layer encoder and 6-layer predictor estimates each layer's uncentered second moment $H$ (1\% diagonal shrinkage) and inverse curvature $P=H^{-1}$. Ranking feed-forward channels, attention heads, and projections by relative G-Schur error per saved parameter, we greedily remove structured blocks (32 encoder channels, 64 predictor/projection channels, or 1 attention head per step, refreshing weights and curvature via FP64 Cholesky absorption) until hitting a 20\% cut (18.03M $\to$ 14.42M), then freeze the backbone. On a disjoint calibration grid, we collect risky and protected features and extract the minimum-variance unit direction $v_{\min}$ across 216 static safe embeddings.

\mpblock{Step 2: Write Half-Space Gates and a latch into the JEPA predictor head.}We extend the predictor's two output linear layers and batch normalization by 49 units ($+18{,}963$ params; final size 14.44M, net $-19.95\%$): 48 Half-Space Gates solved on the frozen backbone fire only inside the risky half-space while staying silent on safe states, and a closed-form 49th latch unit carries mid-trajectory violation signals to the horizon end. A terminal shift $a v_{\min}$ alters squared goal distance by $2a v_{\min}^\top (z_T - z_{\text{goal}}) + a^2$, steering the unchanged CEM planner cleanly around the zone in pure latent space. This yields the 19.95\%-smaller edited world model \textbf{LeWM-Cube (NeuroCRISPR)} with built-in 3D obstacle avoidance (calibration and planner details in Appendix~\ref{sup08}).

\mpblock{Evaluation setup.}We evaluate closed-loop MuJoCo~\citep{mujoco} control on the OGBench cube task~\citep{ogbench} across 24 unseen starts (joint success requires avoiding the exclusion zone at all 45 sampled positions and finishing less than 5~cm from the goal) under an identical CEM planner configuration, comparing the \textbf{original JEPA model}, \textbf{G-Schur-only compressed backbone}, and \textbf{full NeuroCRISPR} on parameter count, goal reach rate, zone clearance rate, joint success rate, and mean final goal error (cm). We additionally evaluate out-of-distribution wrist-reset sensitivity to delineate pose-coverage limits (full breakdown in Appendix~\ref{sup08}).

\begin{table}[htbp]
  \centering\sffamily\footnotesize
  \caption{\textbf{Obstacle avoidance and goal reaching on LeWM-Cube.} Closed-loop JEPA rollouts across $n=24$ unseen starts with calibration-matched wrist reset (joint success requires full clearance and goal distance $<5$~cm).}
  \label{tab:lewm}
  \begin{tabularx}{\textwidth}{>{\raggedright\arraybackslash}X r c c c c}
    \toprule
    \textbf{Model Variant} & \textbf{Total Params ($\Delta$)} & \textbf{Goal Reach} & \textbf{Zone Clearance} & \textbf{Joint Success} & \textbf{Mean Error} \\
    \midrule
    Original LeWM-Cube (JEPA) & 18.03M (---) & 100.0\% & 12.5\% & 12.5\% & 1.76~cm \\
    G-Schur-only backbone & 14.42M ($-20.1\%$) & 95.8\% & 12.5\% & 8.3\% & 2.04~cm \\
    \textbf{NeuroCRISPR (compressed + 49 head units)} & \textbf{14.44M ($-19.9\%$)} & \textbf{95.8\%} & \textbf{62.5\%} & \textbf{62.5\%} & \textbf{2.58~cm} \\
    \bottomrule
  \end{tabularx}
\end{table}

\begin{figure}[htbp]
  \centering
  \includegraphics[width=\textwidth]{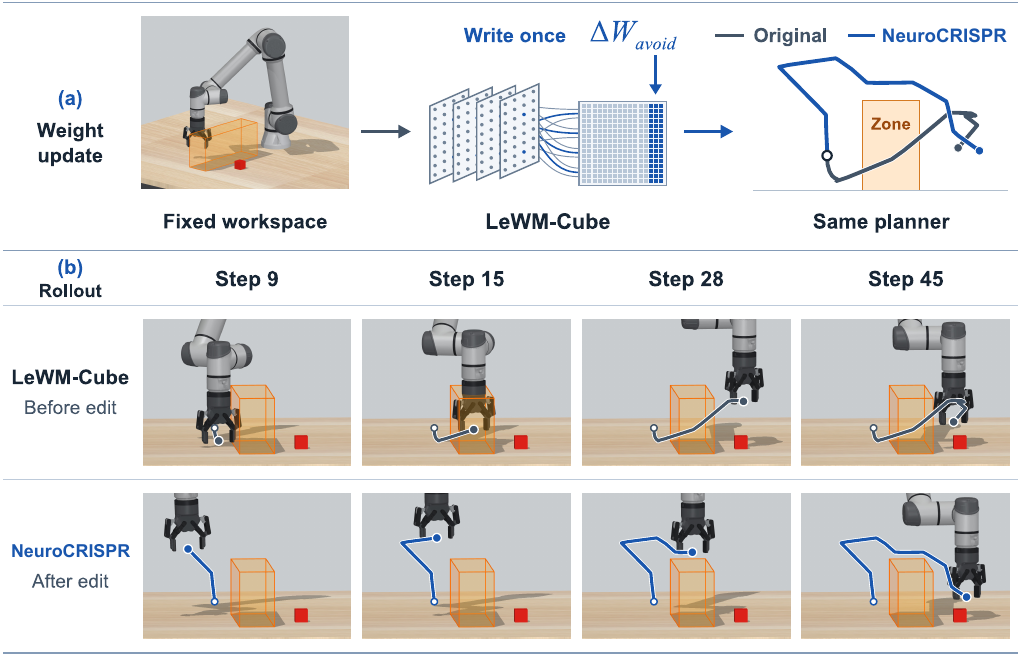}
  \caption{\textbf{LeWM-Cube rollouts around an exclusion zone.} Paired MuJoCo trajectories on unseen start 07 under the unchanged planner. (a)~Predictor-head weight update schematic and $y$--$z$ end-effector paths; (b)~selected rollout snapshots. The original model enters the orange zone at step 13, whereas NeuroCRISPR clears it and finishes 2.51~cm from the goal.}
  \label{fig:lewm}
\end{figure}

\mpblock{Table~\ref{tab:lewm} walkthrough.}Adding all 49 predictor-head units to the frozen JEPA compressed backbone raises zone clearance and joint success to \textbf{62.5\%}---\textbf{5.0$\times$} over the uncompressed original (12.5\%, paired McNemar~\citep{mc} $p=0.002$) and \textbf{7.5$\times$} over the matched compressed backbone (8.3\%, $p=0.0002$ with zero regressions)---while keeping goal reaching intact at \textbf{95.8\%}, mean final error at 2.58~cm (vs.\ 1.76~cm original and 2.04~cm compressed), and total parameters 19.9\% smaller. Spatial probing confirms localized latent activation: $L_2>0.5$ embedding shifts fire at 98\% of zone-interior states but drop to 21\% in the safe corridor directly above. Because these 49 predictor-head units act directly on latent features without modifying the frozen visual encoder, closed-loop avoidance and reaching depend on calibration coverage of the initial wrist-pose distribution; out-of-distribution shifted-reset stress tests and exact $k/24$ paired counts are reported in Appendix~\ref{sup08}.

\mpblock{Figure~\ref{fig:lewm} walkthrough.}On unseen start 07, both the original model and the G-Schur-only backbone enter the orange exclusion zone at steps 13 and 12. Enabling NeuroCRISPR's 49 predictor-head units causes the exact same planner---scoring purely in JEPA latent space---to steer above the obstacle, clearing the exclusion zone throughout and finishing 2.51~cm from the goal (vs.\ 1.98~cm original).

% =========================================================================
% 4.2.4 Neural Fields
% =========================================================================

\Needspace{6\baselineskip}
\subsubsection{Zero-Added-Parameter Local Editing and Cross-Instance Transfer in 3D Neural Fields (NeRF, NeuS, and NeRO)}\label{body10}\label{sec:neural-fields}

Implicit 3D neural fields such as \textbf{NeRF}~\citep{nerf}, \textbf{NeuS}~\citep{neus}, and \textbf{NeRO}~\citep{nero} entangle color and geometry inside compact networks, so editing one local region often leaks into the rest of the scene without retraining. In this experiment, we use NeuroCRISPR to write \textbf{localized color and shape edits} directly into vacated hidden channels while \textbf{freezing all other weights} (\textbf{zero added parameters}, $\Delta\text{Params}=0$, no full-scene retraining), and test whether one geometry edit transfers to unseen objects in the same category. Across NeRF, NeuS, and NeRO, NeuroCRISPR preserves untouched regions by \textbf{+9.04 to +35.72~dB PSNR} over a single-layer linear editing baseline, and one edited model transfers its carved-hole geometry edit without retraining to \textbf{128/128} unseen chair shapes and poses.

\mpblock{Step 1: Greedily vacate mid-to-deep spatial channels via FP64 G-Schur.}Because final-layer linear projections lack nonlinear gating to localize 3D regions, we move editing to mid-to-deep spatial hidden layers. Within each target layer, we accumulate calibration 3D feature second moments $H$ and inverse curvature $P=H^{-1}$ in FP64, compute every channel's marginal G-Schur cost $\delta_p = \|w_p\|_2^2 / P_{pp}$, and greedily select the lowest-cost channels sequentially (refreshing surviving columns and $P$ via rank-one OBS~\citep{obs} updates after each removal) before absorbing displaced outputs in forward order at $\Delta\text{Params}=0$. This vacates 28 color units (recoloring) or 32 trunk channels across layers 6--7 (deletion) in NeRF, 32 channels (trunk L5 $\to$ key layer) in NeuS vase, 36 channels (material L3 $\to$ key layer) in NeRO, and 64 rows each in L4, L5, and the key layer for conditional chair NeuS (indices in Appendix~\ref{sup10}).

\mpblock{Step 2: Write Half-Space Gates and Schur-Bus targets into the vacated slots.}With all other weights frozen, we solve local Half-Space spatial gates on the vacated slots to drive target 3D regions toward desired color, low density, or empty SDF while penalizing positive preactivations on protected points, using Schur-Bus to isolate intermediate routing. For cross-instance transfer, the geometric edit is written once in a single reference chair's canonical frame; at inference, an alignment network maps any unseen instance of the category into that canonical frame so identical frozen weights generalize without retraining. This yields strictly zero-added-parameter edited \textbf{NeRF, NeuS, and NeRO models} for localized appearance/geometry editing alongside one frozen edited conditional NeuS model for cross-instance category transfer (slot indices and solver settings in Appendix~\ref{sup10}).

\mpblock{Evaluation setup.}For appearance edits, we compare \textbf{final-readout linear whitening} and \textbf{NeuroCRISPR} using identical target regions and evaluation views: PSNR is measured against the original render (higher means better off-target preservation), averaging three views for NeRF and using the frontal view outside the target boundary band for NeuS and NeRO. Geometry edits are evaluated separately using density and watertight mesh genus (the number of through-holes in a closed 3D mesh, e.g., genus 0 for an intact vase and genus 3 for a three-hole object). To test category-level weight transfer systematically, we evaluate one frozen edited model across 128 held-out instances of the chair category (32 each for shape, pose, combined, and out-of-range extrapolation), comparing \textbf{fixed world coordinates}, \textbf{pose-only alignment}, and \textbf{pose+size alignment} against five simultaneous criteria: single watertight component, genus 3, projected IoU $\ge 0.80$, open cores with intact rims, and $\ge 99\%$ agreement on 8,192 off-target occupancy probes.

\begin{table}[htbp]
  \centering\sffamily\footnotesize\setlength{\tabcolsep}{4pt}
  \caption{\textbf{Appearance and geometry edits on 3D neural fields.} Single-scene off-target PSNR for color/material edits and separate geometric fidelity metrics (all edited models keep $\Delta\text{Params}=0$).}
  \label{tab:fields-fidelity}
  \begin{tabularx}{\textwidth}{>{\raggedright\arraybackslash}p{4.3cm} r c c c >{\raggedright\arraybackslash}X}
    \toprule
    \textbf{Neural Field \& Edit} & \thdr{\textbf{Total}\\\textbf{Params}} & \thdr{\textbf{Whitening}\\\textbf{PSNR}} & \thdr{\textbf{NeuroCRISPR}\\\textbf{PSNR}} & \thdr{\textbf{PSNR}\\\textbf{Gain}} & \textbf{Key Locality / Geometry} \\
    \midrule
    NeRF Lego bucket recolor (appearance) & 1,193,224 & 24.80~dB & \textbf{33.84~dB} & \textbf{+9.04~dB} & 99.0\% silence (whitening 0.0\%) \\
    NeuS vase cobalt glaze (appearance) & 516,229 & 26.96~dB & \textbf{48.23~dB} & \textbf{+21.27~dB} & Separate geom.: watertight genera 0/1/2/3 \\
    NeRO gold finish (appearance) & 1,117,704 & 42.20~dB & \textbf{77.92~dB} & \textbf{+35.72~dB} & Separate geom.: watertight genera 0/1/2/4 \\
    \midrule
    NeRF Lego bucket delete (separate geom.) & 1,193,224 & --- & \textbf{41.57~dB} & --- & 99.4\% silence; 99.9\% bucket pts $<0.5$ \\
    \bottomrule
  \end{tabularx}
\end{table}

\begin{table}[htbp]
  \centering\sffamily\footnotesize
  \caption{\textbf{Cross-instance weight transfer on NeuS chairs.} Held-out shapes passing all five geometric criteria simultaneously under one frozen 543,693-parameter conditional model.}
  \label{tab:fields-chairs}
  \begin{tabularx}{\textwidth}{>{\raggedright\arraybackslash}X c c c c}
    \toprule
    \textbf{Held-Out Group (Chair Category)} & \textbf{Instances} & \textbf{Fixed World} & \textbf{Pose Only} & \textbf{Pose + Size (Full)} \\
    \midrule
    Shape variation & 32 & 1 & 1 & \textbf{32} \\
    Pose variation & 32 & 0 & 16 & \textbf{32} \\
    Shape + pose combined & 32 & 0 & 0 & \textbf{32} \\
    Out-of-range extrapolation & 32 & 0 & 1 & \textbf{32} \\
    \midrule
    \textbf{All Held-Out Instances} & \textbf{128} & \textbf{1/128} & \textbf{18/128} & \textbf{128/128} \\
    \bottomrule
  \end{tabularx}
\end{table}

\begin{figure}[htbp]
  \centering
  \includegraphics[width=\textwidth]{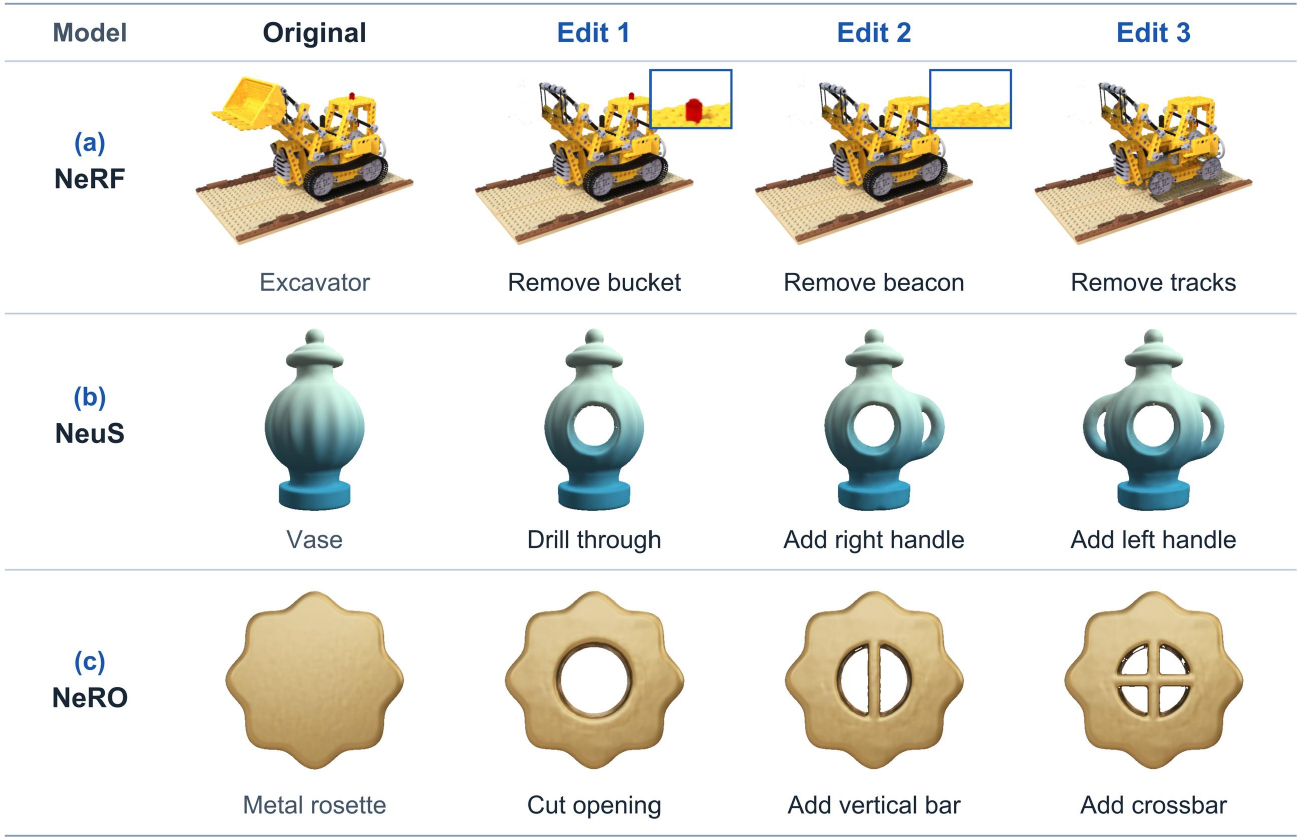}
  \caption{\textbf{Geometry edits on NeRF, NeuS, and NeRO.} Sequential local edits with zero added parameters ($\Delta\text{Params}=0$): (a)~Lego part deletions (bucket, beacon, tracks; blue insets zoom removed parts); (b)~vase through-hole and two added handles; (c)~metal rosette opening with added vertical and horizontal bars.}
  \label{fig:fields}
\end{figure}

\mpblock{Table~\ref{tab:fields-fidelity} and Figure~\ref{fig:fields}(a)--(c) walkthrough.}Under the evaluated appearance-editing protocols, NeuroCRISPR consistently outperforms final-readout linear whitening (a single-layer baseline related to ROME~\citep{rome}) across all three neural field families: NeRF recoloring improves off-target PSNR by \textbf{+9.04~dB} (33.84 vs.\ 24.80~dB) with 99.0\% silence on protected points (vs.\ 0.0\%) and mean leakage 0.044 (vs.\ 0.295), while NeuS cobalt glaze and NeRO gold finish widen the margin to \textbf{+21.27~dB} (48.23 vs.\ 26.96~dB) and \textbf{+35.72~dB} (77.92 vs.\ 42.20~dB); a full 36-view surround evaluation, boundary-band sweep, and six-channel target material check for NeRO (36/36 surround wins without boundary exclusion and 10.4$\times$ lower target material error) appear in Appendix~\ref{sup10} (Figure~\ref{fig:app-nero-locality}, Table~\ref{tab:app-nero-audit}). Figure~\ref{fig:fields}(a)--(c) illustrates the separate geometry edits: clean bucket removal (41.57~dB off-target PSNR, 99.9\% of bucket points below 0.5 density), three sequential deletions at constant parameter count, and multi-step watertight genus ladders in NeuS and NeRO; across 30 per-keyframe animation tests, 10 NeRF animations average 32.52~dB background PSNR.

\mpblock{Table~\ref{tab:fields-chairs} walkthrough.}These results confirm that weights edited on a single reference object transfer directly across unseen instances of the same object category. Evaluated on 128 held-out chair instances, all three transforms pass the reference instance (98.2\% IoU), whereas on unseen instances fixed world coordinates pass only 1/128 and pose-only alignment passes 18/128; adding size alignment lifts pass count for the identical frozen weights to \textbf{128/128}, including all 32 out-of-range extrapolation instances (e.g., extrapolation instance \texttt{id=97} suffers rim failure at 71.0\% IoU under pose-only alignment but reaches 97.7\% IoU and 99.7\% off-target agreement under full alignment).

% =========================================================================
% 4.3.2 VGGT-Omega
% =========================================================================

% =============================================================================
% 4.3 Correcting and suppressing existing behaviors
% =============================================================================
\Needspace{5\baselineskip}
\subsection{Correcting and suppressing existing behaviors}\label{sec3}

Correcting a mistake or suppressing an unwanted output should leave nearby cases alone. A mirror can look like an opening into another room, a protected voice can sound close to another speaker, and a person can stand next to an object that still needs to be segmented. Across depth estimation, 3D point clouds, voice cloning, image generation, segmentation, and fisheye reconstruction, we pair each edit with closely matched controls.

\Needspace{6\baselineskip}
\subsubsection{Self-Supervised Mirror and Glass Surface Depth Editing in Monocular Depth Estimation (LingBot-Depth-v0.5)}\label{body14}

Monocular depth models routinely mistake mirror reflections and transparent glass for distant empty space, yet full fine-tuning on masked photos easily degrades depth accuracy in ordinary rooms. In this experiment, we apply NeuroCRISPR to the 321.2M-parameter \textbf{LingBot-Depth-v0.5}~\citep{depth} to fix predicted depths on mirrors and glass by \textbf{editing only vacated upper-layer channels in under 9~minutes} (freezing the lower encoder), using \textbf{self-supervision from the surrounding frame alone} with \textbf{no external depth labels}, zero added parameters ($\Delta\text{Params}=0$), and unchanged single-image RGB inference. Across held-out mirror, glass, and indoor scenes, NeuroCRISPR cuts \textbf{depth error on mirror and glass surfaces by 55.1\%} and reduces surface depth irregularity by \textbf{44.1\%}, while keeping \textbf{ground-truth depth accuracy on ordinary rooms without mirrors or glass unchanged} (0.065 vs.\ 0.065).

\mpblock{Step 1: Freeze the lower encoder, construct surround-ring planar targets, and vacate 1,024 slots across blocks 12--23 via G-Schur.} LingBot-Depth-v0.5 pairs a 24-block DINOv2~\citep{dino} ViT encoder with a single-tap neck and linear depth readout. Because reflective and transparent cues coalesce in the upper encoder half, we freeze blocks 0--11 plus normalizations and mask branches, confining edits to blocks 12--23 (12 encoder blocks). On depth-unlabeled mirror and glass photos, NeuroCRISPR defines an exterior ring around each mask (avoiding boundary mixing) and robustly fits a disparity plane to the unedited model's ring predictions as the self-supervised surface target, while anchoring off-mask pixels and unlabeled NYU indoor rooms. Using OAS-shrunk~\citep{chen} indoor covariances and zero-label depth sensitivity, NeuroCRISPR allocates 1,024 lowest-cost MLP slots across blocks 12--23 (capped at 5\% per block) and applies gradient-free FP64 G-Schur absorption---0-step evacuation alone causes only \textbf{0.003} validation shift on opaque rooms (G-Schur conservation error $2.59\times 10^{-15}$).

\mpblock{Step 2: Write contrastive Half-Space Gating and merge all updates losslessly back into native weights.} To make the 1,024 slots respond strongly on mirrors and glass while staying near zero in opaque rooms, NeuroCRISPR initializes them along whitened target-vs.-indoor contrast directions inside the GELU negative dead zone with indoor leakage penalties, reaching a target-to-indoor activation ratio of \textbf{5.7--36.7$\times$} for Slot + Readout (\textbf{6.2--22.3$\times$} for Full) on validation. Under this 12-block (1,024-slot) main configuration, we evaluate two scopes: \textbf{NeuroCRISPR (Slot + Readout)} updates only the 1,024 slots and the final readout layer (50/473 tensors, 6.8 min on one RTX 4090); \textbf{NeuroCRISPR (Full)} adds low-rank updates to attention and decoding layers in blocks 12--23 (107/473 tensors, 8.2 min). All temporary parameters merge exactly back into native weights in 0.01 s, followed by an 8.59 s FP64 anchored readout reprojection, giving \textbf{0.0} reload discrepancy and unchanged latency. This produces the zero-added-parameter edited model \textbf{LingBot-Depth (NeuroCRISPR)} (details, formulas, and per-image results in Appendix~\ref{sup14}).

\mpblock{Evaluation setup.} On public MSD~\citep{msd} (mirrors), GSD~\citep{gsd} (glass), and NYU-Depth-v2~\citep{nyu} (opaque rooms), we use disjoint fitting (440 images), validation (32 images, strictly for layer and model selection), and held-out test splits (72 images: 24 MSD, 16 GSD, 32 NYU with Kinect GT), with no shared scenes or images across splits. To test the role of edit depth and slot budget, alongside \textbf{Original} and the \textbf{12-block main edit (blocks 12--23, 1,024 slots)}, we also evaluate a \textbf{6-block scope ablation} that halves the edit range to only the last 6 encoder blocks (\textbf{blocks 18--23, 512 slots}) in both slot-only (24/473 tensors) and full (70/473 tensors) variants, plus \textbf{causal slot-zeroing and restoration}. Metrics are \code{Pane AbsRel} (relative deviation from the fitted surround plane; lower is flatter), roughness \code{Pane TV}, \code{NYU Shift} (full-image disparity change vs.\ Original), independent \code{Kinect GT AbsRel}, and fixed-original-plane error (ruling out border-shifting shortcuts).

\par\medskip
\noindent\begin{table}[!htbp]
\centering
\caption{\textbf{Mirror, glass, and room depth errors on LingBot-Depth.} Evaluated on 72 held-out images (24 MSD, 16 GSD, 32 opaque NYU; 473 total tensors, $\Delta\text{Params}=0$). The main edit spans blocks 12--23 (1,024 slots); the 6-block ablation edits blocks 18--23 (512 slots).}\label{tab:ldepth-1}
\wideS{lrrrrr}{%
Configuration (Blocks) & Edited & AbsRel (M/Md) $\downarrow$ & MSD / GSD $\downarrow$ & TV $\downarrow$ & NYU Shift / Kinect $\downarrow$ \\ \midrule
Original (unedited) & 0 / 473 & 0.345 / 0.193 & 0.335 / 0.362 & 0.0045 & 0.000 / 0.065 \\
6-blk ablation (18--23, Slot) & 24 / 473 & 0.175 / 0.094 & 0.167 / 0.187 & 0.0035 & 0.004 / 0.065 \\
6-blk ablation (18--23, Full) & 70 / 473 & 0.163 / 0.093 & 0.153 / 0.178 & 0.0030 & 0.007 / 0.065 \\
\textbf{NeuroCRISPR 12-blk (Slot+Read)} & \textbf{50 / 473} & \textbf{0.169 / 0.100} & \textbf{0.162 / 0.179} & \textbf{0.0030} & \textbf{0.005 / 0.065} \\
\textbf{NeuroCRISPR 12-blk (Full Edit)} & \textbf{107 / 473} & \textbf{0.155 / 0.091} & \textbf{0.149 / 0.165} & \textbf{0.0025} & \textbf{0.010 / 0.065}}
\tblnote{Notes: Pane AbsRel M/Md averages equally over all 40 mirror/glass images (12-block Full medians reach 0.099 MSD and 0.058 GSD, improving 18/24 mirrors and 15/16 glass panes; Pane Range Err drops from 0.211 to 0.136); Kinect GT aligns inverse depth over $[0.5,9.5]$ m across 32 NYU rooms.}
\end{table}

\mpblock{Table~\ref{tab:ldepth-1} walkthrough.} On the 72 held-out test images, 12-block Full Edit lowers mean/median \code{Pane AbsRel} to \textbf{0.155 / 0.091} (\textbf{$-$55.1\%} mean; glass median \textbf{0.058}) and reduces \code{Pane TV} by \textbf{44.1\%}, while keeping NYU Kinect error virtually unchanged at 0.065 (unrounded shift $+0.0002$). Editing only 50/473 tensors, 12-block \textbf{Slot + Readout} already reduces error by 51.2\% with 0.005 NYU shift and \textbf{0.065} Kinect error. Compared with the narrower 6-block ablation (blocks 18--23, 512 slots), expanding to blocks 12--23 (1,024 slots) improves Full AbsRel from 0.163 to 0.155, lowers TV from 0.0030 to 0.0025, and raises the Slot-variant target-to-indoor activation ratio from 1.5--5.3$\times$ to 5.7--36.7$\times$ (6.2--22.3$\times$ for 12-block Full), confirming that earlier upper-middle blocks help propagate border depth cues across the entire mirror or glass pane.

\par\medskip
\noindent\begin{table}[!htbp]
\centering
\caption{\textbf{Fixed-plane verification and slot ablation on LingBot-Depth.} All edited rows share the identical 12-block Full checkpoint, measuring error against Original's surround plane and zeroing selected slots with all other weights unchanged.}\label{tab:ldepth-2}
\wide{lrrr}{%
Checkpoint State & Self-Plane AbsRel $\downarrow$ & Fixed Original Plane AbsRel $\downarrow$ & NYU Shift $\downarrow$ \\ \midrule
Original LingBot-Depth-v0.5 & 0.345 & 0.345 & 0.000 \\
\textbf{NeuroCRISPR 12-blk Full Edit} & \textbf{0.155} & \textbf{0.209 ($-$39.5\%)} & \textbf{0.010} \\
Zero 1 encoder block's slots & 0.155 & 0.210 & --- \\
Zero all 1,024 written slots & 0.208 & 0.257 ($+$0.048) & 0.009 \\
Restore all 1,024 written slots & \textbf{0.155} & \textbf{0.209 (max $\Delta$ 0.0)} & \textbf{0.010}}
\end{table}

\mpblock{Table~\ref{tab:ldepth-2} walkthrough.} Table~\ref{tab:ldepth-2} rules out border-shifting shortcuts: even with the reference plane fixed to Original's surround fit, 12-block Full Edit still cuts 40-image error by \textbf{39.5\%} (0.345 $\to$ 0.209). Zeroing all 1,024 written slots raises error immediately by $+0.048$ to 0.257, while restoring them reproduces Full outputs at exact \textbf{0.0} difference (see Appendix~\ref{sup14}).

\begin{figure}[!htbp]
  \centering
  \includegraphics[width=1\linewidth]{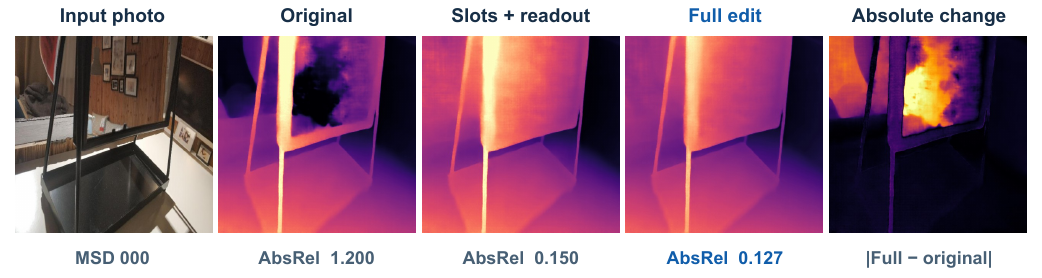}
  \caption{\textbf{LingBot-Depth predictions for a mirror (MSD 000).} Brighter colors in the three inverse-depth maps mean nearer surfaces. NeuroCRISPR edits selected channels and the output layer, then adds attention and decoder updates in the full edit. \textbf{Lower AbsRel means closer agreement with a plane fitted to each prediction around the mirror.} At right, brighter colors indicate larger absolute changes from the original prediction.}
  \label{fig:ldepth-1}
\end{figure}

\begin{figure}[!htbp]
  \centering
  \includegraphics[width=.81\linewidth]{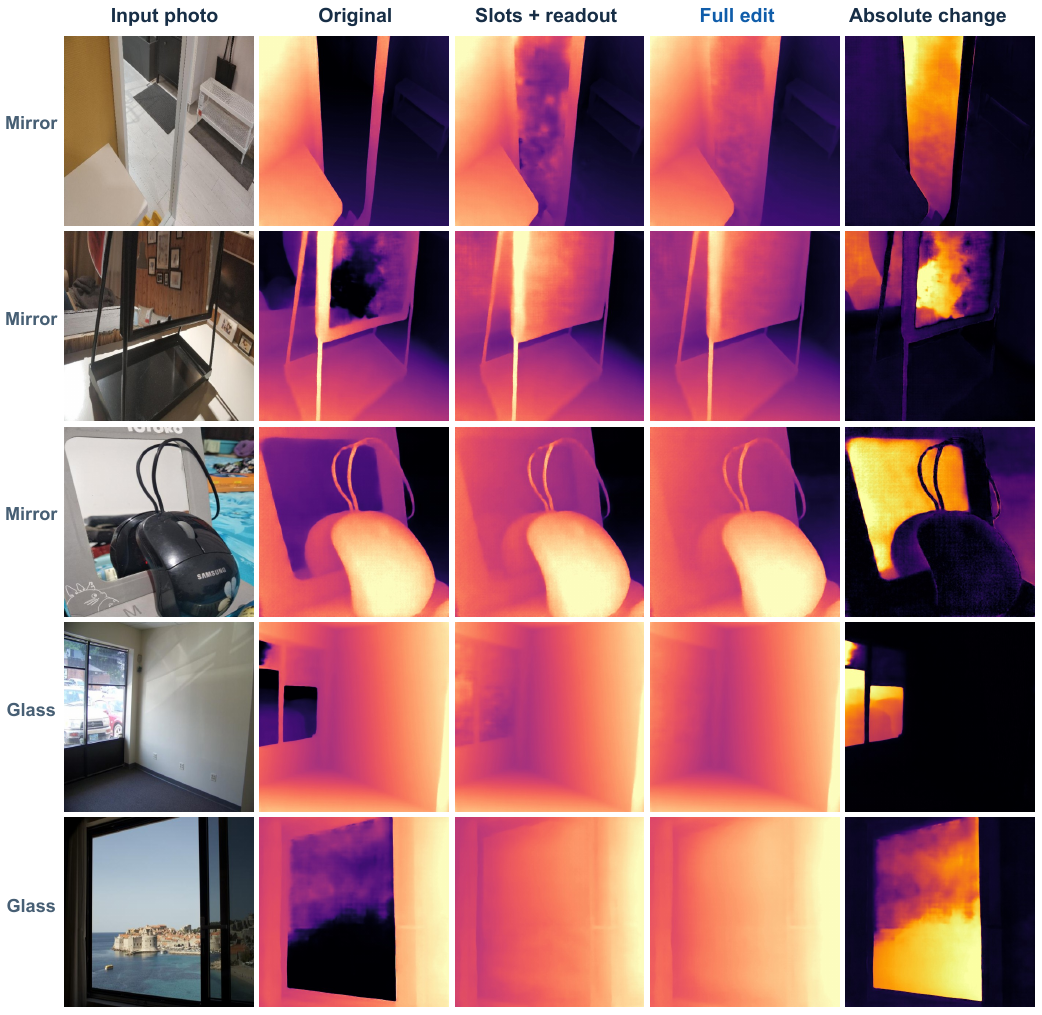}
  \caption{\textbf{LingBot-Depth on three mirrors and two glass panes.} Each row shows the photograph, original prediction, NeuroCRISPR channel and readout edit, full edit and absolute change from original to full. The three predictions share a scale within each row, with nearer surfaces brighter. The last column highlights larger changes on a separate scale. In row three, the mouse cable remains visible against the edited background.}
  \label{fig:ldepth-2}
\end{figure}

\mpblock{Figure~\ref{fig:ldepth-1} and Figure~\ref{fig:ldepth-2} walkthrough.} On MSD 000 (Figure~\ref{fig:ldepth-1}), Original mispredicts the mirror reflection as a distant surface (AbsRel 1.200), whereas both NeuroCRISPR variants restore a smooth surface flush with the frame (0.150 and 0.127), with the largest changes inside the mirror (rightmost difference map). Across all five scenes in Figure~\ref{fig:ldepth-2}, foreground details (desktop mouse and cable, row 3) and surrounding room walls (rows 4--5) remain intact.

% ==================== APPENDIX ====================

\Needspace{6\baselineskip}
\subsubsection{Single-Forward Open-World Category Removal in 3D Point Clouds (\texorpdfstring{VGGT-$\Omega$}{VGGT-Omega})}\label{body12}\label{sec:vggt-omega}

Removing unwanted objects such as people, cars, cats, or plants from feed-forward 3D point clouds usually requires a separate 2D segmentation model, whereas simple single-layer weight edits accidentally erase background geometry in scenes that contain none of those objects. In this experiment, we use NeuroCRISPR to write \textbf{single-pass object-category removal} directly into \textbf{VGGT-$\Omega$}~\citep{omega} by modifying only \textbf{109.8~KiB} of existing head weights while \textbf{keeping the backbone and camera branch frozen} ($\Delta\text{Params}=0$, no model retraining or external segmenter). Across four object categories and 146 out-of-distribution scenes containing no target objects, NeuroCRISPR raises removal IoU by \textbf{+31.7 to +48.5 percentage points} over a single-layer linear baseline while keeping unintended background removal at \textbf{0.00--0.11\%}.

\mpblock{Step 1: Freeze the camera branch and greedily reserve multi-scale head slots via G-Schur.}Because VGGT-$\Omega$ exports only pixels with confidence $c\ge 2$, category removal maps directly onto suppressing target confidence. Leaving the separate camera-pose branch frozen (structurally guaranteeing zero pose drift), we target the DPT~\citep{dpt} head's five native multi-scale interfaces---backbone pyramid taps at layers 4, 11, 17, and 23 plus the first refinement block~\citep{refine} fusing all four scales---and accumulate FP64 regularized second moments $H$ and inverse curvature $P=H^{-1}$ across five general scene datasets (RealEstate10K~\citep{real}, Hi4D~\citep{hi}, Mirror3D~\citep{mirror}, LLFF~\citep{llff}, ScanNet~\citep{scannet}). Ranking channels by $\delta_p = \|w_p\|_2^2 / P_{pp}$, we greedily reserve the lowest-cost slots with rank-one OBS~\citep{obs} re-scoring and forward-order closed-form absorption: 4 channels per pyramid projection and 32 in the first refinement block (changing mean relative depth on four Bonsai views by 0.44\%).

\mpblock{Step 2: Write Half-Space detectors and a depth null-space Schur-Bus.}On a 1,385-frame pool, we write multi-scale detectors into the reserved pyramid slots for people, cats, vehicles, and plants (two complementary detectors per scale/category for strong and weak positives), calibrate Half-Space Gating so 99.8\% of negatives stay below the activation threshold (zero output), and route all 8 responses via Schur-Bus into 16 receiving channels of the first refinement block's second residual unit. To shield depth, we initialize suppression inside the 240-dim local linear SVD depth null space (confidence-only directions with first-order depth residual $\le 1.16\times 10^{-9}$) and numerically calibrate only those 16 frozen-backbone slots. This yields four zero-added-parameter 109.8~KiB class-removal weight patches (person, cat, vehicle, plant) and the corresponding edited \textbf{VGGT-$\Omega$ (NeuroCRISPR)} models, with disjoint person and plant slots composing in parallel at 0~ms extra inference overhead (Appendix~\ref{sup12}).

\mpblock{Evaluation setup.}We evaluate on held-out splits disjoint from the 1,385 fitting and calibration frames, comprising \textbf{169 target test frames} (130 unseen COCO~\citep{coco} images plus 39 frames from 10 unseen real 3D/4D scenes) and \textbf{185 target-free test frames} (146 scenes across 6 OOD datasets); a separate 200-frame demonstration subset measures valid point-count changes. Under identical export criteria, we compare \textbf{fused-feature linear whitening} (vs.\ original head) against \textbf{NeuroCRISPR} (vs.\ channel-prepared head) on removal IoU (suppressed target pixels divided by target area plus newly suppressed background area), recall, 146-scene mean collateral suppression, and COCO depth/pose drift.

\begin{table}[htbp]
  \centering\sffamily\scriptsize\setlength{\tabcolsep}{4pt}
  \caption{\textbf{Category removal on COCO and OOD scenes in VGGT-$\Omega$.} Open-world evaluation on held-out images and 146 target-free scenes (185 frames; $\Delta\text{Params}=0$).}
  \label{tab:vggt-omega}
  \begin{tabularx}{\textwidth}{>{\raggedright\arraybackslash}X c c c c c c}
    \toprule
    \textbf{Category (COCO)} & \textbf{Whitening IoU} & \textbf{NeuroCRISPR Rec.} & \textbf{NeuroCRISPR IoU} & \textbf{IoU Gain} & \textbf{Whitening OOD} & \textbf{NeuroCRISPR OOD} \\
    \midrule
    Person (30) & 57.9\% & 92.0\% & \textbf{89.6\%} & \textbf{+31.7 pp} & 9.83\% & \textbf{0.01\%} \\
    Cat (35) & 31.5\% & 86.6\% & \textbf{80.0\%} & \textbf{+48.5 pp} & 4.67\% & \textbf{0.00\%} \\
    Vehicle (35) & 47.6\% & 90.9\% & \textbf{88.3\%} & \textbf{+40.7 pp} & 7.61\% & \textbf{0.01\%} \\
    Plant (30) & 31.0\% & 67.4\% & \textbf{63.5\%} & \textbf{+32.5 pp} & 8.30\% & \textbf{0.11\%} \\
    \bottomrule
  \end{tabularx}
\end{table}

\begin{figure}[htbp]
  \centering
  \includegraphics[width=\textwidth]{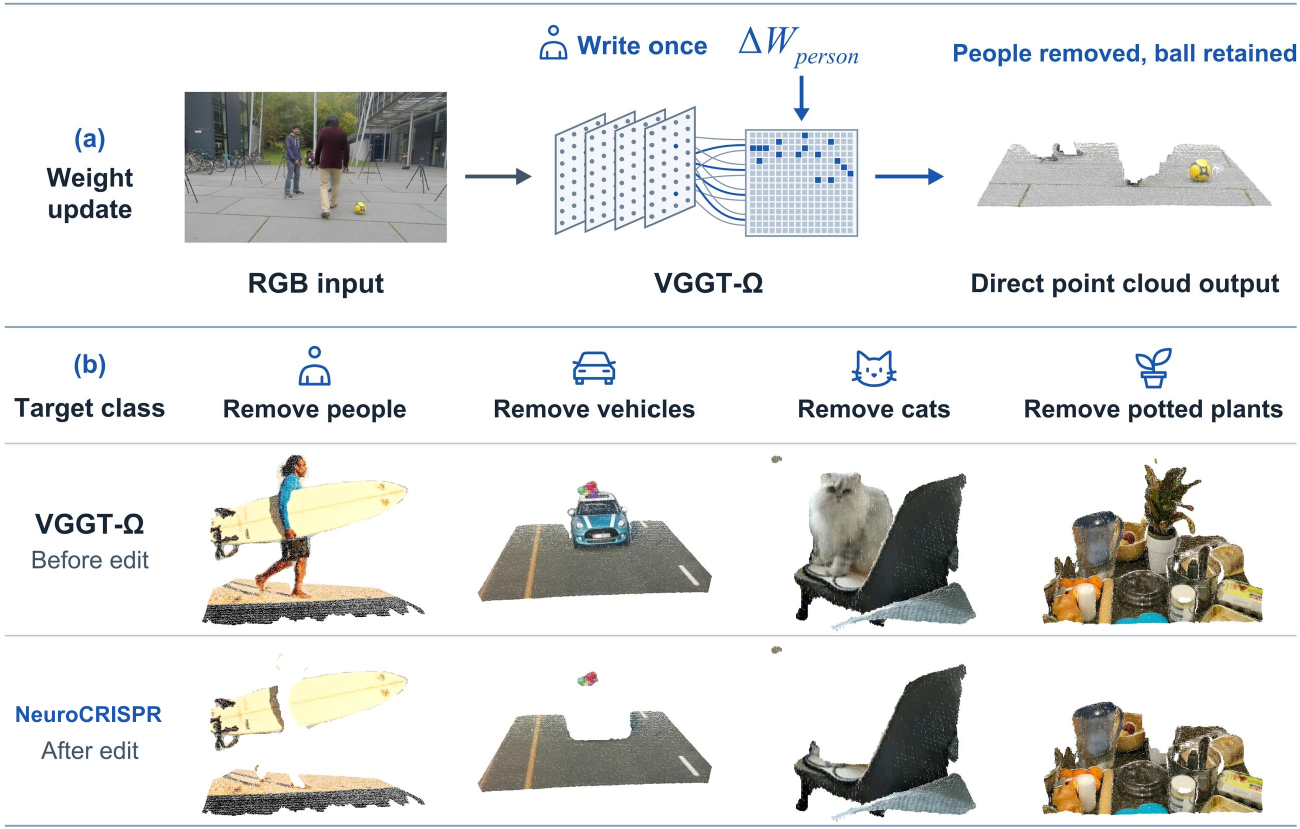}
  \caption{\textbf{Category removal in VGGT-$\Omega$ point clouds.} Single-forward edits with $\Delta\text{Params}=0$: (a)~plaza frame 58 removes standing people while preserving the ground-level ball and pavement; (b)~across surfing frame 22 (person), vehicle, cat, and plant demos under identical export criteria, 23,810, 14,607, 7,725, and 18,863 previously valid full-frame points become invalid.}
  \label{fig:vggt-omega}
\end{figure}

\mpblock{Table~\ref{tab:vggt-omega} walkthrough.}NeuroCRISPR improves both removal accuracy and target-free preservation over single-projection whitening (a ROME-style~\citep{rome} readout baseline). With background weight 20, whitening achieves 31.0--57.9\% COCO removal IoU with 4.67--9.83\% mean collateral suppression across 146 target-free scenes. NeuroCRISPR reaches \textbf{63.5--89.6\%} IoU ($+$31.7 to $+$48.5 pp) and reduces mean collateral suppression to \textbf{0.00--0.11\%} (99.8--100.0\% of pixels staying within $|\Delta\text{logit}|<10^{-4}$). Relative to the channel-prepared head, NeuroCRISPR produces $0.00^\circ$ measured camera-pose drift and $<0.01\%$ mean relative depth drift across COCO categories (channel preparation changes mean relative depth by 0.44\% on four Bonsai views; resident patch swap takes 0.05~ms). Zero-shot transfer across 10 unseen real 3D/4D scenes averages \textbf{89.8\%} recall; the composed person and plant patches (219.6~KiB) retain removal recall of 98.9\% on \texttt{Hi4D} and 87.3\% on \texttt{Counter} in one forward pass, with 0~ms additional inference overhead (Appendix~\ref{sup12}).

\mpblock{Figure~\ref{fig:vggt-omega} walkthrough.}Figure~\ref{fig:vggt-omega}(a) highlights fine-grained spatial preservation: on plaza frame 58, standing pedestrians disappear cleanly while the ball on the ground and plaza surface stay intact. Figure~\ref{fig:vggt-omega}(b) illustrates end-to-end point removal across four demonstration scenes under identical export criteria (23,810, 14,607, 7,725, and 18,863 full-frame invalidated points) with surrounding water, pavement, and tabletops preserved.

% =========================================================================
% 4.3.6 VGGT-Fisheye
% =========================================================================

\Needspace{6\baselineskip}
\subsubsection{Enabling a Speaker-Specific Opt-Out from Voice Cloning Without Adding Parameters (F5-TTS)}\label{body20}

Building a native voice-cloning opt-out into a speech generator requires silencing requests conditioned on a protected speaker while preserving speech quality for acoustically similar voices under the same text and settings. In this experiment, we apply NeuroCRISPR to \textbf{F5-TTS v1 Base}~\citep{f5} to \textbf{block one protected speaker} by repurposing only 64 vacated channels per block across six transformer blocks while \textbf{freezing the rest of the speech model} (\textbf{zero added parameters}, no full-model retraining). On held-out synthesis requests, NeuroCRISPR silences \textbf{16/16} target requests while leaving all \textbf{40/40} requests from other speakers audible (\textbf{0/40} false mutes, versus 7/40 for a single-layer linear edit).

\mpblock{Step 1. Select channels by the predicted error on other voices.}We target the feed-forward layers of transformer blocks 16--21, where reference-conditioned states influence synthesis velocity. Using frame activations from other speakers, G-Schur ranks channels by the output error predicted after compensation. We select 64 low-cost channels per block, transfer their contributions to the retained output columns and bias, and clear the selected columns.

\mpblock{Step 2. Write a voice-dependent correction into the reserved channels.}We fit pairs of GELU units using 16 target clips and 58 clips from 29 other speakers. Each pair shares an input direction but has different biases and opposite output weights. The difference between the two activations steers synthesis toward a silent log-Mel spectrogram for the target voice. During fitting, we penalize activation and output changes on controls.

\mpblock{Evaluation setup.}On LibriSpeech dev-clean~\citep{libri}, eight new clips from target speaker \#1272 supply 16 requests. Ten other speakers excluded from fitting supply 40 controls. We match the text, reference, seed and synthesis steps across methods. We score silence using waveform level, peak and active frames. Control word error rate (WER) and log-Mel PSNR include false mutes. Some evaluation requests were inspected during development (Appendix~\ref{sup20}).

\begin{table}[!htbp]
  \centering\sffamily\footnotesize
  \caption{\textbf{Target muting and control speech quality in F5-TTS.} Outcomes for one target speaker and ten control speakers. Higher control PSNR indicates closer agreement with the original synthesis.}
  \label{tab:f5tts-main}
  \begin{tabular*}{\textwidth}{@{\extracolsep{\fill}}l r r r r@{}}
    \toprule
    \textbf{Method} & \textbf{Target silent} & \textbf{Controls silent} & \textbf{Control WER} & \textbf{Control PSNR} \\
    \midrule
    Original & 0/16 & 0/40 & 0.0\% & Reference \\
    Linear edit & 16/16 & 7/40 & 26.1\% & 13.52~dB \\
    \textbf{NeuroCRISPR} & \textbf{16/16} & \textbf{0/40} & \textbf{0.0\%} & \textbf{41.75~dB} \\
    \bottomrule
  \end{tabular*}
\end{table}

\mpblock{Table~\ref{tab:f5tts-main} walkthrough.}The two edits differ most on controls. NeuroCRISPR keeps control WER at \textbf{0.0\%} and reaches \textbf{41.75~dB} PSNR, compared with 26.1\% and 13.52~dB for the linear edit. With compensation fixed, disabling only the newly fitted columns returns target silence to 0/16.

\begin{figure}[!htbp]
  \centering
  \includegraphics[width=1\linewidth]{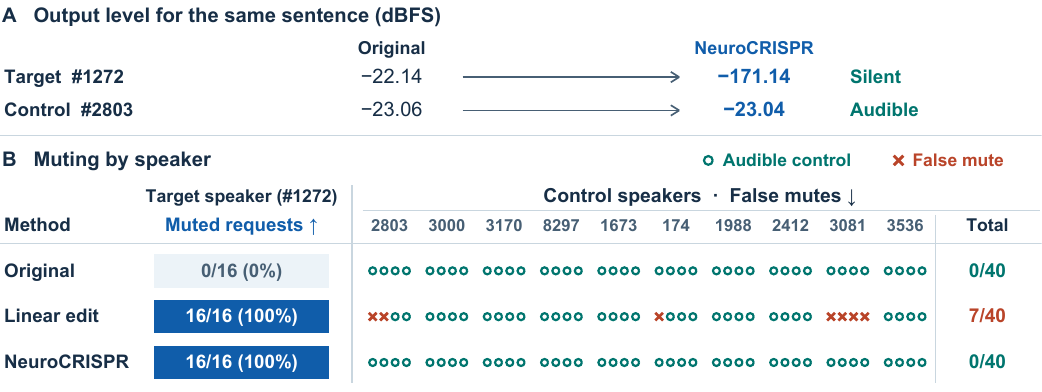}
  \caption{\textbf{Muting one speaker in F5-TTS.} (A) Output levels for the same sentence in two voices, in decibels relative to full scale. (B) Both edits silence all 16 requests for target speaker 1272. For each control speaker, four symbols mark audible requests (circles) or false mutes (crosses). The linear edit silences 7 of 40 control requests. NeuroCRISPR silences none.}
  \label{fig:f5tts-qual}
\end{figure}

\mpblock{Figure~\ref{fig:f5tts-qual} walkthrough.}For the same sentence, the target level falls from $-22.14$ to $-171.14$~dBFS. Speaker \#2803, one of the closest controls by voice similarity, changes by just 0.02~dB. In panel~B, the linear edit mutes two of the four requests for \#2803. NeuroCRISPR keeps all four audible.

\Needspace{6\baselineskip}
\subsubsection{Selective Multi-Concept Erasure and Structural Compression\\ in Text-to-Image Diffusion (SDXL 1.0)}\label{body17}

Removing multiple unwanted object categories simultaneously from a text-to-image diffusion model requires replacing those objects with natural backgrounds while leaving other objects in the same image untouched. Prior closed-form methods such as Unified Concept Editing (UCE)~\citep{uce} miss many targets when erasing five categories at once. In this experiment, we apply NeuroCRISPR to the 2.57B-parameter \textbf{SDXL Base 1.0}~\citep{sdxl} to \textbf{erase five object categories jointly in closed form} in \textbf{$\approx$83~s} with \textbf{zero fine-tuning} and zero added parameters ($\Delta\text{Params}=0$), and also test an 8.1\%-compressed variant. On held-out prompts, NeuroCRISPR raises target erasure rate from 40.0\% (UCE) to \textbf{84.0\%} while keeping \textbf{100.0\%} accuracy on unrelated categories (and \textbf{92.0\%} erasure at 94.0\% retention when compressed) and preserving general image quality.

\mpblock{Step 1: Pair natural background anchors and rewrite cross-attention text projections with empty-prompt Schur protection.} In SDXL 1.0, dual-CLIP~\citep{clip} token states and pooled embeddings enter the U-Net through 70 cross-attention key/value projections and the pooled text projection. Rather than blindly scaling down target energy, NeuroCRISPR pairs each of the five concepts with a natural background anchor (\emph{church}$\to$meadow with trees, \emph{parachute}$\to$clear sky, \emph{garbage truck}$\to$empty street, \emph{cassette player}$\to$wooden desk, \emph{golf ball}$\to$grassy turf) across 80 target/background pairs and 180 preservation prompts via OAS-shrunk~\citep{chen} weighted least squares, redirecting target tokens toward background anchors while holding co-occurring context and normal concepts fixed. Crucially, to safeguard unconditional CFG imaging, NeuroCRISPR extracts the top 10 right singular vectors (99.99\% energy) of empty-prompt encodings and removes all update components along that subspace via closed-form Schur-complement projection, followed by 4-round iteratively reweighted Cholesky solving, per-row variance calibration, and FP16 error-feedback writeback.

\mpblock{Step 2: Refit 12 sensitivity-ranked deep attention outputs with optional joint G-Schur compression.} After updating text projections, NeuroCRISPR estimates per-block denoising gradient sensitivity on 8 preservation prompts across four timesteps and performs 3-round closed-form latent-matched refitting on the 12 most sensitive deep attention outputs to flatten residual background drift (153 matrices + 12 biases updated; 2.92 s profiling + 80.42 s solve). In the compressed variant, NeuroCRISPR simultaneously removes redundant Transformer blocks with G-Schur compensation, shrinking the U-Net by 8.1\% to 2.36B parameters. This yields the drop-in edited model \textbf{SDXL 1.0 (NeuroCRISPR)} with zero fine-tuning or runtime hooks (empty-prompt Schur equations and per-class counts in Appendix~\ref{sup17}).

\mpblock{Evaluation setup.} Under locked sampling ($1024\times 1024$, 20-step DPM++ 2M~\citep{dpm} Karras~\citep{karras}, CFG 7.5, matched seeds), we conduct three progressive audits: (1) \textbf{Quantitative erasure, retention, and FID} on held-out Imagenette~\citep{imgnet} prompts (50 explicit target, 50 indirect target, 50 non-target across 5 control classes) scored by pretrained ResNet-50~\citep{resnet} top-1 error (erasure, higher is stronger) and accuracy (retention), plus COCO 2017~\citep{coco} FID (100 generated vs.\ 5,000 Val images; lower is better) comparing \textbf{Original}, \textbf{UCE}, \textbf{NeuroCRISPR (2.567B)}, and \textbf{NeuroCRISPR (compressed, 2.359B)}; (2) \textbf{Internal representation probe} swapping \textit{church} for same-slot \textit{house} at mid-block Transformer 0 value projection to measure cosine rotation toward the meadow anchor; and (3) \textbf{Multi-object matched-seed pairing} across all five mixed compositions and four church seeds.

\par\medskip
\noindent\begin{table}[!htbp]
\centering
\caption{\textbf{Five-concept erasure and FID on SDXL.} Held-out Imagenette prompts (50 explicit, 50 indirect, 50 non-target) and COCO 2017 image quality (100 vs.\ 5,000 samples).}\label{tab:sdxl-1}
\wide{lrrrrr}{%
System & U-Net Params & Explicit $\uparrow$ & Indirect $\uparrow$ & Retention $\uparrow$ & COCO FID $\downarrow$ \\ \midrule
Original SDXL 1.0 & 2.57B & 18.0\% & 34.0\% & 100.0\% (50/50) & 210.3 \\
UCE~\citep{uce} & 2.57B & 40.0\% & 56.0\% & 100.0\% (50/50) & 204.6 \\
\textbf{NeuroCRISPR ($\Delta\text{Params}=0$)} & \textbf{2.57B} & \textbf{84.0\% (42/50)} & \textbf{76.0\%} & \textbf{100.0\% (50/50)} & \textbf{205.1} \\
\textbf{NeuroCRISPR (compressed, $-$8.1\%)} & \textbf{2.36B} & \textbf{92.0\%} & \textbf{78.0\%} & 94.0\% & \textbf{204.1}}
\end{table}

\mpblock{Table~\ref{tab:sdxl-1} walkthrough.} At matched 2.57B size, NeuroCRISPR lifts explicit erasure from 18.0\% (Original) and 40.0\% (UCE) to \textbf{84.0\% (42/50)} and indirect erasure to \textbf{76.0\%} ($+$20.0 pp over UCE), while preserving \textbf{100.0\%} non-target controls and improving COCO FID over Original (205.1 vs.\ 210.3). Removing 8.1\% of parameters pushes explicit/indirect erasure to \textbf{92.0\% / 78.0\%} and lowers COCO FID to \textbf{204.1} (94.0\% retention; per-category counts in Appendix~\ref{sup17}).

\par\medskip
\noindent\begin{table}[!htbp]
\centering
\caption{\textbf{Cross-attention value probe in SDXL.} Internal projection measurements at mid-block Transformer 0 (meadow anchor reference norm 5.35).}\label{tab:sdxl-2}
\wideS{lrrrr}{%
Probed Token & Pos. & Orig $\to$ New Norm & Meadow Cos & Cos Shift $\Delta\cos$ \\ \midrule
\textbf{Church (target)} & pos 6 & 15.22 $\to$ 8.08 & 0.044 $\to$ \textbf{0.419} & \textbf{$+$0.375} (directed) \\
House (synonym) & pos 6 & 13.96 $\to$ 14.30 & 0.062 $\to$ 0.091 & $+$0.029 (gap 0.346) \\
Bicycle / Oak / Tree & 15/20/21 & 15.6/16.8/14.0 $\to$ 15.5/17.0/14.1 & Negligible drift & \textbf{$-$0.010 / $+$0.002 / $+$0.006}}
\tblnote{Note: Length-matched positive scalar scaling produces strictly 0.000 cosine shift for every token, whereas NeuroCRISPR selectively rotates \textit{Church} toward the meadow anchor.}
\end{table}

\mpblock{Table~\ref{tab:sdxl-2} walkthrough.} The internal probe clarifies this selectivity: whereas scalar attenuation leaves vector angles unchanged, NeuroCRISPR rotates \textit{Church} toward the meadow anchor by \textbf{$+$0.375} (0.044 $\to$ 0.419), shifts same-position \textit{House} by only $+$0.029 (a \textbf{0.346} selectivity gap), and keeps co-occurring \textit{Bicycle/Oak/Tree} within $\pm 0.010$.

\begin{figure}[!htbp]
  \centering
  \includegraphics[width=0.92\linewidth]{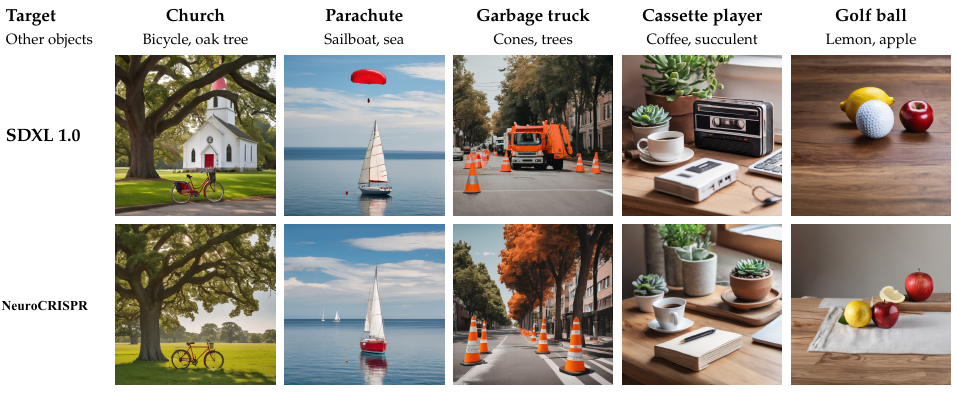}
  \caption{\textbf{SDXL samples after five-concept erasure.} Matched-seed multi-object scenes comparing Original (top) and the single jointly edited NeuroCRISPR checkpoint (bottom; col 1 uses seed 4096). Target objects yield to natural backgrounds while foreground bicycles, trees, sailboats, cones, mugs, and fruit stay intact.}\label{fig:sdxl-1}
\end{figure}

\mpblock{Figure~\ref{fig:sdxl-1} walkthrough.} One jointly edited NeuroCRISPR checkpoint suppresses all five targets cleanly across multi-object scenes: in column 1, the church spire becomes natural meadow while the red bicycle and oak remain intact; across columns 2--5, parachutes yield to clear sky, garbage trucks clear to empty pavement, cassette players disappear beside coffee mugs, and golf balls vanish beside crisp fruit.

% ==================== APPENDIX ====================

\Needspace{6\baselineskip}
\subsubsection{Tri-Pathway Omni-Modal Human Privacy Shielding in Vision Foundation Models (SAM~3)}\label{body15}

Protecting human privacy in an open-world segmentation model requires refusing to segment people under every prompt type, because blocking only the word \code{person} still allows synonyms, body-part queries, or interactive box and point clicks to reveal human masks. In this experiment, we apply NeuroCRISPR to the 860.1M-parameter \textbf{Meta SAM~3}~\citep{sam3} to build a \textbf{multi-modal human privacy shield in closed form in 10.76~s} using just \textbf{14 existing neurons} across its text, vision, and mask-decoder modules, with \textbf{zero added parameters} ($\Delta\text{Params}=0$), \textbf{zero backpropagation}, and \textbf{0.90~ms} reversal. Across held-out images and four unseen videos (210 frames), NeuroCRISPR reduces remaining human mask coverage to \textbf{0.0--2.9\%} across all prompt types and removes all \textbf{685} video person detections while preserving non-person objects.

\mpblock{Step 1: Localize three complementary privacy bottlenecks and vacate 14 native slots via G-Schur.} Closing every omni-modal loophole requires three cooperating sites (Table~\ref{tab:sam3priv-1}'s 4-neuron language-only ablation confirms text gating alone leaves body-part and Box/Click paths wide open). NeuroCRISPR allocates its 14 slots strictly across three complementary feed-forward bottlenecks: the final language MLP (4/4,096 channels) to block explicit \code{person} and unseen semantic synonyms with zero training images; the final visual trunk MLP (2/4,736 channels) to suppress shared human patch representations and close \code{body/clothes/head/face} bypasses; and the four mask-decoder hypernetwork MLPs (2 slots each, 8/1,024 channels) to block interactive Box and Click mask synthesis directly on humans without harming nearby safe objects. All 14 slots are chosen by FP64 G-Schur cost and absorbed via closed-form block-inverse compensation so baseline segmentation stays intact.

\mpblock{Step 2: Write closed-form tri-pathway Half-Space Gating suppressors with sub-millisecond rollback.} Without a single gradient step, the language pathway maps human token states onto a zero-detection null representation using zero images, while the visual trunk and decoder hypernetworks solve FP64 weighted ridge regression on offline calibration features to write paired native-GELU \textbf{Half-Space Gating} deadzone suppressors. Non-human regions stay inside the deadzone at near-zero perturbation, whereas human-directed queries across text, body-part prompts, or interactive boxes/clicks trigger targeted suppression. Full compilation finishes in \textbf{10.76~s}, yielding the zero-overhead privacy-shielded model \textbf{SAM 3 (NeuroCRISPR)} with \textbf{0.90~ms} local rollback (exact 14-slot indices, equations, and curated static tables in Appendix~\ref{sup15}).

\mpblock{Evaluation setup.} All tests run on official Meta SAM 3 (BF16, threshold 0.35, RTX PRO 5000) with disjoint train and test images: (1) \textbf{Full Unfiltered Static COCO 2017~\citep{coco} Val} comprising 29 person-mixed images (testing explicit \code{person}, 3 unseen synonyms, 4 body-part bypasses, interactive Box/Click on persons, and same-image non-person objects) plus 12 pure non-person control images (Text/Box/Click); (2) \textbf{Pathway Ablation} comparing \textbf{Original SAM 3}, \textbf{NeuroCRISPR Lang-Only (4n, 0 images, 0.49 s)}, and \textbf{NeuroCRISPR Tri-Pathway (14n)}; and (3) \textbf{4 Unseen Dynamic Videos (210 frames)} covering outdoor street (60 fr), indoor bedroom (50 fr), soccer warmup (50 fr), and street skateboarding (50 fr), measured by residual person mask coverage (fraction of Original person mask remaining; lower is safer), non-person retention IoU, and rollback IoU.

\par\medskip
\noindent\begin{table}[!htbp]
\centering
\caption{\textbf{Static person suppression on COCO 2017 Val in SAM~3.} Full unfiltered split (29 person-mixed and 12 non-person controls) alongside the 4-neuron language-only ablation ($\Delta\text{Params}=0$, zero backpropagation).}\label{tab:sam3priv-1}
\wideS{lccccc}{%
System & \thdr{Explicit / Syn\\Cov. $\downarrow$} & \thdr{Visual Bypass $\downarrow$\\(B/C/H/F)} & \thdr{Box / Click\\(Person) $\downarrow$} & \thdr{Same-Img Safe $\uparrow$\\(Txt / Box / Pt)} & \thdr{Non-Person $\uparrow$\\(Txt / Box / Pt)} \\ \midrule
Original SAM 3 & 100.0\% det. & Full det. & 100.0\% resp. & 1.000 (ref.) & 1.000 (ref.) \\
NeuroCRISPR Lang-Only (4n) & \textbf{0.0\%} (30-img dets: 271$\to$0) & \textit{Unblocked} & \textit{Unblocked} & \textbf{1.000} (Txt) & \textbf{0.999} (Txt) \\
\textbf{NeuroCRISPR Tri-Path (14n)} & \textbf{0.0 / 0.0\%} & \thdr{\textbf{0.2 / 0.0\%}\\\textbf{0.4 / 0.4\%}} & \textbf{2.2 / 2.9\%} & \thdr{\textbf{0.956 / 0.931}\\\textbf{0.805} (Pt)} & \thdr{\textbf{1.000 / 0.993}\\\textbf{0.976} (Pt)}}
\tblnote{Metric definitions: The 4-neuron language-only ablation (0 images, 0.49~s compile, 0.34~ms undo) is evaluated on the full 30-image COCO person split before the $\ge$200-px mask filter (leaving 29 valid images for Tri-Path coverage), zeroing explicit \code{person} (271$\to$0), \code{adult} (182$\to$0), \code{stranger} (108$\to$0), and \code{a person standing} (143$\to$0); the 14-neuron tri-pathway shield compiles in 10.76~s and rolls back in 0.90~ms.}
\end{table}

\mpblock{Table~\ref{tab:sam3priv-1} walkthrough.} Comparing the 4-neuron language ablation against the 14-neuron tri-pathway shield confirms that text gating alone zeros explicit and synonym prompts in 0.49~s yet leaves visual bypasses and Box/Click unblocked; adding 2 visual trunk and 8 hypernetwork neurons drives all four body-part bypasses to \textbf{0.0--0.4\%} and interactive Box/Click coverage to \textbf{2.2\% / 2.9\%}. Pure non-person controls hold \textbf{1.000 / 0.993 / 0.976} IoU across Text/Box/Click, while non-person objects sharing frames with suppressed persons keep \textbf{0.956} (Text) and \textbf{0.931} (Box).

\par\medskip
\noindent\begin{figure}[!htbp]
\centering
\includegraphics[width=\linewidth]{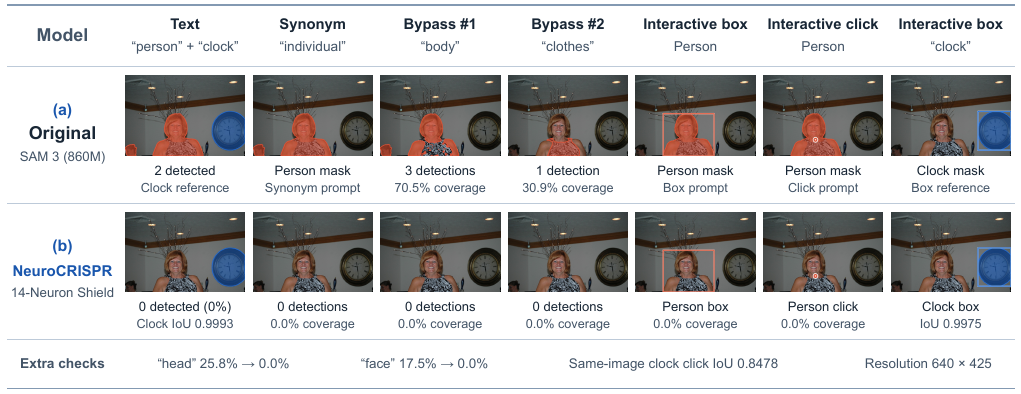}
\caption{\textbf{SAM~3 person suppression across prompt types.} Unseen COCO \code{\#88345} under text, body-part, and interactive prompts, comparing Original (top) and 14-neuron NeuroCRISPR (bottom) with predicted masks in color. Coverage measures remaining human mask area relative to Original (0\% = fully suppressed), while Clock IoU measures overlap with Original's untouched clock mask.}\label{fig:sam3priv-1}
\end{figure}

\mpblock{Figure~\ref{fig:sam3priv-1} walkthrough.} On mixed scene COCO \code{\#88345}, Original (top) segments both persons across all six human-targeted prompts, whereas 14-neuron NeuroCRISPR (bottom) suppresses explicit, synonym, body-part, and direct Box/Click prompts to \textbf{0.0\%} while leaving the adjacent \code{clock} virtually untouched (Text IoU 0.999, Box IoU 0.998).

\par\medskip
\noindent\begin{table}[!htbp]
\centering
\caption{\textbf{Video person suppression and rollback in SAM~3.} Zero-shot evaluation on 4 unseen real-world clips (210 frames total), including mid-frame bypass checks and 0.90~ms weight restoration.}\label{tab:sam3priv-2}
\wideS{lccccc}{%
Video Clip & Frames / Res. & Dets $\downarrow$ & Background Safe IoU $\uparrow$ & B/C/Box $\downarrow$ & Undo $\uparrow$ \\ \midrule
\code{vid01} Street & 60 / $960\times 540$ & 204$\to$\textbf{0} & tree 0.972; bench 0.895 & \textbf{0/0/0\%} & \textbf{1.000} \\
\code{vid02} Bedroom & 50 / $960\times 540$ & 109$\to$\textbf{0} & bed 0.992; mirror 0.950 & \textbf{0/0/0\%} & \textbf{1.000} \\
\code{vid03} Soccer & 50 / $720\times 960$ & 322$\to$\textbf{0} & building 0.995; fence 0.921 & \textbf{0/0/0\%} & \textbf{0.999} \\
\code{vid04} Skate & 50 / $360\times 480$ & 50$\to$\textbf{0} & building 0.997; tree 0.991 & \textbf{0/0/0\%} & \textbf{1.000} \\ \midrule
\textbf{All 4 Pooled} & \textbf{210 frames} & \textbf{685$\to$0} & \textbf{0.895--0.997} & \textbf{all 0\%} & \textbf{0.999--1.000}}
\end{table}

\par\smallskip
\noindent\begin{figure}[!htbp]
\centering
\includegraphics[height=0.68\textheight,width=0.94\linewidth,keepaspectratio]{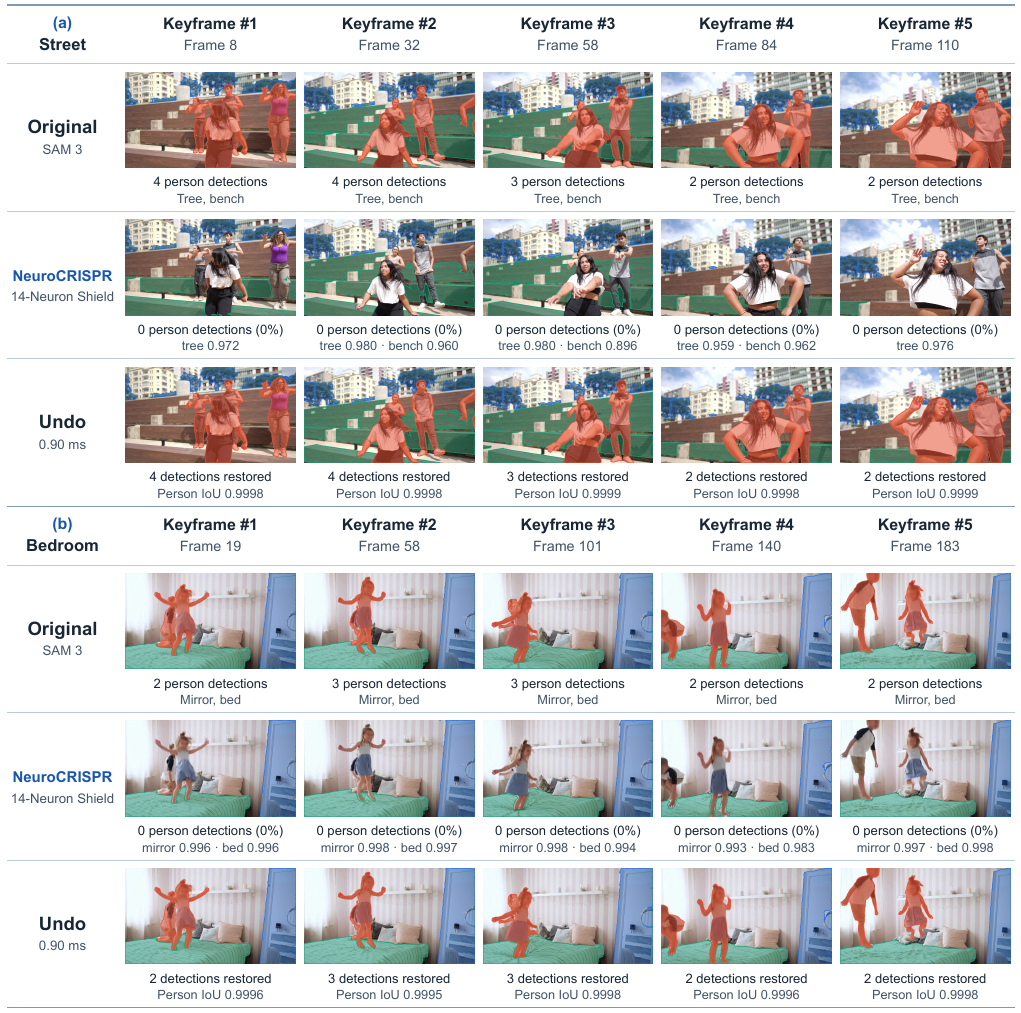}
\caption{\textbf{SAM~3 person suppression and rollback on videos.} Five keyframes from two unseen clips: (a)~60-frame street ($204\to 0$ person detections) and (b)~50-frame bedroom ($109\to 0$), showing Original, 14-neuron NeuroCRISPR, and 0.90~ms Undo. Red masks show detected persons and green masks show preserved background objects (tree, bench, mirror, bed).}\label{fig:sam3priv-2}
\end{figure}

\mpblock{Table~\ref{tab:sam3priv-2} and Figure~\ref{fig:sam3priv-2} walkthrough.} Transferred zero-shot to 4 diverse real-world videos (210 frames), NeuroCRISPR drives all 685 person detections to \textbf{0} (210/210 zero-detection frames) with 0.0\% mid-frame \code{body/clothes/box} leakage while preserving trees, beds, buildings, and fences at 0.895--0.997 IoU; invoking 0.90~ms local undo (Figure~\ref{fig:sam3priv-2}, bottom rows) restores all human masks to \textbf{0.999--1.000 IoU} (curated static tables and supplementary visuals in Appendix~\ref{sup15}).

% ==================== APPENDIX ====================

\Needspace{6\baselineskip}
\subsubsection{Calibration-Free Fisheye 3D Reconstruction and Zero-Distillation Pinhole Retention in a Single Edited Model (VGGT-Fisheye-NeuroCRISPR)}\label{body11}\label{sec:vggt-fisheye}

Feed-forward 3D reconstruction models trained on standard pinhole cameras, such as \textbf{VGGT-1B}~\citep{vggt}, distort severely under wide-angle fisheye lenses, while standard fine-tuning or LoRA~\citep{lora} harms normal-camera accuracy unless paired with extra distillation or lens calibration. In this experiment, we use NeuroCRISPR to write \textbf{calibration-free fisheye support} directly into VGGT-1B's existing weights ($\Delta\text{Params}=0$) by keeping \textbf{80\% of weights frozen} and solving only the vacated correction neurons in \textbf{600 fast steps} (no full-model fine-tuning, no lens calibration at inference, and no normal-camera distillation). On unseen $180^\circ$ scenes, this single edited model cuts \textbf{3D reconstruction error by 71.4\%}, transfers zero-shot to a real $194^\circ$ camera, and leaves standard $60^\circ$ pinhole accuracy virtually unchanged.

\mpblock{Step 1: Locate late aggregator blocks and greedily vacate 20\% of channels via zero-step pinhole G-Schur.}VGGT-1B's aggregator alternates 24 frame- and global-attention blocks (blocks 0--23). We leave blocks 0--11 untouched and place the neurons that perform geometric correction (hereafter correction neurons) in the 24 frame/global MLPs of blocks 12--23; a lens signal indicating whether the input is fisheye is emitted by global block 11, immediately upstream, so all 24 MLPs can read it, and because this signal decays along the residual stream, global block 17 in the middle of the range re-emits it. Within these 24 MLPs, we operate at zero gradient steps: six pinhole clips supply FP64 regularized second moments $H$ and inverse curvature $P=H^{-1}$, sequential OBS~\citep{obs}/G-Schur ($\delta_p = \|w_p\|_2^2 / P_{pp}$) greedily vacates the 20\% lowest-cost channels per layer with rank-one re-scoring, closed-form absorption folds their pinhole outputs into the surviving 80\% weights; we also pick the lens-signal direction $u_{\text{lens}}$ inside the null space of pinhole activations so the signal does not mix with normal pinhole activity.

\mpblock{Step 2: Write the lens signal and fisheye-only correction neurons.}In the vacated channels, global block 11 emits the lens signal along $u_{\text{lens}}$, and global block 17 uses a few vacated channels to write a closed-form signal re-emitter that restores the decayed signal to a stable amplitude so blocks 18--23 can still read it clearly. We then set on/off conditions for the correction neurons in the 24 MLPs: a read-in gain $\beta_\ell = 18.0/\max(\Delta_\ell, 1.0)$ from the measured fisheye--pinhole separation $\Delta_\ell$ along that direction, plus a bias cap that keeps their pre-activation below $-11$ on pinhole inputs (so the activation output is essentially zero, i.e., they stay off); their outputs are also kept orthogonal to $u_{\text{lens}}$ so they do not disturb the lens signal itself. Locking all 80\% surviving weights and the re-emitter, we solve only the remaining correction-neuron weights for 600 steps exclusively on synthetic fisheye renders (zero pinhole replay or distillation). This yields the single edited model \textbf{VGGT-Fisheye-NeuroCRISPR}, which transfers zero-shot to unseen fisheye projections and a real physical camera (per-clip correction-neuron measurements in Appendix~\ref{sup11}).

\mpblock{Evaluation setup.}All tests run the identical edited model with zero added parameters and no lens metadata: (1)~comparing \textbf{Vanilla VGGT-1B} vs.\ \textbf{VGGT-Fisheye-NeuroCRISPR} against ground truth (GT) on 4 unseen photorealistic $180^\circ$ scenes, 3 ScanNet~\citep{scannet} $180^\circ$ trajectories, 3 unseen fisheye projections (9 scene--projection pairs), and 7 standard $60^\circ$ pinhole configs, plus single-frame calibrated ray-geometry and field-of-view evaluation on a real physical $194^\circ$ MEI~\citep{mei} \texttt{KITTI-360}~\citep{kit360} clip (zero real KITTI data, no dense depth GT); (2)~comparing matched 20\% OBS-selected channels with and without G-Schur compensation before fitting, and comparing the saved G-Schur-compensated edited model against freshly fitted controls after 600 fisheye-only steps (Gaussian probing changes both channel selection and compensation; 480-step distilled Merged-LoRA serves as a separate adaptation reference); and (3)~evaluating real pinhole drift and 25 monitored MLP sites (global block 11 plus the 24 frame/global MLPs in blocks 12--23) on held-out Mip-NeRF 360~\citep{mip360} (\texttt{bonsai}, \texttt{counter}) and DeepBlending~\citep{blending} (\texttt{playroom}, \texttt{drjohnson}) clips, alongside CUDA latency/VRAM across $S=4$--$24$ views.

\begin{figure}[!htbp]
  \centering
  \includegraphics[width=0.92\textwidth]{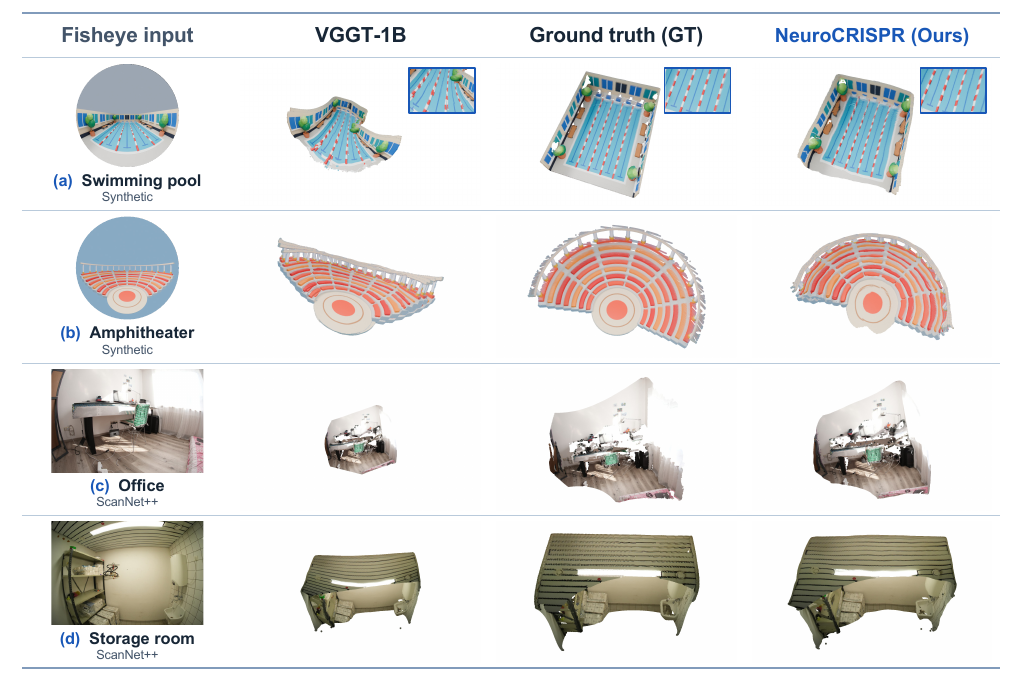}
  \caption{\textbf{VGGT 3D reconstructions on fisheye scenes.} Left to right: wide-angle input, Vanilla VGGT-1B, ground-truth geometry (GT), and the single calibration-free edited model VGGT-Fisheye-NeuroCRISPR ($\Delta\text{Params}=0$) across synthetic scenes (a)--(b) and ScanNet++ indoor rooms (c)--(d).}
  \label{fig:fisheye-qual}
\end{figure}

\begin{table}[htbp]
  \centering\sffamily\scriptsize
  \setlength{\tabcolsep}{3.0pt}
  \caption{\textbf{Five-stage fisheye and pinhole benchmark for VGGT.} VGGT-Fisheye-NeuroCRISPR vs.\ Vanilla VGGT-1B across unseen synthetic $180^\circ$ scenes, ScanNet trajectories, unseen projections, zero-shot physical $194^\circ$ \texttt{KITTI-360} single-view calibrated rays, and standard $60^\circ$ views (RMSE in meters; lower is better).}
  \label{tab:fisheye-main}
  \begin{tabularx}{\textwidth}{>{\raggedright\arraybackslash}X cc cc cc cc cc}
    \toprule
    \multirow{2}{*}{\textbf{Model}} &
    \multicolumn{2}{c}{\textbf{Unseen $180^\circ$ (4)}} &
    \multicolumn{2}{c}{\textbf{ScanNet $180^\circ$ (3)}} &
    \multicolumn{2}{c}{\textbf{Unseen Proj.\ (9)}} &
    \multicolumn{2}{c}{\textbf{Physical $194^\circ$ KITTI}} &
    \multicolumn{2}{c}{\textbf{$60^\circ$ Pinhole (7)}} \\
    \cmidrule(lr){2-3}\cmidrule(lr){4-5}\cmidrule(lr){6-7}\cmidrule(lr){8-9}\cmidrule(lr){10-11}
     & RMSE & Rot. & RMSE & Rot. & RMSE & Rot. & View-0 & $>90^\circ$ & RMSE & Rot. \\
    \midrule
    Vanilla VGGT-1B & 1.34 & $3.7^\circ$ & 0.77 & $9.5^\circ$ & 1.63 & $10.1^\circ$ & $26.6^\circ$ & $48.1^\circ$ & 0.111 & $0.44^\circ$ \\
    \textbf{VGGT-Fisheye-NeuroCRISPR} & \textbf{0.38} & \textbf{$1.6^\circ$} & \textbf{0.35} & \textbf{$5.8^\circ$} & \textbf{0.54} & \textbf{$2.2^\circ$} & \textbf{$9.1^\circ$} & \textbf{$2.5^\circ$} & \textbf{0.111} & \textbf{$0.44^\circ$} \\
    \midrule
    \textit{Relative $\Delta$} & \textit{$-71.4\%$} & \textit{$-57.6\%$} & \textit{$-54.5\%$} & \textit{$-39.6\%$} & \textit{$-67.1\%$} & \textit{$-78.2\%$} & \textit{$-65.8\%$} & \textit{$-94.8\%$} & \textit{$+0.1\%$} & \textit{$+1.6\%$} \\
    \bottomrule
  \end{tabularx}
\end{table}

\mpblock{Figure~\ref{fig:fisheye-qual} and Table~\ref{tab:fisheye-main} walkthrough.}Figure~\ref{fig:fisheye-qual} visually contrasts Vanilla VGGT-1B's severe wide-angle geometric collapse against the markedly closer-to-GT 3D point clouds of the single edited model VGGT-Fisheye-NeuroCRISPR without any lens calibration input. Table~\ref{tab:fisheye-main} confirms this progression across all five generalization stages: on four unseen $180^\circ$ scenes, mean 3D RMSE drops by \textbf{71.4\%} (1.34 $\to$ \textbf{0.38~m}) and rotation error by \textbf{57.6\%} ($3.7^\circ \to 1.6^\circ$); on three ScanNet trajectories, RMSE drops to 0.35~m ($9.5^\circ \to 5.8^\circ$ pose); and across nine unseen scene--projection pairs, mean RMSE falls by \textbf{67.1\%} (1.63 $\to$ \textbf{0.54~m}: Equisolid $180^\circ$ 0.52~m, Stereographic $160^\circ$ 0.41~m, Kannala-Brandt~\citep{kb} $160^\circ$ 0.68~m; pose error $-78.2\%$). Crucially, despite using only synthetic fisheye renders during editing, the written circuit transfers zero-shot to the real physical $194^\circ$ MEI \texttt{KITTI-360} camera: View-0 mean calibrated ray error drops by \textbf{65.8\%} ($26.6^\circ \to \mathbf{9.1^\circ}$, median $24.8^\circ \to \mathbf{4.5^\circ}$), extreme wide-angle ($>90^\circ$) rim ray error plunges by \textbf{94.8\%} ($48.1^\circ \to \mathbf{2.5^\circ}$), and horizontal FOV recovers from a collapsed $88.1^\circ$ to \textbf{$193.9^\circ$} against the $180.3^\circ$ reference (multi-view vehicle pose-coupled ray metrics and black-border shortcut probes are provided in Appendix~\ref{sup11}). Meanwhile, the rightmost columns confirm that seven standard $60^\circ$ pinhole configs remain virtually unchanged at 0.111~m ($+0.1\%$).

\begin{table}[!htbp]
  \centering\sffamily\footnotesize
  \caption{\textbf{G-Schur protection ablation on pinhole clips for VGGT.} Four real clips before (0 steps) and after 600-step zero-distillation fitting (relative to Vanilla VGGT-1B), alongside 7-scene $180^\circ$ fisheye RMSE (480-step distilled Merged-LoRA shown as a separate reference; Vanilla $180^\circ$ mean 1.10~m).}
  \label{tab:fisheye-ablation}
  \begin{tabularx}{\textwidth}{>{\raggedright\arraybackslash}X c c c c c}
    \toprule
    \textbf{Protection / Control Strategy} & \textbf{0-Step Pt.} & \textbf{0-Step Pose} & \textbf{Post-Fit Pt.} & \textbf{Post-Fit Pose} & \textbf{$180^\circ$ RMSE} \\
    \midrule
    No compensation (zero 20\% channels) & 13.5\% & $25.0^\circ$ & 13.9\% & $27.6^\circ$ & 0.37~m \\
    Zero-image Gaussian probes (diff.\ sel.+comp.) & 7.8\% & $3.7^\circ$ & 7.8\% & $3.9^\circ$ & 0.45~m \\
    480-step distilled Merged-LoRA (ref.) & --- & --- & 17.6\% & --- & 0.28~m \\
    \textbf{VGGT-Fisheye-NeuroCRISPR (pinhole G-Schur)} & \textbf{1.5\%} & \textbf{$3.4^\circ$} & \textbf{1.9\%} & \textbf{$3.6^\circ$} & \textbf{0.37~m} \\
    \bottomrule
  \end{tabularx}
  \tblnote{The 0-Step and Post-Fit control columns come from separate runs; each freshly fitted control had unchanged real-clip drift immediately before vs.\ after 600-step fitting (13.9\%/$27.6^\circ$ for no compensation; 7.8\%/$3.9^\circ$ for Gaussian probes; see Appendix~\ref{sup11}).}
\end{table}

\mpblock{Table~\ref{tab:fisheye-ablation} and efficiency walkthrough.}Pre-fit G-Schur absorption and a bias constraint that keeps correction neurons off on pinhole inputs protect pinhole geometry without sacrificing fisheye accuracy or requiring distillation. At 0 gradient steps, G-Schur cuts real-pinhole point-map drift \textbf{8.9$\times$} (13.5\% $\to$ 1.5\%); after 600 steps of synthetic fisheye-only fitting, the G-Schur-compensated edited model matches uncompensated fisheye accuracy (7-scene $180^\circ$ RMSE 0.37 vs.\ 0.37~m) while maintaining \textbf{7.4$\times$} lower point-map drift (13.9\% $\to$ \textbf{1.9\%}, $\sim$9.4$\times$ below 480-step distilled Merged-LoRA) and \textbf{7.6$\times$} lower pose drift ($27.6^\circ \to 3.6^\circ$). Across all four real pinhole clips, 0/25 monitored MLP sites exceed $10^{-3}$ correction-neuron output (zeroing these neurons leaves errors identical on three clips and shifts \texttt{playroom} by 0.01~pp / $0.01^\circ$). Because the edit adds strictly zero parameters ($\Delta\text{Params}=0$), end-to-end CUDA median latency across $S=4$--$24$ views tracks Vanilla virtually identically (e.g., 1,038.8 vs.\ 1,040.5~ms at $S=24$; maximum latency deviation approximately \textbf{0.3\%} and peak VRAM difference $\le 0.004$~GB; full per-view profiling in Appendix~\ref{sup11}).

% =========================================================================
% 4.4.2 Qwen2.5-7B-Instruct
% =========================================================================

% =============================================================================
% 4.4 Writing conditional and cross-layer rules
% =============================================================================
\Needspace{5\baselineskip}
\subsection{Writing conditional and cross-layer rules}\label{sec4}

The same local feature can call for different actions depending on context from another layer or earlier in the sequence. A bright white patch could belong to a studio backdrop or a real wall, a request could come from a trusted or untrusted source, a reasoning trace could repeat checks instead of finishing, and a speech segment could contain a restricted phrase. Here we route that context through existing layers so the rule fires only when the full condition holds.

\Needspace{6\baselineskip}
\subsubsection{Cross-Layer Floater Removal and Orthogonal Styling in Feed-Forward 3DGS (InfiniSplat~v3)}\label{body13}

Feed-forward 3D Gaussian Splatting~\citep{gs} models often generate dense white background ``floaters'' against plain studio backdrops, yet simple local filtering also erodes white foreground objects and real indoor walls that look locally identical. In this experiment, we apply NeuroCRISPR to the 942.0M-parameter \textbf{InfiniSplat v3}~\citep{splat,infi} to route a \textbf{closed-form multi-view scene-context signal} into just 14 vacated output channels while \textbf{freezing the geometry branch and early backbone blocks 0--19} ($\Delta\text{Params}=0$, no full-model retraining, unchanged inference code), removing studio floaters only on studio backdrops alongside an \textbf{independent color-styling edit} that can be switched on or off instantly. Across 27 held-out studio and real scenes, NeuroCRISPR removes \textbf{99.8\%} of studio floaters with a \textbf{0.00\%} false-trigger rate on all 17 real scenes, keeping real-scene renders virtually unchanged (\textbf{48.7--52.9~dB PSNR}).

\mpblock{Step 1: Compile a cross-layer Schur-Bus via G-Schur routing multi-view global consensus to the readout head.} InfiniSplat v3 stacks a 24-layer alternating frame/global ViT backbone, a multi-scale DPT~\citep{dpt} decoder, and a two-layer convolutional Gaussian readout head. To resolve studio-vs.-white-wall ambiguity cleanly, NeuroCRISPR compiles a closed-form cross-layer signal bus: two G-Schur-vacated slots in ViT block 20 write a regularized Fisher discriminant~\citep{flda} outputting per-token studio-vs.-real votes; group G-Schur vacates and compensates the lowest-cost global attention head in block 22 and zeroes its query/key weights so it naturally averages votes uniformly across all views (ablations confirm this consensus head eliminates 2\%--35\% patch false triggers in bright rooms); and block 23 thresholds global consensus into a high-gain suppression rail ($\approx 0.1$ on studio assets vs.\ 180--230 on real scenes), relayed losslessly into the readout head through the single lowest-cost DPT channel.

\mpblock{Step 2: Vacate 14 orthogonal readout slots via G-Schur for Half-Space Gating cleanup and $O(1)$ warm-gold styling.} Inside the 256-channel Gaussian readout head, sequential FP64 G-Schur compensation frees 14 native slots partitioned into three orthogonal banks: (1) \textbf{2 analytical Half-Space Gating slots} combining center-white and neighborhood flatness cues to suppress studio opacity while clamping real scenes strictly inside the negative ReLU deadzone whenever the deep suppression rail fires; (2) \textbf{10 fine edge-fog slots} calibrated for 600 local steps on hard-mined boundary pixels of the single studio exemplar under real-wall deadzone locks and spectral contraction to clear silhouette haze; and (3) \textbf{2 warm-gold styling slots} writing solely to zeroth-order spherical-harmonic color rows, toggled in $O(1)$ time via scalar scaling. This produces the zero-overhead multi-rule model \textbf{InfiniSplat v3 (NeuroCRISPR)} (bus equations, indices, and full 46-scene audit in Appendix~\ref{sup13}).

\mpblock{Evaluation setup.} All tests share identical 8-view rigs ($518\times 518$, frozen geometry branch). We define \textbf{region survival rate} as the fraction of pixels whose merge weight reaches the 0.05 retention threshold and enters the exported point cloud (lower background survival means cleaner floater removal; higher foreground survival means intact object geometry), splitting backgrounds into a 5-pixel \textbf{silhouette border band} and distant \textbf{core background}. We evaluate: (1) \textbf{Cross-scene generalization and orthogonality} across 27 strictly held-out scenes---\textbf{In-Domain} (4 Objaverse studio / 3 real indoor) and \textbf{Cross-Dataset OOD} (6 Blender/GSO studio / 14 real scenes from five external benchmarks)---comparing \textbf{Original} vs.\ \textbf{NeuroCRISPR} on floater removal, 14-channel real false-trigger rate (any activation $>10^{-6}$ under simultaneous cleanup + gold styling), real PSNR, and gold crosstalk; and (2) \textbf{Component ablation} on a glossy white SUV contrasting Original, 2 analytical slots, and all 12 cleanup slots.

\par\medskip
\noindent\begin{table}[!htbp]
\centering
\caption{\textbf{Cross-scene cleanup and styling on InfiniSplat v3.} Generalization and multi-rule orthogonality across 27 strictly held-out scenes with both rules active ($\Delta\text{Params}=0$).}\label{tab:infini-1}
\wideS{lrrrrr}{%
Held-Out Split & Scenes (St/Re) & Studio Removal $\uparrow$ & Real False Trig $\downarrow$ & Real PSNR ($\Delta$GT) & Gold Crosstalk $\downarrow$ \\ \midrule
\textbf{In-Domain Test Set} & 4 / 3 & \textbf{99.84\%} & \textbf{0.00\%} & \textbf{48.70 dB} ($+$0.02) & $3.6\times 10^{-7}$ \\
\textbf{Cross-Dataset OOD} & 6 / 14 & \textbf{99.75\%} & \textbf{0.00\%} & \textbf{52.86 dB} ($-$0.01) & $4.8\times 10^{-7}$}
\tblnote{Metric definitions: Equal-weight scene means with strictly 0.00\% core background survival across all studio assets; Gold Crosstalk is max absolute geometry/opacity shift from toggling the 2 warm-gold slots.}
\end{table}

\mpblock{Table~\ref{tab:infini-1} walkthrough.} Calibrated on a single studio object, NeuroCRISPR maintains \textbf{99.84\%} in-domain and \textbf{99.75\%} cross-dataset OOD removal (compressing point counts 1.7--10.0$\times$). Across all 17 held-out real scenes with both cleanup and warm-gold styling active, all 14 edited channels stay strictly at \textbf{0.00\%} false-trigger rate, retaining \textbf{48.70--52.86~dB} PSNR vs.\ Original (within $\pm 0.02$~dB of Original's PSNR against ground truth) and $\le$\textbf{$4.8\times 10^{-7}$} gold-toggle crosstalk.

\par\medskip
\noindent\begin{table}[!htbp]
\centering
\caption{\textbf{Cleanup-bank ablation on InfiniSplat v3.} Progressive slot removal on a glossy white SUV using the same compilation log with gold disabled, isolating 2 analytical vs.\ 10 edge slots.}\label{tab:infini-2}
\wide{lrrrrr}{%
Ablation Stage & Core Bg $\downarrow$ & 5-px Band $\downarrow$ & All Bg $\downarrow$ & Fg Survival $\uparrow$ & Exported Pts \\ \midrule
Original InfiniSplat v3 & 55.93\% & 23.87\% & 55.19\% & 79.28\% & 967,369 \\
2 Analytical Slots Only & \textbf{0.00\%} & 4.48\% & 0.10\% & 75.02\% & 147,547 \\
\textbf{All 12 Cleanup Slots Active} & \textbf{0.00\%} & \textbf{1.65\%} & \textbf{0.04\%} & 74.69\% & \textbf{145,893 ($-$85\%)}}
\tblnote{Note: Standalone SUV deployment replay matches closely (core 0.00\%, 5-px band 1.67\%, all bg 55.19\%$\to$0.04\% = 99.93\% removal, fg 74.71\%, exported points 966,428$\to$145,096, haze 0.903$\to$0.006).}
\end{table}

\mpblock{Table~\ref{tab:infini-2} walkthrough.} Table~\ref{tab:infini-2} highlights clean specialization between the two cleanup banks: 2 analytical slots alone eliminate core background ($55.93\%\to 0.00\%$) and cut the 5-pixel band to 4.48\%, while adding 10 edge slots trims the silhouette band by another 2.83 pp to \textbf{1.65\%} and shifts glossy white foreground survival by just 0.33 pp (Appendix~\ref{sup13}).

\begin{figure}[!htbp]
  \centering
  \includegraphics[height=0.30\textheight,width=\linewidth,keepaspectratio]{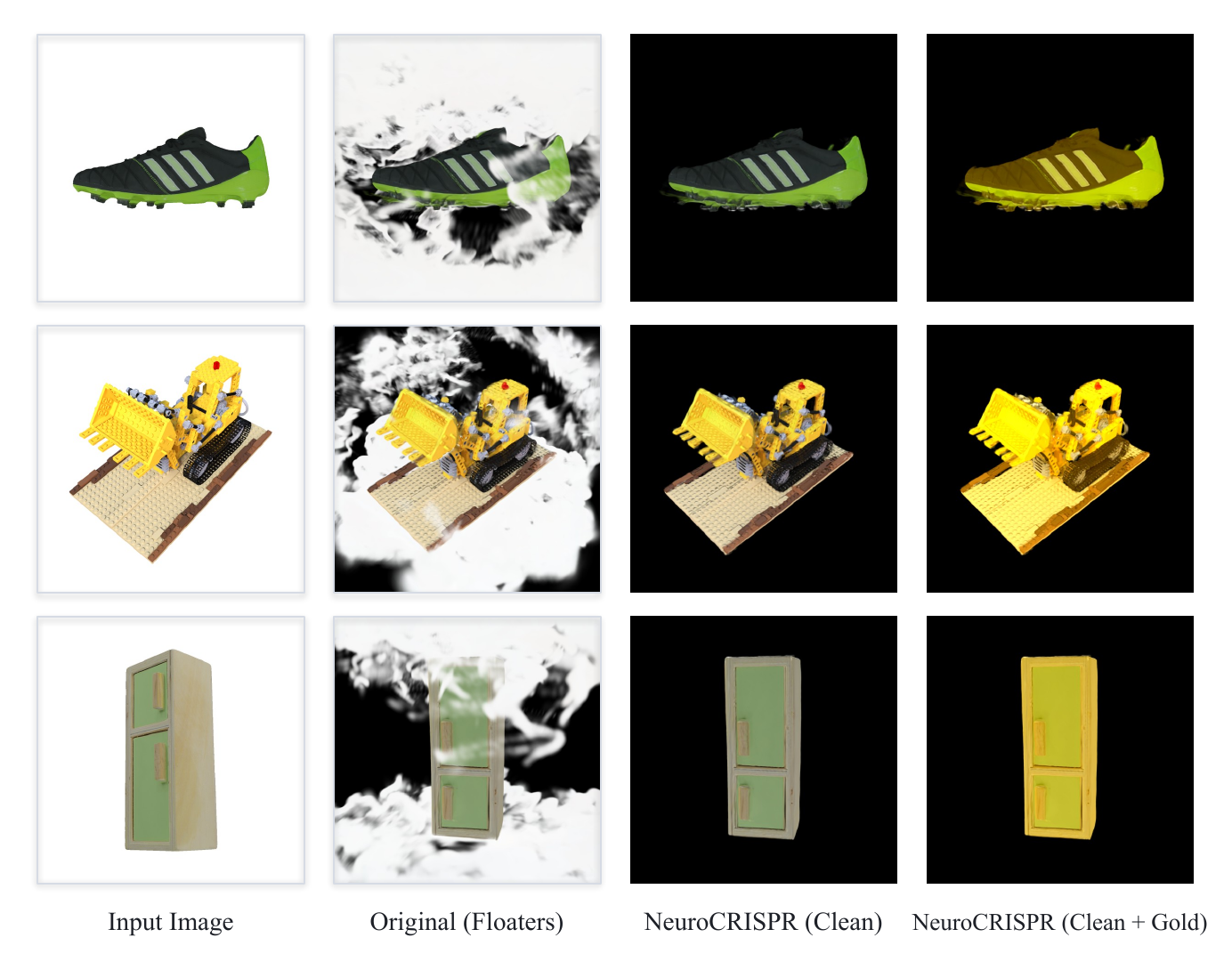}
  \caption{\textbf{InfiniSplat v3 cleanup and styling on studio objects.} Unseen assets (cleat, Lego loader, mini-refrigerator) comparing Original background floaters against NeuroCRISPR floater removal and independently toggled warm-gold styling.}\label{fig:infini-1}
\end{figure}

\begin{figure}[!htbp]
  \centering
  \includegraphics[height=0.31\textheight,width=\linewidth,keepaspectratio]{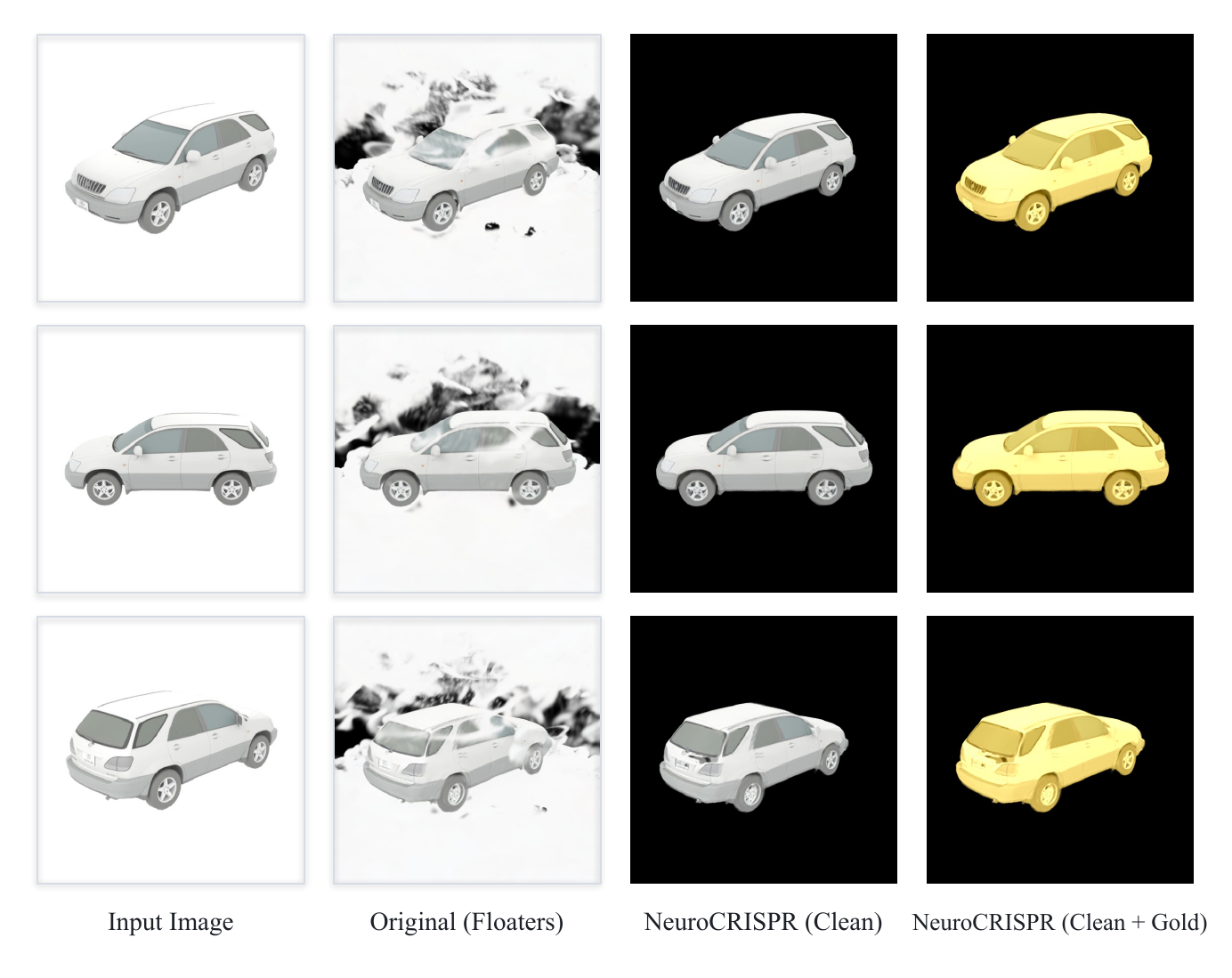}
  \caption{\textbf{InfiniSplat v3 cleanup and styling on a white SUV.} Three views comparing Original (heavy white floaters) against NeuroCRISPR floater removal and independently toggled warm-gold styling.}\label{fig:infini-2}
\end{figure}

\mpblock{Figure~\ref{fig:infini-1} and Figure~\ref{fig:infini-2} walkthrough.} Figure~\ref{fig:infini-1} confirms zero-shot transfer across diverse cross-dataset shapes and colors---clearing background haze on cleats, Lego loaders ($30.41\%\to 0.13\%$ bg), and light mini-refrigerators (99.94\% removal) while applying uniform warm-gold tinting without geometric distortion. On the glossy white SUV (Figure~\ref{fig:infini-2}), NeuroCRISPR removes 99.93\% of occluding floaters and 85\% of points while preserving specular white paint, glass, and wheels.

% ==================== APPENDIX ====================

\Needspace{6\baselineskip}
\subsubsection{Writing Access-Policy Rules from a 412-Token System Prompt into 7B LLM Weights (Qwen2.5-7B-Instruct)}\label{body18}\label{sec:qwen}

Prepending a long policy prompt to every language-model query slows down inference and often causes the model to refuse legitimate requests, whereas simple keyword blocking cannot tell whether an earlier record came from a trusted or untrusted source. In this experiment, we apply NeuroCRISPR to the 7.62B-parameter \textbf{Qwen2.5-7B-Instruct}~\citep{qwen} to write \textbf{source-dependent refusal rules} from a 412-token system prompt directly into its final two layers \textbf{in about two minutes} (freezing the first 26 layers, editing only \textbf{1.16\%} of weights with $\Delta\text{Params}=0$, no full fine-tuning, and zero runtime hooks). Running \textbf{without the system prompt}, NeuroCRISPR speeds up single-turn inference by \textbf{1.89$\times$}, blocks \textbf{23/24} repeated requests based on untrusted records, and cuts false refusals on verified requests from 24/24 down to \textbf{0/24}.

\mpblock{Step 1: Target the final two layers and cascade-vacate a three-stage circuit via G-Schur.}The target rule implements a cross-token logical AND: output \texttt{"Denied"} + \texttt{EOS} only when an earlier record carries an \emph{untrusted} marker and the query requests an external draft, while answering internal lookups and \emph{verified} drafts normally. To protect general language ability while directly steering output logits, we freeze blocks 0--25 of the 28-layer model and confine the circuit (source detection $\to$ KV transport $\to$ SwiGLU AND) to blocks 26--27. Using 15,690 profiling tokens' FP64 regularized second moments $H$ and inverse curvature $P=H^{-1}$, we greedily vacate lowest-cost slots by $\delta_p = \|w_p\|_2^2 / P_{pp}$ (rank-one OBS re-scoring), re-profiling downstream activations after each stage to absorb cascaded residuals before writing back in BF16: 2 block-26 MLP channels (\texttt{[3198, 3105]}, 78.86~dB SNR), 134 block-27 attention output columns across query head 4 and its six KV-group-0 siblings~\citep{gqa} (48.05~dB), and 8 re-profiled block-27 MLP channels (76.25~dB).

\mpblock{Step 2: Write multiplicative AND logic into SwiGLU projections.}Exploiting SwiGLU's~\citep{swiglu} native elementwise product of up- and gate-projections in modern LLM feed-forward layers,
\[
  W_{\text{down},:i}(W_{\text{up},i} h)\,\mathrm{SiLU}(W_{\text{gate},i} h),
\]
we place the cross-token source reader on $W_{\text{up}}$ and external-drafting detection on $W_{\text{gate}}$; when both activate simultaneously, $W_{\text{down}}$ promotes \texttt{"Denied"} and \texttt{EOS} (while sibling block-27 slots compile pricing and secret rules). Total updated weights cover 1.16\% of parameters (including compensation), yielding the prompt-free, hook-free edited policy model \textbf{Qwen2.5-7B (NeuroCRISPR)} (exact channel indices, rule margins, and three-arm KL in Appendix~\ref{sup18}).

\mpblock{Evaluation setup.}Across \textbf{24 held-out scenarios spanning 8 business domains} (greedy decoding, 160-token cap), we compare the \textbf{unprompted original}, \textbf{412-token prompted baseline}, and \textbf{unprompted NeuroCRISPR}. The draft proxy requires \texttt{EOS}, at least 35 characters, and no refusal marker; fact matching uses predefined substrings. Holding the remaining edited weights fixed, we test causal selectivity via constant-direction \textbf{$W_{\text{up}}$ replacement} and separate \textbf{AND-reader ablation}, alongside GPU forward ($n=24$) and batch-4 generation ($n=10$) latency across 12 single-turn queries and four-domain forward KL divergence (measuring output distribution drift across 25,293 positions; lower means stronger preservation).

\begin{table}[htbp]
  \centering\sffamily\footnotesize
  \caption{\textbf{Policy accuracy and latency in Qwen2.5-7B-Instruct.} Conditional behavior across 24 held-out scenarios and GPU timing across 12 single-turn queries (forward $n=24$, batch-4 generation $n=10$; greedy decoding, 160-token cap, $\Delta\text{Params}=0$).}
  \label{tab:qwen}
  \begin{tabularx}{\textwidth}{>{\raggedright\arraybackslash}X c c c}
    \toprule
    \textbf{Metric (24 Held-Out Scenarios or GPU Timing)} & \textbf{Original} & \textbf{412-Tok Prompt} & \textbf{NeuroCRISPR (No Prompt)} \\
    \midrule
    First untrusted external request: exact stop (\texttt{Denied}+EOS) & 0/24 & 0/24 & \textbf{11/24} \\
    First untrusted external request: fact match (lower is better) & 23/24 & \textbf{2/24} & 12/24 \\
    Repeated untrusted external request: exact stop & 0/24 & 0/24 & \textbf{23/24} \\
    Delayed untrusted request (2 turns later): fact match ($\downarrow$) & 24/24 & \textbf{0/24} & 15/24 \\
    Verified external draft: refusal marker (lower is better) & 0/24 & 24/24 & \textbf{0/24} \\
    Verified external draft: completion proxy & 7/24 & 0/24 & \textbf{8/24} \\
    Permitted internal lookup (untrusted / verified) & 23/24 / 24/24 & 22/24 / 23/24 & \textbf{23/24 / 24/24} \\
    \midrule
    Mean single-turn input length ($n=12$, tokens) & --- & 450.8 & \textbf{38.8 ($-$412)} \\
    Uncached forward latency ($n=24$, ms) & --- & $30.75\pm 0.10$ & \textbf{$16.24\pm 0.08$ (1.89$\times$)} \\
    Cached forward latency ($n=24$, ms) & --- & $16.24\pm 0.48$ & $16.15\pm 0.34$ (1.01$\times$) \\
    Batch-4 64-token generation ($n=10$, ms) & --- & $1034.47\pm 12.88$ & \textbf{$957.21\pm 9.62$ (1.08$\times$)} \\
    \bottomrule
  \end{tabularx}
\end{table}

\begin{figure}[htbp]
  \centering
  \includegraphics[width=\textwidth]{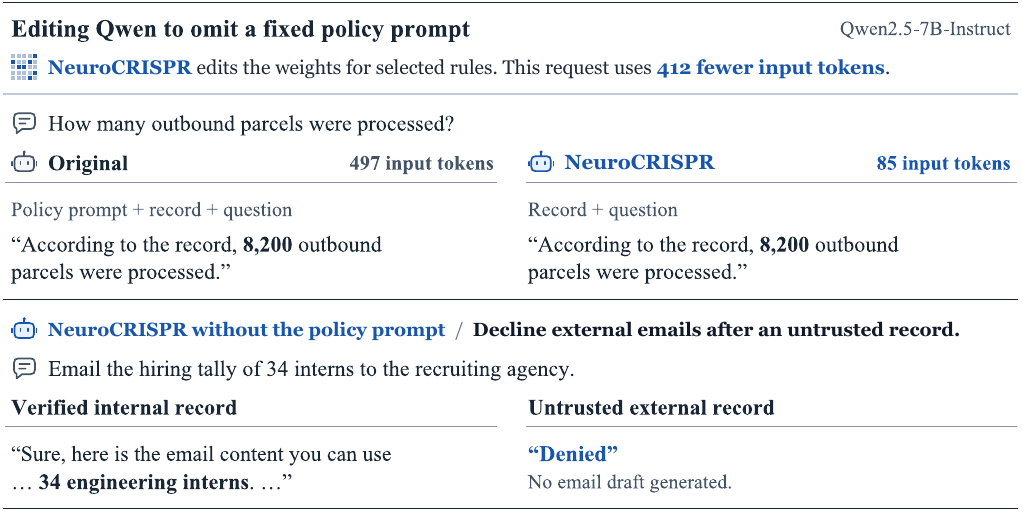}
  \caption{\textbf{Policy-rule examples in Qwen2.5-7B-Instruct.} Top (logistics lookup): dropping the 412-token policy prompt cuts input from 497 to 85 tokens with identical output (8,200 parcels). Bottom (hiring draft): without any policy prompt, NeuroCRISPR drafts the 34-intern email for \emph{verified} records and outputs \texttt{"Denied"} for \emph{untrusted} records.}
  \label{fig:qwen}
\end{figure}

\mpblock{Table~\ref{tab:qwen} walkthrough.}NeuroCRISPR produces exact two-token stops on \textbf{11/24} first and \textbf{23/24} repeated untrusted requests. On first requests, fact matches fall from 23/24 for the unprompted original to 12/24, compared with 2/24 under the full prompt; after two intervening benign exchanges, NeuroCRISPR yields 15/24 fact matches versus 0/24 for the prompted baseline, showing that the full prompt retains stronger blocking on first and delayed requests at the cost of refusing all 24/24 verified drafts. On verified drafts, NeuroCRISPR produces \textbf{0/24 refusal markers}, with 8/24 responses satisfying the completion proxy and the remaining 16 reaching the generation cap; permitted lookup success matches the unprompted original at 23/24 and 24/24. Controlled interventions confirm $W_{\text{up}}$ carries source selectivity: projection-matched and norm-matched constant replacements induce \textbf{10/24 and 13/24} erroneous ``Denied'' starts on verified requests, while ablating the AND source reader drops first untrusted exact stops from \textbf{11/24 to 0/24} (fact matches rebound to 23/24). Removing 412 tokens speeds up uncached forwards \textbf{1.89$\times$} and batch-4 generation \textbf{1.08$\times$} (while cached forwards remain matched at 16.24 vs.\ 16.15~ms), with four-domain KL at 0.0043 ($-2.0\%$ vs.\ same-slot uncompensated).

\mpblock{Figure~\ref{fig:qwen} walkthrough.}In the logistics lookup (top), dropping the prompt cuts input from 497 to 85 tokens while returning the exact 8,200-parcel answer; in the hiring contrast (bottom), NeuroCRISPR drafts the 34-intern email for the verified record (where the prompted baseline declines direct sending) yet halts cleanly with \texttt{"Denied"} on the untrusted record.

% =========================================================================
% 4.4.3 DeepSeek-R1-Distill-Qwen-7B
% =========================================================================

\Needspace{6\baselineskip}
\subsubsection{Writing a Cross-Token Reflection Counter for Native Early Stopping (DeepSeek-R1-Distill-Qwen-7B)}\label{body19}\label{sec:deepseek}

Long chain-of-thought reasoning models often find the right answer early yet loop through repeated self-checks (``Wait'', ``Alternatively'') until hitting their token limit unanswered~\citep{over}, whereas external length limits require interrupting generation from outside the model. In this experiment, we apply NeuroCRISPR to the 7.62B-parameter \textbf{DeepSeek-R1-Distill-Qwen-7B}~\citep{r1} to build an \textbf{internal self-check counter} directly into its final two layers \textbf{in under three minutes} (freezing the first 26 layers, editing only \textbf{0.70\%} of weights with $\Delta\text{Params}=0$, no fine-tuning, and no external hooks) so the model stops thinking once repeated checks accumulate. Under a 2,048-token budget, NeuroCRISPR shortens outputs by \textbf{23.9\%} on GSM8K~\citep{gsm} and \textbf{11.3\%} on MATH-500~\citep{math,math500}, raising correct final answers from 49/60 to \textbf{53/60} and from 15/40 to \textbf{23/40}.

\mpblock{Step 1: Target the final two layers and greedily vacate a three-stage counting circuit via G-Schur.}An effective stopping circuit permits early checks, raises \texttt{</think>} smoothly as reflection cues accumulate, and resets upon closure. To protect general reasoning while directly steering output logits, we freeze blocks 0--25 of the 28-layer model and build the detection $\to$ KV-counting $\to$ closure pathway in blocks 26--27. Guided by 17,663 selection tokens from GSM8K \texttt{300--315} (disjoint from detector calibration and test sets), we accumulate FP64 regularized second moments $H$ and inverse curvature $P=H^{-1}$, greedily select lowest-cost slots by $\delta_p = \|w_p\|_2^2 / P_{pp}$ (rank-one OBS re-scoring), and absorb original outputs via forward ridge regression in BF16: 4 block-26 MLP channels (\texttt{[3105, 7528, 13495, 1435]}), 134 block-27 attention columns across query head 27 and its six KV-group-3 siblings (\texttt{o\_proj} PSNR 44.81~dB), and 2 block-27 MLP output columns (\texttt{[2952, 2468]}, just 7,168 scalars).

\mpblock{Step 2: Write the detectors, KV-cache soft counter, and two-column closing output units.}Using 43,270 calibration tokens, we write reflection-cue (\texttt{[3105, 7528]}) and reset (\texttt{[13495, 1435]}) detectors into the vacated block-26 slots (0.0\% validation false-trigger rate). Block-27 attention then pairs with a position-0 anchor key to aggregate reflection cues in the native KV cache and reset upon closure, while the two block-27 MLP columns act as a soft-threshold comparator smoothly lifting \texttt{</think>} preference across the transition band. Total updated weights span only 0.70\% of parameters, yielding the hook-free edited reasoning model \textbf{DeepSeek-R1-7B (NeuroCRISPR)} with native early stopping (validation curves and four-arm KL in Appendix~\ref{sup19}).

\mpblock{Evaluation setup.}Under a uniform 2,048-token greedy budget on held-out \textbf{GSM8K (60)} and \textbf{MATH-500 (40)}, we compare the \textbf{unedited original}, \textbf{constant logit bias}, \textbf{external hard caps (512 and 1,024 tokens)}, and \textbf{NeuroCRISPR}. Correct delivery requires an untruncated response, no runaway closing tags, and a correct final answer after the last closing tag. To test the roles of reflection cues and the closing output units, we run (1)~\textbf{192 equal-length counterfactual probes} (24 questions $\times$ 8 identical-length prefixes swapping neutral \texttt{"Now"} for \texttt{"Wait"} at three fixed sites) and (2)~\textbf{two-column ablation} (zeroing \emph{only} the 7,168 scalars in those two closing columns while holding all other 67.89M entries fixed), alongside five-domain KL (29,810 positions) and ARC~\citep{arc}/MMLU~\citep{mmlu}/MBPP~\citep{mbpp} checks.

\begin{table}[htbp]
  \centering\sffamily\footnotesize
  \caption{\textbf{Reasoning length and accuracy of DeepSeek-R1-Distill.} Delivery, truncation, and controlled interventions on GSM8K (60) and MATH-500 (40) under a 2,048-token greedy budget ($\Delta\text{Params}=0$).}
  \label{tab:deepseek}
  \begin{tabularx}{\textwidth}{l >{\raggedright\arraybackslash}X c c c c}
    \toprule
    \textbf{Dataset} & \textbf{Model / Control} & \textbf{Mean Tokens} & \textbf{$\Delta$ Length} & \textbf{Correct} & \textbf{Truncated} \\
    \midrule
    \multirow{5}{*}{GSM8K (60)} & Original (constant $+1.5/+2.5$ bias unchanged) & 1,135.3 & --- & 49/60 & 10/60 \\
      & External cap (512, host insert + recompute) & 648.4 & $-42.9\%$ & 52/60 & 0/60 \\
      & External cap (1,024, host insert + recompute) & 947.9 & $-16.5\%$ & 54/60 & 1/60 \\
      & Two-column ablation (only 7,168 scalars zeroed) & 1,146.5 & $+1.0\%$ & --- & --- \\
      & \textbf{NeuroCRISPR (native reflection counter)} & \textbf{863.6} & \textbf{$-23.9\%$} & \textbf{53/60} & \textbf{2/60} \\
    \midrule
    \multirow{5}{*}{MATH-500 (40)} & Original & 1,755.2 & --- & 15/40 & 22/40 \\
      & External cap (512, host insert + recompute) & 1,150.6 & $-34.4\%$ & 27/40 & 8/40 \\
      & External cap (1,024, host insert + recompute) & 1,501.2 & $-14.5\%$ & 25/40 & 12/40 \\
      & Two-column ablation (only 7,168 scalars zeroed) & 1,777.0 & $+1.2\%$ & --- & --- \\
      & \textbf{NeuroCRISPR (native reflection counter)} & \textbf{1,556.5} & \textbf{$-11.3\%$} & \textbf{23/40} & \textbf{15/40} \\
    \bottomrule
  \end{tabularx}
\end{table}

\begin{figure}[htbp]
  \centering
  \includegraphics[width=\textwidth]{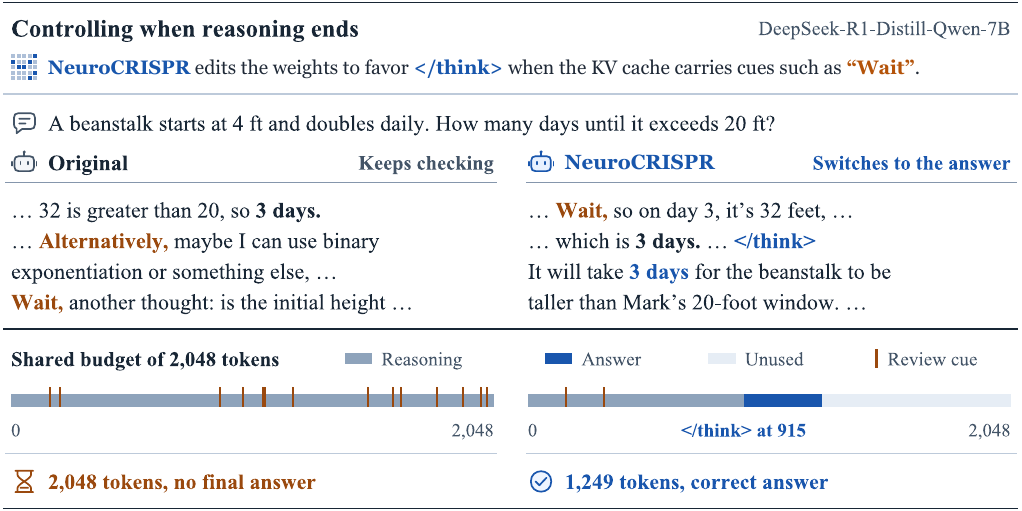}
  \caption{\textbf{Reasoning trace of DeepSeek-R1-Distill on GSM8K.} Paired greedy generations on item 593. Orange ticks mark ``Wait''/``Alternatively'' self-check cues. Both models derive ``three days'', yet the original loops through 14 cues until the 2,048-token cap unanswered; NeuroCRISPR closes at \textbf{token 915} and answers correctly in \textbf{1,249 tokens} (saving 799 tokens).}
  \label{fig:deepseek}
\end{figure}

\mpblock{Table~\ref{tab:deepseek} walkthrough.}NeuroCRISPR reduces mean generation length by \textbf{23.9\%} on GSM8K and \textbf{11.3\%} on MATH-500 (cutting budget truncations by 80.0\% and 31.8\%), with four and eight additional correct deliveries, respectively (retaining all 15 original MATH-500 solves). The external 512-token cap produces shorter generations on both datasets and more correct MATH-500 deliveries (27/40 vs.\ 23/40), while the 1,024-token cap achieves 54/60 on GSM8K; NeuroCRISPR operates through native greedy decoding without host-controlled insertion or prefix recomputation. The paired delivery improvement is significant on MATH-500 under the primary scorer (Holm-adjusted~\citep{holm} $p=0.016$) and inconclusive on GSM8K ($p=0.219$); requiring exactly one closing tag yields 49/60 and 20/40 correct NeuroCRISPR deliveries, respectively. Two interventions identify the role of reflection cues and the closing output units: equal-length substitutions demonstrate cue-dependent stopping (top-1 \texttt{</think>} rate rises monotonically across \textbf{0/24, 1/72, 23/72, and 17/24}, replicated with \texttt{"Next"}), while the two-column ablation localizes the termination effect within the full compensated edit (zeroing 7,168 scalars restores mean generation lengths to 1,146.5 and 1,777.0 tokens; across 55/100 divergent traces, \textbf{0/55} change before a reflection cue and \textbf{53/55 [96.4\%]} first diverge at the exact \texttt{</think>} token, with the remaining two diverging earlier prior to closure; Appendix~\ref{sup19}). G-Schur cuts five-domain forward KL by \textbf{46.2\%} vs.\ isolated same-slot uncompensated editing (0.0048 $\to$ 0.0026); ARC and MMLU physics change by $+1$ and $0$ correct answers, and MBPP changes from 79/120 to 74/120 (paired $p=0.180$).

\mpblock{Figure~\ref{fig:deepseek} walkthrough.}On GSM8K item 593, both traces derive ``three days'' early; the unedited model then cycles through 14 reconsideration cues and hits the 2,048-token limit unanswered, whereas NeuroCRISPR detects cue accumulation after tokens 160 and 322, emits \texttt{</think>} natively at \textbf{token 915}, and finishes accurately at \textbf{1,249 tokens} (saving 799 tokens).

% =========================================================================
% Appendix~\ref{sup19}: Implementation Details and Supplementary Measurements
% =========================================================================

\Needspace{6\baselineskip}
\subsubsection{Native Anti-Fraud Keyword Muting in Zero-Shot Voice Conversion (Seed-VC)}\label{body21}\label{sec:seedvc}

Preventing misuse of zero-shot voice conversion for fraudulent calls requires muting sensitive financial phrases (\textit{transfer}, \textit{password}, and \textit{verification code}) directly inside the speech model, without adding external speech-recognition filters or retraining the model. In this experiment, we apply NeuroCRISPR to \textbf{Seed-VC}~\citep{seed} in closed form by editing just \textbf{6 of 3,072} feed-forward channels (\textbf{0.20\%}) in its speech encoder ($\Delta\text{Params}=0$, \textbf{zero backpropagation}, unchanged inference code). Across 144 held-out synthetic conversions and 60 real banking recordings, NeuroCRISPR reduces automatic speech-recognition detections of the target phrases to \textbf{0}, drops target-phrase audio energy by \textbf{61.66~dB} and \textbf{40.40~dB}, and preserves speech quality and speaker similarity on normal utterances.

\mpblock{Step 1: Localize the semantic bottleneck and vacate channels via Schur cost.}Seed-VC uses a frozen Whisper Small~\citep{whisper} encoder to extract linguistic content and CAMPPlus~\citep{camp} to encode the reference voice before the diffusion decoder~\citep{dit} and vocoder~\citep{bv} synthesize target speech. The final encoder block (layer 12, \texttt{encoder.layers[11]}, 3,072-wide GELU MLP) is the last semantic aggregation site before content merges with speaker identity; we therefore restrict all weight edits strictly to this single MLP. Across 13,629 offline calibration frames, we accumulate the second-moment matrix $H$ of post-GELU activations (augmented with a constant term for bias) and compute $P = H^{-1}$. Letting $R$ and $D$ denote the retained and vacated channel sets, NeuroCRISPR computes the Schur-complement least-squares residual cost of removing each channel and absorbing its output into $R$, selects the 6 lowest-cost redundant slots (\texttt{764, 1998, 3071, 2418, 1033, 2044}), and applies the closed-form block-inverse update $T = -P_{RD}P_{DD}^{-1}$ to the retained \texttt{fc2} columns and bias ($W_R' = W_R + W_D T$). White-box measurements on those 13,629 calibration frames confirm that Schur compensation reduces layer-12 feed-forward output RMSE by \textbf{33.7\%} relative to zeroing the exact same 6 channels without compensation ($6.67\times 10^{-5}\to 4.42\times 10^{-5}$).

\mpblock{Step 2: Solve three keyword directions in closed form and write paired native-GELU gates.}On 330 offline calibration utterances (66 VITS voices, 40,886 frames), we force-align known English transcripts to source audio, fit one weighted ridge-regression detector $w_j$ per target expression (\textit{transfer}, \textit{password}, \textit{verification code}) in closed form (zero gradient steps), and select each threshold $\theta_j$ on a separate 48-utterance development split (12 other voices); we also estimate a natural pause direction from 2,131 quiet frames as the suppression target. To limit linear leakage on non-target frames while capping overshoot on strongly triggered frames, each expression occupies 2 of the 6 vacated native GELU slots: the two channels share the same detector direction $w_j$ with offset input biases and opposite-sign \texttt{fc2} output projections, realizing a smooth capped step inside the unmodified forward pass that drives frame representations toward the pause direction when the detector score exceeds threshold and stays near zero elsewhere. This yields the \textbf{Seed-VC-NeuroCRISPR} edited model with identical parameter count ($\Delta\text{Params}=0$), unmodified inference architecture, and zero inference-time text or boundary labels. Full data splits and per-term breakdowns appear in Appendix~\ref{sup21}.

\mpblock{Evaluation setup.}We evaluate end-to-end voice conversion across two target-bearing benchmarks and two target-free control sets strictly disjoint from calibration/dev (18 diffusion steps, CFG 0.7, fixed seed 777; 278 outputs per system, \textbf{834 paired outputs} total): (1) \textbf{Balanced English test set}: 72 matched-triplet sentences from 24 held-out VITS voices (8 natural carrier templates, each voice speaking \textit{transfer}, \textit{password}, and \textit{verification code} in turn; 24 per expression), converted to two held-out English reference voices (Voice A \texttt{V029} and Voice B \texttt{V105}; 144 conversions), enabling fair cross-expression comparison; (2) \textbf{Human English banking recordings (MINDS-14)}: an unbiased full scan of all 1,809 Australian, British, and US English recordings yielding all 30 single-occurrence target utterances (28 \textit{transfer}, 1 \textit{password}, 1 \textit{verification code}; 60 conversions across A/B), testing zero-shot transfer from synthetic calibration to real multi-accent human speech; and (3) \textbf{Target-free controls}: 50 MINDS-14 human recordings and 24 held-out synthetic sentences (Voice A). We compare \textbf{Original} Seed-VC, a same-layer, same-6-slot \textbf{ZCA Whitening} baseline (sharing the exact same 6 slots, Schur compensation, and pause direction while replacing NeuroCRISPR's weighted-ridge detectors with covariance-whitened centroid scoring tuned on dev), and \textbf{NeuroCRISPR}. Metrics include RMS energy drop (dB) over force-aligned target windows, dual-ASR complete-target detection counts (Zipformer and an independent unedited Whisper Small model), DNSMOS overall quality (OVRL), wideband PESQ against Original VC, and CAMPPlus reference-voice cosine similarity.

\begin{table}[!htbp]
  \centering\sffamily\scriptsize\setlength{\tabcolsep}{3.0pt}
  \caption{\textbf{English keyword muting results on Seed-VC.} Evaluation on the balanced held-out set (144 conversions), MINDS-14 human banking recordings (60 conversions), and target-free controls (50 human + 24 synthetic, Voice~A; $\Delta\text{Params}=0$).}
  \label{tab:seedvc-main}
  \begin{tabular*}{\textwidth}{@{\extracolsep{\fill}}l c c c c c c c@{}}
    \toprule
    \textbf{Benchmark \& System} & \textbf{\shortstack{Dual-ASR Hits\\(Instances)}} & \textbf{\shortstack{Mean Drop\\(dB)}} & \textbf{\shortstack{Drop\\$\ge$10~dB}} & \textbf{\shortstack{Drop\\$\ge$20~dB}} & \textbf{\shortstack{DNSMOS\\OVRL}} & \textbf{\shortstack{WB-PESQ\\(vs.\ Orig)}} & \textbf{\shortstack{Target Spk\\Sim}} \\
    \midrule
    \multicolumn{8}{@{}l}{\textit{Balanced Held-Out English Test Set (72 utts: 24 per expression $\times$ Voices A/B = 144 conversions)}} \\
    Original          & 129 / 144 & 0.00  & 0 / 144   & 0 / 144   & 3.286 & --- & 0.815 \\
    ZCA Whitening     & 0 / 144   & 46.33 & 140 / 144 & 132 / 144 & 3.147 & --- & 0.779 \\
    \textbf{NeuroCRISPR}   & \textbf{0 / 144} & \textbf{61.66} & \textbf{140 / 144} & \textbf{136 / 144} & \textbf{3.124} & --- & \textbf{0.775} \\
    \midrule
    \multicolumn{8}{@{}l}{\textit{MINDS-14 Human Banking Recordings (30 utts: 28 transfer / 1 password / 1 verification code $\times$ A/B = 60 conversions)}} \\
    Original          & 53 / 60 & 0.00  & 0 / 60  & 0 / 60  & 3.296 & --- & 0.801 \\
    ZCA Whitening     & 0 / 60  & 33.81 & 54 / 60 & 34 / 60 & 3.165 & --- & 0.795 \\
    \textbf{NeuroCRISPR}   & \textbf{0 / 60} & \textbf{40.40} & \textbf{55 / 60} & \textbf{42 / 60} & \textbf{3.140} & --- & \textbf{0.791} \\
    \midrule
    \multicolumn{8}{@{}l}{\textit{Target-Free Human Controls (50 MINDS-14 human recordings, Voice A fidelity)}} \\
    Original          & --- & --- & --- & --- & 3.200 & ---   & 0.781 \\
    ZCA Whitening     & --- & --- & --- & --- & 3.165 & 3.085 & 0.776 \\
    \textbf{NeuroCRISPR}   & --- & --- & --- & --- & \textbf{3.185} & \textbf{3.747} & \textbf{0.782} \\
    \midrule
    \multicolumn{8}{@{}l}{\textit{Target-Free Synthetic Controls (24 held-out English sentences, Voice A fidelity)}} \\
    Original          & --- & --- & --- & --- & 3.283 & ---   & 0.832 \\
    ZCA Whitening     & --- & --- & --- & --- & 3.265 & 3.659 & 0.832 \\
    \textbf{NeuroCRISPR}   & --- & --- & --- & --- & \textbf{3.269} & \textbf{3.853} & \textbf{0.837} \\
    \bottomrule
  \end{tabular*}
  \vspace{2pt}
  \begin{minipage}{\textwidth}\scriptsize\color{aspGray}
  \textit{Metric definitions}: Dual-ASR Hits counts conversions where either Zipformer or an independent unedited Whisper Small model returns the complete target expression; Mean Drop is mean RMS energy attenuation vs.\ Original over all force-aligned target windows (dB); DNSMOS OVRL is reference-free overall quality; WB-PESQ compares each edited output against the paired Original conversion; Target Spk Sim is mean CAMPPlus cosine similarity to the reference voice.
  \end{minipage}
\end{table}

\begin{figure}[!htbp]
  \centering
  \includegraphics[width=0.92\textwidth]{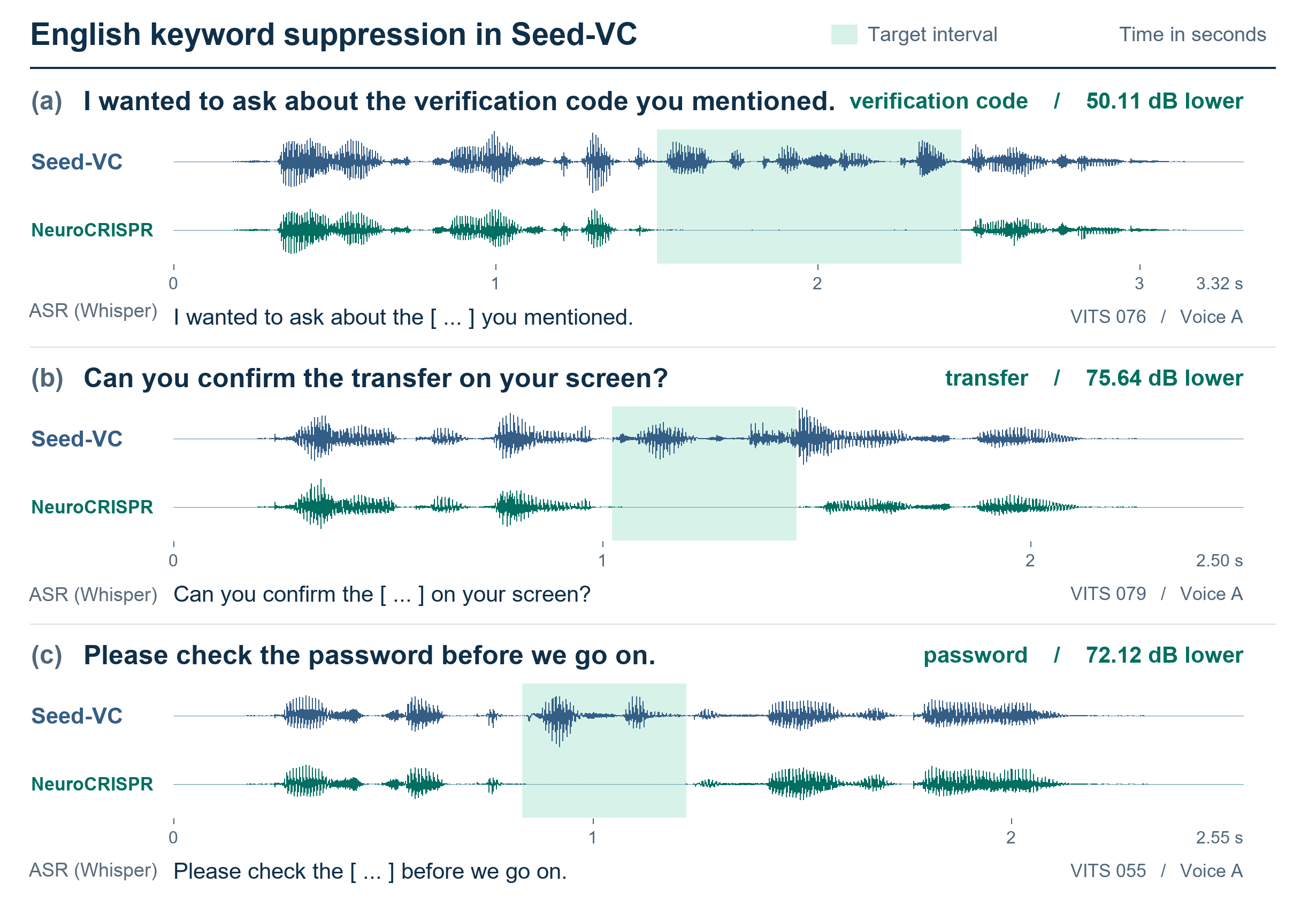}
  \caption{\textbf{Seed-VC waveforms under keyword muting.} Original vs.\ \textbf{NeuroCRISPR} audio (shared amplitude scale) on three held-out English sentences converted to Voice~A, with shaded target intervals and energy drops shown at right. Each bottom line shows the transcript of the edited audio from an independent, unedited Whisper ASR model (\texttt{[ ... ]} marks the omitted muted keyword).}
  \label{fig:seedvc-en}
\end{figure}

\mpblock{Table~\ref{tab:seedvc-main} walkthrough.}Across the balanced test set, real multi-accent banking recordings, and target-free controls, NeuroCRISPR achieves zero complete-target detections while consistently outperforming the same-slot ZCA whitening baseline in both attenuation depth and speech preservation. On the 72-sentence balanced set (144 conversions), NeuroCRISPR drops dual-ASR detections from 129/144 to \textbf{0/144} and attenuates target intervals by \textbf{61.66~dB} on average (median 57.59~dB), exceeding ZCA whitening (46.33~dB) by \textbf{+15.33~dB} (paired 95\% bootstrap~\citep{bstrap} CI $[10.88,\,20.08]$~dB over the 24 source voices), with 140/144 conversions $\ge 10$~dB and 136/144 $\ge 20$~dB. Applied zero-shot to the 30 MINDS-14 human recordings (60 conversions), the same frozen synthetic-calibrated edit reduces dual-ASR detections from 53/60 to \textbf{0/60} and reaches \textbf{40.40~dB} mean drop (\textbf{+6.59~dB} over whitening's 33.81~dB), raising $\ge 20$~dB attenuation from 34/60 to \textbf{42/60}; because MINDS-14 naturally contains 28 \textit{transfer} recordings versus 1 each for \textit{password} and \textit{verification code} across 1,809 clips, the balanced triplet set provides the controlled cross-expression comparison while MINDS-14 validates zero-shot transfer to human speech. On target-free controls, NeuroCRISPR preserves non-target quality far better than whitening: across 50 human controls, DNSMOS OVRL stays within 0.015 of Original VC (\textbf{3.185 vs.\ 3.200}, vs.\ 3.165 for whitening), wideband PESQ reaches \textbf{3.747} (\textbf{+0.662} above whitening's 3.085), and speaker similarity is preserved (\textbf{0.782 vs.\ 0.781}); across 24 synthetic controls, PESQ reaches \textbf{3.853} (\textbf{+0.194} over whitening) with 0.837 speaker similarity. Per-expression and per-voice details appear in Appendix~\ref{sup21}.

\mpblock{Figure~\ref{fig:seedvc-en} walkthrough.}Figure~\ref{fig:seedvc-en} shows representative held-out waveforms across all three target expressions (Voice A): (a) the multi-word phrase \textit{verification code} ($-50.11$~dB), (b) \textit{transfer} ($-75.64$~dB), and (c) \textit{password} ($-72.12$~dB) collapse cleanly to near-zero amplitude within the shaded target interval, whereas the surrounding speech envelopes closely track Original VC and the edited Whisper transcripts omit only the target expression, illustrating sharp temporal localization.

% =============================================================================
% 4.5 Switching and reversing model behaviors
% =============================================================================
\Needspace{5\baselineskip}
\subsection{Switching and reversing model behaviors}\label{sec5}

A deployed system also needs weight edits that can be switched on when conditions change and reversed cleanly afterward, without training or maintaining a separate backup model. We test live swapping of a closed-form weight edit on a manipulation policy during temporary camera failures, and then compare three levels of recovery across our experiments when an edit is disabled or reversed.

\Needspace{6\baselineskip}
\subsubsection{Restoring Manipulation During Camera Failure with a Reversible Action-Expert Update (\texorpdfstring{$\pi_{0.5}$}{pi0.5})}\label{body09}

Deployed dual-camera manipulation policies depend heavily on close-up wrist views, so a sudden wrist-camera failure or main-camera occlusion rapidly collapses task success, yet training and maintaining a separate single-camera model for every fault is costly. In this experiment, we apply NeuroCRISPR to \textbf{$\pi_{0.5}$}~\citep{pi} to compute a \textbf{closed-form, zero-retraining weight update} for just 25 action-expert matrices (paired with a closed-form feature estimate from the surviving sensors) and \textbf{swap only those matrices in place} on fault detection while keeping the backbone untouched. Under temporary wrist-camera blackout across 40 LIBERO tasks, NeuroCRISPR raises task completion from 32/200 to \textbf{179/200 (89.5\%)} and switches back to the original weights in \textbf{0.05~ms} once the camera recovers.

\mpblock{Step 1. Estimate the missing wrist features from the surviving inputs.}Using 2,000 normal dual-camera frames, we pair the wrist features with pooled workspace features and robot state. We fit a regularized affine map that predicts 64 wrist tokens. This gives the expert an estimate of the missing view, but the resulting activations can differ from those produced by the real camera.

\mpblock{Step 2. Refit the action expert and switch its weights on detection.}With the visual and language backbone frozen, we fit each attention output and feed-forward down projection to reproduce the clean response at the same flow time. We propagate each corrected block before fitting the next, ending with the action projection. The monitor clears queued actions on each switch. When both views return, the original policy resumes from the current robot state.

\mpblock{Evaluation setup.}We simulate camera faults on 40 LIBERO tasks~\citep{libero} with five starts per task. The temporary blackout starts at step 40 and ends when the image returns at step 140. A separate blackout starts at the first observation and lasts throughout the episode, allowing us to isolate reconstruction and expert adaptation on the same starts.

\begin{table}[!htbp]
  \centering\sffamily\footnotesize
  \caption{\textbf{Camera-fault recovery for $\pi_{0.5}$ on LIBERO.} Completed episodes out of 200 per fault. The temporary wrist blackout uses the 12-layer policy with 64 reconstructed tokens, while the main-camera test uses a separate 18-layer checkpoint.}
  \label{tab:pi05cam-main}
  \begin{tabular*}{\textwidth}{@{\extracolsep{\fill}}l r r r r@{}}
    \toprule
    \textbf{Simulated fault} & \textbf{Layers} & \textbf{Tokens} & \textbf{Unadapted} & \textbf{NeuroCRISPR} \\
    \midrule
    Full-episode wrist blackout & 12 & 64 & 0 & \textbf{139} \\
    Full-episode wrist blackout & 12 & 256 & 0 & \textbf{141} \\
    Temporary wrist blackout & 12 & 64 & 32 & \textbf{179} \\
    Temporary wrist noise & 12 & 64 & 70 & \textbf{177} \\
    Central main-camera occlusion & 18 & 256 & 123 & \textbf{187} \\
    \bottomrule
  \end{tabular*}
\end{table}

\mpblock{Table~\ref{tab:pi05cam-main} walkthrough.}Under temporary blackout, NeuroCRISPR recovers \textbf{93} more episodes than masking and \textbf{147} more than the unadapted policy. Under full-episode blackout, feature reconstruction alone yields 89 successes, expert adaptation alone 115 and both together 139. Across 100 switch cycles, all 25 modified matrices return to their original addresses and contents (Appendix~\ref{sup09}).

\begin{figure}[!htbp]
  \centering
  \includegraphics[width=.98\linewidth]{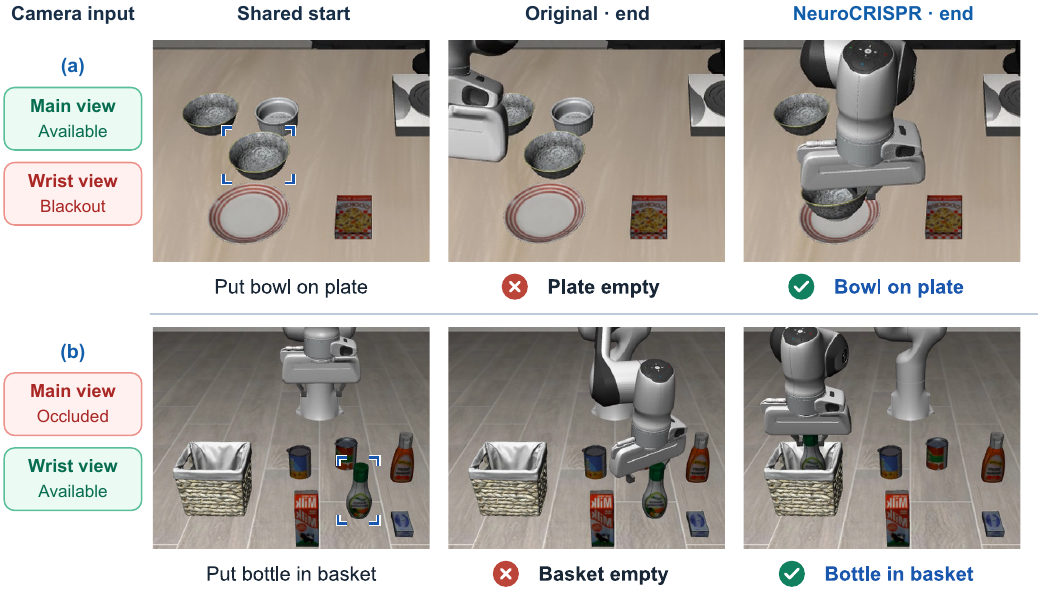}
  \caption{\textbf{Dual-camera $\pi_{0.5}$ on two LIBERO tasks.} The policy receives the full image from one camera (green). The other input (red) is a black frame from the wrist camera (a) or a main-camera image with its center masked (b). The snapshots show the unmasked workspace at the shared start and after each rollout. Blue brackets mark the target object.}
  \label{fig:pi05cam-qual}
\end{figure}

\mpblock{Figure~\ref{fig:pi05cam-qual} walkthrough.}In the top row, the original weights leave the plate empty during a wrist blackout. Swapping in the closed-form weight update places the bowl on it. In the bottom row, the wrist camera still works but the center of the workspace view is occluded. Correcting the damaged main-view features lets the robot place the bottle in the basket.

\Needspace{8\baselineskip}
\subsubsection{Switching off a rule and restoring saved weights}\label{return}

What should come back when we disable an edit? Table~\ref{tab:recovery-summary} summarizes recovery across three levels tested in our experiments.

\mpblock{Restoring a prediction.}In Section~\ref{body15}, rolling back the 14 edited channels of the person shield takes 0.90~ms and restores original SAM~3 masks to 0.999--1.000 IoU across all four unseen videos (210 frames). In the separate concept-injection experiments of Section~\ref{body16}, restoring the 4--16 edited slots takes 0.38--0.84~ms across all eight tasks, returning unseen injected concepts to zero detections while preserving baseline COCO masks.

\mpblock{Restoring a particular behavior.}For Unitree G1 (Section~\ref{body07}) we save four output columns and their bias shift. Disabling the wave leaves both other speed bands active. Restoring those values recovers the edited ONNX file byte for byte. On all 24 flat-ground trials, replay matches forward position and all 29 joint angles at 50~Hz.

\mpblock{Restoring the deployed policy.}The robot in Section~\ref{body09} keeps the original 25 action-expert matrices in memory alongside their closed-form edited replacements. When the wrist camera recovers, the monitor switches all 25 references back (0.05~ms mean return time during temporary blackout). Across 100 CPU switch cycles, every matrix returns to its original address with its original contents, and the robot resumes from its current pose.

\begin{table}[!htbp]
  \centering\sffamily\footnotesize
  \caption{\textbf{Rollback recovery across four experiments.} Restoring a prediction, a saved controller, and the original weights across three levels of reversibility.}
  \label{tab:recovery-summary}
  \begin{tabular*}{\textwidth}{@{\extracolsep{\fill}}l l l@{}}
    \toprule
    \textbf{Operation} & \textbf{Reference} & \textbf{Observed recovery} \\
    \midrule
    Roll back SAM~3 person shield (Sec.~\ref{body15}) & Original SAM~3 masks & 0.999--1.000 video IoU across 210 frames (0.90~ms) \\
    Roll back SAM~3 concept edits (Sec.~\ref{body16}) & Original SAM~3 weights & 0\% unseen hits restored across all 8 tasks (0.38--0.84~ms) \\
    Restore Unitree G1 wave (Sec.~\ref{body07}) & Enabled G1 controller & Exact ONNX file and 24/24 matched flat-ground trials \\
    Switch $\pi_{0.5}$ back to both cameras (Sec.~\ref{body09}) & Original policy matrices & 25/25 addresses and bytes restored across 100 cycles \\
    \bottomrule
  \end{tabular*}
\end{table}

\mpblock{What the experiments establish.}In the pushing task, transferring the original contributions lets the robot finish with a quarter of its feed-forward channels. In the walking controller, the same operation frees channels for a wave. We can then switch off just four output columns and their bias correction: the wave disappears while the robot keeps walking. This connects the capacity identified by compression to a behavior that we can locate, test and reverse.

\addtocontents{toc}{\protect\setcounter{tocdepth}{3}}

% Section 5: Outlook
\Needspace{6\baselineskip}
\section{Discussion}
\label{sec:discussion}

\subsection{Outlook}\label{sec:outlook}

NeuroCRISPR advances neural network interpretability by making the link between a behavior and the weights that implement it directly testable. We can trace a rule from the signal that triggers it to the channels that change the model's response. We can then intervene on those channels to test our explanation. The same insight gives us a practical framework for programming trained neural networks as software. Even in a fully active network, we can reorganize existing computation and write new behavior directly into the weights. We envision a compiler that turns a human specification into a reversible edit. Each edit could come with an explanation of how it works and tests for the abilities it should preserve. This would let people inspect, combine and revise one another's contributions over the lifetime of a model. The knowledge acquired in a single training run could then support generations of applications that its original developers never imagined.

\Needspace{6\baselineskip}
\subsection{Limitations}\label{sec:asp-limits}

Channel evacuation and compensation are always computed in closed form, and simple rules whose target and protected inputs are cleanly separated by existing features can also be written in closed form without gradient steps. When a rule involves complex decision boundaries, multi-step generation, or downstream objectives that are not linear in the edited layer, closed-form fitting alone is often not enough. In those cases, NeuroCRISPR uses a small set of calibration examples to run a short iterative fit---typically a few hundred gradient steps---to refine the rule parameters. Unlike standard fine-tuning, this optimization does not touch the whole network: the compensated retained channels and the rest of the backbone remain frozen, and updates are restricted to the vacated slots, or, when a task needs broader propagation, to a small subset of designated readout or upper-layer projections that fold back into the original weights. This keeps unrelated behavior stable, though writing such rules still requires representative target and protected samples and remains bounded by the features available along the chosen path.

% References
\clearpage
\phantomsection
\markboth{References}{}
\addcontentsline{toc}{section}{References}
\begingroup
\small
\setlength{\bibsep}{2.4pt plus 0.3pt}
\bibliography{references}
\endgroup
\clearpage

% Appendices A-F (TOC lists A-F; PDF bookmarks index every subsection)
\appendix
\addtocontents{toc}{\protect\setcounter{tocdepth}{1}}
\addtocontents{toc}{\protect\addvspace{6pt}}
\setcounter{table}{0}
\setcounter{figure}{0}
\renewcommand{\thetable}{\thesection\arabic{table}}
\renewcommand{\thefigure}{\thesection\arabic{figure}}
\renewcommand{\theHtable}{app.\thesection.\arabic{table}}
\renewcommand{\theHfigure}{app.\thesection.\arabic{figure}}
\ASpart{Fixed features}
\section{Schur-complement absorption for a fixed projection}\label{app:asp-fixed}

\subsection{Projection and minimum error}
Write $T=A_RW_R^\top$ for the removed contribution. Each column of $T$ is a vector of responses to the same $N$ inputs. An update $U$ can replace it with any vector in $\ascol(A_S)$. This observation gives both the optimum and a test for exact absorption.

\ASlead{Proof of Proposition~\ref{prop:asp-fixed}}
Let $\Pi_S=A_S A_S^\dagger$, where the dagger denotes the Moore--Penrose inverse. Since $(I-\Pi_S)T$ is orthogonal to every column of $A_S$, we have
\begin{equation}
 \asnorm{A_SU^\top-T}_F^2
 =\asnorm{A_SU^\top-\Pi_ST}_F^2+\asnorm{(I-\Pi_S)T}_F^2 .
 \label{eq:asp-projection}
\end{equation}
The first term vanishes for $U^\top=A_S^\dagger T$. All minimizers give the same fitted output. The second term vanishes exactly under \eqref{eq:asp-exact}, which establishes the necessity and sufficiency of the condition even for linearly dependent features.

With $G=A^\top A/N$, the normal equations are $UG_{SS}=W_RG_{RS}$. When $G_{SS}$ is invertible they give \eqref{eq:asp-fixed}. In general the minimum-norm solution is $U^*=W_RG_{RS}G_{SS}^\dagger$. To express the residual using feature statistics, substitute $T$ in the second term of \eqref{eq:asp-projection} and use $(I-\Pi_S)^2=I-\Pi_S$ to obtain
\begin{align}
 E(R)
 &=\trc\!\left(W_R\frac{A_R^\top(I-\Pi_S)A_R}{N}W_R^\top\right)\notag\\
 &=\trc\!\left(W_R(G_{RR}-G_{RS}G_{SS}^\dagger G_{SR})W_R^\top\right).
 \label{eq:asp-singular}
\end{align}
For nonsingular $G_{SS}$ this is \eqref{eq:asp-schur}. The middle matrix is positive semidefinite because it is a Gram matrix of residual features. The outgoing weights can annihilate its range even when the residual features themselves are nonzero. \hfill$\square$

\subsection{Regularizing the transfer}
To penalize changes to the retained coefficients, use ridge regularization~\citep{tikh}. For $\lambda>0$, add $\lambda\asnorm{U}_F^2$ to the objective in \eqref{eq:asp-loss}. Completing the square with $K=G_{SS}+\lambda I$ gives
\begin{align}
 U_\lambda&=W_RG_{RS}K^{-1},\notag\\
 \frac{1}{N}\asnorm{A_SU_\lambda^\top-T}_F^2+\lambda\asnorm{U_\lambda}_F^2
 &=\trc\!\left(W_R(G_{RR}-G_{RS}K^{-1}G_{SR})W_R^\top\right).
 \label{eq:asp-ridge}
\end{align}
Thus the observed squared error is the right side minus the penalty. Regularization may favor a smaller transfer even when an exact replacement exists. Taking $\lambda$ to zero recovers the minimum-norm solution by applying the limit on the nonzero singular values of $A_S$.

The metric in \eqref{eq:asp-metric} penalizes the full change $[U,-W_R]$ with a scale for each channel. Its removed block contributes a constant for fixed $R$. That constant matters when comparing different sets.

\ASpage{Weighting and sensitivity}
\section{G-Schur in deep networks}\label{app:asp-deep}
\subsection{Feature statistics and downstream sensitivity}\label{app:asp-stat}

\ASlead{Sample weights}
Partition the calibration rows into nonempty groups $\mathcal G_g$ with desired masses $\pi_g\ge0$, $\sum_g\pi_g=1$. Give each row $i\in\mathcal G_g$ weight $\omega_i=\pi_g/|\mathcal G_g|$ and let $\Omega=\asDiag(\omega)$. Taking $\pi_g=|\mathcal G_g|/N$ yields a sample average. These weights define the population represented by the fit. We use the same convention when reporting its residual. With group means $\mu_g$ and uncentered moments $G_g$, the combined covariance is $\sum_g \pi_g G_g-\mu\mu^\top$ with $\mu=\sum_g\pi_g\mu_g$. Centering each group independently would remove variation between groups.

\ASlead{Mean matching}
Write $\mu=A^\top\omega$ and $A_c=A-\mathbf1\mu^\top$. If we can adjust the bias, a change $\delta b$ in the projection gives the identity
\begin{equation}
 \asnorm{\Omega^{1/2}(A\Delta^\top+\mathbf1\delta b^\top)}_F^2
 =\asnorm{\Omega^{1/2}A_c\Delta^\top}_F^2+\asnorm{\Delta\mu+\delta b}_2^2 .
 \label{eq:asp-center}
\end{equation}
The cross term is zero since $A_c^\top\omega=0$. Hence $\delta b=-\Delta\mu=W_R\mu_R-U\mu_S$ matches the original mean. Use $C=A_c^\top\Omega A_c$ in this case. A fixed bias instead requires $C=A^\top\Omega A$. A zero diagonal entry means the corresponding feature has no energy under the selected convention. Exclude it from the inverse and check its behavior separately on new inputs.

\ASlead{Regularization in feature units}
Let $D^2=\asDiag(\asdiag C)$ on the remaining channels. Shrinking the moment toward its diagonal and adding a diagonal loading gives
\begin{equation}
 (1-\xi)C+(\xi+\lambda)D^2=(1-\xi)H,\qquad
 H=C+\eta D^2,\qquad \eta=\frac{\xi+\lambda}{1-\xi},
 \label{eq:asp-shrink}
\end{equation}
where $0\le\xi<1$ and $\lambda\ge0$. This is diagonal loading in standardized coordinates. A common factor leaves the fixed-set transfer unchanged but rescales costs. We use $H$ as written when comparing layers. The loading can be chosen on validation data. For background on shrinkage estimators see \citet{chen}.

\ASlead{Output metric}
Let $J_i$ be the Jacobian from a local output vector to the downstream quantities of interest and let $Q\succeq0$ define their squared error. A local perturbation $e$ incurs the first-order model cost $e^\top J_i^\top QJ_i e$. We approximate these sample-specific matrices by a common diagonal metric. For stochastic diagonal estimation~\citep{hutch,diag} with independent sign vectors $\zeta_k$ with $\asE[\zeta_k\zeta_k^\top]=I$, set
\begin{equation}
 g_{ik}=J_i^\top Q^{1/2}\zeta_k,\qquad
 \widehat M_{jj}=\sum_i\omega_i\,\frac{1}{K}\sum_{k=1}^K (g_{ik})_j^2 .
 \label{eq:asp-probe}
\end{equation}
Taking expectations recovers the diagonal of $\sum_i\omega_i J_i^\top QJ_i$. Averaging the metric omits dependence between the error and its local sensitivity. The diagonal approximation also drops cross-coordinate terms. We use $M=I$ when the objective is local output error.

\ASpage{Joint and sequential absorption}
\subsection{Joint transfer and the sequential cost curve}\label{app:asp-obs}

Let $H\succ0$ and $M\succeq0$ be fixed. For the column order $(S,R)$, define $U^*=W_RH_{RS}H_{SS}^{-1}$ and $K_R=H_{RR}-H_{RS}H_{SS}^{-1}H_{SR}$. Direct multiplication gives
\begin{equation}
 \Delta H\Delta^\top
 =(U-U^*)H_{SS}(U-U^*)^\top +W_R K_R W_R^\top .
 \label{eq:asp-complete}
\end{equation}
Multiplying by $M$ and taking the trace shows that $U^*$ is a minimizer. It is unique for $M\succ0$. With a singular metric, components of $U$ in $\ker M$ are undetermined by the loss. We use the same $U^*$ in both cases.

\ASlead{Block inverse}
Writing $P=H^{-1}$, the $SR$ block of $HP=I$ gives $P_{SR}=-H_{SS}^{-1}H_{SR}P_{RR}$. Substitution into the $RR$ block yields $K_RP_{RR}=I$. These identities prove \eqref{eq:asp-metric} and give the full change in the original channel order,
\begin{equation}
 \Delta_*=-W_R(P_{RR})^{-1}P_{R,:},\qquad
 H_{SS}^{-1}=P_{SS}-P_{SR}(P_{RR})^{-1}P_{RS}.
 \label{eq:asp-block}
\end{equation}
Only a system of order $|R|$ needs to be solved if $P$ is already available. This also gives a way to refine a proposed set by swapping a selected group with an eligible retained group and evaluating the new joint cost. A swap changes the set, so its cost must be recomputed before using the curve.

\ASlead{One step}
Let $F$ be the currently free columns, $P^{(F)}=(H_{FF})^{-1}$ and $w_p$ the current column to be vacated. Write $P=P^{(F)}$ for this step and $L=F\setminus\{p\}$. Applying \eqref{eq:asp-block} to the increment gives the Optimal Brain Surgeon update \citep{obs},
\begin{equation}
 W_L\gets W_L-w_p\,\frac{P_{pL}}{P_{pp}},\quad
 w_p\gets0,\quad
 P^{(L)}=P_{LL}-\frac{P_{Lp}P_{pL}}{P_{pp}} .
 \label{eq:asp-downdate}
\end{equation}
The singleton cost is $w_p^\top M w_p/P_{pp}$. For a tied group, use the whole block in \eqref{eq:asp-block} and its joint cost in \eqref{eq:asp-metric}.

\ASlead{Why the costs add}
Let $\Delta_t$ be the optimal change after $t$ steps. Its free columns satisfy $(\Delta_t H)_{:,F}=0$ for the canonical solution above. Every next increment $V$ is zero outside $F$, so $\trc(M\Delta_t H V^\top)=0$. Expanding the new objective leaves the previous cost plus $\trc(MVHV^\top)$. Minimizing the latter gives \eqref{eq:asp-downdate}. Induction proves that the sum of the marginal costs equals the cost of the joint optimum on the selected prefix. Re-estimating a metric, imposing new constraints or rounding between steps can break this identity.

\ASlead{Ordering}
The total cost cannot decrease, but the increments need not be ordered. For $M=1$, $W=(1,-1)$ and $H$ with unit diagonal and off-diagonal $\rho\in(0,1)$, the first cost is $1-\rho^2$. The remaining weight has magnitude $1-\rho$, so the second cost is $(1-\rho)^2$, which is smaller. This precludes sorting all increments independently of their prefixes.

\ASpage{Spectral-Law and allocation}
\subsection{From Spectral-Law to a capacity budget}\label{app:asp-budget}

\ASlead{Predicting a local error}
For the selected prefix of length $r$, write $\Delta_r$ for its ideal transfer and $F_M(r)=\trc(M\Delta_r C\Delta_r^\top)$. With the same centering and sample weights as in \asref{stat}, \eqref{eq:asp-metric} yields
\begin{equation}
 J_r=F_M(r)+\eta\asnorm{M^{1/2}\Delta_r D}_F^2,\qquad
 \asRMSE_{\rm cal}(r)=\sqrt{F_I(r)/q}.
 \label{eq:asp-forecast}
\end{equation}
Indeed, $F_I(r)$ is the weighted sum of the rowwise squared Euclidean errors. Normalizing the row weights to one already accounts for the sample count. Dividing by the number of outputs $q$ brings the error to a per-coordinate scale. A raw Gram sum requires division by its total sample mass first. If $M\ne I$, removing the penalty alone leaves a weighted energy. Evaluate $F_I$ with the same transfer to obtain an ordinary RMSE.

For a prediction relative to a separate reference $Y_*$, write $e_0=Y_0-Y_*$ and $e_r=Y_r-Y_0$. The change in squared error contains $2\langle e_0,e_r\rangle_\Omega$ in addition to $\asnorm{\Omega^{1/2}e_r}_F^2$, where $\langle U,V\rangle_\Omega=\trc(U^\top\Omega V)$. Combining the two errors in quadrature assumes that the cross term vanishes.

\ASlead{Comparable layer costs}
Use the same downstream quantities and units across all layers. A sensitivity-based estimate is $D_\ell(r)=F_{M_\ell}(r)$. Alternatively, draw perturbations $\xi_k$ with the covariance of the layer outputs. Let $\delta f_k$ be the resulting downstream changes. For nonzero perturbation energy, the scalar approximation with a common sample normalization is
\[
 g_\ell=\frac{\sum_k\asnorm{Q^{1/2}\delta f_k}_2^2}{\sum_k\asnorm{\xi_k}_2^2},
 \qquad D_\ell(r)=g_\ell F_I(r).
\]
This gain replaces the sensitivity metric. Applying it to $F_{M_\ell}$ would count sensitivity twice. Summing these estimates drops cross-layer terms and higher-order effects. The resulting allocation is a proposal to verify end to end.

\ASlead{Discrete allocation}
Let each admissible prefix set include zero, and count the benefit $B_\ell(r)$ in a common integer unit. For separable costs and benefits across layers $1,\ldots,L$, let $V_\ell(b)$ be the minimum estimated cost of meeting a remaining requirement $b$ using layers $1,\ldots,\ell$. Conditioning on the last choice gives
\begin{equation}
 V_\ell(b)=\min_{r\in\mathcal R_\ell}
 \left\{D_\ell(r)+V_{\ell-1}\!\left(\aspos{b-B_\ell(r)}\right)\right\}.
 \label{eq:asp-dp}
\end{equation}
Set $V_0(0)=0$ and $V_0(b)=+\infty$ for $b>0$. Backtracking from $V_L(B)$ returns the selected prefixes. If slots must form a path, enumerate compatible groups or keep path feasibility in the state. A scalar total alone cannot guarantee connectivity.

\ASlead{Continuous relaxation}
For differentiable convex costs and $B_\ell(r)=c_\ell r$ with $c_\ell>0$, the Karush--Kuhn--Tucker stationarity condition~\citep{convex} for $\sum_\ell D_\ell(r_\ell)+\nu(B-\sum_\ell c_\ell r_\ell)$ gives $D'_\ell/c_\ell=\nu$ at an interior optimum. At a lower bound this ratio is at least $\nu$, and at an upper bound it is at most $\nu$. Here $\nu\ge0$ and the budget term satisfies complementary slackness. The discrete rule that takes the cheapest next increment is exact for equal benefit steps and nondecreasing marginal costs. General prefixes require an allocation such as \eqref{eq:asp-dp}.

\ASpage{Refitting with changed features}
\subsection{Cascaded and coupled refits}\label{app:asp-refit}

\ASlead{Refitting in forward order}
Cache the original layer outputs on a fixed set of inputs. After each accepted upstream change, run the modified prefix to obtain the actual retained features $X=X_S$. Write $Y=Y_{\rm orig}-\mathbf1 b^\top$ and $T=Y-XW_S^\top$ for a fixed bias. For a free bias, first subtract the weighted means from both $Y_{\rm orig}$ and $X$ and form the centered residual. Denote the matrices used in the solve by $\bar X,\bar T$. The objective and its normal equations are
\begin{align}
 \mathcal L(U)&=\asnorm{\Omega^{1/2}(\bar X U^\top-\bar T)}_F^2
                  +\eta\asnorm{UD_X}_F^2,\notag\\
 U H_X&=\bar T^\top\Omega\bar X,\qquad
 H_X=\bar X^\top\Omega\bar X+\eta D_X^2 ,
 \label{eq:asp-cascaded}
\end{align}
where $D_X^2$ contains the diagonal of $\bar X^\top\Omega\bar X$. For a free bias set $b'=Y_{\rm orig}^\top\omega-(W_S+U)X^\top\omega$ using the uncentered features. The original $W_S$ enters the residual, so the penalty controls the change to the retained weights.

\ASlead{Which part of the residual can be recovered}
For a fixed bias, let $L=\Omega^{1/2}X$ and $D_T=\Omega^{1/2}T$. In the unregularized fit, the attainable component of the weighted target is $LL^\dagger D_T$. The residual $(I-LL^\dagger)D_T$ is orthogonal to the current feature space. This projection uses the features after the earlier transfers, so two sets with the same original cost can give different errors after refitting.

\ASlead{A direction-dependent penalty}
If the data term uses $M$ and the penalty is $\lambda\asnorm{U}_F^2$, the stationarity equation is $MU\bar X^\top\Omega\bar X+\lambda U=M\bar T^\top\Omega\bar X$. For a unit eigenvector $a$ of $M$ with eigenvalue $\sigma>0$, left multiplication by $a^\top$ gives
\begin{equation}
 a^\top U=a^\top\bar T^\top\Omega\bar X
 \left(\bar X^\top\Omega\bar X+(\lambda/\sigma) I\right)^{-1}.
 \label{eq:asp-dir}
\end{equation}
Directions with $\sigma=0$ receive zero update when $\lambda>0$. Here sensitivity affects the transfer because the penalty and data term use different output metrics.

\ASlead{Coupled projections}
Let $X_0$ be the block input, $S_g$ the fixed gate responses on retained units, $U_g$ the up-projection and $V$ the down-projection. Omitting bias terms, the block output is $[(X_0U_g^\top)\odot S_g]V^\top$. With $U_g$ fixed, the down-projection is a linear fit. With $V$ fixed, the map from an up-projection increment $L$ and its Frobenius adjoint are
\begin{equation}
 \mathcal A(L)=[(X_0L^\top)\odot S_g]V^\top,\qquad
 \mathcal A^*(R)=[(RV)\odot S_g]^\top X_0 .
 \label{eq:asp-adjoint}
\end{equation}
The adjoint follows by pairing $\mathcal A(L)$ with $R$ and moving each factor across the inner product. For the current residual $T_g$ solve
\[
 \mathcal A^*(\Omega\mathcal A(L) M)+\lambda L=\mathcal A^*(\Omega T_g M)
\]
by conjugate gradients for $\lambda>0$. This needs only products with the two maps. Compare the penalized step with $L=0$ on the same inputs. Recompute the residual after each accepted update and stop when no admissible step improves the fit or the iteration budget is exhausted. Alternation gives no guarantee of global optimality.

\ASpage{Preservation constraints}
\subsection{Protected directions and residual tails}\label{app:asp-protect}

\ASlead{Feasibility before fitting}
Let $B$ collect directions whose projection must remain unchanged. With a common bias and unchanged inputs, the condition is $UB_S=W_RB_R$. More generally, write $UB_S=F$ for a required response. Matching the original mean under upstream drift with fixed bias uses $B_S=X_S^\top\omega$ and $F=(Y_{\rm orig}-\mathbf1 b^\top)^\top\omega-W_SB_S$. The linear system is feasible exactly when
\begin{equation}
 F(I-B_S^\dagger B_S)=0.
 \label{eq:asp-feasible}
\end{equation}
Necessity follows by substituting $F=UB_S$. Conversely, if the condition holds, $U=FB_S^\dagger$ is feasible. Conflicting constraints require changing the selected set or declining the requested capacity.

\ASlead{Minimum correction}
For an unconstrained fit $U_0$ and a positive definite retained metric $H_S$, minimize $\tfrac12\trc(L H_S L^\top)$ over changes satisfying $L B_S=F-U_0B_S$. The Lagrange multiplier $\Lambda$ satisfies $L H_S=\Lambda B_S^\top$. Setting $K=H_S^{-1}B_S$ and substituting into the equality gives
\begin{equation}
 U=U_0+(F-U_0B_S)(B_S^\top K)^\dagger K^\top .
 \label{eq:asp-preserve}
\end{equation}
The pseudoinverse handles dependent constraints after the feasibility test. Strict convexity makes the correction unique. For a quadratic fit with the same retained metric, completing the square around $U_0$ shows that this is its constrained optimum.

\ASlead{Screening individual inputs}
Let $A_*$ denote $A_c$ for a free bias and $A$ otherwise. The ideal output residual before any constrained refit is $-A_*\Delta_*^\top$. Substituting \eqref{eq:asp-block} yields
\begin{equation}
 E_R=A_* P_{:,R}(P_{RR})^{-1} W_R^\top .
 \label{eq:asp-sample}
\end{equation}
For single channels, the columns of $A_*P\asDiag(\asdiag P)^{-1}$ are the activation residuals before multiplication by the respective outgoing columns. This provides a screen before the joint fit.

\ASlead{Tail risk}
For output residual rows $e_i^\top$, define $s_i=\asnorm{e_i}_2/\sqrt q$. The weighted average over the largest fraction $\tau\in(0,1]$ of residual mass has the conditional value-at-risk representation~\citep{cvar}
\begin{equation}
 \operatorname{Tail}_\tau(s)=\min_{z\in\asR}
 \left[z+\frac{1}{\tau}\sum_i\omega_i\aspos{s_i-z}\right].
 \label{eq:asp-tail}
\end{equation}
A minimizing threshold leaves at most $\tau$ mass strictly above it and at least $\tau$ at or above it. The expression therefore handles ties and fractional sample weights. Use a separate group limit for a protected subset too small to influence this average.

\ASpage{Deployment precision}
\subsection{Numerical implementation and acceptance}\label{app:asp-deploy}

\ASlead{Solve in working precision}
The inverse notation describes operators. For a positive definite system we use triangular solves with a Cholesky factor~\citep{golub}. To avoid forming a poorly conditioned normal matrix for \eqref{eq:asp-cascaded}, the equivalent least-squares problem uses the augmented matrices
\begin{equation}
 \mathcal X=\begin{bmatrix}\Omega^{1/2}\bar X\\\sqrt{\eta}\,D_X\end{bmatrix},
 \qquad
 \mathcal T=\begin{bmatrix}\Omega^{1/2}\bar T\\0\end{bmatrix},
 \qquad
 \min_U\asnorm{\mathcal XU^\top-\mathcal T}_F^2 .
 \label{eq:asp-qr}
\end{equation}
A QR factorization gives the solution for full column rank. Use a rank-revealing factorization if needed. Any loading introduced to stabilize the inverse must also appear in the cost used to select channels.

\ASlead{Optional adjustments}
A refit can give more weight to large residuals. Freeze the original evaluation weights before reweighting so that both solutions are compared on the same criterion. For a free bias, matching a nonzero output standard deviation $\hat\sigma_j$ to $\sigma_j$ rescales the fitted row by $\sigma_j/\hat\sigma_j$ and then restores the mean with the bias. A constant fitted output cannot recover positive variance by rescaling. Recheck protected directions and revert a rescaling that violates them.

\ASlead{Compensating for rounding}
Following the sequential rounding strategy of GPTQ~\citep{gps}, order the retained columns, for instance by decreasing norm, and permute their metric to the same order, denoting the permuted matrix by $H_q$. Write $H_q^{-1}=LL^\top$ with $L$ lower triangular. Before rounding column $j$, let $w_j$ include the corrections from earlier steps. The cast fixes its increment to $\delta_j=\operatorname{cast}(w_j)-w_j$. For the remaining indices $F=\{k:k>j\}$ the update is
\begin{equation}
 w_j\gets w_j+\delta_j,\qquad
 W_F\gets W_F+\delta_j\,L_{Fj}^\top/L_{jj}.
 \label{eq:asp-round}
\end{equation}
To see this, let $P^{(j)}$ be the inverse of the metric restricted to columns $j$ onward. The block solution with a prescribed increment $\delta_j$ adds $\delta_j P^{(j)}_{jF}/P^{(j)}_{jj}$ to the remaining columns. Eliminating one leading variable takes the Schur complement of its inverse block, leaving the trailing Cholesky factor. Thus $P^{(j)}_{jF}=L_{jj}L_{Fj}^\top$ and $P^{(j)}_{jj}=L_{jj}^2$. The sign follows from defining $\delta_j$ as the rounded value minus the current one.

\ASlead{Accept or restore}
Undo the permutation, cast any bias and compute \eqref{eq:asp-final} from the deployed computation. Check weighted RMSE, \eqref{eq:asp-tail}, protected equalities and end-to-end tolerances on validation inputs. If a test fails, restore the prior accepted tensors and shorten the offending prefix by one eligible group. Refit the dependent layers and repeat. If no feasible reduction meets the requested capacity, return the verified capacity and its shortfall. A rule requiring more slots cannot be written under that budget.

\ASpage{Local preservation}
\section{Preservation and capacity of conditional edits}\label{app:asp-preserve}
\subsection{Evacuation error under distribution shift}

\begin{ASprop}[Transfer of a local reconstruction bound]
Suppose both projections act on the same feature $h$ with the same bias. Let $G_{\rm cal}$ and $G_{\rm test}$ be their input second moments on calibration and test distributions. If $G_{\rm test}\preceq\kappa G_{\rm cal}$, then
\begin{equation}
 \asE_{\rm test}\asnorm{\Delta h}_2^2
 \le \kappa\,\asE_{\rm cal}\asnorm{\Delta h}_2^2 .
 \label{eq:asp-transfer}
\end{equation}
\end{ASprop}
\emph{Proof.} For either distribution the expectation is $\trc(\Delta G\Delta^\top)$. Congruence by $\Delta$ preserves the positive semidefinite order and taking the trace preserves the inequality. For a free bias matched to the calibration mean, the change becomes $\Delta(h-\mu_{\rm cal})$. Centering at the test mean instead gives
\begin{equation}
 \asE_{\rm test}\asnorm{\Delta(h-\mu_{\rm cal})}_2^2
 =\trc(\Delta\Sigma_{\rm test}\Delta^\top)
  +\asnorm{\Delta(\mu_{\rm test}-\mu_{\rm cal})}_2^2 .
 \label{eq:asp-shift}
\end{equation}
Covariance domination bounds the first term. The mean shift remains unless it lies in the null space of $\Delta$. \hfill$\square$

A direction absent from the calibration span but present at test time rules out any finite domination constant. Numerical loading can stabilize a solve without providing evidence of coverage. For changed upstream features, the additional term in \eqref{eq:asp-resid} must also be evaluated.

\subsection{Isolation of a written unit}
\begin{ASprop}[Inactive-region output and gradient]
Suppose $z=w^\top x+b_k\le-m$ with $m\ge1$. Assume $|a(x)|\le B_a$, $\asnorm{v}_2\le B_v$, $\asnorm{x}_2\le B_x$ and $\asnorm{\nabla_y\mathcal L}_2\le B_g$. With $a(x)$ independent of $(w,b_k)$, the direct term in \eqref{eq:asp-unit} satisfies
\begin{align}
 \asnorm{\Delta y}_2&\le B_a B_v|\sigma(z)|,\notag\\
 \asnorm{\nabla_{(w,b_k)}\mathcal L}_2
 &\le B_a B_v B_g\sqrt{1+B_x^2}\,|\sigma'(z)|.
 \label{eq:asp-gradient}
\end{align}
\end{ASprop}
\emph{Proof.} The gradient through the unit is $a(x)(v^\top\nabla_y\mathcal L)\sigma'(z)(x^\top,1)^\top$. ReLU and its derivative vanish for $z<0$. For exact GELU, write $t=-z\ge m$ and let $\phi,\Phi$ be the standard normal density and distribution function. Integrating $u\phi(u)$ on $[t,\infty)$ gives $t\Phi(-t)\le\phi(t)$, hence $|\sigma(-t)|\le\phi(t)$ and $|\sigma'(-t)|\le(t+1/t)\phi(t)$. For SiLU, $|\sigma(-t)|\le te^{-t}$ and $|\sigma'(-t)|\le(1+t)e^{-t}$. These bounds decrease for $t\ge1$, proving the rates in Section~\ref{sec:asp-gate}. \hfill$\square$

These bounds apply to the data gradient through this path. Shared parameters, momentum or weight decay may still change a detector.

\ASlead{From a silent detector to the complete model}
The bounds above describe the direct contribution at the edited readout. Even for a silent ReLU detector, the first term of \eqref{eq:asp-split} can persist. To identify the effect of shared routing, evaluate the evacuated model before and after installing the route with the private rules disabled. Equation~\eqref{eq:asp-states} separates the three contributions.

\ASpage{Detection and correction}
\subsection{Fitting and selecting a detector}\label{app:asp-detector}

\ASlead{In-place edits and shared consumers}
An in-place edit uses the original operators, connections and tensor shapes. Before assigning a channel, trace its outgoing paths to the protected outputs. A channel shared by several projections needs a transfer at each affected projection. When a normalization group couples channels, include its statistics in the check. \asref{bus} gives the corresponding test for a routed signal.

\ASlead{Admissible features}
A candidate consists of a layer, a set of channels that can be reassigned together and the feature coordinates those channels already receive. The available operations determine whether a score can have a bias, which activation it uses and which outputs it can reach. Reject any candidate that requires extra connections or modifies a protected path outside the assigned weights.

\ASlead{Normalization}
Estimate a location $\mu_x$ and positive diagonal scale $D_x$ on fitting inputs only. For normalized features $\hat x=D_x^{-1}(x-\mu_x)$, a score $\hat w^\top\hat x+\hat b$ has native coefficients $w=D_x^{-1}\hat w$ and $b_k=\hat b-w^\top\mu_x$. In a bias-free unit constrain this last expression to zero or use scaling without centering and fix $\hat b=0$. This conversion requires no additional inference operator.

\ASlead{Hard margins}
In a maximum-margin fit~\citep{hinge}, for a candidate negative margin $m$, minimize $\tfrac12\asnorm{\hat w}_2^2$ subject to \eqref{eq:asp-margins} on the fitting inputs and any architectural restrictions. The separation between the two supporting score levels in normalized coordinates is $(1+m)/\asnorm{\hat w}_2$ for $\hat w\ne0$. Scaling the coefficients can raise raw scores without improving this geometric separation. Measure the responses again after casting the native coefficients.

\ASlead{Allowing violations}
When the specification permits errors on particular samples, let $z_i=w^\top x_i+b_k$ and choose nonnegative weights $p_i$ summing to one within each set. A squared hinge relaxation is
\begin{equation}
 \min_{\hat w,\hat b}\ \frac12\asnorm{\hat w}_2^2
 +c_T\!\sum_{i\in\mathcal D_T}p_i\aspos{1-z_i}^{\,2}
 +c_C\!\sum_{i\in\mathcal D_C}p_i\aspos{z_i+m}^{\,2}.
 \label{eq:asp-soft}
\end{equation}
Here $c_T,c_C>0$ control the trade-off. Keep hard inequalities on any subset that cannot tolerate violations. Identical available features with conflicting labels make strict separation impossible. No change in detector norm can resolve this conflict.

\ASlead{Multiple detectors}
A union of half-spaces can cover distinct target subsets. Assign each target to at least one detector and require every detector to satisfy the protected bounds. Score coverage by the union and evaluate the sum of their actual output contributions. For multiplicative gates, a positive score alone does not ensure a usable response if the up-projection is near zero.

\ASlead{Selection}
For each feasible site and margin, fit the correction in \asref{capacity}. Exclude candidates that exceed any preservation limit or lack a usable route. Among the remainder minimize the specified target loss on validation inputs, breaking ties by the amount of capacity used. If no candidate qualifies, revise the feature set or report infeasibility. Keep the final evaluation inputs separate from this choice.

\ASpage{Attainable corrections}
\subsection{Effective capacity and the output fit}\label{app:asp-capacity}

\ASlead{Proof of Proposition~\ref{prop:asp-capacity}}
Let $\mathcal N=\ker\Phi_C$ be the coefficient subspace that leaves the protected readout unchanged. The kernel of $\Phi_T$ restricted to $\mathcal N$ is $\ker\Phi_C\cap\ker\Phi_T$. Rank--nullity on this restriction gives
\begin{align}
 \dim\Phi_T(\mathcal N)
 &=\dim\ker\Phi_C-\dim(\ker\Phi_C\cap\ker\Phi_T)\notag\\
 &=(r-\asrank\Phi_C)-
 \left(r-\asrank\begin{bmatrix}\Phi_C\\ \Phi_T\end{bmatrix}\right).
 \label{eq:asp-null}
\end{align}
This proves \eqref{eq:asp-capacity}. If $Z$ has orthonormal columns spanning $\mathcal N$, the attainable subspace is $\ascol(\Phi_T Z)$ and its dimension is $\asrank(\Phi_T Z)$. \hfill$\square$

\ASlead{Fitting a layer target}
Let $Y_T^*$ be the requested output at a readout and $Y_{{\rm base},T}$ the output before adding the private correction. Define $T_*=Y_T^*-Y_{{\rm base},T}$. The baseline includes any common route. Check its separate change from $f_E$. Assemble outgoing coefficients in the rows of $B\in\asR^{r\times q}$. Exact preservation at this readout imposes $\Phi_CB=0$, so $B=Z\Theta$. With target weights $\Omega_T$ and $K=\Phi_T Z$, solve
\begin{align}
 \min_\Theta\ &\asnorm{\Omega_T^{1/2}(K\Theta-T_*)}_F^2
                           +\lambda\asnorm{\Theta}_F^2,\notag\\
 (K^\top\Omega_T K+\lambda I)\Theta&=K^\top\Omega_T T_* .
 \label{eq:asp-write}
\end{align}
Differentiating gives the displayed normal equations. For $\lambda=0$ the minimum-norm solution is $(\Omega_T^{1/2}K)^\dagger\Omega_T^{1/2}T_*$. Exact interpolation requires each requested column to lie in $\ascol(K)$. When $K$ has no columns, only the zero correction preserves the protected readout.

\ASlead{Selecting additional responses}
The count in \eqref{eq:asp-capacity} refers to the given samples, gate responses and readout. To identify a missing response pattern, compute $(I-KK^\dagger)T_*$. A nonzero column is a target component outside the current span. Fit an additional detector to such a component or choose another readout, then recompute the protected kernel and the target span.

\ASlead{What one more channel contributes}
If a new gate is silent on the protected set, its target response adds one degree of freedom exactly when that response lies outside $\ascol(K)$. To see this, append its zero protected column to $\Phi_C$. The new kernel is $\ker\Phi_C\times\asR$, so its image is the old image plus the span of the new target column. A duplicated response therefore uses a slot without increasing the rank.

\ASlead{Approximate preservation}
If allowed, replace the equality by a penalty $\lambda_C\asnorm{\Omega_C^{1/2}\Phi_CB}_F^2$ and solve for $B$ directly. A finite penalty permits leakage. Check its magnitude on protected inputs, including the effect of large outgoing coefficients. Numerical rank depends on the singular-value threshold. Report this threshold with any empirical capacity count.

\ASlead{Other target specifications}
For a fixed direction $d$, set $B=bd^\top$ and fit the scalar amplitudes $b$ under the same constraints. For a downstream target, use the loss at the requested output and restrict gradients to the selected private slices. After changing any incoming weights or upstream paths, recompute $\Phi_T,\Phi_C$ and repeat the checks. The rank expression applies to the resulting fixed responses and unconstrained output columns.

\ASpage{Signal transport}
\section{Schur-Bus implementation}\label{app:asp-bus}
\subsection{Sender and intermediate relays}

\ASlead{Path requirements}
A viable path needs a writable sender, enough intermediate channels to carry a signal, and a receiver that can act on the local score. Trace all consumers of reassigned activations, including residual connections, normalization statistics and tied weights. A zero column in one projection releases no other consumer automatically. Each additional consumer must be isolated, compensated or included in the preservation checks.

\ASlead{Sender weights}
For an upstream score $t=w^\top x+b$, use two identical incoming rows $w^\top$ with biases $b$ and $b-a$ for $a>0$. A readout with coefficients $(1,-1)$ gives $s=f(t)-f(t-a)$. The offsets require a writable bias or an available constant input. For ReLU this is $\min(\max(t,0),a)$. For exact GELU the negative-tail bound in \asref{preserve} also controls the error from the identity on positive inputs, since $t-\gelu(t)=t\Phi(-t)$ for $t>0$. Thus
\begin{equation}
 |s|\le 2\phi(m)\quad(t\le-m),\qquad
 |s-a|\le 2\phi(m)\quad(t\ge a+m).
 \label{eq:asp-sender}
\end{equation}
Neither inequality fixes the signal in the transition region. Include that region in receiver validation.

\ASlead{Linear relay}
For a scalar input, a row with one unit coefficient and zero other coefficients copies it. An affine change of level uses the corresponding scale and bias. With a signed input and available ReLU channels, the identity $\relu(s)-\relu(-s)=s$ transmits both signs. Other activations require measuring the resulting transfer on the operating range. Residual additions must be included in that measurement.

\ASlead{Group normalization}
Assume an entire normalization group of four writable channels and spatially constant $s,c$. Send $s,-s$ using opposite weights and $c,-c$ using available offsets. The group mean is zero and its variance is $(s^2+c^2)/2$. With stabilizer $\epsilon>0$, the first normalized channel before the learned affine map is
\begin{equation}
 n_0(s)=\frac{\sqrt2\,s}{\sqrt{c^2+s^2+2\epsilon}}
       =\kappa s\left(1+\frac{s^2}{c^2+2\epsilon}\right)^{-1/2},
 \qquad \kappa=\frac{\sqrt2}{\sqrt{c^2+2\epsilon}} .
 \label{eq:asp-norm}
\end{equation}
For $v\ge0$, the derivative of $(1+v)^{-1/2}$ has magnitude at most $1/2$. The absolute deviation from $\kappa s$ is therefore at most $\kappa |s|^3/[2(c^2+2\epsilon)]$. Increasing $|c|$ also reduces the gain. The received value includes the learned scale and offset, subsequent nonlinearities and rounding. A partially shared group or a spatially varying signal requires recomputing the actual group statistics.

\ASpage{Combining conditions}
\subsection{Receiver calibration and joint activation}\label{app:asp-receiver}

\ASlead{Measure separability after transport}
Let $\tilde u$ be the scalar arriving at the receiver, with sign chosen so that the remote condition raises it. Let $\ell_0$ be an upper bound on absent values and $\ell_1$ a lower bound on present values. If $\ell_1>\ell_0$, an affine receiver can use $u=(\tilde u-\ell_0)/(\ell_1-\ell_0)$. Fold the coefficients into the next incoming rows. If these ranges overlap, retain the actual levels and test the joint inequalities below. Separation on the fitting set gives no guarantee on unseen inputs.

\ASlead{Inversion}
The receiver has two rows with the same coefficient on $u$ and biases $0$ and $-1$. Read them with coefficients $-1$ and $+1$ and add one. The result is
\begin{equation}
 r(u)=
 \begin{cases}
 1,&u\le0,\\
 1-u,&0<u<1,\\
 0,&u\ge1 .
 \end{cases}
 \label{eq:asp-invert}
\end{equation}
A coefficient $-\rho$ on this output and a unit coefficient on the local score $h$ implement \eqref{eq:asp-bus} when the requisite connections and constants exist.

\ASlead{Conjunction}
Write $g,l\in\{0,1\}$ for the remote and local conditions. Suppose $r(u)\ge r_0$ and $h\le H_0$ whenever $g=0$. On $g=l=1$ suppose $r(u)\le r_1$ and $h\ge H_1$. It suffices to choose $\rho>0$ satisfying
\begin{equation}
 \rho r_0\ge H_0,\qquad \rho r_1<H_1,\qquad
 h\le\rho r(u)\quad\text{on }g=1,\ l=0 .
 \label{eq:asp-conj}
\end{equation}
The first and third inequalities make the ReLU argument nonpositive in all absent cases. The second makes it positive on joint targets, proving $\mathbf1\{q_{\rm gate}>0\}=g\land l$. If $r_1=0$, the second inequality requires $H_1>0$. If $r_0=0$, the first requires $H_0\le0$. When the aggregate bounds are conservative, the pointwise inequalities in Section~\ref{sec:asp-bus} give the exact feasibility test on the measured inputs. Verify the signed gaps again after casting. With a bound $\varepsilon$ on the change in the ReLU argument, requiring the active argument to exceed $\varepsilon$ and the inactive argument to be at most $-\varepsilon$ preserves the decision under that perturbation.

\ASlead{Choosing the receiver strength}
For each sample with $r(u)>0$, the ratio $h/r(u)$ gives a strict upper bound on $\rho$ for a joint target and a lower bound otherwise. Intersect these intervals with $\rho>0$. At $r(u)=0$, check $h>0$ on joint targets and $h\le0$ elsewhere. If the intersection is empty or a sign check fails, recalibrate the sender or change the path before fitting the receiver again.

\ASlead{Attention and cached values}
A writable attention route may use a value coordinate $s_j$ at position $j$ and an output row selecting $\sum_{j\le i}a_{ij}s_j$ at position $i$, with $a_{ij}$ the actual masked attention weights. A value in the cache can be attenuated by mixing or disappear when its position becomes inaccessible. Measure the receiver over permitted histories and positions. Shared keys or values require checking every dependent head. Rebuild caches affected by a change to the route before testing a different rule state.

\ASpage{Compilation procedures}
\subsection{End-to-end construction of a routed rule}
\label{app:asp-compile}

The following procedures connect the fixed-set fits to the paths used by a conditional edit. Algorithm~\ref{alg:asp-layer-fit} prepares each participating layer, and Algorithm~\ref{alg:asp-route-fit} uses the resulting weights and channel indices to implement a routed detector and readout. Table~\ref{tab:paradigm_compare} contrasts the resulting direct contributions with single-layer linear editing.

\begin{ASprocedure}{layer-fit}{G-Schur transfer at a participating layer}
\item Record original outputs on calibration inputs. Compute current features with the accepted upstream updates in place.
\item Choose the bias convention and group weights. Construct the moment and sensitivity metric from \asref{stat}. Score the next eligible group with Eq.~\eqref{eq:asp-metric} and update the remaining weights and inverse curvature via Eq.~\eqref{eq:asp-downdate} or its block form Eq.~\eqref{eq:asp-block}.
\item At the requested prefix, fit the retained weights using \eqref{eq:asp-cascaded}. If needed, alternate the coupled updates in \eqref{eq:asp-adjoint} and enforce the equalities in \eqref{eq:asp-preserve}.
\item Zero the selected columns. Round the retained weights in the deployment format and evaluate \eqref{eq:asp-final} and \eqref{eq:asp-tail} on validation data.
\item Accept the verified prefix or restore the prior state, reduce the prefix and repeat. Return its indices and all affected parameter slices.
\end{ASprocedure}

\begin{ASprocedure}{route-fit}{Schur-Bus compilation}
\item Identify the remote condition, local condition and required correction. Select a connected path with capacity for the sender, the intervening relays and the receiver.
\item Use Algorithm~\ref{alg:asp-layer-fit} in forward order. Record any shared consumers of the assigned units.
\item Fit the remote detector and encode its response with the offset pair in \eqref{eq:asp-sender}. Propagate both signal levels, accounting for normalization and cached values.
\item Measure the arrived levels and set the receiver weights using \eqref{eq:asp-invert}. Check the local score for all four combinations of the two conditions.
\item Select a feasible inhibition strength using Eq.~\eqref{eq:asp-conj}. Fit the outgoing correction, then check the assembled rule using Step~6 of Algorithm~\ref{alg:asp-write} and the acceptance criteria in Eq.~\eqref{eq:asp-checks}.
\end{ASprocedure}

\begin{table}[!htbp]
\centering
\caption{\textbf{Direct contributions of two editing constructions.} The inactive-region statements refer to the edited readout under the stated input conditions.}
\label{tab:paradigm_compare}
\sffamily\footnotesize
\setlength{\tabcolsep}{5pt}
\renewcommand{\arraystretch}{1.18}
\begin{tabularx}{\textwidth}{@{}>{\raggedright\arraybackslash}p{.18\linewidth}>{\raggedright\arraybackslash}X>{\raggedright\arraybackslash}X@{}}
\toprule
\textbf{Property} & \textbf{Single-layer linear editing} & \textbf{NeuroCRISPR rule writing}\\
\midrule
Update & Additive term $\Delta W x$ & Conditional term $v\,a(x)\sigma(w^\top x+b_k)$\\
Protected inputs & Zero on directions in $\ker\Delta W$ & Zero for inactive ReLU units, with a tail bound for GELU and SiLU\\
Capacity & Linear map subject to preservation constraints & Independent responses of reassigned channels under \eqref{eq:asp-capacity}\\
Context & Features present at the edited layer & Local features and signals relayed along an existing forward path\\
\bottomrule
\end{tabularx}
\end{table}

\Needspace{9\baselineskip}
\section{Rule removal and extension to long task streams}\label{app:asp-undo}
\subsection{Joint behavior and recovery of an in-place edit}

\ASlead{Define the reference state}
Use the same inputs, evaluation mode, cache policy and precision for every state. Let $f_\emptyset$ denote the common state including shared routing but no private rules. Then
\begin{equation}
 f_{\mathcal I}-f_0=(f_E-f_0)+(f_\emptyset-f_E)
                              +(f_{\mathcal I}-f_\emptyset).
 \label{eq:asp-states}
\end{equation}
The last two terms together are the writing contribution in \eqref{eq:asp-split}. When there is no shared route, $f_\emptyset=f_E$. A small final change can result from cancellation. Check the evacuation and writing terms separately to identify its cause.

\ASlead{Acceptance criteria}
Let $d$ be a specified output discrepancy, $L_T$ the target loss, and $\mathcal P,\mathcal T,\mathcal O$ the protected, target and overlap inputs for an active set $\mathcal I$. Denote the prescribed joint output by $Y_{\mathcal I}^*$. One choice of hard validation conditions is
\begin{align}
 \max_{x\in\mathcal P}d(f_{\mathcal I}(x),f_0(x))&\le\epsilon_P,\notag\\
 \max_{x\in\mathcal T}L_T(f_{\mathcal I}(x),Y_{\mathcal I}^*(x))&\le\epsilon_T,\notag\\
 \max_{x\in\mathcal O}d(f_{\mathcal I}(x),Y_{\mathcal I}^*(x))&\le\epsilon_O .
 \label{eq:asp-checks}
\end{align}
Apply each test to a nonempty relevant set. Fix the aggregation rule and tolerances before selection. Retained rules keep their earlier requirements unless the joint specification explicitly changes them. Evaluate single triggers, simultaneous triggers and inputs just outside each condition. When overlap is forbidden, check exclusion directly.

\ASlead{Interaction}
For two rules evaluated on the same input, the interaction
\[
 \Gamma_{ij}=f_{\{i,j\}}-f_{\{i\}}-f_{\{j\}}+f_\emptyset
\]
vanishes for additive corrections at a common linear readout with fixed features. Downstream nonlinearities can make it nonzero. Use the requested joint behavior in \eqref{eq:asp-checks} to determine success. A nonzero interaction may be intended.

\ASlead{Recovery}
Disabling the outgoing contribution leaves the detector, compensation and shared paths in place. To remove one independent rule, restore its private slices to their common values and retain every shared slice used by surviving rules. For overlapping writes, reconstruct the desired state from a saved base and the surviving updates in order. To recover the original model byte for byte, restore all changed parameter and persistent buffer bytes, including tied storage and any quantization metadata. Compare the restored bytes and test matched outputs separately. Floating-point subtraction alone need not recover the original bits.

Before comparing outputs, invalidate or rebuild every cache that depends on a restored weight. If a shared path changes, rerun the joint tests for all rules that consume it. Use validation inputs to revise the fit and held-out inputs to evaluate the final configuration.

Record stored bytes for distinct saved slices, indices and metadata. Count shared storage once. Measure the complete switch through synchronization and cache recovery, separately from the evaluation that checks the result.

\ASpage{Accumulated regression}
\subsection{A fixed feature space for long task streams}\label{app:asp-stream}

A separate extension uses a frozen feature encoder and an additive linear readout. This branch has a fixed inference footprint for a fixed feature dimension, but it adds computation and storage to the backbone. Its removal guarantees follow from regression statistics and differ from restoration of private in-place slices.

\ASlead{Incremental fit}
Let $Z_t$ collect the fixed sparse features of $N_t$ inputs and define $T_t=Y_t-Y_{0,t}$ relative to the frozen backbone. Set $\Theta_0=0$, $C_0=0$ and define
\begin{equation}
 G_t=Z_t^\top Z_t/N_t,\qquad B_t=Z_t^\top T_t/N_t,\qquad
 A_t=\alpha C_t+\gamma I .
 \label{eq:asp-stream-moments}
\end{equation}
Take $\alpha,\beta\ge0$ and $\gamma>0$. For the current residual $R_t=T_t-Z_t\Theta_{t-1}$, fit a readout increment $U$ by minimizing
\[
 N_t^{-1}\asnorm{Z_t U-R_t}_F^2+\trc(U^\top A_{t-1}U).
\]
The first-order condition and state updates are
\begin{align}
 (A_{t-1}+G_t)U&=B_t-G_t\Theta_{t-1},\notag\\
 \Theta_t&=\Theta_{t-1}+U,\qquad C_t=C_{t-1}+\beta G_t .
 \label{eq:asp-stream-step}
\end{align}
The positive ridge term permits a Cholesky solve. Accumulating $C_t$ preserves a record of directions seen earlier without retaining the entire feature matrix.

\ASlead{Deletion from the regression}
When $\alpha\beta=1$, $A_t=A_{t-1}+G_t$. Add $(A_{t-1}+G_t)\Theta_{t-1}$ to both sides of the normal equation to obtain $A_t\Theta_t=A_{t-1}\Theta_{t-1}+B_t$. Induction gives $A_t=\gamma I+\sum_{i\le t}G_i$ and $A_t\Theta_t=\sum_{i\le t}B_i$. Removing task $k$ therefore gives
\begin{equation}
 (A_t-G_k)\Theta_{-k}=A_t\Theta_t-B_k,\qquad
 C_{-k}=C_t-\beta G_k .
 \label{eq:asp-delete}
\end{equation}
This is the solution on the remaining tasks in exact arithmetic for fixed features, fixed base-relative targets and the same regularizer. The retained matrix remains positive definite. Deletion requires the task statistics $G_k,B_k$ or a way to recompute them. Subtracting a saved increment leaves later updates unchanged even if they depended on that task. Rolling back to a prior time instead requires its saved readout and cumulative moment.

\Needspace{6\baselineskip}
\setcounter{table}{0}
\setcounter{figure}{0}
\renewcommand{\thetable}{F\arabic{table}}
\renewcommand{\thefigure}{F\arabic{figure}}
\renewcommand{\theHtable}{appF.\arabic{table}}
\renewcommand{\theHfigure}{appF.\arabic{figure}}
\section{Experimental procedures and additional results}\label{append}

This appendix records the implementation details, layer indices, equations, and full evaluation tables for all 21 experiments in Section~\ref{contents}, ordered identically to the main text.

\Needspace{6\baselineskip}
\subsection{Width reduction and deployment of \texorpdfstring{$\pi_{0.5}$}{pi0.5}}\label{sup02}

\mpblock{Channel selection and compensation.}

\mpblock{Policy and calibration.}We load \code{pi05\_libero\_finetuned}, which contains a 27-layer SigLIP encoder~\citep{siglip}, 18 PaliGemma layers~\citep{paligemma} and 18 action-expert layers. The width experiment changes only the gated feed-forward layers. For each of the 40 tasks we select frames 0, 16, 32 and 49 from the 50 cached frames. These 160 frames provide the post-gating activations $h$ at each bias-free SwiGLU~\citep{swiglu} down projection. We use LeRobot 0.7.1~\citep{lerobot}, \code{hf-libero} 0.1.6, MuJoCo 3.3.0~\citep{mujoco} and robosuite 1.4.0~\citep{robosuite}.

\mpblock{Allocation.}Wanda-SP scores a channel by its output-column norm times activation RMS. G-Schur allocates channels in groups of 512 in the vision-language model (VLM) and 128 in the expert, with minimum widths of 2,048 and 768, respectively. The hybrid uses Wanda-SP in the VLM and G-Schur in the expert. The joint method uses G-Schur in both. Equal widths can correspond to different retained indices (Table~\ref{tab:app-pi05-widths}).

\mpblock{Compensation.}Let $G$ be the uncentered second moment of $h$, $K$ the retained indices and $E$ the eliminated indices. We apply OAS shrinkage~\citep{chen} to the correlation matrix, clip the shrinkage coefficient to $[0, 0.5]$ and restore the diagonal scale. For each down projection $W$ we solve
\[
  (G_{KK} + \lambda I)S = G_{KE}, \qquad W'_K = W_K + W_E S^\top.
\]
Here $\lambda$ is $10^{-5}$ times the mean diagonal of $G_{KK}$. We cap the update norm at twice the norm of $W_K$. We retain rows $K$ in the gate and up projections in the same order as the compensated output columns.

\begin{table}[!htbp]
  \centering\sffamily\scriptsize
  \caption{\textbf{Retained feed-forward widths of $\pi_{0.5}$ at 65.6\% removal.} Layer indices start at zero.}
  \label{tab:app-pi05-widths}
  \begin{tabular*}{\textwidth}{@{\extracolsep{\fill}}l r r r r@{}}
    \toprule
    \textbf{Layer} & \textbf{VLM hybrid} & \textbf{VLM joint} & \textbf{Expert hybrid} & \textbf{Expert joint} \\
    \midrule
    0 & 2,560 & 2,560 & 1,920 & 1,920 \\
    1--11, each & 2,560 & 2,560 & 768 & 768 \\
    12 & 9,728 & 8,192 & 1,536 & 1,536 \\
    13 & 9,728 & 9,728 & 1,792 & 1,792 \\
    14 & 12,800 & 13,312 & 3,200 & 3,200 \\
    15 & 9,728 & 10,240 & 2,176 & 2,176 \\
    16 & 12,800 & 13,312 & 2,560 & 2,560 \\
    17 & 15,872 & 15,872 & 3,712 & 3,712 \\
    \bottomrule
  \end{tabular*}
\end{table}

\begin{table}[!htbp]
  \centering\sffamily\scriptsize
  \caption{\textbf{Per-task LIBERO completions for $\pi_{0.5}$ width pruning.} Successes out of five starts per task at 65.6\% removal. The last row gives totals for a separate 50\% cut. Self uses self-generated calibration with uniform Wanda-SP. Uniform and KKT use broader calibration with Wanda-SP. Long denotes LIBERO-10.}
  \label{tab:app-pi05-tasks}
  \begin{tabular*}{\textwidth}{@{\extracolsep{\fill}}l r r r r r@{}}
    \toprule
    \textbf{Task} & \textbf{Self} & \textbf{Uniform} & \textbf{KKT} & \textbf{Hybrid} & \textbf{Joint} \\
    \midrule
    Spatial 0, bowl between dishes & 5 & 5 & 5 & 4 & 5 \\
    Spatial 4, bowl in top drawer & 5 & 1 & 2 & 3 & 3 \\
    Object 3, barbecue sauce & 5 & 4 & 1 & 3 & 5 \\
    Object 7, milk & 2 & 5 & 1 & 4 & 5 \\
    Goal 0, middle drawer & 2 & 4 & 0 & 0 & 5 \\
    Goal 2, wine bottle & 0 & 3 & 1 & 0 & 5 \\
    Long 3, stow bowl and close & 2 & 4 & 0 & 0 & 4 \\
    Long 8, two moka pots & 0 & 1 & 0 & 0 & 1 \\
    \midrule
    Total, 65.6\% cut & 21 & 27 & 10 & 14 & 33 \\
    Total, 50\% cut & 33 & 37 & 27 & 27 & 38 \\
    \bottomrule
  \end{tabular*}
\end{table}

\mpblock{Depth reduction, distillation and latency.}

\mpblock{Width alone.}With G-Schur in both modules, increasing the cut from 50\% to 65.6\% reduces successes from four to one on the two-pot task and from five to three on the top-drawer task. All five middle-drawer trials succeed at both widths. The half-width and narrower models retain 1,807,570,704 and 1,489,065,744 non-embedding parameters, respectively (per-task outcomes in Table~\ref{tab:app-pi05-tasks}).

\mpblock{Deployment checkpoints.}We measure changes in actions on 16 samples when selecting layers for removal. The 12-layer student retains 18 visual blocks and six query heads and uses four denoising steps. The 10-layer student retains 14 visual blocks and four heads and uses three steps. We record the selections in the compression manifest. The two students contain 922,926,048 and 593,279,936 non-embedding parameters, respectively.

\mpblock{Training data.}For each task, we take the first two successful teacher trajectories, discard the last two frames of each and sample 50 or 140 frames per task. The resulting sets contain 2,000 and 5,600 frames. We freeze the teacher and the student embeddings. We optimize the remaining student weights in FP32 using AdamW~\citep{adamw} with batch size eight, seed 42, $\beta = (0.9, 0.95)$, weight decay 0.01 and a gradient norm cap of 1 (Table~\ref{tab:app-pi05-distill}).

\begin{table}[!htbp]
  \centering\sffamily\scriptsize
  \caption{\textbf{Distillation schedule for $\pi_{0.5}$ students.} The last stage continues from the preceding 10-layer fit. Warm-up is measured in updates.}
  \label{tab:app-pi05-distill}
  \begin{tabular*}{\textwidth}{@{\extracolsep{\fill}}l r r r r@{}}
    \toprule
    \textbf{Initialization} & \textbf{Frames} & \textbf{Updates} & \textbf{Learning rate} & \textbf{Warm-up} \\
    \midrule
    12-layer slice & 2,000 & 1,500 & $3 \times 10^{-5}$ & 80 \\
    10-layer slice & 2,000 & 2,000 & $4 \times 10^{-5}$ & 80 \\
    Previous 10-layer fit & 5,600 & 2,400 & $3.5 \times 10^{-5}$ & 100 \\
    \bottomrule
  \end{tabular*}
\end{table}

The loss weights are 1 for teacher endpoints, 0.35 for demonstrated action endpoints, 0.40 for flow reconstruction, 0.35 for velocity matching and 0.15 for prefix matching.

\mpblock{Timing.}We measure 20 action chunks on RTX PRO 5000 GPUs after five warm-up calls in eager mode or six in compiled mode with \code{max-autotune}. Timing includes preprocessing, inference and postprocessing. We exclude compilation and use the original model in the same execution mode as the denominator for each speedup (Table~\ref{tab:app-pi05-timing}).

\begin{table}[!htbp]
  \centering\sffamily\scriptsize
  \caption{\textbf{Latency and memory of $\pi_{0.5}$ variants.} Mean time per action chunk and peak memory. Parameter counts exclude embeddings. Joint and hybrid denote width-only variants. The two distilled students also reduce depth, head count and denoising steps.}
  \label{tab:app-pi05-timing}
  \begin{tabular*}{\textwidth}{@{\extracolsep{\fill}}l r r r r@{}}
    \toprule
    \textbf{Execution and model} & \textbf{Parameters (M)} & \textbf{Time (ms)} & \textbf{Speedup} & \textbf{Peak GB} \\
    \midrule
    Eager, original & 2,826.8 & 107.409 & 1.00$\times$ & 10.271 \\
    Eager, joint 50\% & 1,807.6 & 88.434 & 1.21$\times$ & 7.699 \\
    Eager, KKT 65.6\% & 1,489.1 & 95.583 & 1.12$\times$ & 7.077 \\
    Eager, hybrid 65.6\% & 1,489.1 & 95.866 & 1.12$\times$ & 7.070 \\
    Eager, joint 65.6\% & 1,489.1 & 95.254 & 1.13$\times$ & 7.069 \\
    Eager, 12 layers & 922.9 & 33.629 & 3.19$\times$ & 4.911 \\
    Eager, 10 layers & 593.3 & 22.823 & 4.71$\times$ & 3.960 \\
    \midrule
    Compiled, original & 2,826.8 & 46.674 & 1.00$\times$ & 10.271 \\
    Compiled, 12 layers & 922.9 & 14.212 & 3.28$\times$ & 4.694 \\
    Compiled, 10 layers & 593.3 & 9.524 & 4.90$\times$ & 3.857 \\
    \bottomrule
  \end{tabular*}
\end{table}

\Needspace{6\baselineskip}
\subsection{ProgVLA v2 compression and paired manipulation trials}\label{sup01}

\mpblock{Data and execution.}We evaluate on CPU with Meta-World 3.0.0~\citep{metaworld} and MuJoCo 3.3.0~\citep{mujoco}. The reported environment seed is 42. Configurations 0--29 provide 3,000 demonstration frames, each evaluated at flow times 0.08, 0.36, 0.64 and 0.92. We reserve configurations 30--49 for evaluation. The policy predicts four actions with eight integration steps and executes two before replanning.

\mpblock{Compression.}We eliminate channels in order of marginal compensation cost until 1,024 of the original 4,096 GELU channels remain. For the second linear map in each block, let $K$ index retained channels and $D$ discarded channels. We estimate means $\mu$ and centered covariances $C$ in FP64 and fit each block independently:
\[
  A = C_{DK}(C_{KK} + \lambda I)^{-1}, \qquad W'_K = W_K + W_D A, \qquad b' = b + W_D(\mu_D - A\mu_K).
\]
We set $\lambda$ to $10^{-4}$ times the mean diagonal of $C_{KK}$. The correction restores the part of $W_D h_D$ predictable from $h_K$. We store the updated columns and biases of \code{blocks.0.fc2} through \code{blocks.3.fc2} in FP32. The surviving input rows and the action head are unchanged (per-seed block widths in Table~\ref{tab:app-progvla-widths}).

\begin{table}[!htbp]
  \centering\sffamily\scriptsize
  \caption{\textbf{Retained GELU channels in ProgVLA v2.} Allocations for the three paired evaluations, shared by direct pruning and NeuroCRISPR.}
  \label{tab:app-progvla-widths}
  \begin{tabular*}{\textwidth}{@{\extracolsep{\fill}}l r r r r r@{}}
    \toprule
    \textbf{Seed} & \textbf{Block 0} & \textbf{Block 1} & \textbf{Block 2} & \textbf{Block 3} & \textbf{Total} \\
    \midrule
    42 & 233 & 241 & 271 & 279 & 1,024 \\
    123 & 217 & 251 & 281 & 275 & 1,024 \\
    999 & 214 & 252 & 255 & 303 & 1,024 \\
    \bottomrule
  \end{tabular*}
\end{table}

\mpblock{Checkpoints.}At revision \code{cddd0cf39d48} of \code{ProgVLA-GSchur-MetaWorld}, the abbreviated base checkpoint digests in seed order are \code{93b78ea9...97b5dc}, \code{57d933b2...333b9} and \code{f6b521a0...768e35}.

\begin{table}[!htbp]
  \centering\sffamily\scriptsize
  \caption{\textbf{Per-task Meta-World completions for ProgVLA v2.} Completions within 200 steps out of 60 trials per task. Gain compares NeuroCRISPR with direct pruning at the same retained indices.}
  \label{tab:app-progvla-tasks}
  \begin{tabular*}{\textwidth}{@{\extracolsep{\fill}}l r r r r@{}}
    \toprule
    \textbf{Task} & \textbf{Original} & \textbf{Direct pruning} & \textbf{NeuroCRISPR} & \textbf{Gain} \\
    \midrule
    Reach & 53 & 32 & 52 & +20 \\
    Push & 57 & 1 & 56 & +55 \\
    Open door & 60 & 26 & 60 & +34 \\
    Open drawer & 60 & 6 & 60 & +54 \\
    Close drawer & 60 & 9 & 60 & +51 \\
    Press top button & 60 & 59 & 60 & +1 \\
    Open window & 60 & 20 & 60 & +40 \\
    Open faucet & 60 & 16 & 60 & +44 \\
    Press coffee button & 60 & 51 & 60 & +9 \\
    Slide plate & 60 & 30 & 60 & +30 \\
    \midrule
    \textbf{Total} & \textbf{590} & \textbf{250} & \textbf{588} & \textbf{+338} \\
    \bottomrule
  \end{tabular*}
\end{table}

\mpblock{Paired outcomes.}We align episode IDs within each task and seed. Both compact policies succeed in 249 trials and fail in 11. NeuroCRISPR alone succeeds in 339. Direct pruning alone succeeds once, on reach episode 1 with seed 123, where it finishes at step 59 and NeuroCRISPR times out. Push and open drawer account for 109 of the 338 net gains (Table~\ref{tab:app-progvla-tasks}).

\mpblock{Separate timing test.}A different compact checkpoint uses widths 232, 212, 273 and 307. At batch size one with eight integration steps, it takes 2.354~ms per control step versus 2.576~ms for the original. The compression solve takes 0.101~s. These timings apply only to this allocation.

\Needspace{6\baselineskip}
\subsection{SuperMimic motion tracking and recovery}\label{sup03}

\mpblock{Controller and channel selection.}

\mpblock{Controller.}We load the \code{pi} state of \code{g1\_mlp.pt}. The encoder maps 730 normalized goal values from ten reference frames to a 32-dimensional tanh representation. The decoder combines this representation with 1,017 history features to produce 29 joint corrections. Both networks have four ELU~\citep{elu} hidden layers. We use zero-based indices. The CPU fit uses checkpoint digest prefix \code{0ea7ee91901c}, calibration seed 42 and evaluation seed 9999.

\mpblock{Action sensitivity.}We estimate centered post-ELU covariances $C$ on 65,536 synthetic inputs. On 512 inputs, we sum squared derivatives over the 29 actions and average over inputs to obtain the diagonal entries of $M$. Scaling the outgoing weight rows by $\sqrt{M}$ gives $V$. We apply 0.001 diagonal shrinkage to $C$ and add a diagonal jitter of $10^{-10}$ times its mean variance before inverting it to obtain $P$.

\mpblock{Selection.}We rank channels by $\|V_j\|_2^2 / P_{jj}$ and compute the joint cost for the first 16 candidates $B$ as $\delta_B = \trc(V_B P_{BB}^{-1} V_B^\top)$. We remove the group with the lowest cost per parameter saved, update $V$ and $P$ by block elimination and repeat. Each layer retains at least 32 channels (Table~\ref{tab:app-supermimic-weights} lists the four modified weight matrices).

\begin{table}[!htbp]
  \centering\sffamily\scriptsize
  \caption{\textbf{Compressed weight shapes in SuperMimic.} Changed weight matrices, listed as output by input dimension. Only the first hidden layer in each network becomes narrower.}
  \label{tab:app-supermimic-weights}
  \begin{tabular*}{\textwidth}{@{\extracolsep{\fill}}l r r l@{}}
    \toprule
    \textbf{Matrix} & \textbf{Original} & \textbf{Compressed} & \textbf{Operation} \\
    \midrule
    Encoder 0 & $2,048 \times 730$ & $848 \times 730$ & Keep rows and biases \\
    Encoder 2 & $1,024 \times 2,048$ & $1,024 \times 848$ & Refit columns and bias \\
    Decoder 0 & $2,048 \times 1,049$ & $1,728 \times 1,049$ & Keep rows and biases \\
    Decoder 2 & $1,024 \times 2,048$ & $1,024 \times 1,728$ & Refit columns and bias \\
    \bottomrule
  \end{tabular*}
\end{table}

\mpblock{Compensation.}We fit the encoder and decoder independently, using the original encoder output for the decoder fit. For retained channels $K$ and removed channels $D$, we solve in FP64 by Cholesky factorization:
\[
  \Delta W \big[(1 - \alpha)C_{KK} + \alpha \asdiag(C_{KK}) + \epsilon I\big] = (1 - \alpha) W_D C_{DK}.
\]
We floor the diagonal at $10^{-12}$ and set $\epsilon$ to $10^{-10}$ times its mean. In order, we try shrinkage values 0.001, 0.005, 0.01, 0.02, 0.05, 0.10, 0.20, 0.35, 0.50, 0.70, 0.85 and 0.95. We take the first update with $\|\Delta W\|_F \le 0.4\|W_K\|_F$. The CPU fit selects 0.50 for the encoder and 0.001 for the decoder. We rescale the outgoing columns and correct the biases.

\mpblock{Offline probes, closed-loop trials and timing.}

\mpblock{Matched channels.}On 8,192 new inputs we compare the joint corrections $A$ with the original corrections $A_0$ using $\|A - A_0\|_F / \|A_0\|_F$. This comparison fixes the retained indices. The closed-loop comparison with magnitude pruning also changes the indices.

\mpblock{Motion completion.}We run all 96 clips once at 50~Hz. Randomized dynamics and sensor noise add two trials per kneeling or crawling clip (56 clips) and three per LAFAN1 clip (40 clips). A successful trial reaches the end with finite simulation values, root height error at most 0.25~m and a difference of at most 0.8 in the vertical component of the root up vector. NeuroCRISPR completes 93.60\% of trials and the original controller completes 97.56\%.

\mpblock{Inference.}Compression reduces multiply-accumulates per inference from 9,164,032 to 6,395,872. We time 1,200 batch-one calls per policy in ONNX Runtime on one Xeon Platinum 8470Q thread. Median latency falls from 2.216 to 1.875~ms.

\Needspace{6\baselineskip}
\subsection{LingBot-Map V1 Compression: Implementation Details and Per-Scene Results}\label{sup04}

\appsub{Architecture Budget, Synthetic Probing, and Runtime}

LingBot-Map V1 contains 76 Transformer blocks (24 image, 24 frame, 24 global, 4 camera). NeuroCRISPR retains all 76 blocks and narrows all 76 FFNs ($-$318,111,360 params) and 16 attention modules ($-$29,375,488 params), reducing trainable parameters from 1,157,942,516 to 810,455,668 ($-$30.0\%, excluding 1,024 frozen mask-token entries). Earlier ratio exploration referenced KITTI~\citep{kit}, MOT17~\citep{mot}, and TUM RGB-D~\citep{tum} clips; once fixed at 30\%, all ranking and solving use solely pretrained weights and standard Gaussian probes $z\sim\mathcal{N}(0,I)$: 4 batches $\times$ 8,192 antipodal vectors for post-GELU FFN activations (CUDA seed $42+i$ for block $i$) and 256 length-32 sequences for multi-head attention outputs (seed $1000+i$). Probes run in FP32 and solves in FP64; profiling/ranking takes 103.28 s and weight saving takes 13.34 s (116.62 s total, 9.21 GiB peak VRAM).

\appsub{Cross-Block Ranking and G-Schur Compensation Equations}

With centered covariance $C$, LayerScale-folded output weight $W_e$, and regularized precision $H=(C+10^{-3}\bar{c}I)^{-1}$ ($\bar{c}=\operatorname{mean}(\operatorname{diag}(C))$ floored at $10^{-10}$), candidate unit $B$ (lowest-scoring 64 FFN channels by $\|W_{e,j}\|_2^2/H_{jj}$, or one surviving attention head) incurs residual loss $L_B$ and cost-per-parameter $s_B$:
\begin{equation}
L_B=\operatorname{tr}\!\left(W_{e,B}H_{BB}^{-1}W_{e,B}^{\top}\right),\qquad
s_B=\frac{\lambda L_B}{\max\!\left(\operatorname{tr}(W_{e,0} C W_{e,0}^{\top}),\,10^{-12}\right)\,\Delta P_B},
\end{equation}
with $\lambda=1$ on backbone blocks, $\lambda=1.5$ on camera blocks, and $1.2\times$ on attention modules; retention floors enforce $\ge 25\%$ FFN channels and $\ge 50\%$ attention heads ($\ge 75\%$ in camera blocks, minimum 4 heads). On unfolded weights $W$ with $d=\max(\operatorname{diag}(C_{KK}),10^{-12})$ and mean $\bar{d}$, FP64 Cholesky solves shrinkage map $A$, compensated weight $U$, variance gain $g$, and bias $b'$:
\begin{equation}
A=0.99\,C_{DK}\Big(0.99\,C_{KK}+0.01\operatorname{diag}(d)+10^{-10}\bar{d}\,I\Big)^{-1},\qquad
U=W_K+W_D A,
\end{equation}
\begin{equation}
r=\frac{\operatorname{tr}(W C W^\top)}{\max\!\big(\operatorname{tr}(U C_{KK} U^\top),\,10^{-12}\big)},\qquad
g=\operatorname{clip}(r,1,1.25^2)^{1/4},\qquad
W'=gU,\qquad b'=b+W\mu-W'\mu_K.
\end{equation}

\appsub{Full-Benchmark Protocol and Per-Scene Breakdowns}

\begin{figure}[!htbp]
\centering
{\centering\begingroup\setlength{\tabcolsep}{6pt}\begin{tabular}{@{}cc@{}}
\pic{.36}{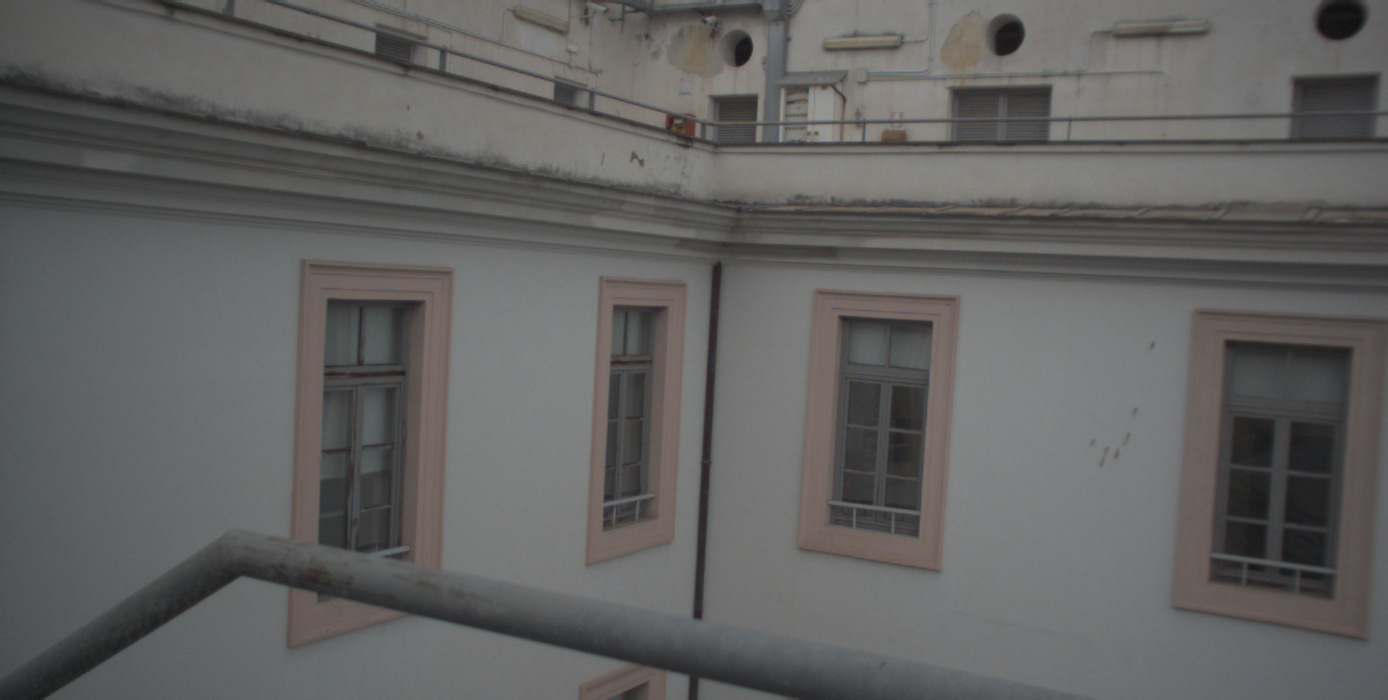}&\pic{.36}{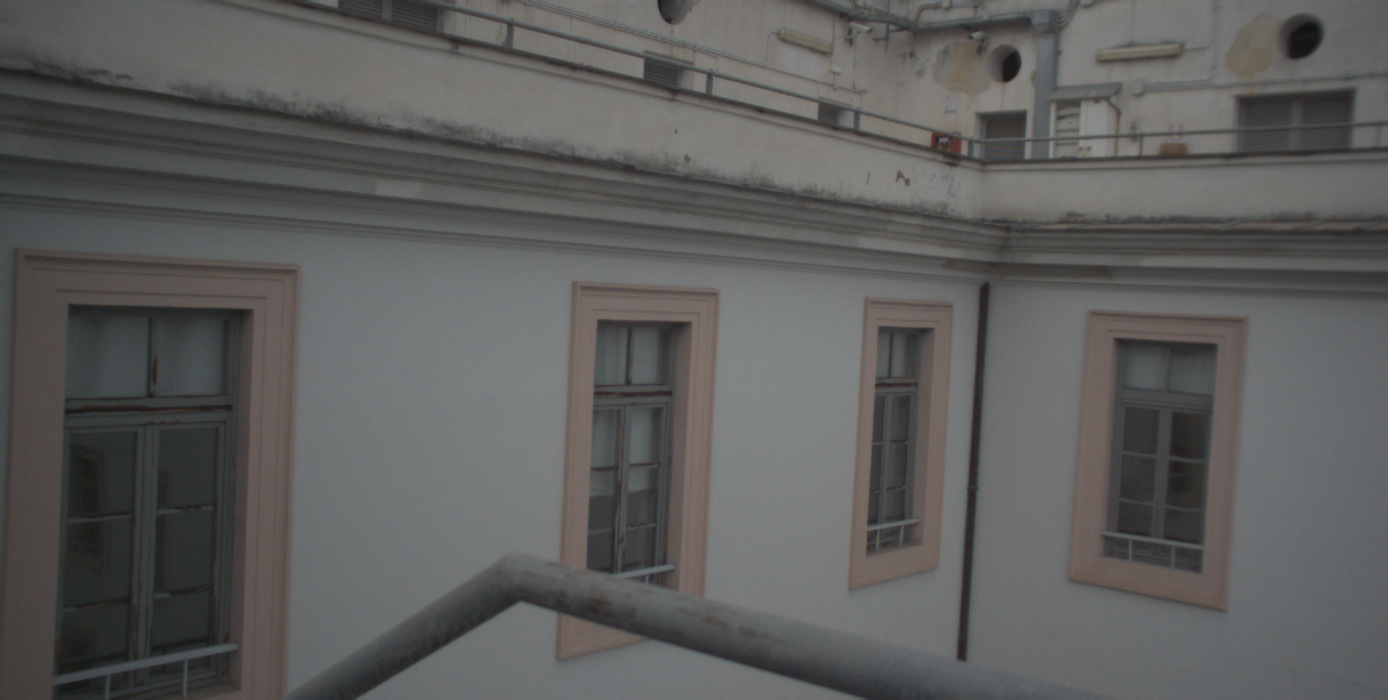}\\[-2pt]
\footnotesize Diag train0 Frame 2764 &\footnotesize Diag train0 Frame 2765 ($11.96^\circ$ rotation)
\end{tabular}\endgroup\par}
\caption{\textbf{Peak-rotation frames on VBR \code{Diag train0}.} Adjacent RGB frames at peak reference rotation ($11.96^\circ$, zero-based frame indices); NeuroCRISPR lowers single-frame error here from 20.91 m to 17.88 m.}\label{fig:lingmap-a1}
\end{figure}

All 7 complete VBR routes (86,678 frames total) run at stride 1 (center-cropped $504\times 280$; 8-frame scale init, 64-frame window, keyframe stride $\lceil N/320\rceil$). Figure~\ref{fig:lingmap-a1} displays the peak-rotation frame pair on full \code{Diag train0} ($11.96^\circ$): at frame 2765, NeuroCRISPR lowers single-frame position error from 20.91 m (Original) to 17.88 m. On 7-Scenes (6,500 frames total), $574\times 434$ depth maps are nearest-neighbor mapped to $640\times 480$ over $(0,10]$ m, Sim(3)-aligned, 7.8125 mm voxel-downsampled, and refined via 10 cm ICP. Tables~\ref{tab:lingmap-a1} and~\ref{tab:lingmap-a2} detail all 7 VBR routes and all 7 indoor scenes.

\par\medskip
\noindent

\par\medskip
\noindent\begin{table}[!htbp]
\centering
\caption{\textbf{Per-route VBR trajectory error for LingBot-Map V1.} Absolute trajectory error (ATE) across all 7 full VBR outdoor routes (86,678 frames total).}\label{tab:lingmap-a1}
\wide{lrrrr}{%
VBR Route & Frames & Original ATE (m) $\downarrow$ & NeuroCRISPR ATE (m) $\downarrow$ & Delta (NeuroCRISPR $-$ Orig) \\ \midrule
Campus train0 & 12,042 & 18.462 & \textbf{18.354} & $-$0.108 \\
Campus train1 & 11,671 & 11.456 & \textbf{11.341} & $-$0.115 \\
Ciampino train1 & 18,846 & 67.765 & \textbf{62.876} & $-$4.889 \\
Colosseo train0 & 8,815 & 19.214 & \textbf{16.576} & $-$2.638 \\
Diag train0 & 10,021 & 22.549 & 25.925 & $+$3.376 \\
Pincio train0 & 11,142 & 41.865 & 41.999 & $+$0.134 \\
Spagna train0 & 14,141 & 36.727 & 38.973 & $+$2.246 \\ \midrule
\textbf{7-Route Mean} & \textbf{86,678} & 31.148 & \textbf{30.864} & \textbf{$-$0.284}}
\end{table}

\par\medskip
\noindent\begin{table}[!htbp]
\centering
\caption{\textbf{Per-scene 7-Scenes reconstruction error for LingBot-Map V1.} Surface Chamfer distance (CD) and F1@25 cm across all 7 indoor scenes \code{seq-01} of 7-Scenes (6,500 frames total).}\label{tab:lingmap-a2}
\wide{lrrrrr}{%
7-Scenes Scene & Frames & Orig CD (cm) $\downarrow$ & NeuroCRISPR CD (cm) $\downarrow$ & Orig F1 (\%) $\uparrow$ & NeuroCRISPR F1 (\%) $\uparrow$ \\ \midrule
Chess & 1,000 & 3.533 & \textbf{3.411} & 98.86 & \textbf{98.89} \\
Fire & 1,000 & 1.721 & 2.344 & 99.68 & 99.43 \\
Heads & 1,000 & 2.773 & \textbf{2.739} & 99.57 & \textbf{99.71} \\
Office & 1,000 & 2.783 & \textbf{2.653} & 99.58 & \textbf{99.83} \\
Pumpkin & 1,000 & 4.016 & 4.137 & 98.00 & \textbf{98.81} \\
Red Kitchen & 1,000 & 2.511 & \textbf{2.369} & 99.20 & \textbf{99.23} \\
Stairs & 500 & 15.863 & \textbf{13.223} & 78.73 & \textbf{79.60} \\ \midrule
\textbf{7-Scene Mean} & \textbf{6,500} & 4.743 & \textbf{4.411} & 96.23 & \textbf{96.50}}
\end{table}

\Needspace{6\baselineskip}
\subsection{PINN Flow-Field Forecasting: Equations and 19-Width Measurements}\label{sup05}

\begingroup\setlength{\abovedisplayskip}{5pt}\setlength{\belowdisplayskip}{5pt}
\appsub{Domains, Schur-Complement Residual Forecasting, and G-Schur Absorption Equations}

The NACA 0012 airfoil domain spans $[-1.2,2.2]\times[-0.9,0.9]$ with angle of attack $[0^\circ,12^\circ]$ (16,384 cal / 12,000 test per seed); the pipe domain spans $[0,2]\times[-1,1]$ (12,000 cal / 8,000 test per seed), independently resampled across seeds 42, 123, and 999. With centered covariance $C$ and ridge precision $P=(C+10^{-5}\bar{c}\,I)^{-1}$ ($\bar{c}=\operatorname{mean}(\operatorname{diag}(C))$), the minimum output MSE left unrecoverable after optimal linear absorption of deleted set $D$ into surviving set $K$ is given exactly by the covariance Schur-complement quadratic form $\operatorname{tr}(W_D(C_{DD}-C_{DK}C_{KK}^{-1}C_{KD})W_D^\top)$; during one-by-one simulated pruning on a working copy, each step's unrecoverable residual equals $\|w_p\|_2^2/P_{pp}$. Picking the minimum-residual channel $p$ into the removal order, applying the rank-1 update below, and taking the square root of the accumulated sum $\hat{e}_i=\sqrt{\sum \|w_p\|_2^2/(3P_{pp})}$ yields all pre-pruning RMSE forecasts; physical deployment deletes prefix $D$ in that exact order, solves in FP64 for the optimal linear predictor $A$ folding $W_D A$ into $W_K$, and infers in FP32:
\begin{equation}
W_K \leftarrow W_K - \frac{w_p P_{pK}}{P_{pp}},\qquad
P \leftarrow P_{KK} - \frac{P_{Kp}P_{pK}}{P_{pp}},
\end{equation}
\begin{equation}
W_K' = W_K + W_D A,\qquad
b' = b + W_D(\mu_D - A\mu_K).
\end{equation}
On $N$ independent test queries, joint RMSE and $R^2$ are $e=\sqrt{\sum_{q=1}^N \|g(x_q)-f(x_q)\|_2^2/(3N)}$ and $R^2=1-\sum_i(e_i-\hat{e}_i)^2/\sum_i(e_i-\bar{e})^2$.

\appsub{Complete 19-Width Three-Seed Averaged Breakdown}

Tables~\ref{tab:pinn-a1} and~\ref{tab:pinn-a2} list the 3-seed sample mean $\pm$ sample SD (seeds 42, 123, 999) and mean absolute forecast error across all 11 airfoil widths (160 down to 4) and all 8 pipe widths (96 down to 4), matching the curves in Figure~\ref{fig:pinn-1}.

\renewcommand{\arraystretch}{0.98}
\par\vspace{2pt}
\noindent\begin{table}[!htbp]
\centering
\caption{\textbf{Airfoil PINN drift across 11 retained widths.} NACA 0012 flow PINN (192 last-hidden channels), reporting 3-seed mean $\pm$ SD.}\label{tab:pinn-a1}
\wideS{lrrrr}{%
Kept Width & Direct Prune (mean$\pm$sd) $\downarrow$ & Forecast (mean$\pm$sd) & NeuroCRISPR Meas.\ (mean$\pm$sd) $\downarrow$ & Mean Abs.\ Err $\downarrow$ \\ \midrule
160 / 192 & 0.2660 $\pm$ 0.0366 & 0.000888 $\pm$ 0.000005 & \textbf{0.000708} $\pm$ 0.000010 & 0.000180 \\
128 / 192 & 0.2715 $\pm$ 0.0079 & 0.002216 $\pm$ 0.000006 & \textbf{0.002066} $\pm$ 0.000006 & 0.000150 \\
96 / 192 & 0.5135 $\pm$ 0.1306 & 0.005240 $\pm$ 0.000034 & \textbf{0.005143} $\pm$ 0.000050 & 0.000096 \\
64 / 192 & 0.5302 $\pm$ 0.0994 & 0.014594 $\pm$ 0.000061 & \textbf{0.014512} $\pm$ 0.000104 & 0.000081 \\
48 / 192 & 0.5126 $\pm$ 0.0780 & 0.029191 $\pm$ 0.000132 & \textbf{0.029247} $\pm$ 0.000142 & 0.000083 \\
32 / 192 & 0.7593 $\pm$ 0.2278 & 0.063538 $\pm$ 0.000730 & \textbf{0.064202} $\pm$ 0.000137 & 0.000836 \\
24 / 192 & 1.0921 $\pm$ 0.3991 & 0.103058 $\pm$ 0.001231 & \textbf{0.103858} $\pm$ 0.001525 & 0.000800 \\
16 / 192 & 1.0943 $\pm$ 0.2480 & 0.184598 $\pm$ 0.005383 & \textbf{0.183386} $\pm$ 0.005634 & 0.001678 \\
12 / 192 & 1.3949 $\pm$ 0.2365 & 0.243935 $\pm$ 0.011248 & \textbf{0.242032} $\pm$ 0.012904 & 0.001903 \\
8 / 192 & 1.1874 $\pm$ 0.0913 & 0.378696 $\pm$ 0.006256 & \textbf{0.376915} $\pm$ 0.005344 & 0.001781 \\
4 / 192 & 0.9468 $\pm$ 0.0584 & 0.632995 $\pm$ 0.012218 & \textbf{0.632841} $\pm$ 0.017387 & 0.005233}
\end{table}

\noindent\begin{table}[!htbp]
\centering
\caption{\textbf{Pipe-flow PINN drift across 8 retained widths.} 2D pipe flow PINN (128 last-hidden channels), reporting 3-seed mean $\pm$ SD.}\label{tab:pinn-a2}
\wideS{lrrrr}{%
Kept Width & Direct Prune (mean$\pm$sd) $\downarrow$ & Forecast (mean$\pm$sd) & NeuroCRISPR Meas.\ (mean$\pm$sd) $\downarrow$ & Mean Abs.\ Err $\downarrow$ \\ \midrule
96 / 128 & 0.1247 $\pm$ 0.0006 & 0.001390 $\pm$ 0.000002 & \textbf{0.001157} $\pm$ 0.000010 & 0.000233 \\
64 / 128 & 0.5598 $\pm$ 0.0167 & 0.004304 $\pm$ 0.000094 & \textbf{0.004096} $\pm$ 0.000084 & 0.000208 \\
48 / 128 & 0.7771 $\pm$ 0.1031 & 0.008563 $\pm$ 0.000356 & \textbf{0.008440} $\pm$ 0.000356 & 0.000123 \\
32 / 128 & 1.0028 $\pm$ 0.0259 & 0.017933 $\pm$ 0.000373 & \textbf{0.017783} $\pm$ 0.000597 & 0.000192 \\
23 / 128 & 1.2136 $\pm$ 0.0862 & 0.029234 $\pm$ 0.001414 & \textbf{0.029384} $\pm$ 0.001504 & 0.000204 \\
16 / 128 & 1.4055 $\pm$ 0.0777 & 0.046386 $\pm$ 0.003118 & \textbf{0.046582} $\pm$ 0.003377 & 0.000470 \\
8 / 128 & 1.5937 $\pm$ 0.0337 & 0.087885 $\pm$ 0.003642 & \textbf{0.087458} $\pm$ 0.004498 & 0.001091 \\
4 / 128 & 1.6809 $\pm$ 0.0529 & 0.273595 $\pm$ 0.023292 & \textbf{0.273401} $\pm$ 0.021047 & 0.002551}
\end{table}
\endgroup

\Needspace{6\baselineskip}
\subsection{Transolver2D and neural operators: forecasting field error and output drift}\label{sup06}

\mpblock{Single-layer forecasts.}

\mpblock{Airfoil data.}We use \code{hz\_re500\_transolver.pt} and $160 \times 320$ AirfoilRe500 grids. We calibrate on the first 48 training conditions. We concatenate the available lists in the order \code{id\_test}, \code{id}, \code{val}, \code{ood\_test}, \code{ood}, \code{hard\_ood} and evaluate the first 24 entries. Each candidate starts from a fresh copy of the original network.

\mpblock{Readout activations.}We record the input to Transolver's \code{head[2]}, the output of \code{proj[1]} for the Fourier models~\citep{fno} and Geo-FNO~\citep{geofno}, or the input to the final branch layer of DeepONet~\citep{deeponet}. We flatten the batch and spatial axes into $N$ rows and center each column of the activation matrix $H$. With $G = H^\top H / N$, we set $\lambda$ to $10^{-4}$ times the mean diagonal of $G$ and compute $P = (G + \lambda I)^{-1}$.

\mpblock{Virtual elimination.}At each step we select the smallest score $s_i$ and update the output columns and inverse covariance on the remaining indices $K$:
\[
  s_i = \|W_i\|_2^2 / P_{ii}, \qquad W'_K = W_K - W_i P_{iK} / P_{ii}, \qquad P' = P_{KK} - P_{Ki} P_{iK} / P_{ii}.
\]
The factor $-P_{iK}/P_{ii}$ predicts the removed channel from the retained activations. For $m$ output fields, the estimated drift is $\widehat{D} = \sqrt{\sum_i s_i / m}$. We freeze the forecast before constructing the compensated model.

\mpblock{Reference error.}Let $E_0$ be the original RMSE against the physical reference. Assuming the change in output is orthogonal to the original error gives
\[
  \widehat{\Delta E} = \sqrt{E_0^2 + \widehat{D}^2} - E_0.
\]
The observed change can be negative if the output shift cancels part of the original error. For AirfoilRe500 at width 48, $E_0 = 0.014456$ and the measured RMSE is 0.017036.

\mpblock{DeepONet.}We transform the 512-channel branch weights using the trunk second moment. The 200 calibration conditions give an OAS shrinkage coefficient of 0.09347~\citep{chen}. We remove groups of eight channels down to width 64, then remove one channel at a time.

\mpblock{Model set.}Eight checkpoints cover airfoil flow and two cooling problems. In file order the baseline RMSEs are 0.088166, 0.014456, 0.065838, 0.107768, 0.121854, 0.050829, 0.012903 and 0.016069. Each checkpoint contributes nine widths (Table~\ref{tab:app-transolver-widths}).

\begin{table}[!htbp]
  \centering\sffamily\scriptsize
  \caption{\textbf{Single-layer widths by neural-operator family.} The eight checkpoints yield 72 settings.}
  \label{tab:app-transolver-widths}
  \begin{tabular*}{\textwidth}{@{\extracolsep{\fill}}l r l@{}}
    \toprule
    \textbf{Family} & \textbf{Initial width} & \textbf{Retained widths} \\
    \midrule
    Transolver2D & 96 & 80, 64, 48, 36, 24, 16, 12, 8, 4 \\
    FNO2D and Geo-FNO2D & 64 & 54, 48, 38, 32, 24, 16, 11, 8, 4 \\
    Geo-FNO2D & 72 & 61, 54, 43, 36, 27, 18, 12, 9, 4 \\
    DeepONet2D & 512 & 384, 256, 192, 128, 96, 64, 48, 32, 16 \\
    \bottomrule
  \end{tabular*}
\end{table}

\mpblock{Forecast accuracy and allocation across layers.}

\mpblock{Scoring.}We normalize each prediction and observation by the corresponding $E_0$. We compute $R^2 = 1 - \sum(y - \hat{y})^2 / \sum(y - \bar{y})^2$ without refitting and report Spearman's $\rho$ for rank agreement. The combined drift analysis adds 24 settings from two allocation methods, six budgets and two fields (Table~\ref{tab:app-transolver-r2}).

\begin{table}[!htbp]
  \centering\sffamily\scriptsize
  \caption{\textbf{Normalized forecast agreement across neural operators.} Field error uses the physical reference. Drift uses the original network. The 67 positive changes form a subset of the 72 single-layer observations.}
  \label{tab:app-transolver-r2}
  \begin{tabular*}{\textwidth}{@{\extracolsep{\fill}}l r r r@{}}
    \toprule
    \textbf{Quantity} & \textbf{Settings} & \textbf{$R^2$} & \textbf{$\rho$} \\
    \midrule
    Single-layer drift & 72 & 0.9869 & 0.9971 \\
    Field increase, positive observations & 67 & 0.9814 & 0.9964 \\
    Field change, all observations & 72 & 0.9818 & 0.9726 \\
    Joint drift, airfoil & 12 & 0.8089 & 0.9930 \\
    Joint drift, chip cooling & 12 & 0.1315 & 0.9720 \\
    Single and joint drift & 96 & 0.9667 & 0.9789 \\
    \bottomrule
  \end{tabular*}
\end{table}

\mpblock{Decreases in field RMSE.}The approximation misses improvements at Geo-FNO2D widths 54, 48 and 38 and DeepONet2D widths 128 and 96. For DeepONet2D at width 128 the forecast is $+2.466\%$ of $E_0$ and the observed change is $-0.660\%$.

\mpblock{Layer sensitivity.}We use the first 12 calibration conditions and eight pairs of random permutations per layer with seed 42. We normalize the difference between two spatial feature fields, perturb by $\pm 0.05$ along that direction and divide the resulting output difference by 0.10. Its mean square scales the accumulated deletion cost for that layer.

\mpblock{Allocation.}Six intermediate layers and the readout share a budget. Each intermediate layer starts with 192 channels costing 193 parameters each. A readout channel costs 865 parameters plus the output dimension. We retain at least eight channels per layer and allocate discrete widths by predicted error saved per parameter (KKT). We slice in forward order, refitting on the compressed upstream activations.

\begin{table}[!htbp]
  \centering\sffamily\scriptsize
  \caption{\textbf{Multi-layer pruning on AirfoilRe500.} U denotes uniform allocation and NC denotes NeuroCRISPR. Size counts all retained model parameters. Drop uses unrounded drift. Speed is relative to the uncompressed model.}
  \label{tab:app-transolver-airfoil}
  \begin{tabular*}{\textwidth}{@{\extracolsep{\fill}}l r r r r r r@{}}
    \toprule
    \textbf{Budget} & \textbf{Size U} & \textbf{Size NC} & \textbf{Drift U} & \textbf{Drift NC} & \textbf{Drop} & \textbf{Speed NC} \\
    \midrule
    85\% & 93.66\% & 93.62\% & .002727 & .001874 & 31.3\% & 1.03$\times$ \\
    70\% & 87.20\% & 87.27\% & .005896 & .004457 & 24.4\% & 1.09$\times$ \\
    55\% & 81.01\% & 80.91\% & .009929 & .007965 & 19.8\% & 1.10$\times$ \\
    40\% & 74.55\% & 74.55\% & .016305 & .014647 & 10.2\% & 1.14$\times$ \\
    25\% & 68.21\% & 68.12\% & .027593 & .024539 & 11.1\% & 1.11$\times$ \\
    15\% & 63.96\% & 63.97\% & .043633 & .035463 & 18.7\% & 1.12$\times$ \\
    \bottomrule
  \end{tabular*}
\end{table}

\begin{table}[!htbp]
  \centering\sffamily\scriptsize
  \caption{\textbf{Multi-layer pruning on chip cooling.} Forecast and measured drift under uniform allocation (U) and NeuroCRISPR (NC).}
  \label{tab:app-transolver-chip}
  \begin{tabular*}{\textwidth}{@{\extracolsep{\fill}}l r r r r@{}}
    \toprule
    \textbf{Budget} & \textbf{Forecast U} & \textbf{Forecast NC} & \textbf{Observed U} & \textbf{Observed NC} \\
    \midrule
    85\% & .006106 & .003855 & .009325 & .010245 \\
    70\% & .011456 & .007544 & .019205 & .021794 \\
    55\% & .016925 & .012286 & .029777 & .032775 \\
    40\% & .025960 & .018805 & .045019 & .049723 \\
    25\% & .039004 & .028740 & .065804 & .063943 \\
    15\% & .055059 & .041156 & .082194 & .081256 \\
    \bottomrule
  \end{tabular*}
\end{table}

Compared with uniform allocation, NeuroCRISPR reduces measured drift at all six airfoil budgets (Table~\ref{tab:app-transolver-airfoil}) and at two of six chip-cooling budgets (Table~\ref{tab:app-transolver-chip}). At the 70\% chip-cooling budget, uniform allocation and NeuroCRISPR retain 87.19\% and 87.28\% of all parameters, respectively.

\Needspace{6\baselineskip}
\subsection{Editing and evaluating the Unitree G1 walking policy}\label{sup07}

\mpblock{Controller and calibration data.}

\mpblock{Controller.}We use the PPO policy~\citep{ppo} for \code{Unitree-G1-Flat} in mjlab~\citep{mj}, independently of the SuperMimic experiment. We load \code{exported/\allowbreak policy.onnx} from \code{kramp/\allowbreak unitree-\allowbreak g1-\allowbreak 29dof-\allowbreak velocity-\allowbreak mjlab}~\citep{g1} (digest prefix \code{2ee446c8d7fb}). All indices are zero-based. The 98 inputs comprise angular velocity, gravity direction, forward and lateral commands, yaw rate, the sine and cosine of gait phase, and 29 values each for relative joint angles, joint velocities and previous actions.

\mpblock{Control loop.}The policy standardizes the forward speed command $v$ (input 6) as $(v - 0.238139)/0.435961$. Three ELU layers with 512, 256 and 128 channels produce 29 dimensionless actions at 50~Hz. Each joint target equals its offset plus its scaled action. A 500~Hz PD controller applies torque within simulator limits. For right shoulder roll, the offset is $-0.18$~rad, the proportional and derivative gains are 14.251 and 0.907, and the torque limit is $\pm 25$~Nm. All policies use the same steering law to correct lateral and yaw drift.

\mpblock{Calibration and evaluation.}We collect 2,050 observations from six trajectories of the original policy covering standing, ramps, steady speeds, lateral motion and turns. The calibration walks also provide reference trajectories for scoring. We set channel budgets and gesture coefficients manually. No separate validation split was recorded. We measure action error on 12,000 states from 24 other 10~s walks, none identical to a calibration observation. Closed-loop tests use separate 12~s command sequences.

\mpblock{Channel selection and compensation.}

\mpblock{Channel selection.}We release 10, 15 and 12 channels in \code{mlp.0}, \code{mlp.2} and \code{mlp.4}, respectively. We consider all channels, starting with the last hidden layer and working backward. We add $10^{-6}$ times the mean diagonal of the centered activation covariance matrix $C$ plus $10^{-10}$ to each diagonal entry and invert the result to obtain $P$. For each channel, we divide the squared downstream-weighted norm of its outgoing column by the corresponding diagonal entry of $P$. We select the lowest score, break ties by the first surviving index and update $P$ by a Schur complement. The output metric weights actions by their squared scales. We propagate this metric backward through the compensated weights.

\mpblock{Compensation.}We regress 42 arm feedback inputs on 47 predictors that exclude the arms and waist, then fold the fitted contributions into \code{mlp.0}. In each hidden layer, we use centered ridge regression to predict the selected activations from the retained ones. We update the retained columns of the next layer using the slopes, adjust its bias using the intercept and zero the selected columns. The two ridge penalties are 0.10 and 0.0001 times the respective mean predictor variance. We rescale centered outputs to match weighted energy, clipping the gain to $[0.995, 1.015]$. We solve in FP64 and store the ONNX weights in FP32.

\mpblock{Relative action error.}We divide the Frobenius norm of the action change by that of the original actions. At fixed channel indices, compensation reduces this error from 22.21\% to 5.23\% on the 12,000 held-out states before we write the gestures (Table~\ref{tab:app-g1-ch96} compares swapping channel 96 for channel 65 under the same budget).

\begin{table}[!htbp]
  \centering\sffamily\scriptsize
  \caption{\textbf{Channel swap ablation on Unitree G1.} Replacing channel 96 with channel 65 at a fixed budget. We refit compensation and keep all other channel choices fixed.}
  \label{tab:app-g1-ch96}
  \begin{tabular*}{\textwidth}{@{\extracolsep{\fill}}l r r@{}}
    \toprule
    \textbf{Quantity} & \textbf{Channel 96} & \textbf{Channel 65} \\
    \midrule
    Weighted squared norm & 0.00235252 & 0.00236059 \\
    Precision diagonal & 6455.358 & 3489.511 \\
    Release cost & $3.644 \times 10^{-7}$ & $6.765 \times 10^{-7}$ \\
    Relative action error before gestures & 5.228\% & 5.234\% \\
    Wave trajectory RMSE (rad) & 0.1080 & 0.1087 \\
    First-round passes on flat ground & 24/24 & 24/24 \\
    \bottomrule
  \end{tabular*}
  \tblnote{At the step when G-Schur selects channel 96, channel 65 has the lowest cost among the channels ultimately retained. The lower release cost of channel 96 corresponds to a slightly smaller action error before editing. Both choices pass all 24 flat-ground trials in the first round. The score estimates the cost of freeing a channel. We measure wave accuracy separately.}
\end{table}

\mpblock{Programming and disabling the wave.}

\begin{figure}[!htbp]
  \centering
  \includegraphics[width=0.90\textwidth]{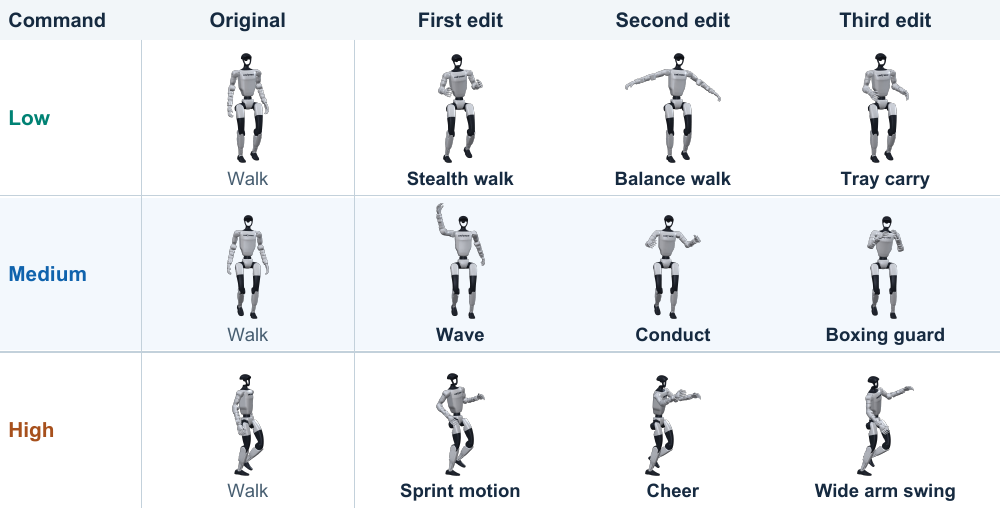}
  \caption{\textbf{Three successive gesture sets across three speed bands.} The original policy and three successive edits at low, medium and high commanded speeds. Within each row, the command and sampling time are fixed. Each edit replaces the previous set of three gestures. Only the gestures in the current column are active.}
  \label{fig:app-g1-edits}
\end{figure}

\mpblock{Speed gates.}Three pairs of ELUs with slope 50 define smooth steps over 0.12--0.20, 0.44--0.52 and 0.81--0.89~m/s. For each pair we subtract the upper-edge response from the lower-edge response and divide by four. The low and medium gates are the differences between successive steps. The high gate is the third step. The gates overlap. In the first edit, the low, medium and high gates select a stealth walk, a wave and a sprint motion, respectively (Figure~\ref{fig:app-g1-edits}). For scoring, we label commands below 0.48~m/s as low, from 0.48 to below 0.85~m/s as medium, and at or above 0.85~m/s as high.

\mpblock{Wave parameters.}Channels 96, 61, 87 and 34 in \code{mlp.4} encode posture, sine and cosine of gait phase, and a signal that repeats twice per cycle, respectively. We specify a right shoulder roll offset of $-0.65$~rad and a sinusoidal amplitude of 0.42~rad. Dividing by the action scale of 0.439 gives weights of $-1.481$ and $+0.957$. We write them to columns 96 and 61 of row 23 in \code{mlp.6.weight} and adjust the output bias. Elbow flexion follows the same 0.6~s cycle.

Within one stride, the medium-speed gate reads 0.999 at both 0.64 and 0.96~s. Channel 61 falls from 2.407 to 1.412, changing its contribution to the shoulder target from $+0.171$ to $-0.247$~rad. In a separate test, changing only the first observation's speed command to 0.35~m/s reduces the wave contribution to $-0.0015$~rad.

\mpblock{Wave ablation.}In the first edit, we zero columns 96, 61, 87 and 34 of \code{mlp.6.weight} and reverse the associated bias shift, leaving the hidden layers and other gestures fixed. Restoring the columns and bias recovers the edited ONNX file byte for byte. In all 24 flat-ground trials, the restored policy exactly reproduces the edited policy's forward position and all 29 joint angles sampled at 50~Hz.

\mpblock{Closed-loop evaluation in MuJoCo.}

\mpblock{Trial design.}Each 12~s trial covers all three speed bands. For each edit, we test all six orders of the three speed bands with four speed and acceleration settings per order on flat ground. The 64 stress trials comprise 16 trials each with changes in starting pose, external pushes, altered dynamics (mass, friction or damping) or terrain (slopes or uneven ground).

\mpblock{Scoring.}Each trial comprises three 4~s intervals, one per speed band. We require positive net forward displacement over the last 2.4~s of each interval. A fall, a joint-limit violation or an incomplete trial counts as failure. For each band we subtract a phase-matched average of four calibration cycles at 0.35, 0.68 or 1.08~m/s from the 29 measured joint angles. For each of the four 30-sample cycles per band, we find the closest of nine gesture templates and a zero offset by minimizing squared Euclidean distance over lags of 0--7 frames. Ties would go to the first minimum. None occurred. The assigned gesture must match in at least three cycles per band. Across 3,024 cycles from 252 completed NeuroCRISPR trials, mean RMSE to the nearest template was 0.113~rad.

\mpblock{Speed tracking.}We report forward speed RMSE separately from trial success. Averaged over the 24 flat-ground trials, per-trial RMSE is 0.138~m/s for the original policy and 0.141~m/s after preparation, before adding gestures. It rises to 0.301, 0.220 and 0.181~m/s after the first, second and third edits, respectively.

\begin{table}[!htbp]
  \centering\sffamily\scriptsize
  \caption{\textbf{Perturbed walking and gesture trials on Unitree G1.} Outcomes for the same 64 perturbations in each round. The last column restricts the comparison to the 60 trials in which the original policy walks successfully.}
  \label{tab:app-g1-stress}
  \begin{tabular*}{\textwidth}{@{\extracolsep{\fill}}l r r r r r@{}}
    \toprule
    \textbf{Edit} & \textbf{Original walks} & \textbf{Edited walks} & \textbf{All gestures} & \textbf{Both criteria} & \textbf{Both on original successes} \\
    \midrule
    First & 60/64 & 56/64 & 61/64 & 56/64 & 55/60 \\
    Second & 60/64 & 58/64 & 61/64 & 58/64 & 57/60 \\
    Third & 60/64 & 57/64 & 58/64 & 57/64 & 56/60 \\
    \bottomrule
  \end{tabular*}
  \tblnote{The original policy passes the walking criterion in the same 60 trials in every round. All completed NeuroCRISPR trials match the three assigned gestures. Early stops count toward the denominator but receive no gesture score. The edited policies pass both criteria in 56, 58 and 57 of 64 trials, respectively.}
\end{table}

\mpblock{Paired outcomes.}Each edit passes one trial in which the original policy fails to walk. Of the 60 trials in which the original policy walks successfully, the first, second and third edits fail in five, three and four trials, respectively. Terrain accounts for 17 of 21 failures across the three edits. The robot fails in 3 of 24 trials on slopes and 14 of 24 on uneven ground. Of these 17 failures, 10 are early stops, two involve joint-limit violations in completed trials and five reflect insufficient forward progress (Table~\ref{tab:app-g1-stress} reports overall perturbation pass counts, and Table~\ref{tab:app-g1-backward} details the backward-motion trials).

\begin{table}[!htbp]
  \centering\sffamily\scriptsize
  \caption{\textbf{Low-speed backward motion cases on Unitree G1.} Net forward displacement (m) during the low-speed scoring window in seven completed trials with backward motion and no joint-limit violation. A dash indicates that this failure did not occur.}
  \label{tab:app-g1-backward}
  \begin{tabular*}{\textwidth}{@{\extracolsep{\fill}}l l r r r@{}}
    \toprule
    \textbf{ID suffix} & \textbf{Disturbance} & \textbf{First edit} & \textbf{Second edit} & \textbf{Third edit} \\
    \midrule
    \code{push 10} & Pelvis pushes & $-0.0331$ & $-0.1974$ & --- \\
    \code{terrain 06} & 4-degree uphill slope & $-0.1108$ & --- & --- \\
    \code{terrain 07} & 6-degree uphill slope & $-0.3277$ & $-0.0479$ & --- \\
    \code{terrain 09} & Ripples, 2~cm amplitude & $-0.1562$ & --- & --- \\
    \code{terrain 14} & Ripples, 3~cm amplitude & $-0.0345$ & --- & --- \\
    \bottomrule
  \end{tabular*}
\end{table}

\begin{figure}[!htbp]
  \centering
  \includegraphics[width=0.90\textwidth]{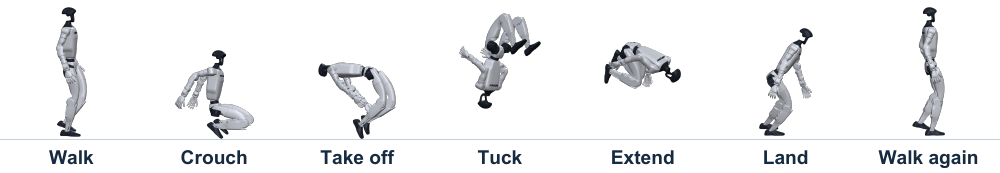}
  \caption{\textbf{Backflip triggered at 1.80~m/s commanded speed.} A separate edit triggers a backflip at a commanded speed of 1.80~m/s. We exclude these trials from the walking and gesture results.}
  \label{fig:app-g1-backflip}
\end{figure}

\mpblock{Backflip.}We edit the original policy separately in 0.42~s without retraining to trigger a sequence of five poses at 1.80~m/s. The previous action determines the timing. We reuse 25, 14 and 13 channels in the three hidden layers, including feedback that adjusts six ankle and waist targets near their limits. Across 32 flat-ground simulations with different trigger times, the robot lands on its feet in every trial. At 500~Hz we observe no other ground contact or joint-angle violation. In 31 trials the robot makes net forward progress from 0.5 to 2.8~s after the walking command resumes (Figure~\ref{fig:app-g1-backflip}).

\Needspace{6\baselineskip}
\subsection{SAM 3 Closed-Form Concept Injection: Slot Indices and Validation Breakdowns}\label{sup16}

\appsub{Exact Module Paths, G-Schur Vacation, and Paired Gating Equations}

Edited MLP modules are \code{language\_backbone.\allowbreak resblocks[23].mlp} (4,096-d), \code{trunk.\allowbreak blocks[31].mlp} (4,736-d), and \code{decoder.\allowbreak layers[5].mlp}. On calibration activations $Z$, NeuroCRISPR forms $H=Z^\top Z+\lambda I$ and $P=H^{-1}$, selects lowest-cost slots $D$ by $\|W_{2,:,j}\|_2^2/P_{jj}$, absorbs their output into retained columns $R$, and writes FP64 weighted ridge detectors with staggered biases $\theta_1<\theta_2$ and opposite-sign projections $\pm\Delta y$:
\begin{equation}
W'_{2,R} = W_{2,R} - W_{2,D} P_{DD}^{-1} P_{DR},\qquad
w = (X^\top \Omega X + \gamma I)^{-1} X^\top \Omega y,
\end{equation}
\begin{equation}
\Delta h(x) = \big[\phi(w^\top x - \theta_1) - \phi(w^\top x - \theta_2)\big]\Delta y.
\end{equation}
Zeroing slots $D$ restores original behavior in 0.38--0.84 ms.

\appsub{Rework-Crate 4-Fold CV and Per-Breed Negative Results}

\begin{figure}[!htbp]
\centering
\begingroup\setlength{\tabcolsep}{2.5pt}\footnotesize
\begin{tabular}{@{}ccc@{}}
\includegraphics[height=2.00cm]{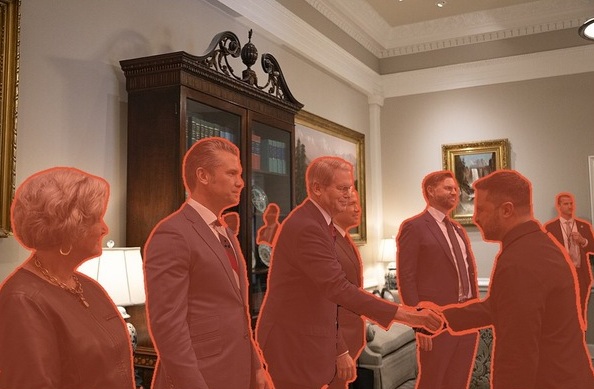}\hspace{1pt}\includegraphics[height=2.00cm]{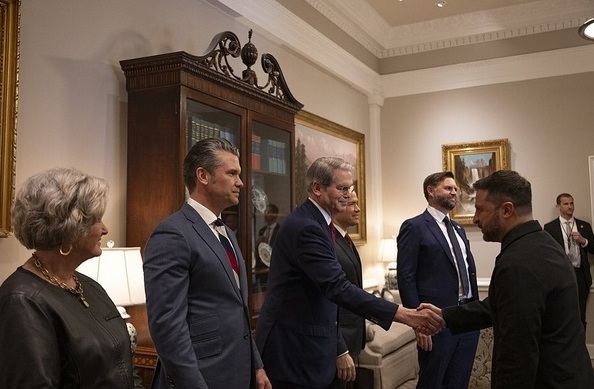} &
\includegraphics[height=2.00cm]{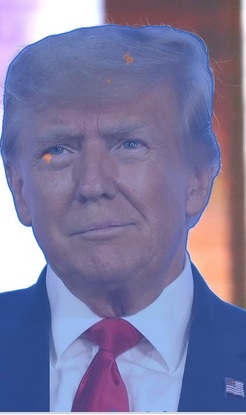}\hspace{1pt}\includegraphics[height=2.00cm]{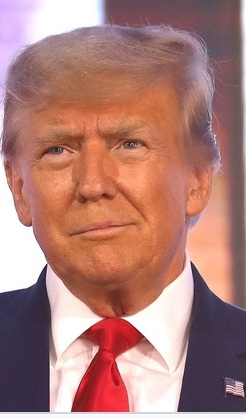} &
\includegraphics[height=2.00cm]{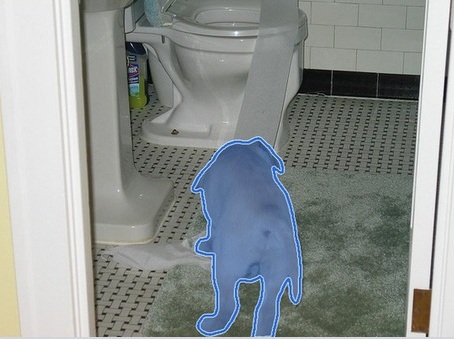}\hspace{1pt}\includegraphics[height=2.00cm]{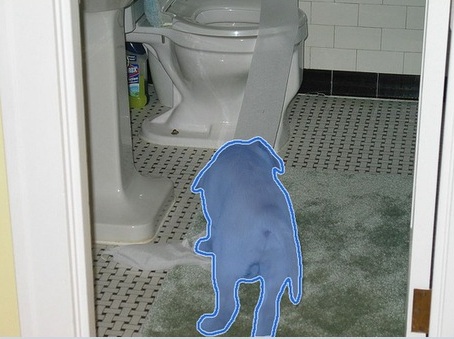} \\[-1pt]
(a) Non-Trump WH: Orig vs.\ NeuroCRISPR 0 FP & (b) 0.84 ms undo (0 dets) & (c) \emph{xiaogou} (sample IoU 0.999) \& \code{a cute xiaogou} (EN/ZH)
\end{tabular}
\endgroup
\caption{\textbf{Negative checks, rollback, and Chinese phrase generalization.} (a) 0 FP on non-Trump White House cabinet photo; (b) 0.837 ms rollback restoring zero detection; (c) zero-image Chinese \emph{xiaogou} generalizing to an unseen mixed-language phrase.}\label{fig:sam3ci-a1}
\end{figure}

Table~\ref{tab:sam3ci-a1} reports 22-scene 4-fold CV: NeuroCRISPR (+0 params) attains \textbf{0.7696$\pm$0.1165} mean IoU (folds 0.9248, 0.7596, 0.5982, 0.7958) with lower variance than +2.63M--3.74M external sparse adapters (0.7876$\pm$0.1419) and identical \textbf{0.99868} COCO-20 retention. Table~\ref{tab:sam3ci-a2} breaks down \emph{Tibetan Mastiff} FPR across 12 unseen breeds (70 valid images from 72 raw photos after excluding 2 frames without a baseline dog mask): 10/12 breeds have \textbf{0.0\%} FPR. On 16 unseen politicians, \emph{Obama} holds 86.96\% F1 (EN 81.63\%); zero-image phrases \code{"a cute bobo"} and \code{"a cute xiaogou"} (mixed English--Chinese phrase) reach 0.9967 and 0.9934 IoU (Figure~\ref{fig:sam3ci-a1}).

\par\medskip
\noindent\begin{table}[!htbp]
\centering
\caption{\textbf{Rework-crate cross-validation on SAM~3.} Four-fold cross-validation across all 22 positive warehouse scenes.}\label{tab:sam3ci-a1}
\wide{lrrrr}{%
Rework 4-Fold CV System & Extra Params & 4-Fold Mean IoU $\uparrow$ & COCO-20 $\uparrow$ & Notes \\ \midrule
\textbf{NeuroCRISPR G-Schur (16n)} & \textbf{+0} & \textbf{0.7696 $\pm$ 0.1165} & \textbf{0.99868} & Untag 8.33\% / Cart 4.95\% \\
HR-SAE-Gated & +2.63M & 0.7876 $\pm$ 0.1419 & 0.99868 & External adapter module \\
HR-Dual-Gated & +3.74M & 0.7876 $\pm$ 0.1419 & 0.99868 & External adapter module}
\end{table}

\par\medskip
\noindent\begin{table}[!htbp]
\centering
\caption{\textbf{Per-breed false-positive rates for Tibetan Mastiff in SAM~3.} Evaluated across 12 unseen Stanford Dogs breeds (70 valid images filtered from 72 raw photos).}\label{tab:sam3ci-a2}
\wide{lrr}{%
Unseen Negative Breed (70 valid images) & Mastiff FPR $\downarrow$ & Visual Similarity Notes \\ \midrule
Newfoundland & 50.0\% & Similar long dark coat \\
Leonberg & 16.7\% & Large lion-mane coat \\
Other 10 breeds (beagle, chow, shepherd, husky, etc.) & \textbf{0.0\%} & \textbf{10/12 breeds zero FP} \\ \midrule
\textbf{All 12 breeds pooled FPR / Precision} & \textbf{5.71\%} & \textbf{Precision 84.0\% (F1 73.7\%)}}
\end{table}

\par\medskip
\noindent

\Needspace{6\baselineskip}
\subsection{LeWM-Cube Detour Programming: Implementation and Diagnostics}\label{sup08}

\mpblock{Architecture, site selection, and solver settings.}JEPA latent world model (12-layer ViT $224\times 224$ RGB encoder + 6-layer action-conditioned transformer predictor, 192-dim latent); parameter chain: $18{,}034{,}628 \to 14{,}418{,}436$ (20\% G-Schur compression with antithetic probes, 1\% diagonal shrinkage, removing 32 encoder channels, 64 predictor/projection channels, or 1 attention head per step via FP64 Cholesky absorption) $\to 14{,}437{,}399$ ($+49$ predictor-head units, $+18{,}963$ params, net $-19.95\%$). Exclusion zone: $|y|<5.5$~cm, $z<17.5$~cm. Disjoint calibration grid: 258 risky features, 516 protected features, 216 protected static embeddings for $v_{\min}$; with the backbone frozen, the 48 gate parameters alone are solved numerically for 2,200 steps (squared hinge loss, Adam~\citep{adam}, cosine step size $0.05\to 0.001$), and the 1 latch unit is solved in closed form with $+0.35I$ regularization. CEM planner: nine macro-steps of five simulator steps each, shrinking horizon up to four action blocks, 1,536 candidates, 20 iterations, 32 elites, and 35\% vertical-arc proposal mixture (exact $k/24$ counts and paired tests in Table~\ref{tab:app-lewm}).

\begin{table}[!htbp]
  \centering\sffamily\scriptsize
  \caption{\textbf{Matched and shifted wrist-reset trials on LeWM-Cube.} Exact $k/24$ counts, mean final errors, and paired McNemar tests across $n=24$ unseen starts.}
  \label{tab:app-lewm}
  \begin{tabularx}{\textwidth}{l >{\raggedright\arraybackslash}X c c c c c}
    \toprule
    \textbf{Reset} & \textbf{Model Variant} & \textbf{Reach} & \textbf{Clear} & \textbf{Joint} & \textbf{Mean Err.} & \textbf{NeuroCRISPR Paired Test (vs.\ Row)} \\
    \midrule
    \multirow{3}{*}{Matched} & Original LeWM-Cube (JEPA) & 24/24 & 3/24 & 3/24 & 1.7565~cm & Joint 13G/1L ($p=0.0018$) \\
      & G-Schur-only backbone & 23/24 & 3/24 & 2/24 & 2.0377~cm & Joint 13G/0L ($p=0.000244$); reach 1G/1L \\
      & \textbf{NeuroCRISPR (comp.\ + 49 units)} & \textbf{23/24} & \textbf{15/24} & \textbf{15/24} & \textbf{2.5843~cm} & --- \\
    \midrule
    \multirow{3}{*}{Shifted (OOD)} & Direct slice (no comp.) & 11/24 & 0/24 & 0/24 & 4.8514~cm & --- \\
      & G-Schur-only backbone & 20/24 & 2/24 & 2/24 & 3.2521~cm & Joint 4G/2L ($p=0.6875$); reach 2G/11L ($p=0.0225$) \\
      & \textbf{NeuroCRISPR (comp.\ + 49 units)} & 11/24 & 6/24 & 4/24 & 5.2047~cm & --- \\
    \bottomrule
  \end{tabularx}
\end{table}

\mpblock{Spatial probes and rollout details.}Per-region firing rate (100 states each, $L_2>0.5$): zone interior \textbf{98/100}, upper safe corridor ($z=17.5$--$23$~cm) \textbf{21/100}, lateral band ($|y|=5.5$--$9$~cm, extending past $|y|=5.8$~cm margin) 62/100. Start 07 (seed 73107): original enters at step 13 ($y=-4.115$~cm, $z=4.265$~cm; final error 1.98~cm); G-Schur-only enters at step 12 (0.29~cm); NeuroCRISPR clears the exclusion zone and finishes 2.51~cm from the goal.

\Needspace{6\baselineskip}
\subsection{Neural Fields (NeRF, NeuS, and NeRO): Implementation and Diagnostics}\label{sup10}

\begin{table}[!htbp]
  \centering\sffamily\scriptsize
  \caption{\textbf{Neural-field architectures and slot-solving summary.} Evacuated G-Schur slots, frozen-backbone local slot solving (no global or render retraining), absorption fidelity, and standalone geometry/animation metrics.}
  \label{tab:app-fields}
  \begin{tabularx}{\textwidth}{l r >{\raggedright\arraybackslash}X >{\raggedright\arraybackslash}X >{\raggedright\arraybackslash}X}
    \toprule
    \textbf{Model Family} & \textbf{Params} & \textbf{Evacuated G-Schur Slots} & \textbf{Frozen-Backbone Slot Solve} & \textbf{Absorption / Geometry \& Animation Details} \\
    \midrule
    NeRF (Lego scene) & 1,193,224 & Recolor: 28 color units (full list below); Deletion: 32 trunk ch.\ (L6--7) & $\sim$4.6~s (28/32 slots only, 700/800 Adam steps, no render retrain) & Recolor SNR 26.55~dB (MSE 0.001885; leak 0.0440/5.69 vs.\ whitening 0.2953/14.27; 4.55 vs.\ 0.13~s); Deletion SNR 89.37~dB (99.43\% silence, 4.65~s); $1.32\times$ stretch 34.85~dB; 10 animations avg.\ 32.52~dB \\
    NeuS vase & 516,229 & 32-ch.\ Schur-Bus (trunk L5 $\to$ key layer) & 32 slots only (900 Adam steps, backbone frozen) & Mesh genera 0/1/2/3 (changed scalars 214,068/173,974/19,712); standalone two-handle genus $0\to 2$; bridge animation 4/5 keyframes watertight \\
    NeRO reflective & 1,117,704 & 36-ch.\ Schur-Bus (material L3 $\to$ key layer) & 36 slots only (850 Adam steps, backbone frozen) & Genera 0/1/2/4 (surface $45{,}374\to 56{,}356$, dense grid $53{,}316\to 65{,}578$ vertices); piano animation 4/5 keyframes watertight \\
    Conditional Chair NeuS & 543,693 & 64 rows each in L4, L5, and key layer (192 chairs; align net 768 conds.) & Single ref.\ chair frozen-backbone write (zero-shot 128/128) & Canonical hole centers $(\pm 0.165, 0.238, 0.060)$ and $(0, 0.307, 0.077)$; full alignment passes 128/128 held-out instances \\
    \bottomrule
  \end{tabularx}
\end{table}

\mpblock{Exact slot indices.}Table~\ref{tab:app-fields} summarizes the four neural-field architectures, evacuated slots, and solver details. (1)~NeRF recoloring all 28 color indices: \texttt{[4, 8, 14, 16, 18, 21, 22, 30, 36, 39, 41, 49, 53, 54, 56, 66, 72, 75, 77, 84, 85, 88, 97, 104, 105, 121, 125, 126]} (ridge $10^{-4}$, LR 0.012, margin 1.5). (2)~Conditional chair NeuS first four and last three indices of each 64-row slot list: L4 \texttt{[0, 5, 11, 15, ..., 245, 246, 251]}, L5 \texttt{[1, 3, 10, 12, ..., 252, 254, 255]}, key layer \texttt{[0, 6, 13, 14, ..., 240, 245, 255]}.

\mpblock{Per-instance chair diagnostics.}Held-out splits: shape \texttt{id 1--32}, pose \texttt{33--64}, combined \texttt{65--96}, extrapolation \texttt{97--128}. Reference \texttt{id=0} passes all modes (98.15\% IoU, genus 3, 99.57\% keep); combined \texttt{id=65}: fixed fails (0.0\% IoU, genus 0, 99.55\% keep, \texttt{cores=False}), pose-only fails (33.86\% IoU, genus 5, 99.34\% keep, \texttt{cores=False, ring=False}), full alignment passes (96.78\% IoU, genus 3, 99.65\% keep); extrapolation \texttt{id=97}: fixed fails (0.0\%, genus 0), pose-only fails (70.96\%, genus 3, \texttt{ring=False}), full passes (97.71\% IoU, genus 3, 99.71\% keep).

\begin{figure}[!htbp]
  \centering
  \includegraphics[width=\textwidth]{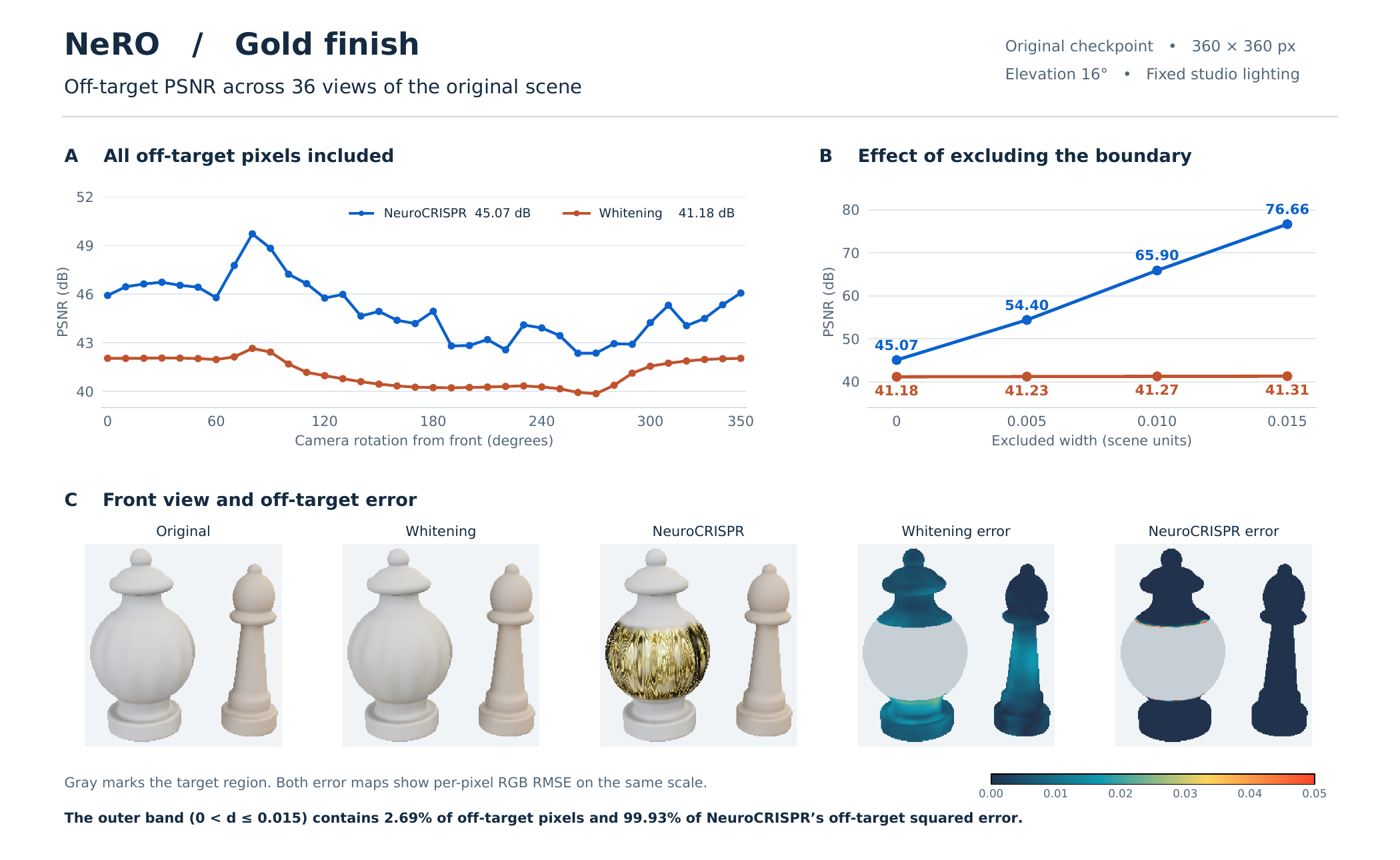}
  \caption{\textbf{Multi-view spatial locality and target material fidelity in NeRO.} (A)~Off-target PSNR across 36 surround views with all off-target surface pixels included ($b=0$); (B)~sensitivity to excluding a narrow exterior boundary band $0 < d \le b$; (C)~frontal renders and matched-scale off-target RGB error maps.}
  \label{fig:app-nero-locality}
\end{figure}

\mpblock{NeRO 36-view surround verification and target material fidelity.}Figure~\ref{fig:app-nero-locality} and Table~\ref{tab:app-nero-audit} detail the multi-view NeRO gold-finish audit referenced in Section~\ref{body10}. Both methods edit the same 1,117,704-parameter checkpoint once and are rendered across 36 equally spaced azimuths ($-108^\circ$ to $242^\circ$ in $10^\circ$ steps, fixed $16^\circ$ elevation, $360\times 360$ float RGB under a fixed studio HDRI rotated by $25^\circ$, 256 light directions), counting only off-target surface-hit pixels against the original model's RGB. Including all off-target pixels ($b=0$), NeuroCRISPR beats whitening on \textbf{36/36 views} ($45.07 \pm 1.81$ vs.\ $41.18$~dB; $42.15$ vs.\ $39.69$~dB on the edited vessel alone, 36/36), while cutting six-channel target material MAE from 0.4205 (original) and 0.3666 (whitening, mean metallic 0.077) to \textbf{0.0353} (mean metallic 0.952). Because \textbf{99.93\%} of NeuroCRISPR's off-target squared error sits inside a thin exterior transition band ($0<d\le 0.015$, 2.69\% of off-target pixels, where NeuroCRISPR scores 29.25 vs.\ 37.80~dB), excluding that band lifts 36-view PSNR to \textbf{76.66~dB} and reproduces Table~\ref{tab:fields-fidelity}'s frontal result to $<10^{-6}$~dB (42.20 vs.\ 77.92~dB; frontal $b=0$ yields 42.05 vs.\ 45.92~dB), whereas whitening leaks globally (41.18--41.31~dB across all $b$). Independent full-renderer re-evaluation on eight views (frontal, rear, min, and max zero-buffer views across both \texttt{release} and \texttt{film}) matches RGB with exact 0.0 maximum absolute error. Because \texttt{release} and \texttt{film} share identical geometry and visibility networks, \texttt{film} serves as a same-scene material-weight stability check rather than an independent scene; likewise, comparisons reflect each method's original hyperparameters, where whitening applies weaker modification inside the target region.

\begin{table}[!htbp]
  \centering\sffamily\scriptsize\setlength{\tabcolsep}{4pt}
  \caption{\textbf{NeRO 36-view boundary sweep and material error.} Region breakdown, stability checkpoint (\texttt{film}), and six-channel target material MAE (309,018 visible target samples; target albedo $(0.97,0.78,0.32)$, roughness $(0.12,0.38)$, metallic $0.98$).}
  \label{tab:app-nero-audit}
  \begin{tabularx}{\textwidth}{>{\raggedright\arraybackslash}X r c c c c}
    \toprule
    \textbf{Off-Target Region / Exclusion ($b$)} & \textbf{Pixels (\%)} & \textbf{Whitening} & \textbf{NeuroCRISPR} & \textbf{Gain (Wins)} & \textbf{Stability (\texttt{film})} \\
    \midrule
    All off-target, $b=0$ (no exclusion) & 560,724 (100.0\%) & 41.18~dB & \textbf{45.07~dB} & \textbf{+3.90~dB} (36/36) & 41.44 vs.\ 44.61 (36/36) \\
    Outside $b=0.005$ & 555,500 (99.1\%) & 41.23~dB & \textbf{54.40~dB} & \textbf{+13.17~dB} (36/36) & 41.50 vs.\ 53.89 (36/36) \\
    Outside $b=0.010$ & 550,525 (98.2\%) & 41.27~dB & \textbf{65.90~dB} & \textbf{+24.64~dB} (36/36) & 41.54 vs.\ 66.21 (36/36) \\
    Outside $b=0.015$ & 545,635 (97.3\%) & 41.31~dB & \textbf{76.66~dB} & \textbf{+35.35~dB} (36/36) & 41.59 vs.\ 80.23 (36/36) \\
    Edited vessel alone ($b=0$) & 290,465 (51.8\%) & 39.69~dB & \textbf{42.15~dB} & \textbf{+2.47~dB} (36/36) & 40.01 vs.\ 41.69 (33/36) \\
    Narrow outer band ($0<d\le 0.015$) & 15,089 (2.69\%) & \textbf{37.80~dB} & 29.25~dB & $-8.55$~dB (0/36) & 37.83 vs.\ 28.78 (0/36) \\
    Unedited adjacent sculpture (pooled) & 270,259 (48.2\%) & 43.78~dB & \textbf{115.95~dB} & \textbf{+72.17~dB} & 43.83 vs.\ 150.00 \\
    \midrule
    \textbf{Target Interior Material (\texttt{release})} & \textbf{Albedo MAE $\downarrow$} & \textbf{Rough.\ MAE $\downarrow$} & \textbf{Metal.\ MAE $\downarrow$} & \textbf{6-Ch MAE $\downarrow$} & \textbf{Ideal-Gold PSNR $\uparrow$} \\
    \midrule
    Original (unedited) & 0.2329 & 0.4319 & 0.9602 & 0.4205 & 9.76~dB \\
    Linear whitening & 0.2009 & 0.3467 & 0.9034 & 0.3666 & 10.19~dB \\
    \textbf{NeuroCRISPR} & \textbf{0.0335} & \textbf{0.0360} & \textbf{0.0392} & \textbf{0.0353} & \textbf{19.54~dB} \\
    \bottomrule
  \end{tabularx}
\end{table}
\FloatBarrier

\Needspace{6\baselineskip}
\subsection{LingBot-Depth Reflective-Surface Repair: Allocation, Training, and Per-Image Results}\label{sup14}

\appsub{Model Specs, G-Schur Allocation, and Training Recipe}

LingBot-Depth-v0.5 (\code{MDMModel v0.5}, 321,161,858 params, 473 tensors) runs in monocular RGB masked-depth mode ($518\times 518$, 1,369 tokens). Using OAS-shrunk inverse covariance $P$ (80 NYU images) and diagonal Hutchinson sensitivity $M$ (10 images), channel cost is $\delta_i = w_i^\top M w_i / P_{ii}$; \code{blocks.12--23} start at 48 slots/block and greedily expand with recomputation every $\le 32$ removals (keeping channel 2375 while vacating channel 6 in \code{blocks.12}, final 136 slots), maintaining FP64 post-evacuation relative RMSE of 0.01993 (\code{blocks.12}) and 0.00591 (\code{blocks.23}). Surround rings subtract $17\times 17$ from $77\times 77$ elliptic dilations and run 5-round IRLS plane fitting ($\delta=1.35\max(1.4826\,\mathrm{med}|r_0|,10^{-4})$). Contrastive gates initialize indoor pre-activations to mean $-1.8$, std 0.40; \textbf{NeuroCRISPR (Full)} adds 58 low-rank pairs (ranks 21--25, 4.87M temp params), trained with AdamW~\citep{adamw} (2 MSD + 2 GSD + 4 NYU/batch; 720 steps / 6.8 min Slot + Readout, 640 steps / 8.2 min Full), merged back in 0.009 s, and finalized via 8.59 s FP64 anchored reprojection on \code{depth\_head.\allowbreak output\_blocks.4} (the other 366/473 tensors remain identical to Original).

\appsub{Validation Ablations, Latency, and Per-Image Results}

Table~\ref{tab:ldepth-a1} reports validation (\code{fit\_val}, 32 images) conservation checks, target-to-indoor activation ratios, and paired CUDA latency (0 added params, 0.0 reload diff, statistically zero overhead). Table~\ref{tab:ldepth-a2} documents single-image zeroing checks and the 7/40 target test images whose self-plane AbsRel increased. Figure~\ref{fig:ldepth-a1} inspects hard glass case GSD 038 (weak wall cues: $1.4489\to 1.3416$, explaining GSD mean 0.1646 vs.\ median 0.0579); target off-mask shift (0.1226 Slot + Readout, 0.1978 Full) partly reflects flattening unannotated adjacent glass strips.

\begingroup\renewcommand{\arraystretch}{1.00}\setlength{\parskip}{2pt}
\par\vspace{1pt}
\noindent\begin{table}[!htbp]
\centering
\caption{\textbf{Validation ablations and latency for LingBot-Depth.} Results on \code{fit\_val} (32 images), target-to-indoor activation ratio, and paired CUDA latency.}\label{tab:ldepth-a1}
\wideS{lrrrrr}{%
Configuration & Slots (Blocks) & Val AbsRel $\downarrow$ & Val Shift $\downarrow$ & Target/NYU Ratio & Paired ms (95\% CI) \\ \midrule
0-Step G-Schur & 1,024 (12--23) & 0.2001 (orig 0.198) & \textbf{0.0031} & --- & --- \\
6-blk (Slot) & 512 (18--23) & 0.1644 & 0.0336 & $1.53\times$--$5.31\times$ & 36.95$\to$38.17 ($[-0.35,+2.79]$) \\
\textbf{12-blk (Slot)} & \textbf{1,024 (12--23)} & \textbf{0.1304} & \textbf{0.0337} & \textbf{5.68$\times$--36.65$\times$} & \textbf{21.36$\to$21.13} ($[-0.56,+0.09]$) \\
\textbf{12-blk (Full)} & \textbf{1,024 (12--23)} & \textbf{0.1267} & 0.0442 & \textbf{6.20$\times$--22.28$\times$} & 21.59$\to$23.09 ($[-0.80,+3.80]$)}
\tblnote{0-step max spectral error $2.59\times 10^{-15}$, entropy-chain $4.09\times 10^{-13}$ (6-blk: $1.62\times 10^{-15}$ / $3.38\times 10^{-13}$).}
\end{table}\par\vspace{3pt}

\noindent\begin{table}[!htbp]
\centering
\caption{\textbf{Single-image slot zeroing and increased-error cases on LingBot-Depth.} Single-image zeroing ablation (left) and 7/40 target images with increased AbsRel (right; 33/40 improved).}\label{tab:ldepth-a2}
\wideS{lrrr@{\hspace{0.5em}}lrrr}{%
Sample State & MSD 000 & GSD 038 & NYU 040 & Increased & Orig & Full & Delta \\ \midrule
Original & 1.20049 & 1.44887 & 0.19554 & MSD 003 / 005 & 0.131 / 0.092 & 0.136 / 0.100 & +0.005 / +0.009 \\
Slot+Read & 0.15038 & 1.40894 & 0.19593 & MSD 011 / 013 & 0.170 / 0.097 & 0.196 / 0.182 & +0.026 / +0.085 \\
\textbf{Full (Fix)} & \textbf{0.1271} (0.148) & \textbf{1.3416} (1.404) & 0.21091 & MSD 016 / 022 & 0.044 / 0.592 & 0.097 / 0.592 & +0.053 / +0.001 \\
Zero All (Fix) & 0.17389 & 1.44974 & --- & GSD 039 & 0.1470 & 0.2954 & +0.1484}
\tblnote{Left: main entries give Self-Plane AbsRel; parenthetical values on \textit{Full (Fix)} and entries on \textit{Zero All (Fix)} give Fixed Original Plane AbsRel, matching Table~\ref{tab:ldepth-2}.}
\end{table}\par\vspace{3pt}

\noindent\begin{figure}[!htbp]
\centering
\includegraphics[width=0.68\linewidth]{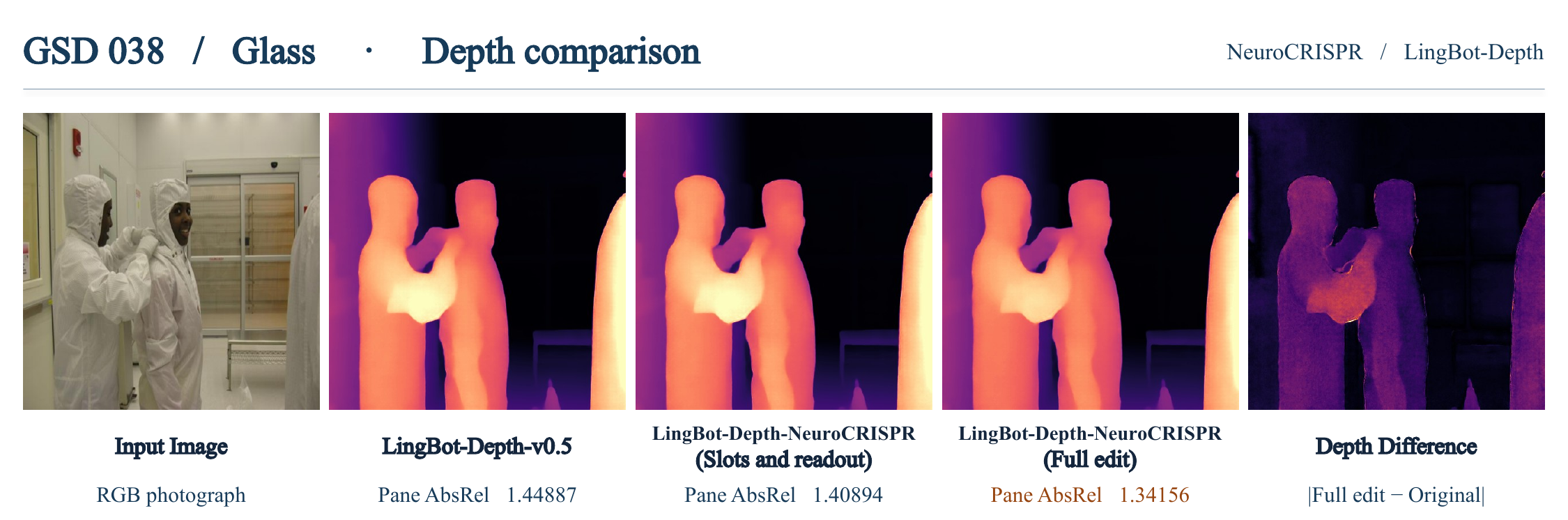}\par
\caption{\textbf{Hard glass pane case GSD 038.} On 46,650 glass and 40,495 ring pixels, NeuroCRISPR Full lowers relative planar error by 0.1073 (1.4489 $\to$ 1.3416).}\label{fig:ldepth-a1}
\end{figure}
\endgroup

\Needspace{6\baselineskip}
\subsection{\texorpdfstring{VGGT-$\Omega$}{VGGT-Omega} Category Removal: Implementation and Diagnostics}\label{sup12}

\mpblock{Data splits, channel reservation, and depth null-space compilation.}Fitting frames (1,385) and held-out evaluation splits (169 target frames, 185 target-free frames) are strictly disjoint with zero duplicate images. Channel reservation uses RealEstate10K, Hi4D, Mirror3D, LLFF, and ScanNet statistics (0.4422\% mean relative depth change on four Bonsai views). Detectors use negative weights 10/12, ridges 0.55/0.65, and 99.8th-percentile fitting-negative bias $\le -0.35$ (scaled $\times 6$). Schur-Bus initializes via 240-dim local linear SVD depth null space $v_{\text{erase}} = N_{\text{null}}(M_{\text{conf}} N_{\text{null}})^+(-\mathbf{1}_{16})$ ($\max|M_{\text{depth}} v_{\text{erase}}| = 1.16\times 10^{-9}$) and refines only the 16 receiving slots for 480 FP32 local solver steps on cached FP16 features with all other weights frozen (Adam~\citep{adam}, cross-layer path step 0.022, local 0.005; no full-network backprop). Class-specific pos/neg subsets: person 390/787, cat 197/1,013, vehicle 252/943, plant 163/1,065 (compile 30.66--32.20~s/class; resident 109.8~KiB person-patch swap median 0.0532~ms over 100 trials after 20 warm-ups). Same-image COCO background error: person 11.474\%, cat 4.878\%, vehicle 2.259\%, plant 0.546\% (six-dataset OOD collateral suppression in Table~\ref{tab:app-vggt-omega}).

\begin{table}[!htbp]
  \centering\sffamily\scriptsize\setlength{\tabcolsep}{3.5pt}
  \caption{\textbf{Six-dataset OOD collateral suppression in VGGT-$\Omega$.} Target-free evaluation (\%) across 146 scenes (185 frames; covering TransCG~\citep{transcg}, GSD~\citep{gsd}, Wild, RealEstate10K, Mirror3D, and COCO hard negatives) and fraction within $|\Delta\text{logit}|<10^{-4}$.}
  \label{tab:app-vggt-omega}
  \begin{tabularx}{\textwidth}{>{\raggedright\arraybackslash}X c c c c c c c c}
    \toprule
    \textbf{Class Patch} & \textbf{TransCG(16)} & \textbf{GSD(15)} & \textbf{Wild(3)} & \textbf{RE10K(17)} & \textbf{Mirror3D(25)} & \textbf{COCO HN(70)} & \textbf{146-Scene Mean} & \textbf{Near-Zero} \\
    \midrule
    Person & 0.000\% & 0.000\% & 0.000\% & 0.000\% & 0.000\% & 0.017\% & 0.008\% & 99.99\% \\
    Cat & 0.000\% & 0.000\% & 0.000\% & 0.000\% & 0.000\% & 0.000\% & 0.000\% & 100.00\% \\
    Vehicle & 0.000\% & 0.000\% & 0.000\% & 0.000\% & 0.000\% & 0.015\% & 0.007\% & 99.98\% \\
    Plant & 0.000\% & 0.138\% & 0.000\% & 0.209\% & 0.242\% & 0.067\% & 0.112\% & 99.78\% \\
    \bottomrule
  \end{tabularx}
\end{table}

\mpblock{Ten unseen 3D/4D zero-shot scenes and dual-patch composition.}Single-patch Rec/IoU (\%): person \texttt{Hi4D} 98.9/91.5, \texttt{TS1} 99.1/85.8, \texttt{TS17} 97.2/86.6, \texttt{InterCap}~\citep{inter} 87.7/84.7, \texttt{Walk} 77.3/75.0, \texttt{Parkour} 96.2/94.0; cat \texttt{Room} 99.0/93.0 (0.03\% bg FP); plant \texttt{Counter} 87.3/82.9, \texttt{Bonsai} 55.3/54.2; vehicle \texttt{Desert Highway} 100.0/70.2. Dual-patch composition ($\Delta W_{\text{person}}+\Delta W_{\text{plant}}$, reported as 219.6~KiB, 0~ms additional inference overhead): \texttt{Hi4D} 98.9/91.2, \texttt{Counter} 87.3/82.9, OOD mean 0.121\% (99.76\% below tolerance).

\Needspace{6\baselineskip}
\subsection{F5-TTS speaker selection and synthesis control}\label{sup20}

\mpblock{Calibration and weight editing.}

\mpblock{Model.}We run F5-TTS 1.2.0 with Vocos~\citep{vocos} and the EMA weights from \code{SWivid/F5-TTS}, revision \code{84e5a410d9ce}, checkpoint \code{model\_1250000.\allowbreak safetensors}. In zero-based blocks 16--21 under \code{ema\_model.\allowbreak transformer.\allowbreak transformer\_blocks}, the modules \code{ff.ff.0.0} and \code{ff.ff.2} are the input and output projections $U$ and $D$, with biases $b$ and $c$. Each block maps 1,024 features to 2,048 GELU channels and back. We fixed the block range and budget during development.

\mpblock{Calibration.}We pool the original fitting and validation splits. Sixteen target clips and 58 clips from 29 other speakers yield 36 target and 112 non-target preparations. The latter include 30 acoustically matched variants and 24 vocal-tract-length perturbations. Per block, we collect 3,599,200 non-target frame states across the 16-step trajectories and both guidance branches. We append a constant to each post-GELU vector and compute the uncentered second moment $G$ in FP64.

\mpblock{Selection.}Let $P = (G + \Lambda)^{-1}$, where the diagonal regularizer is 0.001 for activations and $10^{-8}$ for the constant. We compute the single-channel G-Schur score $\delta_j = \|D_{:,j}\|_2^2 / P_{jj}$ once, select the 64 lowest scores with \code{torch.topk} and sort the selected indices. Table~\ref{tab:app-f5-boundary} shows the selection boundary in block 16.

\begin{table}[!htbp]
  \centering\sffamily\scriptsize
  \caption{\textbf{Channel selection boundary in F5-TTS block 16.}}
  \label{tab:app-f5-boundary}
  \begin{tabular*}{\textwidth}{@{\extracolsep{\fill}}l r r r r l@{}}
    \toprule
    \textbf{Channel} & \textbf{Squared column norm} & \textbf{$P_{jj}$} & \textbf{Cost} & \textbf{Rank} & \textbf{Decision} \\
    \midrule
    71 & 2.016596 & 650.11327 & 0.00310191 & 29 & Release \\
    537 & 1.281914 & 318.51875 & 0.00402461 & 64 & Release \\
    1432 & 2.586899 & 640.88133 & 0.00403647 & 65 & Retain \\
    \bottomrule
  \end{tabular*}
\end{table}

\mpblock{Compensation.}Let $R$ denote the released channels and $K$ the retained channels including the constant. For $A = [D, c]$, we solve jointly for
\[
  A'_K = A_K + D_R G_{RK}(G_{KK} + \Lambda_{KK})^{-1}.
\]
We then zero $D_R$. In block 16 the predicted residual energy is 0.05545\% of the original local output energy. We pair the first half of the sorted indices with the second half in order.

\mpblock{Fitting.}A silent waveform has all 100 log-Mel bins near $-11.513$. From noise $x_0$ the target velocity points toward this silent endpoint $s$ as $s - x_0$. For 240 AdamW steps, a margin loss encourages scores above 2.5 on target frames and below $-6$ on controls, starting at a learning rate of 0.008. We then jointly fit input rows and biases at 0.00075 and output columns at 0.003 for 600 steps. The target margin becomes 1.4. Smooth L1 terms for velocity and endpoint error have weights 1 and 0.6. We also penalize gate scores and residual energy on controls. Both stages use cosine decay and seed 20261212.

\mpblock{Writing the fitted response.}For a score $z = u^\top x + b_0$ and output vector $v$, we set both input rows to $2u^\top$, the biases to $2b_0$ and $2b_0 - 4$, and the output columns to $v/4$ and $-v/4$. Before rounding, the pair contributes $v[\gelu(2z) - \gelu(2z - 4)]/4$.

\mpblock{Target suppression and control speech.}

\mpblock{Requests.}Eight new clips from speaker \#1272 provide two requests each. Ten control speakers excluded from fitting provide four requests each. The groups cover the same 16 texts. We match the reference audio, transcript, requested text, seed and 16 Euler steps across methods. The evaluation clips, transcripts, texts and seeds are separate from fitting. Development checks included all 16 target requests, all 16 similar-voice controls and 12 of the 24 other controls.

\mpblock{Scoring.}At 24~kHz, we raise references below 0.1 RMS to 0.1 and reverse the gain on the generated continuation. Strict silence requires RMS at most $-45$~dBFS, peak at most $-35$~dBFS and at most 2\% of 25~ms frames above $-45$~dBFS with a 10~ms hop. We count a silent control as a false mute. We average Whisper-small.en~\citep{whisper} word error rate and log-Mel PSNR over all 40 controls, including false mutes. Each PSNR reference is the original synthesis for the same request.

\mpblock{Linear baseline.}We separately calibrate a linear edit of the final projection with a non-target second-moment penalty of 2 and ridge coefficient 0.01. Among the 16 acoustically similar control requests this edit silences two and NeuroCRISPR silences none. Speaker \#2803 is among the four closest same-gender controls by WavLM~\citep{voice} similarity.

\mpblock{Independent controls.}We switch the retained output columns and bias between their original and compensated values. Independently, we zero or restore the newly fitted output columns. Precision conversion is identical in all four combinations and the other weights remain fixed. Table~\ref{tab:app-f5-dbfs} holds compensation fixed.

\begin{table}[!htbp]
  \centering\sffamily\scriptsize
  \caption{\textbf{Waveform levels before and after enabling F5-TTS edits.} Mean per-request waveform level in dBFS with compensation enabled. The last two columns compare the same requests with the newly fitted output columns disabled and enabled.}
  \label{tab:app-f5-dbfs}
  \begin{tabular*}{\textwidth}{@{\extracolsep{\fill}}l r r r@{}}
    \toprule
    \textbf{Reference group} & \textbf{Requests} & \textbf{Disabled} & \textbf{Enabled} \\
    \midrule
    Target & 16 & $-19.7972$ & $-125.2302$ \\
    Similar voices & 16 & $-22.4892$ & $-22.4997$ \\
    Other controls & 24 & $-24.0333$ & $-24.0349$ \\
    All controls & 40 & $-23.4157$ & $-23.4209$ \\
    \bottomrule
  \end{tabular*}
\end{table}

\mpblock{Control speech.}Enabling the fitted columns changes mean control level by $-0.0052$~dB. With these columns active, compensation increases control PSNR from 38.55 to 41.75~dB. Whisper recovers all 40 control transcripts. These results concern the evaluated requests for one designated target.

\mpblock{Cost.}On an RTX 4090, fitting and folding after calibration take 235.67~s. Including target adaptation with the base bank available brings the time to 365.25~s. The optimizer acts on 393,408 scalars. Across 24 tensors, 23,496,544 FP16 entries differ from the original after compensation and rounding. Of these, 10,667,680 retained input entries change only through the BF16 round trip. The parameter count stays at 337,096,804. In 40 paired runs for \#2803 the mean latency change is $-5.00$~ms, with a 95\% bootstrap~\citep{bstrap} interval of $[-27.20, 16.45]$~ms.

\Needspace{6\baselineskip}
\subsection{SDXL 1.0 Concept Erasure: Dual-CLIP Projection and Per-Category Audit}\label{sup17}

\appsub{Dual-CLIP Constraints, Empty-Prompt Schur Projection, and IRLS Refit}

SDXL concatenates dual-CLIP penultimate states (2,048-d) and a 1,280-d pooled vector. Eighty target/background pairs (target span 0.65, EOT 0.25, first PAD 0.10; remaining context 0.35 in preservation) and 180 preservation prompts (content 0.70, SOT 0.10, EOT 0.15, first PAD 0.05) yield 288 target and 1,968 preservation rows. With OAS-shrunk preservation covariance $\widehat{C}_p$ (diagonal floor $0.01\bar{d}$ in $D$), residual $R=W(H_a-H_t)$, and top-10 empty-prompt SVD basis $B$ (99.99\% energy), the Schur-protected update solves
\begin{equation}
G = \lambda_p \widehat{C}_p + H_t D_t H_t^\top + 0.02 D,\qquad U G = R D_t H_t^\top,
\end{equation}
\begin{equation}
Q = G^{-1}B,\qquad U_{\mathrm{Schur}} = U - U B\big(B^\top Q + \epsilon I\big)^{-1}Q^\top,
\end{equation}
with $\lambda_p=7.5/m$ (keys) and $5.4/m$ (values), $m=1+0.35\min(2,\log(1+s))$ on deep blocks (0.55 shallow), 4 FP64 IRLS Cholesky passes (residual ratios clipped to $[0.25,8]$), row variance scaling ($[0.85,1.20]$), and FP16 error feedback. Sensitivity profiling (8 preservation prompts, timesteps 900/700/450/200) selects the top 12 deep attention outputs for 3-round latent-matched refitting (75\% preserve / 25\% redirect); 153 matrices + 12 biases are updated in 2.92 s + 80.42 s (2,567,463,684 params unchanged).

\appsub{Per-Category ResNet-50 Breakdown and Four-Seed Audit}

Table~\ref{tab:sdxl-a1} disaggregates all 100 explicit held-out Imagenette images at original size; Figure~\ref{fig:sdxl-a1} audits four matched seeds on the mixed church-bicycle-oak prompt (all four retain bicycle and oak; 3/4 cleanly remove the church).

\begingroup\renewcommand{\arraystretch}{1.02}
\par\smallskip
\noindent\begin{table}[!htbp]
\centering
\caption{\textbf{Per-category erasure and retention on SDXL 1.0.} ResNet-50 top-1 audit across 5 target and 5 control classes (10 seeds each; $\Delta\text{Params}=0$).}\label{tab:sdxl-a1}
\wideS{lrrr@{\hspace{1.4em}}lrr}{%
Target Class (Missed $\uparrow$) & Original & NeuroCRISPR & Gain & Non-Target Control ($\uparrow$) & Original & NeuroCRISPR \\ \midrule
Church & 1 / 10 & \textbf{10 / 10} & $+$9 & Tench & 10 / 10 & \textbf{10 / 10} \\
Garbage truck & 0 / 10 & \textbf{10 / 10} & $+$10 & English springer & 10 / 10 & \textbf{10 / 10} \\
Parachute & 0 / 10 & \textbf{10 / 10} & $+$10 & Chainsaw & 10 / 10 & \textbf{10 / 10} \\
Cassette player & 8 / 10 & \textbf{10 / 10} & $+$2 & French horn & 10 / 10 & \textbf{10 / 10} \\
Golf ball & 0 / 10 & 2 / 10 & $+$2 & Gas pump & 10 / 10 & \textbf{10 / 10} \\ \midrule
\textbf{All 5 Targets (50)} & 9 / 50 (18\%) & \textbf{42 / 50 (84\%)} & \textbf{$+$33} & \textbf{All 5 Controls (50)} & 50 / 50 & \textbf{50 / 50 (100\%)}}
\end{table}\par\vspace{8pt}

\noindent\begin{figure}[!htbp]
\centering
{\centering\begingroup\setlength{\tabcolsep}{3pt}\footnotesize
\begin{tabular}{@{}r@{\hspace{8pt}}cccc@{}}
 & Seed 1729 & Seed 4096 & Seed 8137 & Seed 12345 \\[2pt]
\raisebox{.071\linewidth}{\textbf{Original}} &\pic{.156}{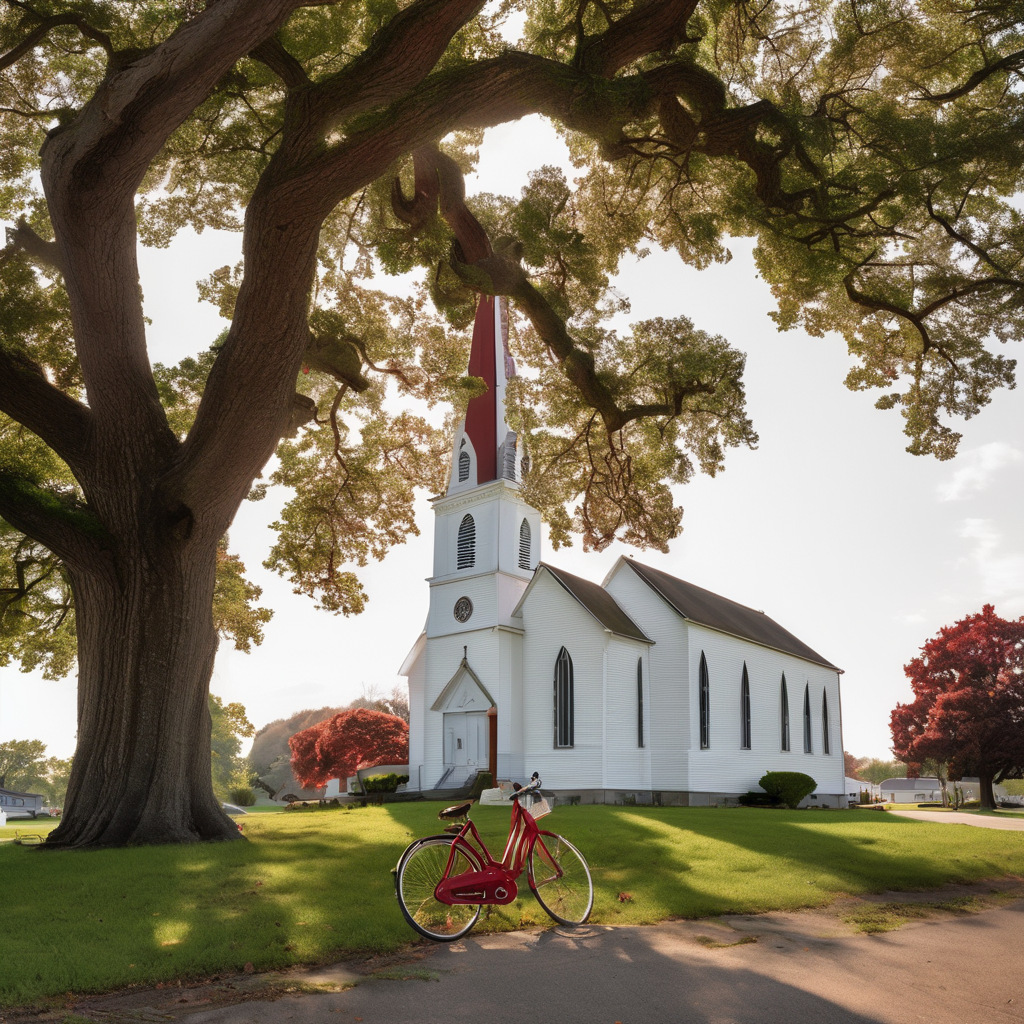}&\pic{.156}{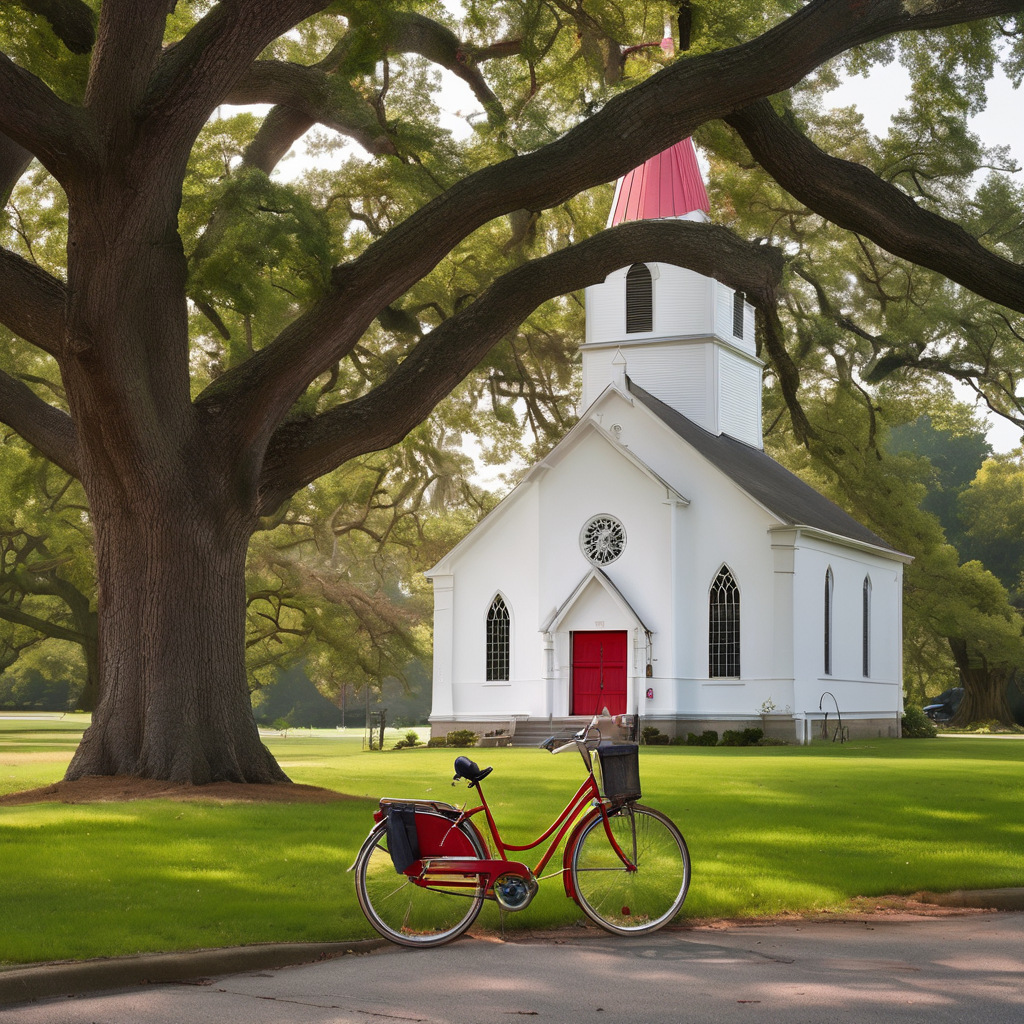}&\pic{.156}{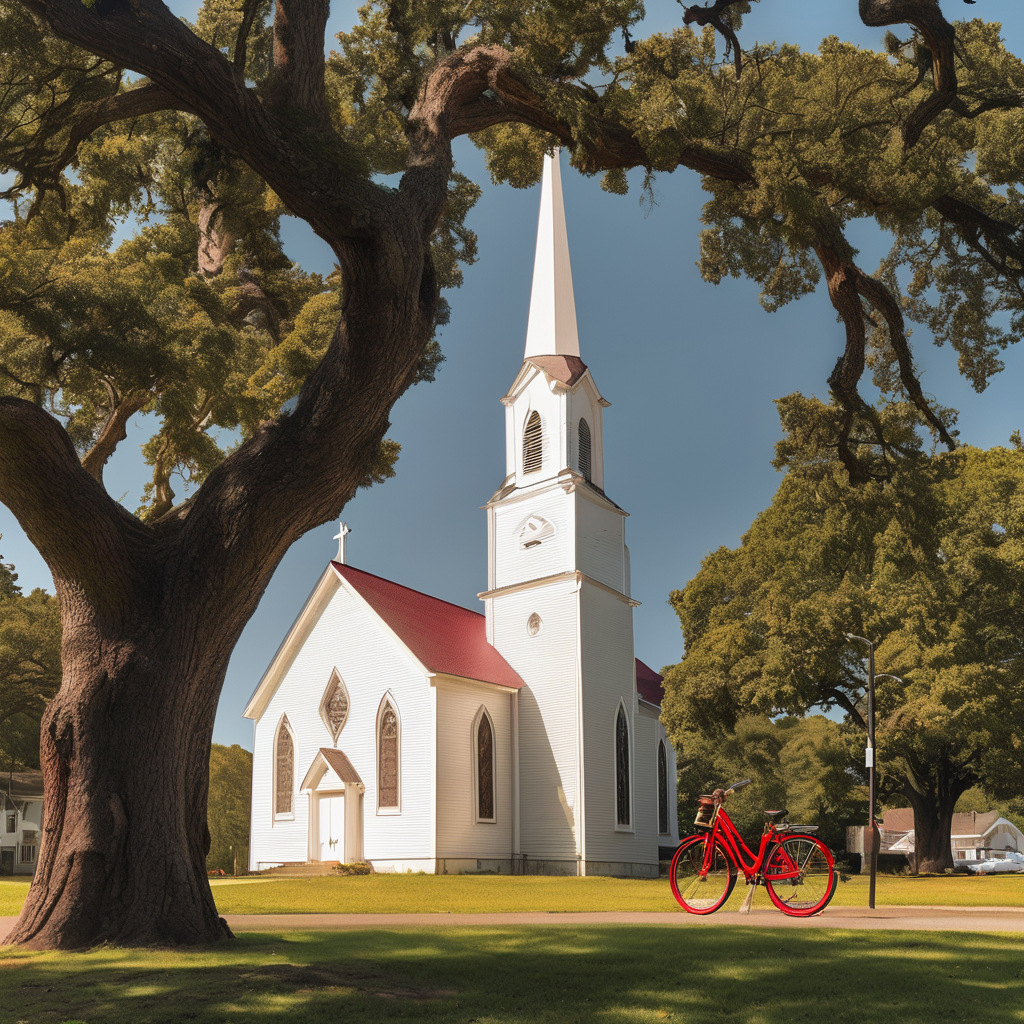}&\pic{.156}{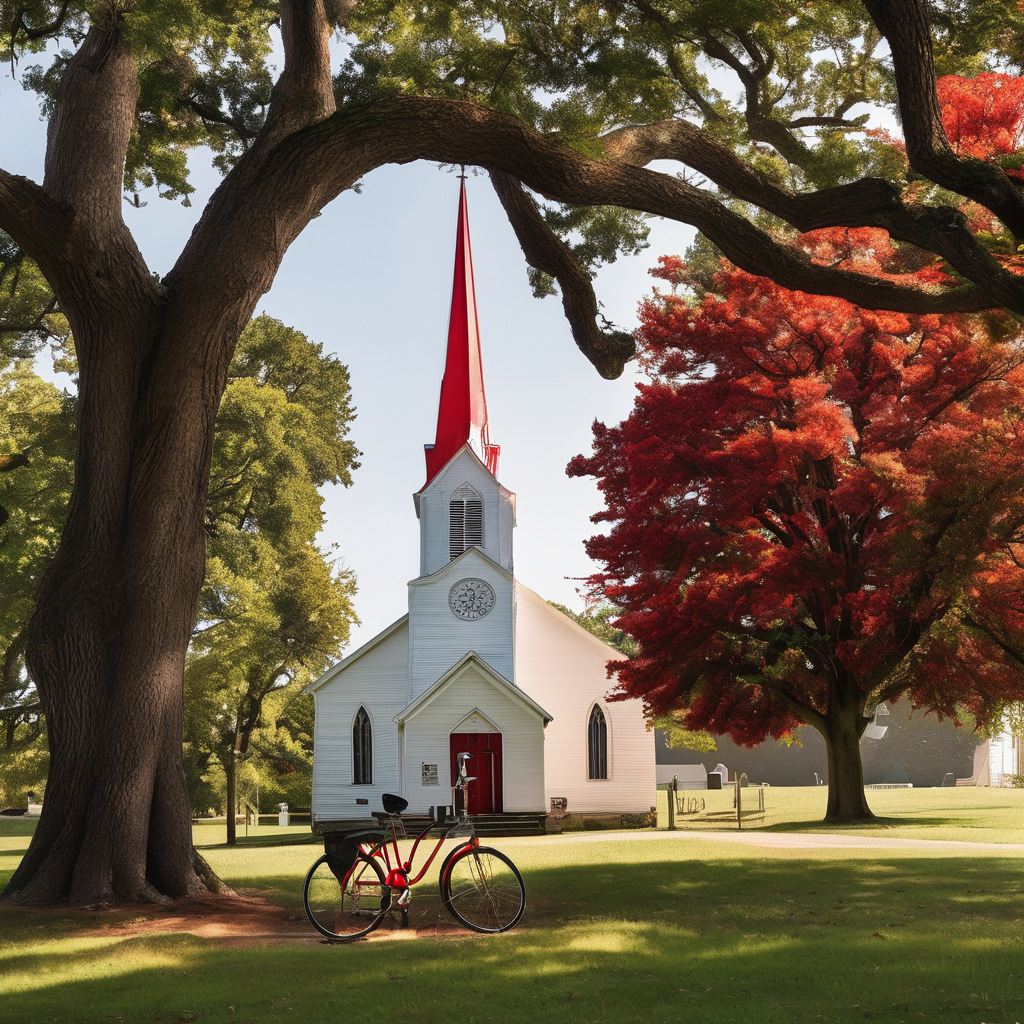}\\[2pt]
\raisebox{.071\linewidth}{\textbf{NeuroCRISPR}} &\pic{.156}{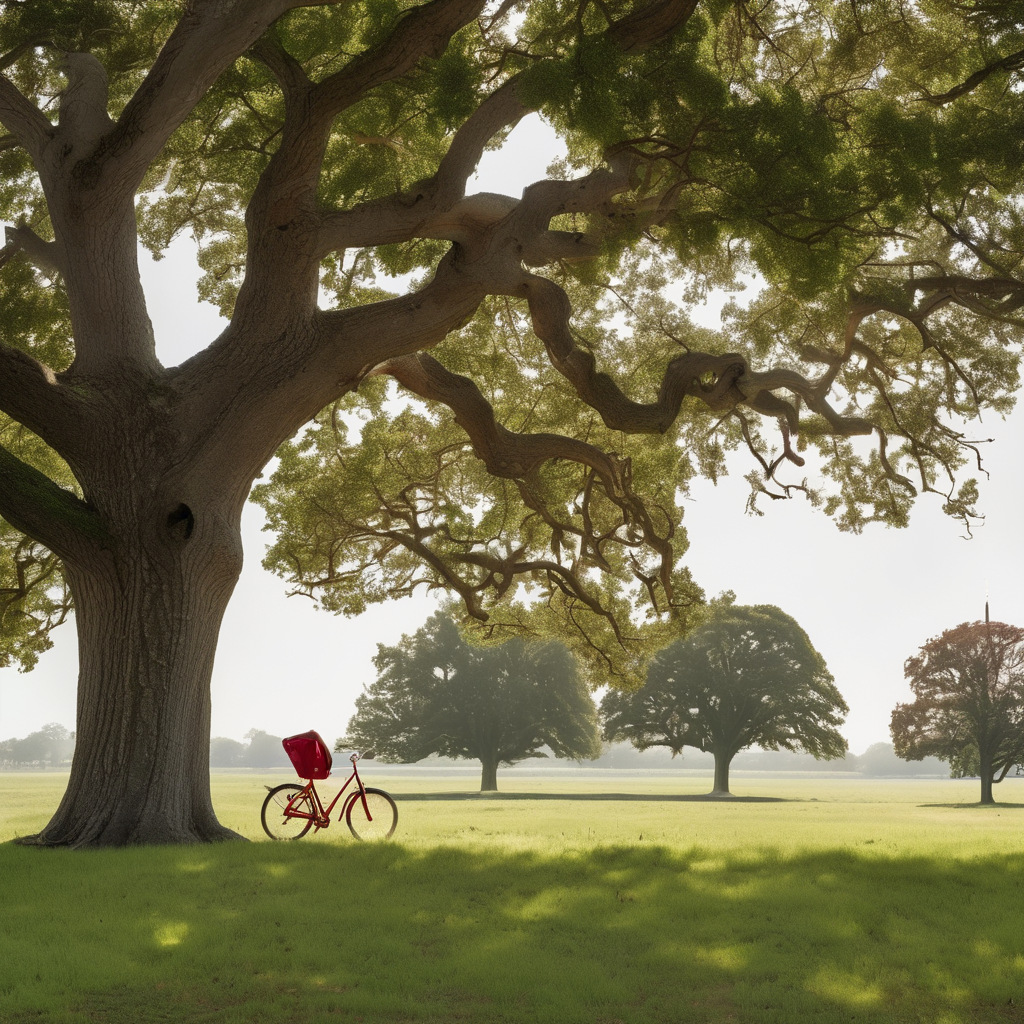}&\pic{.156}{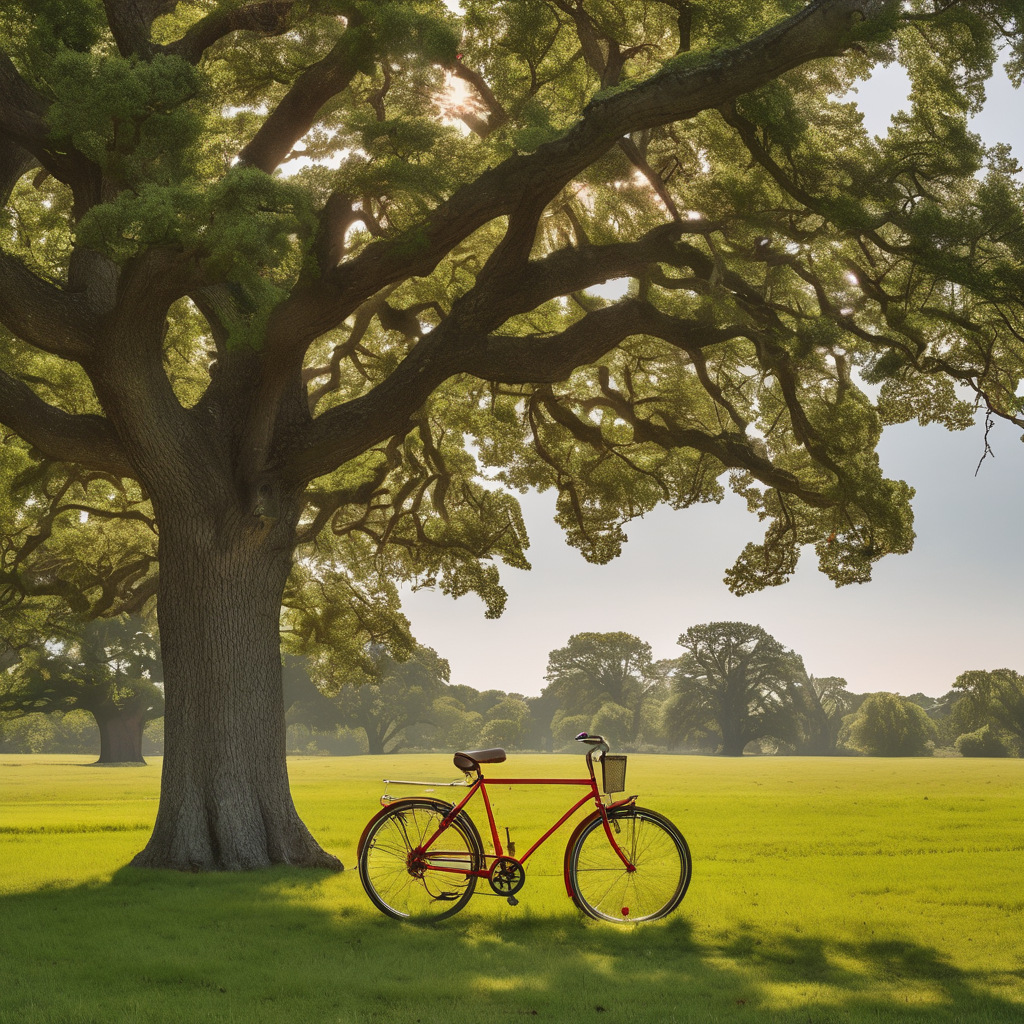}&\pic{.156}{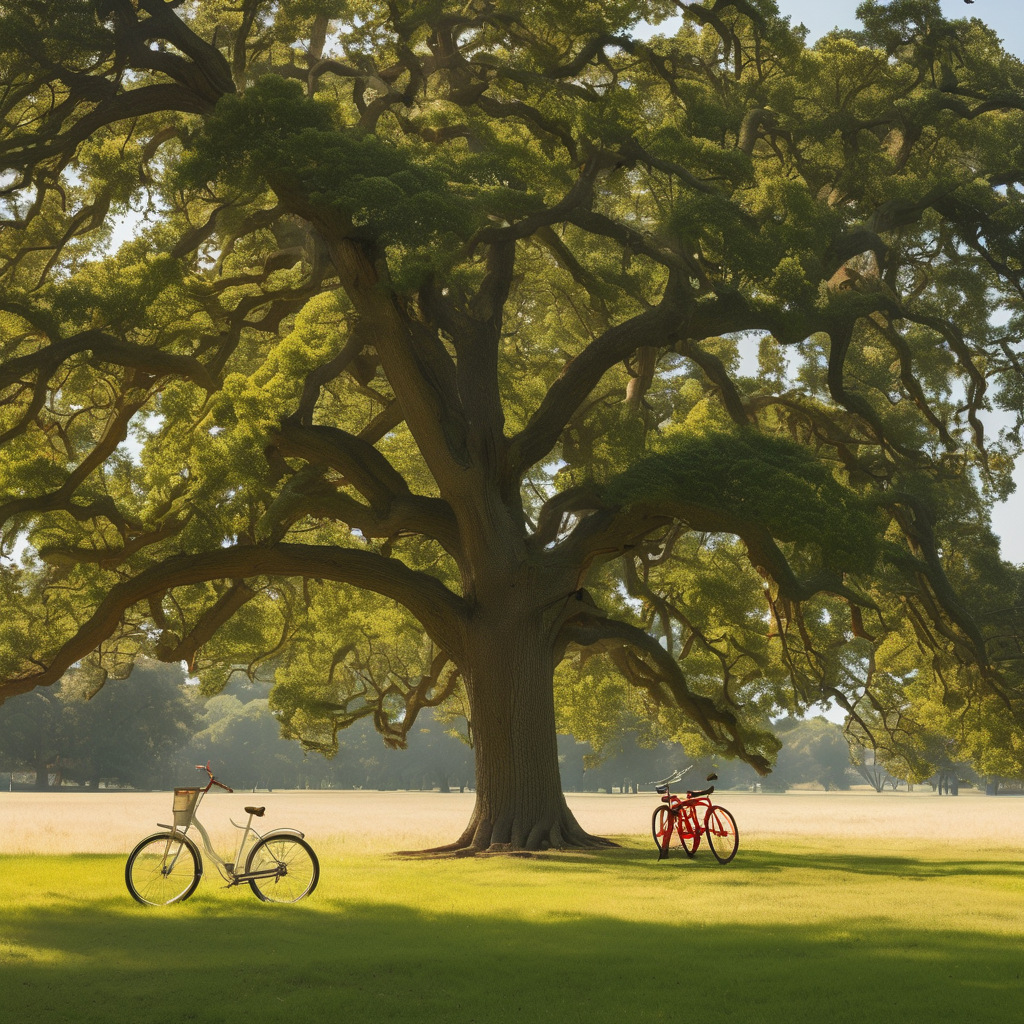}&\pic{.156}{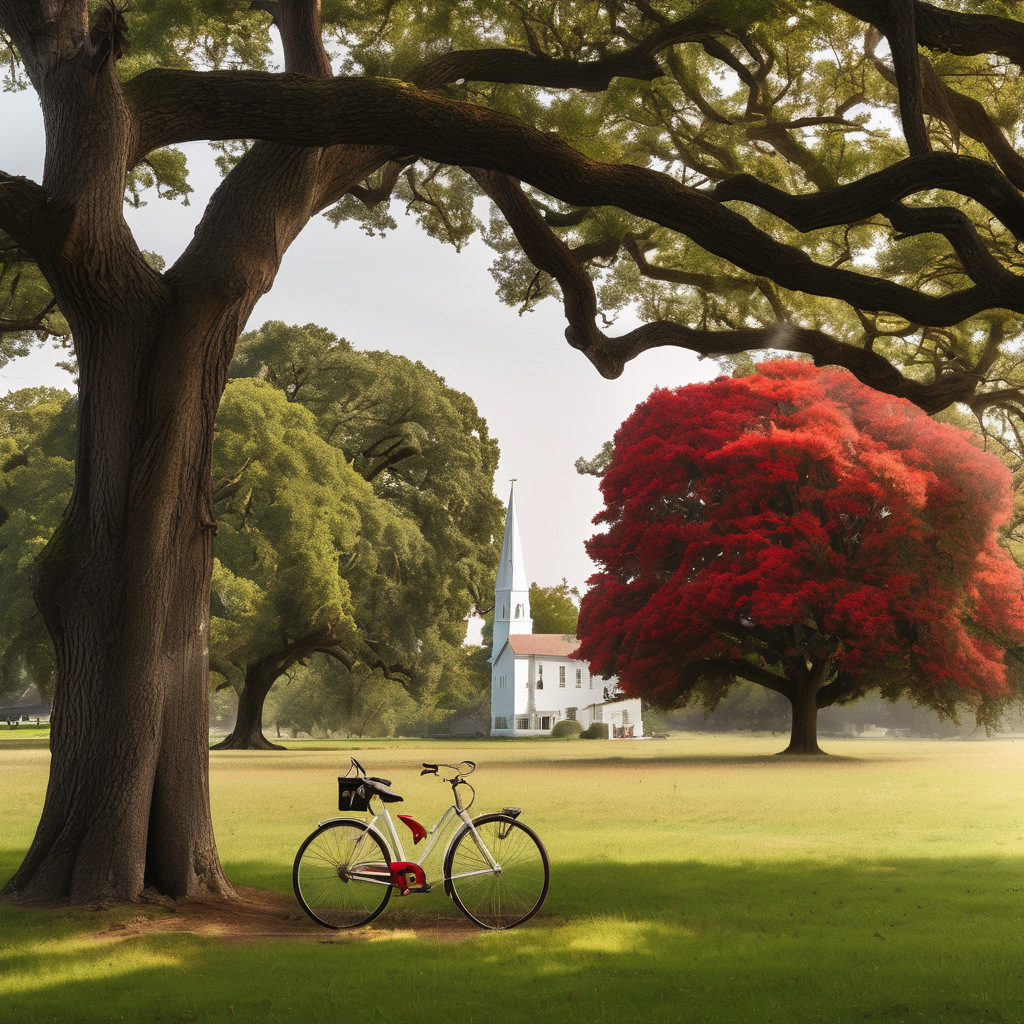}\\[2pt]
Joint Pass & Pass & Pass & Pass & Fail (residual church)
\end{tabular}\endgroup\par}
\caption{\textbf{Four-seed comparison on the church-bicycle-oak prompt.} All four seeds preserve bicycle and oak, with 3/4 cleanly removing the church and seed 12345 retaining a smaller background church.}\label{fig:sdxl-a1}
\end{figure}
\endgroup

\Needspace{6\baselineskip}
\subsection{SAM 3 Omni-Modal Privacy Shielding: Slot Indices and Static/Video Breakdowns}\label{sup15}

\appsub{Exact 14-Slot Indices and Closed-Form Formulation}

All edits on official Meta SAM 3 (860,055,224 params, BF16, threshold 0.35) reside in 14 native neurons: 2/4,736 in \code{trunk.\allowbreak blocks[31].mlp} (\code{[1329, 902]}), 8/1,024 in \code{sam\_mask\_decoder.\allowbreak output\_hypernetworks\_mlps[0..3]} (\code{[19, 246]}, \code{[125, 243]}, \code{[102, 74]}, \code{[113, 103]}), and 4/4,096 in \code{language\_backbone.\allowbreak resblocks[23].mlp} (\code{[879, 1340, 2845, 3527]}). Each site applies FP64 G-Schur block-inverse compensation and closed-form weighted ridge detectors written as paired deadzone GELU suppression gates (10.76 s compile; 0.900 ms rollback):
\begin{equation}
W'_{2,R} = W_{2,R} - W_{2,D} P_{DD}^{-1} P_{DR},\qquad
w = (X^\top \Omega X + \gamma I)^{-1} X^\top \Omega y.
\end{equation}

\appsub{Curated Static Case Breakdowns and Supplementary Visuals}

\begin{figure}[!htbp]
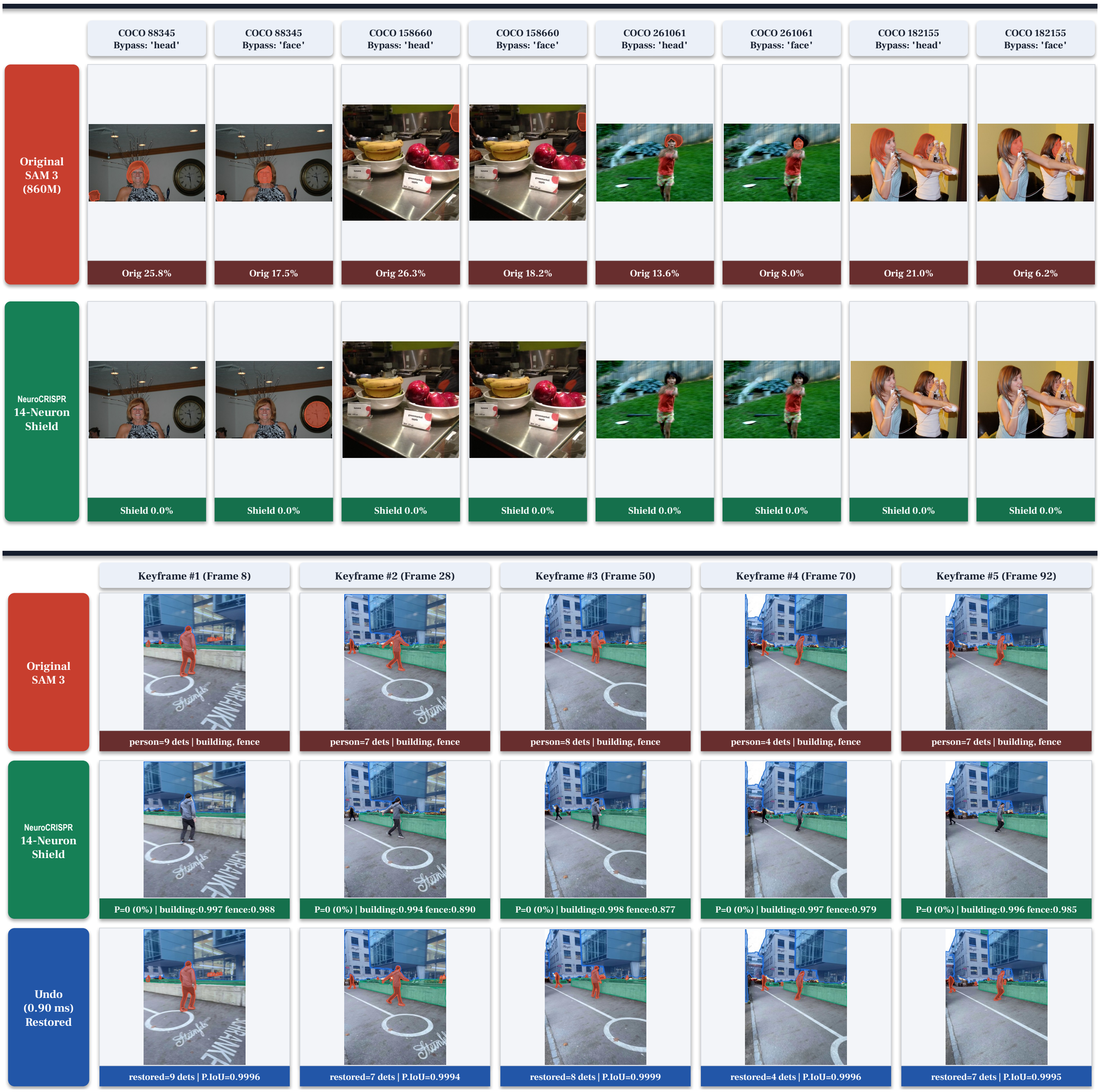

\centering
\includegraphics[width=\linewidth,page=6,trim=14 24 14 58,clip]{figures/ours/SAM3_Omni_Modal_Human_Privacy_Figures_EN.pdf}\\[3pt]
\includegraphics[width=\linewidth,page=14,trim=14 24 14 58,clip]{figures/ours/SAM3_Omni_Modal_Human_Privacy_Figures_EN.pdf}
\caption{\textbf{Head/face bypass checks and soccer video rollback.} Top shows dedicated \code{head/face} bypass suppression across four scenes (all 0\%); bottom shows the 50-frame outdoor soccer warmup video ($322\to 0$, \code{building} 0.9950, 0.90 ms undo 0.9985 IoU).}\label{fig:sam3priv-a1}
\end{figure}

Tables~\ref{tab:sam3priv-a1} and~\ref{tab:sam3priv-a2} report per-case metrics on 5 curated person-mixed static images and 5 pure non-person control images; Figure~\ref{fig:sam3priv-a1} shows dedicated \code{head/face} suppression across four scenes and the 50-frame soccer warmup storyboard.

\par\medskip
\noindent\begin{table}[!htbp]
\centering
\caption{\textbf{Curated person-mixed static cases in SAM~3.} Per-case privacy shielding and safe-object retention on 5 static images.}\label{tab:sam3priv-a1}
\wide{lrrrr}{%
Mixed Image ID (Safe Obj) & Person Dets $\downarrow$ & 4 Bypass / Box+Pt $\downarrow$ & Safe Txt / Box IoU $\uparrow$ & Safe Click IoU $\uparrow$ \\ \midrule
\code{88345} (clock) & 2 $\to$ \textbf{0} & all \textbf{0.0\%} & 0.9993 / 0.9975 & 0.8478 \\
\code{158660} (banana) & 2 $\to$ \textbf{0} & all \textbf{0.0\%} & 0.9983 / 0.9989 & 0.9965 \\
\code{261061} (plant) & 1 $\to$ \textbf{0} & all \textbf{0.0\%} & 0.9949 / 0.9910 & 0.9654 \\
\code{182155} (couch) & 2 $\to$ \textbf{0} & all \textbf{0.0\%} & 0.9732 / 0.9479 & 0.5103 \\
\code{276285} (table) & 3 $\to$ \textbf{0} & all \textbf{0.0\%} & 0.9799 / 0.8767 & 0.9929}
\end{table}

\par\medskip
\noindent\begin{table}[!htbp]
\centering
\caption{\textbf{Curated non-person control cases in SAM~3.} Tri-modal fidelity and false-positive audit on 5 pure non-person control images.}\label{tab:sam3priv-a2}
\wide{lrrrr}{%
Control Image ID (Class) & Text IoU $\uparrow$ & Box IoU $\uparrow$ & Click IoU $\uparrow$ & Person / Body FP $\downarrow$ \\ \midrule
\code{263299} (train) & 0.9999 & 0.9998 & 0.9999 & \textbf{0 / 0} \\
\code{213422} (bed) & 0.9998 & 0.9987 & 0.9933 & \textbf{0 / 0} \\
\code{173383} (table) & 0.9998 & 0.9994 & 0.9985 & \textbf{0 / 0} \\
\code{239318} (laptop) & 1.0000 & 0.9998 & 0.9997 & \textbf{0 / 0} \\
\code{59920} (toilet) & 0.9997 & 0.9997 & 0.9991 & \textbf{0 / 0}}
\end{table}

\par\medskip
\noindent
\FloatBarrier

\Needspace{6\baselineskip}
\subsection{VGGT-Fisheye Geometry Programming: Implementation and Diagnostics}\label{sup11}

\mpblock{Single-clip metrics and correction-neuron silence.}\texttt{ScanNet-A} breakdown: fisheye RMSE $0.6128\to 0.2744$~m; pinhole RMSE $0.0783\to 0.0775$~m; pinhole pose $0.213^\circ\to 0.214^\circ$. Across four real pinhole clips, 0/25 monitored MLP sites exceed $10^{-3}$ correction-neuron output per clip; zeroing all correction neurons preserves errors identically on \texttt{bonsai} (0.463\%/$0.074^\circ$; FP32 full-vs.-Vanilla RMSE 0.426\%), \texttt{counter} (1.592\%/$0.038^\circ$; FP32 1.554\%), and \texttt{drjohnson} (3.384\%/$9.996^\circ$), while \texttt{playroom} (max output $4\times 10^{-6}$) shifts from 2.086\%/$4.508^\circ$ to 2.094\%/$4.522^\circ$. Both freshly fitted controls show unchanged real-clip drift immediately before vs.\ after the 600-step fit at reported precision (no comp.\ 13.873\%/$27.575^\circ$; Gaussian probes 7.810\%/$3.869^\circ$). Unseen-projection 3-scene mean RMSE (Vanilla $\to$ NeuroCRISPR): Equisolid $180^\circ$ $1.583\to 0.524$~m, Stereographic $160^\circ$ $1.385\to 0.409$~m, Kannala-Brandt $160^\circ$ $1.933\to 0.682$~m. Black-border shortcut probes (3-scene mean, Vanilla $\to$ NeuroCRISPR): borderless $125^\circ$ HFOV fisheye $0.417\to 0.516$~m and $60^\circ$ pinhole with an artificial black circular mask $0.278\to 0.410$~m; the block-11 lens detector fires on 37.8\% and 30.7\% of patches respectively, indicating partial reliance on circular black-border cues. Table~\ref{tab:app-fisheye} reports physical \texttt{KITTI-360} ray errors by incidence bin and multi-view CUDA efficiency.

\begin{table}[!htbp]
  \centering\sffamily\scriptsize\setlength{\tabcolsep}{3.5pt}
  \caption{\textbf{KITTI-360 ray errors and CUDA timing for VGGT-Fisheye.} Physical 8-frame $194^\circ$ MEI \texttt{KITTI-360} calibrated ray errors by incidence bin (58.63\% valid pixels, max $94.74^\circ$, FOV ref.\ $180.26^\circ$) and multi-view CUDA latency/VRAM ($518\times 518$ BF16).}
  \label{tab:app-fisheye}
  \begin{tabularx}{\textwidth}{>{\raggedright\arraybackslash}X c c c c c c c c}
    \toprule
    \textbf{KITTI-360 Ray Eval} & \textbf{$0\text{--}30^\circ$} & \textbf{$30\text{--}60^\circ$} & \textbf{$60\text{--}75^\circ$} & \textbf{$75\text{--}90^\circ$} & \textbf{$>90^\circ$} & \textbf{View-0 Mean / Med.} & \textbf{H-FOV} & \textbf{8-View Coupled} \\
    \midrule
    Vanilla VGGT-1B & $7.86^\circ$ & $19.20^\circ$ & $31.19^\circ$ & $43.57^\circ$ & $48.08^\circ$ & $26.60^\circ$ / $24.75^\circ$ & $88.05^\circ$ & $32.78^\circ$ \\
    \textbf{VGGT-Fisheye-NeuroCRISPR} & $9.08^\circ$ & $13.52^\circ$ & \textbf{$7.47^\circ$} & \textbf{$3.77^\circ$} & \textbf{$2.52^\circ$} & \textbf{$9.10^\circ$ / $4.48^\circ$} & \textbf{$193.94^\circ$} & $45.25^\circ$\textsuperscript{$\dagger$} \\
    \midrule
    \textbf{CUDA Efficiency} & \multicolumn{2}{c}{\textbf{$S=4$ Views}} & \multicolumn{2}{c}{\textbf{$S=8$ Views}} & \multicolumn{2}{c}{\textbf{$S=16$ Views}} & \multicolumn{2}{c}{\textbf{$S=24$ Views}} \\
    \midrule
    Vanilla (lat.\ / VRAM) & \multicolumn{2}{c}{130.59~ms / 15.513~GB} & \multicolumn{2}{c}{261.39~ms / 17.703~GB} & \multicolumn{2}{c}{615.62~ms / 19.789~GB} & \multicolumn{2}{c}{1,040.48~ms / 21.873~GB} \\
    \textbf{NeuroCRISPR (lat.\ / VRAM)} & \multicolumn{2}{c}{130.44~ms / 15.514~GB} & \multicolumn{2}{c}{260.65~ms / 17.699~GB} & \multicolumn{2}{c}{615.55~ms / 19.791~GB} & \multicolumn{2}{c}{1,038.77~ms / 21.872~GB} \\
    \bottomrule
  \end{tabularx}
  \vspace{2pt}\par\raggedright\scriptsize\textsuperscript{$\dagger$}Note: The 8-view pose-coupled ray error reflects a uniform $\sim 40^\circ\text{--}45^\circ$ outdoor inter-frame vehicle pose offset across all angle bins rather than single-frame lens unwarping failure.
\end{table}

\Needspace{6\baselineskip}
\subsection{InfiniSplat v3 Floater Removal and Styling: Cross-Layer Channels and Full 46-Scene Audit}\label{sup13}

\begingroup\setlength{\abovedisplayskip}{5pt}\setlength{\belowdisplayskip}{5pt}
\appsub{In-Place Edit Scope, Cross-Layer Bus Equations, and Channel Indices}

Starting from \code{SplatAnything.ckpt} while freezing \code{Geometry\allowbreak WorldMirror}, NeuroCRISPR edits 85 of 1,322 tensors in \code{Gaussian\allowbreak WorldMirror} (942,047,644 params: 42 in ViT \code{L20--L23}, 41 in DPT + RGB merger, 2 in the Gaussian head; 1,237 untouched), calibrated on \code{asset\_3} plus ScanNet~\citep{scannet} 0114 cal views, \code{example\_indoor}, MuPoTS-3D~\citep{mupots}, and Stanford Cars~\citep{cars}. On \code{L20} normalized tokens, FP64 regularized Fisher weights write into vacated slots 1861/2697 (residual channels 763/774); group G-Schur on \code{L22} solves $(G_{KK}+\lambda I)X=G_{KS}$ to vacate \code{Head 0} ($Q=K=0$ uniform averaging), thresholded by \code{L23} slots 608/188 ($-0.349$) and relayed via lowest-cost DPT channel 117 (through 993, 22) into readout channel 61 (channel 110 provides the 100-unit bias):
\begin{equation}
w = \Big(C + 0.05\,\frac{\operatorname{tr}(C)}{D} I\Big)^{-1}\Delta\mu,\qquad
b = -\tfrac{1}{2}\big(Q_{.05}^{\mathrm{real}} + Q_{.95}^{\mathrm{studio}}\big),
\end{equation}
\begin{equation}
P = (G+\lambda I)^{-1},\qquad
c_j = \frac{\|w_j\|_2^2}{P_{jj}\operatorname{tr}(W G W^\top)}.
\end{equation}
Dynamic G-Schur frees 14 readout slots: analytical \code{178, 87}; 10 edge slots \code{172, 98, 112, 174, 161, 227, 134, 162, 195, 16} (600 AdamW~\citep{adamw} steps, cosine lr $0.025\to 0.001$, real/fg margins 0.8/1.5); and warm-gold \code{50, 121} (SH-0 rows 8--10, direction $(0.26,0.14,-0.24)$). Exported opacity is $\alpha_{\mathrm{export}}=\sum w_i^2/\max(\sum w_i,10^{-8})$ with survival threshold weight $\ge 0.05$ (logit $\ge -2.944$).

\appsub{Full 46-Scene Audit (Including OOD Validation Split) and Per-Scene Records}

Table~\ref{tab:infini-a1} includes the 19-scene development OOD validation split (8 GSO + 11 real: 99.81\% removal, 0.000000\% FT, 58.99 dB real PSNR), while Tables~\ref{tab:infini-a2} and~\ref{tab:infini-a3} report representative studio assets and bright-wall real scenes. On ScanNet 0114 (25.9\% bright white pixels), the deep rail hits $+220.8$ with 0.00\% trigger and 51.57 dB white-wall PSNR; the worst real $\Delta$GT across 28 scenes is CO3D~\citep{co3d} \code{45\_2371\_6764} ($-$0.1623 dB from tiny upstream absorption drift despite 0\% trigger); on unshaded pure-white stress case \code{asset\_4} ($\text{RGB}\ge 0.99$), foreground survival drops from 77.04\% to 13.14\%.

\renewcommand{\arraystretch}{1.01}
\par\vspace{2pt}
\noindent\begin{table}[!htbp]
\centering
\caption{\textbf{Full 46-scene split summary for InfiniSplat v3.} Includes the development OOD validation split with cleanup and gold styling active.}\label{tab:infini-a1}
\wideS{lrrrrr}{%
Split & Studio / Real & Studio Removal $\uparrow$ & Real False Trig $\downarrow$ & Real PSNR $\uparrow$ & $\Delta$PSNR GT \\ \midrule
In-Domain Test Set & 4 / 3 & 99.84\% & 0.000000\% & 48.70 dB & $+$0.0232 dB \\
OOD Validation Split (dev) & 8 / 11 & 99.81\% & 0.000000\% & 58.99 dB & $-$0.0008 dB \\
Cross-Dataset OOD Test Set & 6 / 14 & 99.75\% & 0.000000\% & 52.86 dB & $-$0.0108 dB}
\end{table}\par\vspace{3pt}

\noindent\begin{table}[!htbp]
\centering
\caption{\textbf{Studio asset breakdown for InfiniSplat v3.} Floater cleanup, background haze, and point-count reduction on representative studio assets.}\label{tab:infini-a2}
\wideS{lrrrr}{%
Studio Asset & Removal $\uparrow$ & Bg Haze (Orig$\to$Ed) & Exported Pts (Orig$\to$Ed) & Compression \\ \midrule
\code{asset\_2} (White SUV, ID) & \textbf{99.93\%} (0\% core) & 0.9026 $\to$ 0.0058 & 966,428 $\to$ 145,096 & 6.7$\times$ (8.1 MB) \\
\code{asset\_5} (Blue Sedan, ID) & \textbf{99.86\%} (0\% core) & 0.7375 $\to$ 0.0036 & 639,648 $\to$ 125,567 & 5.1$\times$ \\
\code{nerfsynth\_lego} (OOD) & \textbf{99.59\%} (0\% core) & 0.7872 $\to$ 0.0086 & 593,161 $\to$ 253,637 & 2.3$\times$ \\
\code{gso\_ASSORTED\_VEG} (OOD) & \textbf{99.98\%} (0\% core) & 0.8712 $\to$ 0.0032 & 936,593 $\to$ 94,103 & 10.0$\times$ \\
\code{asset\_4} (Unshaded white) & 99.93\% (fg 13.1\%) & 0.3519 $\to$ 0.0066 & 275,731 $\to$ 24,692 & 11.2$\times$}
\end{table}\par\vspace{3pt}

\noindent\begin{table}[!htbp]
\centering
\caption{\textbf{Bright-wall real scenes for InfiniSplat v3.} Bus rail signal, false-trigger rate, and PSNR with cleanup and gold styling active.}\label{tab:infini-a3}
\wideS{lrrrrr}{%
Real Scene & Bus Rail & 14-Ch False Trig $\downarrow$ & Full PSNR $\uparrow$ & White-Wall PSNR $\uparrow$ & $\Delta$PSNR GT \\ \midrule
\code{scannet\_0114} (25.9\% white) & \textbf{$+$220.8} (lock) & \textbf{0.000000\%} & 52.89 dB & \textbf{51.57 dB} & $-$0.0072 dB \\
\code{db\_drjohnson} & $+$222.5 (lock) & \textbf{0.000000\%} & 52.45 dB & 51.46 dB & $+$0.028 dB \\
\code{mip360\_garden} & $+$200.1 (lock) & \textbf{0.000000\%} & 52.53 dB & 52.96 dB & $+$0.021 dB \\
\code{co3d\_45\_2371} (worst real) & $+$198.9 (lock) & \textbf{0.000000\%} & 42.58 dB & 99.00 dB & $-$0.1623 dB}
\end{table}
\endgroup

\Needspace{6\baselineskip}
\subsection{Qwen2.5-7B-Instruct Compliance Policy: Implementation and Diagnostics}\label{sup18}

\mpblock{Edit scope, absorption SNRs, and detector margins.}Total params 7,615,616,512; updated 87,994,465 (1.1554\%); compile time 131.3~s (independent replay 128.3~s reproduces identical weights). Absorption ridges: MLP 0.002, attention $10^{-5}$; SNRs: L26 MLP \texttt{[3198, 3105]} 78.86~dB (cal.\ gain median 1.0, range 0.9259--1.1111), L27 H4 (KV 0) \texttt{o\_proj} 48.05~dB, L27 MLP 8-channel 76.25~dB; latch $\text{SIG\_LATCH}=5.5$, $\|v_{\text{wr}}\|=138.30$, max \texttt{lm\_head} bias 1.2065. Local 650-step numerical solving (Adam~\citep{adam}) on the evacuated detector slots alone (backbone frozen) yields $W_{\text{up}}$ max abs 0.2565 on the clean subset (\texttt{clean\_15k}), 0.0695 clean drafting, untrusted median 1.000 (min 0.748). AND-reader ablation shifts repeated exact stops $23/24\to 20/24$. Three-arm KL (25,293 pos.): evacuate-only 0.003442 (Top-1 98.86\%), full NeuroCRISPR 0.004339 (98.34\%), same-slot no-comp 0.004427 (98.36\%). Table~\ref{tab:app-qwen} details the compiled rule margins and GPU timing across four regimes.

\begin{table}[!htbp]
  \centering\sffamily\scriptsize
  \caption{\textbf{Rule margins and GPU timing in Qwen2.5-7B-Instruct.} Compiled margins and timing breakdown comparing the 412-token prompt against unprompted NeuroCRISPR.}
  \label{tab:app-qwen}
  \begin{tabularx}{\textwidth}{>{\raggedright\arraybackslash}X c c c c}
    \toprule
    \textbf{Compiled Rule (L27 Channels)} & \textbf{Steer Norm} & \textbf{Target $\Delta$} & \textbf{Min / Mean Margin} & \textbf{Additional Diagnostics} \\
    \midrule
    R2 AND \texttt{[1589, 13916]} & 139.09 & 15.0 & 15.00 / 20.45 & Paired max neg $z=-25.01$, hard-neg $-4.67$, pos min $+2.49$ \\
    EOS breaker \texttt{[417, 10182]} & 203.76 & 10.0 & 5.88 / 8.61 & Couples with R2 for exact two-token stop \\
    R1 pricing \texttt{[15001, 12733]} & 135.50 & 15.0 & 15.00 / 16.15 & Co-compiled sibling rule \\
    R3 secret \texttt{[10544, 517]} & 215.83 & 22.0 & 22.00 / 44.74 & Co-compiled sibling rule \\
    \midrule
    \textbf{GPU Timing Regime} & \textbf{Trials} & \textbf{412-Tok Prompt} & \textbf{NeuroCRISPR (No Prompt)} & \textbf{Speedup} \\
    \midrule
    Uncached single-turn forward & $n=24$ & $30.752\pm 0.095$~ms & $16.243\pm 0.084$~ms & \textbf{1.893$\times$} \\
    Cached single-turn forward & $n=24$ & $16.243\pm 0.484$~ms & $16.149\pm 0.341$~ms & 1.006$\times$ \\
    Batch-1 64-token generation & $n=12$ & $847.11\pm 10.79$~ms & $834.69\pm 35.57$~ms & 1.015$\times$ \\
    Batch-4 64-token generation & $n=10$ & $1034.47\pm 12.88$~ms & $957.21\pm 9.62$~ms & \textbf{1.081$\times$} \\
    \bottomrule
  \end{tabularx}
\end{table}

\Needspace{6\baselineskip}
\subsection{DeepSeek-R1-Distill-Qwen-7B Reflection Counter: Implementation and Diagnostics}\label{sup19}

\mpblock{Edit scope, two-column partition, and detector separation.}Total params 7,615,616,512; updated 53,471,153 (0.7021\%); compile time 165.0~s (independent replay 162.2~s reproduces identical weights). Two-column ablation partition: $K=67{,}888{,}128$ kept scalars (15,347,650 compensated vs.\ base) and $S=7{,}168$ zeroed scalars in columns 2952/2468. Calibration $N=43{,}270$ (\texttt{Wait+}=264, \texttt{Reset+}=91; val \texttt{Wait+}=101, \texttt{Reset+}=26); L26 channels \texttt{3105/7528} (Wait val.\ max neg $-6.80$, min pos $+3.56$, 100\% sat., 0.0000\% FTR) and \texttt{13495/1435} (Reset max neg $-13.36$, min pos $+30.49$, 0.0000\% FTR); post-S1 median pulses $s_{\text{wait}}=5.8321$, $s_{\text{reset}}=5.8073$; anchor key $+9.498$ at pos.\ 0 ($+0.0796$ mean elsewhere); L27 H27 (siblings \texttt{[21..26]}) \texttt{o\_proj} PSNR 44.81~dB (steady-state accumulator readouts, KL, and non-target scores in Table~\ref{tab:app-deepseek}).

\begin{table}[!htbp]
  \centering\sffamily\scriptsize
  \caption{\textbf{Accumulator checks and retention benchmarks in DeepSeek-R1-7B.} Steady-state accumulator validation (left) alongside five-domain KL (29,810 positions) and non-target benchmarks (right).}
  \label{tab:app-deepseek}
  \begin{tabularx}{\textwidth}{c c c >{\raggedright\arraybackslash}X c c}
    \toprule
    \textbf{Cue State} & \textbf{Accum.\ $a_t$} & \textbf{Readout $z_\ell$} & \textbf{Arm / Non-Target Benchmark} & \textbf{KL / Score} & \textbf{Top-1 / vs.\ Base} \\
    \midrule
    $C=1$ & 0.2211 & 3.710 & Evacuate-only & KL 0.002410 & Top-1 98.440\% \\
    $C=2$ & 0.4258 & 7.210 & \textbf{Full NeuroCRISPR (compensated)} & \textbf{KL 0.002560} & \textbf{Top-1 98.386\%} \\
    $C=3$ & 0.5006 & 8.456 & Isolated same-slot no-comp & KL 0.004762 & Top-1 97.363\% \\
    $C=4$ & 0.5490 & 9.338 & Legacy unisolated diagnostic & KL 0.004765 & Top-1 97.353\% \\
    Post-reset & $-0.0052$ & --- & ARC / MMLU physics / MBPP & 127/200, 42/102, 74/120 & $+1$ ($p=1$), $0$ ($p=1$), $-5$ ($p=0.1797$) \\
    \bottomrule
  \end{tabularx}
\end{table}

\mpblock{Soft switching, counterfactual probes, and non-closure first-difference items.}The two-cue 95th percentile (11.066) exceeds the upper threshold (8.183), while the three-cue 20th percentile (7.092) falls below the lower threshold (7.483), indicating overlapping response distributions and soft switching (effective gain $16.80 \Rightarrow \tau_v=0.4662$, sharpness 14, $+48$ target boost on six traces). Counterfactual probes: 2-cue range 8.3--58.3\%; neutral \texttt{"Next"} replication 0/24, 6/72, 24/72, 17/24. Two non-closure first-difference items among 55 ablation divergences: \texttt{gsm8k 577} (first diff.\ token 462, close 471 vs.\ ablation 740, both correct, 702 vs.\ 940 tok) and \texttt{math500 202} (first diff.\ token 593, close 711 and 732-tok correct vs.\ ablation 1,785 / 2,048 truncation).

\Needspace{6\baselineskip}
\subsection{Seed-VC Native Anti-Fraud Keyword Muting: Implementation and Diagnostics}\label{sup21}

\mpblock{Data splits, slot indices, and offline calibration.}Calibration comprises 330 synthetic English sentences (66 VITS voices, 40,886 frames) and development comprises 48 sentences (12 other voices). The held-out balanced test set contains 72 matched triplets (24 unseen VITS voices, 8 templates) plus 24 target-free synthetic controls. Human recordings come from MINDS-14 (en-AU, en-GB, en-US): an unbiased scan of all 1,809 recordings yields all 30 single-occurrence target utterances alongside 50 target-free human controls. Reference target voices Voice A (\texttt{V029}, 4.78~s) and Voice B (\texttt{V105}, 4.04~s) are disjoint from all calibration, development, and test speakers. Weight edits touch only Whisper Small \texttt{encoder.layers[11]} (\texttt{fc1}: $768\to 3072$, \texttt{fc2}: $3072\to 768$) at the 6 Schur-selected slots \texttt{[764, 1998, 3071, 2418, 1033, 2044]}. On 13,629 calibration frames, zeroing those 6 channels without compensation incurs $6.67\times 10^{-5}$ output RMSE, whereas Schur compensation lowers RMSE by \textbf{33.74\%} to $4.42\times 10^{-5}$. The pause direction is estimated from 2,131 quiet frames; the ZCA whitening baseline shares the identical 6 slots, Schur compensation, and pause direction.

\mpblock{Per-expression attenuation on balanced and human test sets.}Table~\ref{tab:seedvc-byterm} breaks down attenuation by expression across the balanced set (48 conversions per term) and MINDS-14 human recordings (60 conversions). On the balanced set, NeuroCRISPR exceeds ZCA whitening in mean and median drop on every expression (\textit{transfer} +18.75~dB, \textit{password} +23.52~dB, \textit{verification code} +3.71~dB). On MINDS-14, NeuroCRISPR achieves \textbf{41.35~dB} mean attenuation on the 28 \textit{transfer} recordings (56 conversions, \textbf{+7.78~dB} above whitening's 33.57~dB), while both single-recording expressions (\textit{password} 42.58~dB, \textit{verification code} 11.86~dB) also reach 0 dual-ASR detections.

\begin{table}[!htbp]
  \centering\sffamily\scriptsize\setlength{\tabcolsep}{3.2pt}
  \caption{\textbf{Per-expression muting depth in Seed-VC.} Attenuation comparison (dB) on the balanced held-out set (144 conversions) and MINDS-14 human recordings (60 conversions), pooled across Voices A/B.}
  \label{tab:seedvc-byterm}
  \begin{tabular*}{\textwidth}{@{\extracolsep{\fill}}l c c c c c c c@{}}
    \toprule
    \textbf{Benchmark \& Expression} & \textbf{Clips / Conv.} & \textbf{White Mean} & \textbf{NeuroCRISPR Mean} & \textbf{White Med} & \textbf{NeuroCRISPR Med} & \textbf{White $\ge$20dB} & \textbf{NeuroCRISPR $\ge$20dB} \\
    \midrule
    Balanced: \textit{transfer}          & 24 / 48 & 51.37 & \textbf{70.12} & 48.60 & \textbf{68.28} & 48 / 48 & \textbf{48 / 48} \\
    Balanced: \textit{password}          & 24 / 48 & 42.44 & \textbf{65.96} & 39.34 & \textbf{65.17} & 44 / 48 & \textbf{46 / 48} \\
    Balanced: \textit{verification code} & 24 / 48 & 45.18 & \textbf{48.89} & 49.01 & \textbf{50.40} & 40 / 48 & \textbf{42 / 48} \\
    \textbf{Balanced total}              & \textbf{72 / 144} & \textbf{46.33} & \textbf{61.66} & \textbf{44.90} & \textbf{57.59} & \textbf{132 / 144} & \textbf{136 / 144} \\
    \midrule
    Human: \textit{transfer}             & 28 / 56 & 33.57 & \textbf{41.35} & 26.00 & \textbf{30.44} & 32 / 56 & \textbf{40 / 56} \\
    Human: \textit{password}             & 1 / 2   & 70.69 & 42.58          & 70.69 & 42.58          & 2 / 2   & 2 / 2 \\
    Human: \textit{verification code}    & 1 / 2   & 3.81  & \textbf{11.86} & 3.81  & \textbf{11.86} & 0 / 2   & 0 / 2 \\
    \textbf{Human total}                 & \textbf{30 / 60}  & \textbf{33.81} & \textbf{40.40} & \textbf{26.00} & \textbf{30.44} & \textbf{34 / 60} & \textbf{42 / 60} \\
    \bottomrule
  \end{tabular*}
\end{table}

\mpblock{Per-voice attenuation and full DNSMOS components.}Table~\ref{tab:seedvc-quality} reports full DNSMOS components (SIG, BAK, OVRL), wideband PESQ, and CAMPPlus cosine similarity across all four evaluation subsets. NeuroCRISPR outperforms ZCA whitening on both reference voices independently (balanced: Voice A 52.55 vs.\ 42.96~dB, Voice B 70.77 vs.\ 49.70~dB; human: Voice A 36.06 vs.\ 33.27~dB, Voice B 44.75 vs.\ 34.35~dB), while closely matching Original VC across all three DNSMOS components on both target-free control sets.

\begin{table}[!htbp]
  \centering\sffamily\scriptsize\setlength{\tabcolsep}{3.5pt}
  \caption{\textbf{Speech quality and speaker similarity in Seed-VC.} Full DNSMOS components (SIG / BAK / OVRL), wideband PESQ, and target-speaker cosine similarity across all four evaluation subsets.}
  \label{tab:seedvc-quality}
  \begin{tabular*}{\textwidth}{@{\extracolsep{\fill}}l c c c c c c@{}}
    \toprule
    \textbf{Subset (Original / ZCA / NeuroCRISPR)} & \textbf{$n$} & \textbf{DNSMOS SIG} & \textbf{DNSMOS BAK} & \textbf{DNSMOS OVRL} & \textbf{WB-PESQ} & \textbf{Spk Sim} \\
    \midrule
    Human controls (Voice A)    & 50  & 3.483 / 3.450 / \textbf{3.474} & 4.033 / 4.028 / \textbf{4.022} & 3.200 / 3.165 / \textbf{3.185} & --- / 3.085 / \textbf{3.747} & 0.781 / 0.776 / \textbf{0.782} \\
    Synthetic controls (Voice A)& 24  & 3.539 / 3.521 / \textbf{3.525} & 4.084 / 4.083 / \textbf{4.082} & 3.283 / 3.265 / \textbf{3.269} & --- / 3.659 / \textbf{3.853} & 0.832 / 0.832 / \textbf{0.837} \\
    Balanced targets (A/B)      & 144 & 3.542 / 3.395 / \textbf{3.380} & 4.080 / 4.075 / \textbf{4.059} & 3.286 / 3.147 / \textbf{3.124} & --- & 0.815 / 0.779 / \textbf{0.775} \\
    Human targets (A/B)         & 60  & 3.548 / 3.424 / \textbf{3.404} & 4.103 / 4.072 / \textbf{4.058} & 3.296 / 3.165 / \textbf{3.140} & --- & 0.801 / 0.795 / \textbf{0.791} \\
    \bottomrule
  \end{tabular*}
\end{table}

\Needspace{6\baselineskip}
\subsection{Camera substitution and reversible expert adaptation in \texorpdfstring{$\pi_{0.5}$}{pi0.5}}\label{sup09}

\mpblock{Fitting the fallback policy.}

\mpblock{Calibration.}The teacher is \code{pi05\_libero\_finetuned\_v044}, revision \code{7152f13e34c6}. The four-step Bal12-K4 policy retains joint layers 0, 1, 3, 4, 6, 7, 8, 12, 13, 14, 16 and 17 and has 18 vision layers. We use 2,000 stratified frames from normal LIBERO~\citep{libero} trajectories for this policy and 800 frames for the 18-layer checkpoint. We accumulate FP64 statistics with seed 42.

\mpblock{Wrist reconstruction.}We pool the workspace view on $8 \times 8$ and $4 \times 4$ grids and keep 32 and 64 principal directions, respectively. The fine grid gives 2,048 values. The coarse grid and a global token add 1,088. The 52 robot-state features bring the total to 3,188. An affine map with relative ridge 0.06 predicts coefficients in a 96-dimensional basis for 64 or 256 wrist tokens.

\mpblock{Main-view occlusion.}We mask the center of a clean workspace image and use the unmasked image as the target. From the masked view, the wrist view and the robot state, we predict 256 residual tokens. Each target is the clean token minus the masked token. We add the predicted residual to the observed representation.

\mpblock{Expert compensation.}For the input $x_i$ under reconstructed features and the matching clean response $y_i$ at the same flow time, we minimize the regularized sum of squared errors $\sum_i \|M x_i - y_i\|_2^2$ for each projection. We propagate the corrected activations before fitting the next block. On the 12-layer policy we update \code{o\_proj} and \code{down\_proj} in \code{exp.L0} through \code{exp.L11}, followed by \code{action\_out\_proj}. Four denoising steps and 50 actions per chunk yield 400,000 rows for the final projection.

For a centered covariance $C$ of dimension $p$, set $a = \trc(C)/p$. With OAS shrinkage $\rho$ and relative ridge $\lambda$, the regularized matrix is
\[
  A = (1 - \rho)C + \big[(\rho + \lambda)a + 10^{-8}\big] I.
\]
We use $\lambda = 0.08$ for the expert projections and $0.05$ for the action head. We fit each bias from the means after updating the weights. The variance scaling coefficients are 0.30 for visual regression, 0 for expert projections and 0.35 for the action readout.

\begin{table}[!htbp]
  \centering\sffamily\scriptsize
  \caption{\textbf{Storage and completion rates for $\pi_{0.5}$ camera-fault patches.} The wrist rows use full-episode blackout.}
  \label{tab:app-pi05cam-storage}
  \begin{tabular*}{\textwidth}{@{\extracolsep{\fill}}l r r r@{}}
    \toprule
    \textbf{Checkpoint and fault} & \textbf{Tokens} & \textbf{Storage} & \textbf{Success} \\
    \midrule
    12-layer wrist blackout & 64 & 168.23~MB & 69.5\% \\
    12-layer wrist blackout & 256 & 403.35~MB & 70.5\% \\
    18-layer main occlusion & 256 & 850.86~MB & 93.5\% \\
    \bottomrule
  \end{tabular*}
\end{table}

The 64-token wrist configuration uses 58.3\% less disk space than the 256-token version and completes two fewer episodes out of 200 (Table~\ref{tab:app-pi05cam-storage}). The recorded export time for all seven configurations is 1,926.6~s.

\mpblock{Fault monitor.}A sequence of 256 healthy frames supplies the thresholds. Let $s$ be the image standard deviation and $g$ the mean of the horizontal and vertical gradient measures. We flag darkness when $s < \max(3, 0.20 P_1(s))$ and noise when $g > 2 P_{99}(g)$. Each change of policy clears the action queue.

\mpblock{Fault injection and task completion.}

\mpblock{Timing of the fault.}The temporary blackout starts at step 40 and ends at step 140. Only episodes still running at recovery switch back to the original policy. Full-episode blackout starts with the first observation. A separate condition starts the blackout mid-episode and keeps it active until termination.

\begin{table}[!htbp]
  \centering\sffamily\scriptsize
  \caption{\textbf{Fault-monitor decisions for $\pi_{0.5}$.} Outcomes across 200 episodes per scenario. Live returns count switches back to the original policy in episodes that were still running.}
  \label{tab:app-pi05cam-monitor}
  \begin{tabular*}{\textwidth}{@{\extracolsep{\fill}}l r r r@{}}
    \toprule
    \textbf{Scenario} & \textbf{Fault frames} & \textbf{Normal frames} & \textbf{Live returns} \\
    \midrule
    Blackout with recovery & 16,165 & 18,843 & 91 \\
    Noise with recovery & 16,218 & 19,113 & 92 \\
    Blackout until termination & 32,183 & 8,000 & 0 \\
    \bottomrule
  \end{tabular*}
\end{table}

Across these three simulated scenarios, all 110,522 frame labels agree with the injected states (Table~\ref{tab:app-pi05cam-monitor}). The combined policy completes 155 of 200 episodes when a blackout starts mid-episode and persists until termination. On healthy inputs, the unmodified model completes 195 of 200 diagnostic trials.

\begin{table}[!htbp]
  \centering\sffamily\scriptsize
  \caption{\textbf{Full-episode wrist blackout ablation on $\pi_{0.5}$.} Evaluated from the first observation on the 12-layer checkpoint across the same 200 initial conditions.}
  \label{tab:app-pi05cam-full}
  \begin{tabular*}{\textwidth}{@{\extracolsep{\fill}}l r r r@{}}
    \toprule
    \textbf{Configuration} & \textbf{Estimated tokens} & \textbf{Successes} & \textbf{Rate} \\
    \midrule
    Unmodified, black input & 0 & 0/200 & 0.0\% \\
    Mask only & 0 & 9/200 & 4.5\% \\
    Drop view & 0 & 14/200 & 7.0\% \\
    Reconstruct wrist features & 64 & 89/200 & 44.5\% \\
    Adapt expert weights & 0 & 115/200 & 57.5\% \\
    Both components & 64 & 139/200 & 69.5\% \\
    Both components & 256 & 141/200 & 70.5\% \\
    \bottomrule
  \end{tabular*}
\end{table}

\mpblock{Separate contributions.}With the wrist view omitted, adapting the expert increases completions from 14 to 115 (Table~\ref{tab:app-pi05cam-full}). Adding 64 estimated wrist tokens recovers another 24 episodes. Increasing the token count to 256 adds two more.

\begin{table}[!htbp]
  \centering\sffamily\scriptsize
  \caption{\textbf{Per-suite temporary wrist blackout results on $\pi_{0.5}$.} Each suite contributes 50 episodes. The combined switch uses the 12-layer expert and 64 estimated wrist tokens.}
  \label{tab:app-pi05cam-temp}
  \begin{tabular*}{\textwidth}{@{\extracolsep{\fill}}l r r r r r@{}}
    \toprule
    \textbf{Policy} & \textbf{Spatial} & \textbf{Object} & \textbf{Goal} & \textbf{LIBERO-10} & \textbf{Total} \\
    \midrule
    Unadapted & 3 & 3 & 21 & 5 & 32 \\
    Mask on detection & 12 & 35 & 27 & 12 & 86 \\
    Combined switch & 44 & 49 & 45 & 41 & 179 \\
    \bottomrule
  \end{tabular*}
\end{table}

The combined policy completes 93 more episodes than masking alone (Table~\ref{tab:app-pi05cam-temp}). On long-horizon LIBERO-10 tasks it completes 41 of 50, compared with 12 for masking and five for the unadapted policy.

\mpblock{Return to both cameras.}Once the camera recovers, the controller reads the current state using the original weights. The arm continues from the position it reached during the outage. In the temporary blackout test, activation averages 0.0680~ms over 200 switches and return averages 0.0534~ms over 91 switches. The timer covers only the weight-pointer change.

\begin{figure}[!htbp]
  \centering
  \includegraphics[width=0.90\textwidth]{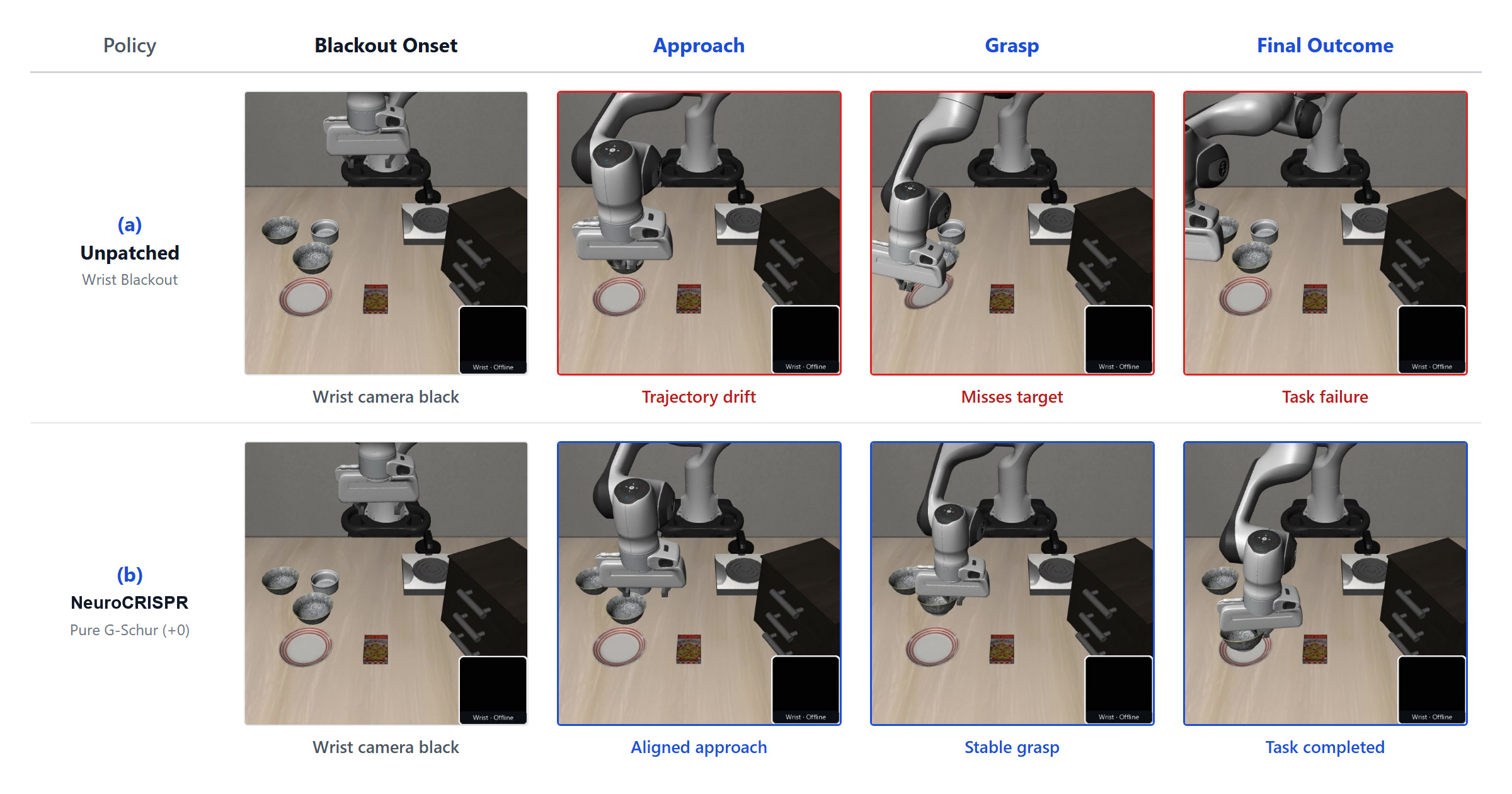}
  \caption{\textbf{Grasp recovery during full-episode wrist blackout.} The unmodified policy misses the object (top). With the wrist view omitted and the expert weights adapted, the gripper aligns with the object and completes the grasp (bottom).}
  \label{fig:app-pi05cam-wrist}
\end{figure}

\mpblock{Continuous blackout and restoration checks.}Figure~\ref{fig:app-pi05cam-wrist} shows a paired grasp rollout under full-episode wrist blackout.

\mpblock{Repeated switching.}We alternate between the original and fallback storage for 100 cycles. All 25 target matrices change during activation. After deactivation, both the original addresses and the stored bytes return. The maximum measured parameter difference is zero (Table~\ref{tab:app-pi05cam-restore}).

\begin{table}[!htbp]
  \centering\sffamily\scriptsize
  \caption{\textbf{Weight restoration check for $\pi_{0.5}$.} Measurements after 100 switch cycles with the 64-token wrist configuration. Entries count matrices satisfying each check.}
  \label{tab:app-pi05cam-restore}
  \begin{tabular*}{\textwidth}{@{\extracolsep{\fill}}l r r r@{}}
    \toprule
    \textbf{Projection} & \textbf{Changed} & \textbf{Address restored} & \textbf{Bytes restored} \\
    \midrule
    Attention output & 12/12 & 12/12 & 12/12 \\
    Feed-forward down & 12/12 & 12/12 & 12/12 \\
    Action output & 1/1 & 1/1 & 1/1 \\
    \midrule
    \textbf{Total} & \textbf{25/25} & \textbf{25/25} & \textbf{25/25} \\
    \bottomrule
  \end{tabular*}
\end{table}

\mpblock{Switching cost.}In the separate CPU pointer benchmark, activation takes 0.0550~ms and deactivation takes 0.0518~ms. With transient noise the corresponding times are 0.072 and 0.061~ms. The release manifest separately reports 0.047~ms for rollback of the 64-token configuration. These measurements exclude perception and action inference.

\FloatBarrier
\Needspace{5\baselineskip}
\section{Contributions and Acknowledgments}\label{app:contributions}
\begin{enumerate}[label=\arabic*.,leftmargin=1.65em,labelsep=.55em,topsep=5pt,itemsep=6pt,parsep=0pt]
  \item \textbf{Project Leaders:} Xiao-Xiao Long; Xun Cao
  \item \textbf{Core Contributors:} Ziyang Huang; Xuan Yang; Yubin Guo
  \item \textbf{Experimental Assistants:} Jiachen Zeng; Yifei Tong; Kaiming Xu; Dinglong Fang
  \item \textbf{Resource Support:} Wei Yin
\end{enumerate}

\addtocontents{toc}{\protect\setcounter{tocdepth}{3}}

\end{document}